\documentclass[pmlr,11pt]{jmlr}
\usepackage{times}
\usepackage{mathtools}
\usepackage{enumitem}
\usepackage{booktabs}
\usepackage{multicol}
\makeatletter
\def\ps@jmlrtps{\let\@mkboth\@gobbletwo
  \let\@oddhead\@empty\let\@evenhead\@empty
  \def\@oddfoot{\hfill\small\thepage\hfill}\let\@evenfoot\@oddfoot}
\renewenvironment{proof}[1][\proofname]{\par\addvspace{6pt plus 2pt minus 1pt}\noindent{\bfseries\upshape #1\ \,}}{\jmlrQED}
\renewcommand{\jmlrQED}{\ifvmode\leavevmode\else\unskip\fi
  {\nobreak\hfil\penalty50\hskip1em\null\nobreak\hfil\jmlrBlackBox
  \parfillskip=0pt \finalhyphendemerits=0 \par}\bigskip}
\newcommand{\shortcontents}{\begingroup\footnotesize
  \renewcommand*\l@section[2]{\@dottedtocline{1}{0pt}{1.6em}{##1}{##2}}%
  \par\addvspace{8pt}\noindent{\normalsize\bfseries Contents}\par\nobreak\vspace{-7pt}%
  \setlength{\columnsep}{20pt}\begin{multicols}{2}\@starttoc{toc}\end{multicols}\endgroup}
\makeatother
\ifdefined\jmlrBlackBox\else\newcommand{\jmlrBlackBox}{\rule{1.5ex}{1.5ex}}\renewcommand{\shortcontents}{}\fi
\newcommand{\eps}{\varepsilon}
\newcommand{\TV}{d_{\mathrm{TV}}}
\newcommand{\nstar}{n^{*}}
\newcommand{\Poi}{\mathrm{Poi}}
\newcommand{\BC}{\mathrm{BC}}
\newcommand{\Hel}{\mathrm{H}}
\newcommand{\E}{\mathbb{E}}
\renewcommand{\Pr}{\mathbb{P}}
\newcommand{\cA}{\mathcal{A}}
\newcommand{\qt}{\tilde q}
\newcommand{\norm}[1]{\lVert #1\rVert}
\newcommand{\Phivv}{\Phi_{\mathrm{VV}}}
\newcommand{\Nd}{N_\Gamma}     % sample size at which Gamma drops to eps

\title[Tilt and Hide: Instance-Optimal Identity Testing]{Tilt and Hide: Instance-Optimal Identity Testing \\ at Every Distance and Confidence Level}
\author[Zhang]{\Name[Xiaochuan Zhang]{Xiaochuan Zhang}}

\begin{document}
\maketitle

\begin{abstract}
In identity testing, one observes samples from an unknown distribution $p$ on $[k]$ and must decide, with error probability at most $\delta$, whether $p$ equals a known reference $q$ or is more than $\eps$ away from it in total variation. We determine the sample complexity $\nstar(q,\eps,\delta)$ up to universal constants, for every reference $q$, every distance $\eps$ and every $\delta\le1/3$. For constant $\delta$ this was an open problem of Canonne (COLT 2024), which several recent manuscripts solve; for small $\delta$, formulas were known only for special $q$ and in the worst case.

We show that an adversary who wants to fool every test needs only two moves. It replaces $q$ by another fixed distribution (tilt); this changes expected counts, and detecting it costs a factor $\log(1/\delta)$. Then it changes the masses of the symbols independently at random (hide); this shows only in repeated observations, and detecting it costs a factor $\sqrt{\log(1/\delta)}$. For $\eps<1/2$ the distances gained by the two moves add up. So the price of confidence depends on the exact distance: for every $\theta\in(3/5,1)$, $\nstar$ can grow like $\log^\theta(1/\delta)$ over an arbitrarily long range of $\delta$.

Our tests are explicit and run in near-linear time. We also treat two different error probabilities, and distances $\eps\ge1/2$, where fewer than $\log(1/\delta)$ samples can suffice. The distance that can be hidden is, up to constants, a maximum of $k$ elementary expressions. For constant $\delta$ we compare our formula with the bounds of Valiant and Valiant, and for $\eps<1/2$ we give a second, direct proof. In experiments with a version of Zipf's law on a million symbols, three distances and $10^{-10}\le\delta\le10^{-1}$, a simplified test needs at most $2.8$ times as many samples as any test with a Poisson sample size.
\end{abstract}

\begin{keywords}
identity testing, instance optimality, error probability, sample complexity
\end{keywords}

\shortcontents

\section{Introduction}\label{sec:intro}

Does a sample come from a given distribution? For discrete data, this question of goodness of fit is called \emph{identity testing}. It arises whenever data are checked against a model, for example to validate a random number generator or to notice that a data stream has changed, and identity testers are building blocks for testing many other properties \citep{Canonne20survey}.

Let $q=(q_1\ge\dots\ge q_k>0)$ be a known reference distribution on $[k]=\{1,\dots,k\}$, $k\ge2$. We observe $n$ i.i.d.\ samples from an unknown distribution $p$ on $[k]$. A (possibly randomized) test must accept if $p=q$ and reject if $\TV(p,q)=\sum_i(q_i-p_i)_+>\eps$, each with probability at least $1-\delta$. Let $\nstar(q,\eps,\delta)$ be the least $n$ for which such a test exists, and let $L=\ln(1/\delta)$. Throughout, $0<\delta\le\frac13$, and $c,C>0$ are universal constants that may vary from line to line. We write $A\asymp B$ if $cB\le A\le CB$; in $\asymp_\eps$, the constants may depend on $\eps$. We call the elements of $[k]$ atoms.

The roles of the reference and of the confidence have mostly been studied separately.

\paragraph{The role of the reference.} For constant $\delta$ and $\eps<\frac12$, $\Theta(\sqrt k/\eps^2)$ samples are necessary and sufficient in the worst case over $q$ \citep{Paninski08,ChanDVV14,ValiantV17,DiakonikolasK16}. But the reference is known before sampling, and many references are much easier. For a vector $v$ with non-negative entries let $\norm v_{2/3}=(\sum_iv_i^{2/3})^{3/2}$. \citet{ValiantV17} proved that
\begin{equation}\label{eq:vv}
c\max\Big\{\frac1\eps,\ \frac{\Phivv(q,\eps)}{\eps^2}\Big\}\ \le\ \nstar\big(q,\eps,\tfrac13\big)\ \le\ C\max\Big\{\frac1\eps,\ \frac{\Phivv(q,\eps/16)}{\eps^2}\Big\} .
\end{equation}
Here $\Phivv(q,\eps)$ is the quasinorm $\norm{\cdot}_{2/3}$ of the vector that remains when one removes from $q$ the largest entry and then the largest set of smallest entries of total mass at most $\eps$. The proof of the lower bound needs the condition $q_1\notin[1-2\eps,1-\eps]$. (We state the bounds as in \citet{Canonne24OP}, with $\eps$ in total variation.) The two sides of \eqref{eq:vv} agree up to a constant factor \emph{inside} $\eps$. This can leave a polynomial gap in $n$, because $\Phivv$ can be very sensitive to the mass that is removed. For Zipf's law $q_i\propto1/i$ and fixed $\eps$, for example, $\nstar(q,\eps,\frac13)$ is of order $k^{(1-\eps)/2}\ln k$, so that even the exponent of $k$ depends on $\eps$, and the two sides differ by a factor $k^{\Theta(\eps)}$. \citet{BlaisCG19} gave incomparable bounds in terms of Peetre's $K$-functional between $\ell_1$ and $\ell_2$, with a gap of the same kind. At COLT 2024, \citet{Canonne24OP} asked three questions:
\begin{enumerate}[label=(Q\arabic*),leftmargin=*,itemsep=1pt,topsep=3pt]
\item Find a succinct and efficiently computable quantity that characterizes $\nstar(q,\eps,\frac13)$ up to constant factors.
\item Relate the bounds with the $\frac23$-quasinorm and those with the $K$-functional directly.
\item Does the lower bound in \eqref{eq:vv} also hold for $q_1\in[1-2\eps,1-\eps]$?
\end{enumerate}
Several recent manuscripts answer (Q1), \citet{Yu26} proposes an answer to (Q3), and \citet{Shmalo26} studies (Q2); see Section~\ref{sec:related}.

\paragraph{The role of the confidence.} The dependence on $\delta$ matters whenever many tests are combined by a union bound. Repeating a test with constant error and taking the majority costs a factor $\Theta(L)$. But for uniform $q$ and $\eps<\frac12$,
\begin{equation}\label{eq:unif}
\nstar(q,\eps,\delta)\ \asymp\ \frac{\sqrt{kL}+L}{\eps^2}
\end{equation}
\citep{HuangM13,DiakonikolasGPP18}, so that confidence costs only $\sqrt L$ as long as $L\le k$. For general $q$, no such formula was known.

\paragraph{This paper.} We treat both together, and determine $\nstar(q,\eps,\delta)$ up to universal constant factors for all $q$, all $\eps$ and all $\delta\le\frac13$. What is new is the joint dependence on $q$, $\eps$ and $\delta$. For constant $\delta$ we give other proofs and another formula, which again answer (Q1) and (Q3); we do not consider (Q2).

\subsection{Main result: tilt and hide}\label{sec:main}

\begin{figure}[t]
\centering
\includegraphics[width=\textwidth]{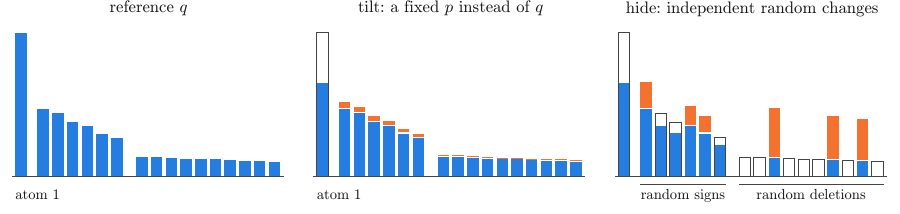}
\caption{The two moves of the adversary (schematic). Blue is the overlap with $q$, orange is excess mass, and empty boxes show missing mass. The tilt changes expected counts, hiding does not. On the right, the tilt has already lowered atom~$1$.}
\label{fig:moves}
\end{figure}

Consider an adversary who looks for a $p$ far from $q$ whose samples look like samples from $q$. We show that, up to constant factors in $n$, it needs only two moves (Figure~\ref{fig:moves}), and a test exists as soon as the distances gained by these moves add up to less than $\eps$.

\emph{Tilt.} Replace $q$ by a fixed $p$ that moves the mass $z$ from one part of $[k]$ to the other, for example from atom~$1$ to the rest. The smaller part can have mass about $s=\min\{\frac12,r\}$ with $r=1-q_1$, and this is best. Its expected count changes by $nz$, while its standard deviation is about $\sqrt{ns}$. With error $\delta$, this can be noticed only if $nz$ is at least of order $\sqrt{nsL}$. So if $ns\ge L$, the tilt gains a distance of about $\sqrt{Ls/n}$.

\emph{Hide.} Now change the atoms independently at random, such that $\E p_i=q_i$, but on average a fraction $x_i$ of atom $i$ is missing, $\E(q_i-p_i)_+=x_iq_i$.
\begin{itemize}[leftmargin=*,itemsep=1pt,topsep=2pt]
\item If $x_i$ is small, multiply $q_i$ by $1\pm2x_i$ with a random sign, as in \citet{Paninski08}.
\item If $x_i$ is close to $1$, delete atom $i$ with probability $x_i$, and multiply its mass by $1/(1-x_i)$ otherwise. Such random deletions were used by \citet{Yu26} and others (Section~\ref{sec:related}).
\end{itemize}
As expected counts stay the same, only repeated observations can give this away. Under $q$, the number of pairs of samples that both show atom~$i$ has a mean of order $\Lambda=(nq_i)^2$. Hiding raises it by the factor $\E(p_i/q_i)^2=1+u$, where $u=4x_i^2$ for signs and $u=x_i/(1-x_i)$ for deletions. We measure the evidence by the relative entropy of the law before hiding with respect to the law after it. It is at most of order $\Lambda\min\{u,u^2\}$ (Lemma~\ref{lem:prices}), as for a Poisson variable whose mean grows from $\Lambda$ to $(1+u)\Lambda$. In both cases, this is about
\[
(nq_i)^2\,h(x_i)\qquad\text{with}\qquad h(x)=\frac{x^4}{1-x} .
\]
The adversary has a budget of order $L$: if all this evidence adds up to less, it is too weak for error $\delta$. So with $m=n/\sqrt L$, it can hide a distance of about the \emph{hiding capacity}
\begin{equation}\label{eq:V}
V(q,m)=\max\Big\{\sum_{i\ge2}q_ix_i\ :\ x\in[0,1)^{k-1},\ \ \sum_{i\ge2}(mq_i)^2h(x_i)\le1\Big\}.
\end{equation}
Atom $1$ is left out: if its mass changes, so does the total count of all other atoms, and this shows like a tilt. Our main result says that nothing beats these two moves.

\begin{theorem}[Distances below one half]\label{thm:small}
For all $k\ge2$, all $q$ on $[k]$, all $0<\eps<\frac12$ and all $0<\delta\le\frac13$, we have $\nstar(q,\eps,\delta)\asymp N$, where $s=\min\{\frac12,1-q_1\}$ and
\begin{equation}\label{eq:N}
N=\frac L\eps+\inf\Big\{n>0:\ \underbrace{V\Big(q,\frac n{\sqrt L}\Big)}_{\text{hide}}+\underbrace{\sqrt{\frac{Ls}n}}_{\text{tilt}}\ \le\ \eps\Big\}.
\end{equation}
\end{theorem}

So confidence has two prices, and their effects add up \emph{inside} $\eps$. What is visible only in repeated observations costs a factor $\sqrt L$: here $n$ appears as $n/\sqrt L$. What is visible in the total count of a set of atoms costs a factor $L$: here $n$ appears as $n/L$. (The term $L/\eps$ covers the case $ns<L$. This many samples are needed to see an event of probability $\eps$ with confidence $1-\delta$.) In infima and minima over $n$, we allow real $n$.

For uniform $q$ we have $V(q,n/\sqrt L)\asymp\min\{1,(kL/n^2)^{1/4}\}$, and \eqref{eq:N} becomes \eqref{eq:unif}. For Zipf's law $q_i\propto1/i$ and fixed $\eps<\frac12$, it gives $\nstar\asymp_\eps\sqrt{L\,k^{1-\eps}}\,\ln k$ if $L\le k^{1-\eps}/\ln^2k$; for larger $L$ the tilt dominates (Proposition~\ref{prop:zipf}; the case $\delta=\frac13$ is due to \citealp{Dewas26harm,Dewas26}). For general $q$, $V$ is given by a convex program with one constraint; for constant $\delta$, such a program is due to \citet{Qin26}. Section~\ref{sec:closed} gives a closed form up to constants, a maximum of $k$ elementary expressions.

\subsection{Contributions}

For constant $\delta$, formulas for all $q$ and $\eps$ were known (Section~\ref{sec:related}), and we only add other proofs, a closed form and the comparison with \eqref{eq:vv}. New are the dependence on $\delta$ for general $q$, and the tools for it.
\begin{itemize}[leftmargin=*,itemsep=1pt,topsep=2pt]
\item \emph{An explicit test} that runs in near-linear time. It combines the number of samples outside atom~$1$ with a sum of piecewise linear scores of the other counts. One parameter determines all scores, by an exponential inequality for a single atom (Lemma~\ref{lem:atom} in Section~\ref{sec:upper}).
\item \emph{A matching lower bound} from one random $p$ with independent coordinates, which is read off from the solution of \eqref{eq:V}. An intermediate law, after the tilt and before the hiding, separates the two moves (Section~\ref{sec:lower}).
\item \emph{Two error probabilities.} For $\eps<\frac12$ and $k\ge3$, the smaller one determines $\nstar$ up to explicit logarithmic factors (Section~\ref{sec:two}). For $\eps\ge\frac12$ this can fail if there are heavy atoms. We determine $\nstar$ in all cases (Section~\ref{sec:large}).
\item \emph{All distances.} For $\eps\ge\frac12$, fewer than $L$ samples can suffice \citep{ProofRush26worst,TPLab26}. We determine $\nstar$ for all $q$, with tests that run in near-linear time, and give one formula for all $\eps$ (Section~\ref{sec:large}).
\item \emph{A closed form, and the quasinorm bounds} (Section~\ref{sec:closed}). The closed form of $V$ can be evaluated in time $O(k)$ for sorted $q$. We also show that the lower bound in \eqref{eq:vv} holds for every $q$, and in a suitable form at every confidence level, but that neither side of \eqref{eq:vv} is tight in general.
\item \emph{A direct proof for constant $\delta$} (Section~\ref{sec:direct}). It does not use the other proof, and its constants are explicit, except for that of the tester of \citet{ValiantV17}. The test splits the alphabet into at most six regions and checks them with this tester, a collision count and a linear statistic.
\item \emph{Experiments} (Section~\ref{sec:exp}). For a version of Zipf's law with $k\approx10^6$, three distances and $10^{-10}\le\delta\le10^{-1}$, a simplified form of the test of Section~\ref{sec:upper} needs at most $2.8$ times as many samples as any other test with a Poisson number of samples. For each of three classical statistics, the certified sample size is more than $4$ times ours for some $\eps$ and $\delta$.
\end{itemize}

\subsection{The price of confidence}\label{sec:cons}

How much more does a small $\delta$ cost than $\delta=\frac13$? This depends on the exact distance.

\paragraph{An example.} Let $q$ have one atom of mass $1-r>\frac23$ and $d$ atoms of mass $r/d$. Then
\[
\nstar(q,\eps,\delta)\ \asymp\ \frac1r\cdot\begin{cases}
\sqrt{dL}+L&\text{if }\eps=\frac12r,\\
d^{2/5}L^{3/5}+L&\text{if }\eps=r,\\
L&\text{if }\eps=\frac32r .
\end{cases}
\]
These orders are due to \citet{TPLab26}, and \eqref{eq:N} explains them. Hiding a fraction $x$ of every light atom gains the distance $rx$, and goes unnoticed as long as $(nr)^2h(x)\le dL$, by~\eqref{eq:V}.
\begin{itemize}[leftmargin=*,itemsep=1pt,topsep=2pt]
\item For $\eps=\frac12r$ it is enough to hide half of each atom. If $L\le d$, this makes the price $\sqrt L$.
\item For $\eps=\frac32r$ hiding is not enough. The tilt has to supply the rest, and the price is $L$.
\item For $\eps=r$ and $L\ll d$ the adversary hides almost everything, $1-x\asymp(nr)^2/(dL)$, and the tilt has to supply the missing distance $r(1-x)$. It fails once this exceeds $\sqrt{Lr/n}$, that is, once $nr$ exceeds $d^{2/5}L^{3/5}$, up to constants. Then $1-x\asymp(L/d)^{1/5}$. If $\eps/r$ differs from $1$ by more than this, the price is again $\sqrt L$ (below) or $L$ (above).
\end{itemize}

\paragraph{The general case.} For $\eps<\frac12$, the values at $\delta=\frac13$ determine all others, up to constants.

\begin{corollary}[The price of confidence]\label{cor:amp}
There are universal constants $c,C>0$ such that for all $q$, $0<\eps<\frac12$ and $0<\delta\le\frac13$,
\begin{gather}
c\,\sqrt L\;\nstar\big(q,\eps,\tfrac13\big)\ \le\ \nstar(q,\eps,\delta)\ \le\ C\,L\,\nstar\big(q,\eps,\tfrac13\big),\label{eq:twosided}\\
\nstar(q,\eps,\delta)\ \asymp\ \frac L\eps+\inf_{0<z<\eps}\max\Big\{\sqrt L\;\nstar\big(q,\eps-z,\tfrac13\big),\ \frac{Ls}{z^2}\Big\}.\label{eq:amp}
\end{gather}
\end{corollary}

In \eqref{eq:amp}, the distance $z$ is left to the tilt. Detecting it needs $Ls/z^2$ samples, and the rest costs a factor $\sqrt L$. (The values at $\delta=\frac13$ also determine $s$, up to constants; see Appendix~\ref{app:lower}.) Both orders in \eqref{eq:twosided} occur in the example. For $\eps\ge\frac12$, the lower bound can fail (Appendix~\ref{app:special}).

\begin{figure}[t]
\centering
\begin{minipage}[c]{0.49\textwidth}
\includegraphics[width=\textwidth]{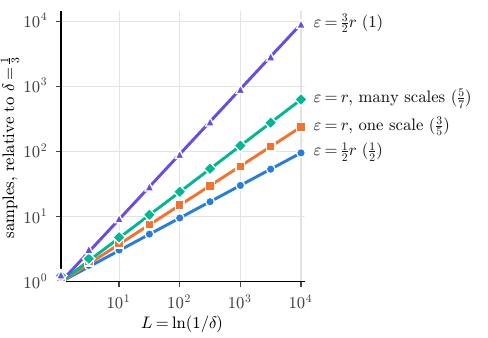}
\end{minipage}\hfill
\begin{minipage}[c]{0.48\textwidth}
\makeatletter\long\def\@makecaption#1#2{\raggedright#1: #2\par}\makeatother
\caption{The price of confidence if $q$ has one atom of mass $1-r=0.7$ and smallest atoms of mass about $2^{-60}$. All values are relative to $N$ at $\delta=\frac13$. Lines: $N$ from Theorem~\ref{thm:small} (slopes in parentheses). ``Many scales'' refers to Proposition~\ref{prop:crit} with $\theta=\frac57$. Points: numbers of samples that suffice for a test as in Section~\ref{sec:upper}, also divided by one constant for each line (between $1.7$ and $8.5$), so that only slopes can be compared (Appendix~\ref{app:num}).}
\label{fig:price}
\end{minipage}
\end{figure}

\paragraph{Critical distances.} At $\eps=r$, the light atoms must be hidden almost completely, and the exponent of $L$ depends on their masses. Every value between $\frac35$ and $1$ can occur (Figure~\ref{fig:price}).

\begin{proposition}[A continuum of exponents]\label{prop:crit}
Let $\frac35<\theta<1$ and $0<r<\frac12$. For every $L_{\max}$ there are a reference $q$ with $1-q_1=r$ and a number $n_0>0$ such that
\[
\nstar(q,r,\delta)\ \asymp_\theta\ n_0\,L^\theta\qquad\text{for all }\delta\le\tfrac13\text{ with }L\le L_{\max} .
\]
\end{proposition}

The light atoms of this $q$ have masses of about $a,2a,4a,\dots$ for some $a$, and the total mass of the atoms at each scale decreases geometrically (Appendix~\ref{app:critical}).

\paragraph{Zipf's law.} The reference $q_i\propto1/i$ on $[k]$ is the standard example for the role of the exact distance \citep{BlaisCG19,Canonne24OP}. Theorem~\ref{thm:small} gives $\nstar$ in closed form for all $k\ge2$, $\eps<\frac12$ and $\delta\le\frac13$ (Proposition~\ref{prop:zipf}, which also covers fixed $\eps\ge\frac12$). With $k_\eps=k^{1-\eps}$, the index beyond which the atoms have a total mass of about $\eps$,
\[
\nstar(q,\eps,\delta)\ \asymp\ \sqrt{Lk_\eps}\,\max\Big\{\ln k,\frac1{\eps^2\ln k}\Big\}+L\,\max\Big\{\frac1\eps,\ \frac{\ln k}{\ln(e+L\ln^2k/k_\eps)}\Big\}^2 .
\]
For $\delta=\frac13$ the first term dominates; this case is due to \citet{Dewas26harm} for $\eps\le\frac13$, and to \citet{Dewas26} for fixed $\eps$. The two sides of \eqref{eq:vv} are of order $k^{(1-\eps)/2}/\ln k$ and $k^{(1-\eps/16)/2}/\ln k$ for fixed $\eps$, and no other fixed fraction of $\eps$ in place of $\eps/16$ gives the right order. For fixed $\eps$ and small $\delta$, the second term takes over at $L\approx k_\eps/\ln^2k$. From there on, the number of samples per unit of $L$ decreases from $\ln^2k$ to a constant, which it reaches when $L$ exceeds $k_\eps$ by a power of $k$.

\paragraph{Special cases and extensions.} In Appendix~\ref{app:special} we derive the known results for uniform references, for the worst case over $q$ \citep{ProofRush26worst} and for one heavy atom with light atoms of bounded mass \citep{TPLab26} from our theorems. As in most of the manuscripts on constant $\delta$, we extend the theorems in Appendix~\ref{app:ext} to alternatives that charge symbols of $q$-mass $0$ and to countable alphabets.

\subsection{The quasinorm bounds at every confidence level}\label{sec:introvv}

How good are the bounds in \eqref{eq:vv}? For $1\le J\le k$ let $r_J=\sum_{i>J}q_i$, so that $r_1=r$. In Section~\ref{sec:closed} we compare $V$ with the $\frac23$-quasinorm.

\begin{corollary}[Quasinorm bounds]\label{cor:vv}
For all $q$, $0<\eps<\frac12$ and $0<\delta\le\frac13$,
\[
c\max\Big\{\frac L\eps,\ \frac{\sqrt L\,\Phivv(q,\eps)}{\eps^2}\Big\}\ \le\ \nstar(q,\eps,\delta)\ \le\ C\min_{J:\,r_J<\eps}\Big[\frac L\eps+\frac{\sqrt L\,\norm{(q_2,\dots,q_J)}_{2/3}+Ls}{(\eps-r_J)^2}\Big].
\]
\end{corollary}

For $\delta=\frac13$, the lower bound is that of \eqref{eq:vv}, now for every $q$, as asked in (Q3); \citet{Yu26} proposed a proof of the missing case before. The lower bound in \eqref{eq:vv} comes from random signs alone. They hide at most half of the mass of the atoms that they touch, and this is why a tail of mass about $\eps$ is cut off there. Random deletions hide almost all of the mass of light atoms, so no cut-off is needed; what limits them is the number of collisions that they cause.

The upper bound allows us to discard a tail of any mass $r_J<\eps$. For $r_J\le\eps/16$ it gives the upper bound in \eqref{eq:vv}, but the best choice of $J$ can be much better: for Zipf's law, a tail of mass $\eps-\Theta(1/\ln k)$ is discarded, and the bound is tight for fixed $\eps$ and $\delta$. In general, however, neither side is tight.

\begin{proposition}[A reference for which both bounds fail]\label{prop:sep}
Let $0<\eta\le\frac14$, and let $q$ have two atoms of mass $\frac13$ and $K$ atoms of mass $\frac1{3K}$. Let $\eps=\frac{1-\eta}3$ and $\delta\le\frac13$ with $L\le\frac12\eta^5K$. Then
\[
\nstar(q,\eps,\delta)\asymp\sqrt{\eta KL},\qquad
\frac{\sqrt L\,\Phivv(q,\eps)}{\eps^2}\asymp\eta\sqrt{\eta KL},\qquad
\frac{\sqrt L\,\Phivv(q,\eps/16)}{\eps^2}\asymp\sqrt{KL},
\]
and the minimum over $J$ in Corollary~\ref{cor:vv} is also of order $\sqrt{KL}$.
\end{proposition}

So the lower bound is too small by a factor $1/\eta$, and every bound that discards part of the tail and charges the rest by its quasinorm is too large by a factor $1/\sqrt\eta$. The light atoms weigh slightly more than $\eps$, and what matters is the part of their mass that cannot be hidden. In the closed form \eqref{eq:Vhat} this is the term $m^2M_J^2$.

\subsection{A direct proof for constant error}\label{sec:introdirect}

For $\delta=\frac13$ and $\eps<\frac12$, where the order of $\nstar$ was found before in the manuscripts that we discuss below, we give a second proof, which does not use the first one (Theorem~\ref{thm:direct} in Section~\ref{sec:direct}). Its functional $\Gamma(q,n)$ is a variant of $\hat V(q,n)+\sqrt{s/n}$, where $\hat V$ is the closed form of $V$ from Section~\ref{sec:closed}. The lower bound uses random groups of atoms and pairs of atoms with opposite random signs, so that every $p$ that is drawn has total mass one, and it works in Hellinger distance with explicit constants. The test splits the alphabet into at most six regions and bounds the missing mass $\sum_i(q_i-p_i)_+$ of $p$ on each of them. For most regions it runs the tester of \citet{ValiantV17}. For the light tail it combines a collision count with the linear statistic $\sum_i\sqrt{q_i}X_i$. Two lemmas of this proof, the closed form of $\Gamma$ and the lemma that turns additive losses into constant factors of $n$, are formally verified in Lean~4.

\subsection{Related work}\label{sec:related}

\begin{table}[t]
\centering
\small
\begin{tabular}{@{}p{0.38\textwidth}p{0.22\textwidth}p{0.20\textwidth}l@{}}
\toprule
 & reference $q$ & distance & error $\delta$\\
\midrule
\raggedright\citet{Paninski08,ChanDVV14,ValiantV17,DiakonikolasK16} & worst case & exact, $\eps<\frac12$ & constant\\[2pt]
\raggedright\citet{ValiantV17,BlaisCG19} & all & \raggedright up to a constant factor inside $\eps$ & constant\\[2pt]
\raggedright\citet{HuangM13,DiakonikolasGPP18} & \raggedright uniform; worst case & exact\textsuperscript{(a)} & all\\[2pt]
\citet{DangMVW23} & all & \raggedright exact, by an algorithm; no formula\textsuperscript{(b)} & all\\[2pt]
\raggedright\citet{Qin26}, \citet{ProofRush26inst}, \citet[App.~A]{TPLab26}, \citet{Dewas26} & all & exact & constant\\[2pt]
\citet{ProofRush26worst} & worst case & exact & $\delta\le1/3$\\[2pt]
\citet{TPLab26} & \raggedright $q_1=1-r\ge\frac12$; $d$ other atoms of mass at most $2r/d$\textsuperscript{(c)} & exact & $\delta\le1/16$\\
\midrule
This paper & all & exact & $\delta\le1/3$\\
\bottomrule
\end{tabular}
\caption{Sample complexity of identity testing up to constant factors. (a)~For $\eps$ bounded away from $1$; the order for $\eps$ near $1$ is due to \citet{ProofRush26worst}, see \eqref{eq:uniflarge} and \eqref{eq:worst}. (b)~The lower bound holds in the limit where every atom is split into infinitely many copies. (c)~If $\eps>\frac34$, also at least $r/(2d)$.}
\label{tab:prior}
\end{table}

Table~\ref{tab:prior} lists the results. To our knowledge, the manuscripts from 2026 that we cite have not been peer reviewed.

\paragraph{Constant error.} Identity testing goes back to \citet{BatuFFKRW01}; see \citet{Canonne20survey,Canonne22} for surveys. Testers with the optimal worst-case sample size were given by \citet{ChanDVV14}, \citet{AcharyaDK15}, \citet{DiakonikolasK16} and \citet{ValiantV17}, and \citet{Goldreich16} reduced the problem to uniform references. \citet{ValiantV17} started the instance-optimal theory, and \citet{BlaisCG19} gave bounds in terms of Peetre's $K$-functional. Both leave a constant factor in the argument $\eps$, as does the related local minimax theory \citep{BalakrishnanW19,ChhorC22}. \citet{Shmalo26} compares the $\frac23$-quasinorm with the $K$-functional. At the exact distance, \citet{Dewas26harm} treated Zipf's law, and the manuscripts in the fifth row of Table~\ref{tab:prior} characterize $\nstar(q,\eps,\frac13)$ for all $q$ and $\eps$, with different functionals. That of \citet{Qin26} is closest to ours. It is essentially \eqref{eq:V} with $x^4/(1-x^4)$ in place of $h(x)$, and a term $\sqrt{r/n}$ inside $\eps$ if $q_1>\frac34$ and $\eps\le r$ (Appendix~\ref{app:special}). The priors of \citet{Qin26} and \citet{Dewas26} combine random signs, random supports and a deterministic shift, and \citet{Yu26} used random supports for a missing case in the lower bound of \citet{ValiantV17}. \citet{ProofRush26inst} also reports a formal verification. \citet{BlancCW25} study instance optimality in the unknown $p$.

\paragraph{High confidence.} \citet{HuangM13} and \citet{DiakonikolasGPP18} found the $\sqrt L$ dependence for uniform references, and \citet{DiakonikolasGKPP21} treated closeness and independence testing. \citet{GuptaP22} found sharp constants for uniform $q$ in some regimes. Their Huber statistic is, like our scores, linear for large counts. \citet{ProofRush26worst} settled the worst case over $q$ and corrected the lower bound of \citet{DiakonikolasGPP18} for $\eps$ near $1$. \citet{TPLab26} settled the family in Table~\ref{tab:prior} and discovered the exponent $\frac35$. \citet{DangMVW23} showed that the best additive test is the solution of a game and computed it numerically; for $\eps<\frac12$, our explicit test is as good up to a constant factor in $n$. Near-optimal tests between convex hypotheses can be found by convex programming \citep{GoldenshlugerJN15}; here the set of alternatives is not convex. \citet{Kim26} studied two different error probabilities for uniform $q$, and \citet{PensiaJL24} for two simple hypotheses.

\subsection{Organization}

Sections~\ref{sec:upper} and~\ref{sec:lower} contain the test and the lower bound for Theorem~\ref{thm:small}. Section~\ref{sec:two} treats two different error probabilities, and Section~\ref{sec:large} treats distances of at least one half and the single formula. Section~\ref{sec:closed} proves the closed form and compares it with the quasinorm bounds. Section~\ref{sec:direct} contains the direct proof for constant error. Experiments and open problems follow in Sections~\ref{sec:exp} and~\ref{sec:open}. Longer proofs are in the appendices. Table~\ref{tab:notation} collects the notation.

\begin{table}[t]
\centering
\small
\begin{tabular}{@{}lp{0.71\textwidth}@{}}
\toprule
$q_1\ge\dots\ge q_k>0$; $r$, $s$ & the reference; $r=1-q_1$ and $s=\min\{\frac12,r\}$\\
$\eps$, $\tau$; $\delta$, $L$ & distance and $\tau=1-\eps$; error probability and $L=\ln(1/\delta)$\\
$h$, $T_\lambda$ & $h(x)=x^4/(1-x)$; cost $T_\lambda(x)=\min\{\lambda x^2,\lambda^2h(x)\}$ of lowering an atom with expected count $\lambda$ by a fraction $x$, and $T_\lambda(1)=\lambda$\\
$V$, $\hat V$; $N$, $\hat N$ & hiding capacity \eqref{eq:V} and its closed form \eqref{eq:Vhat}; the sample sizes \eqref{eq:N} that they define\\
$r_J$, $M_J$, $A_J$ & sums of $q_i$ and $q_i^{3/2}$ over $i>J$ and of $q_i^{2/3}$ over $2\le i\le J$\\
$\psi$, $x(\lambda,\psi)$, $\sigma_i$ & parameter of the test, see \eqref{eq:xpsi}; the scores \eqref{eq:score}\\
$\alpha$, $\beta$, $\vartheta$; $h_\vartheta$, $V_\vartheta$, $N_\vartheta$ & two different error probabilities, see Section~\ref{sec:two}\\
$n_1$, $n_2$, $M$; $N_*$ & sample sizes for $\eps\ge\frac12$, see \eqref{eq:n1}, \eqref{eq:n2} and \eqref{eq:M}; sample size in Theorem~\ref{thm:one}\\
$\tau_0$, $\tau_1$, $R$; $\vartheta_\tau$, $\vartheta'$, $T^*_\lambda$ & two different error probabilities for $\eps\ge\frac12$, see \eqref{eq:R}, \eqref{eq:n1two} and \eqref{eq:Tstar}\\
$\Phivv(q,\eps)$ & truncated $\frac23$-quasinorm, see \eqref{eq:vv}\\
$\qt$; $\Gamma$, $\Nd$ & Section~\ref{sec:direct} only: $\qt_1=\min\{q_1,1-q_1\}$ and $\qt_i=q_i$ for $i\ge2$; the functional \eqref{def:gamma} of the direct proof and its sample size\\
\bottomrule
\end{tabular}
\caption{Notation.}
\label{tab:notation}
\end{table}

\section{An explicit test}\label{sec:upper}

We describe the test behind Theorem~\ref{thm:small} and prove that it works, up to a lemma about a single atom (Appendix~\ref{app:atom}) and some bookkeeping (Appendix~\ref{app:upper}). We use a Poisson number of samples, so that the counts $X_i\sim\Poi(np_i)$ are independent. $\E_p$ and $\Pr_p$ refer to these counts, and $\E_\mu$ and $\Pr_\mu$, for a number $\mu$, to $X\sim\Poi(\mu)$. Let $\lambda_i=nq_i$.

The test rejects if a sum $S=\sum_i\sigma_i(X_i)$ of scores is at least $A+2L$, where $A=\ln\E_qe^S$. By Markov's inequality, $\Pr_q(S\ge A+2L)\le e^{-2L}$ and $\Pr_p(S<A+2L)\le e^{A+2L}\,\E_pe^{-S}$. So both errors are at most $e^{-2L}$ if $\ln\E_qe^S+\ln\E_pe^{-S}\le-4L$ for every alternative~$p$, and the left side is a sum over the atoms.

\paragraph{One score for each atom.} It is piecewise linear, with a kink just above $\lambda_i$:
\begin{equation}\label{eq:score}
\sigma_i(X)=t_i\big[(X-j_i)_+-b_iX\big],\qquad j_i=\lfloor\lambda_i\rfloor+1 .
\end{equation}
Why this form? If $b=\Pr_\lambda(X\ge j)$, then the function $\mu\mapsto\E_\mu[(X-j)_+-bX]$ has the derivative $\Pr_\mu(X\ge j)-b$, which increases with $\mu$ and vanishes at $\mu=\lambda$. So every change of $\mu$ away from $\lambda$, up or down, increases the expected score. A quadratic score has the same property, but its exponential moments are infinite, and this costs confidence.

\paragraph{One parameter for all weights.} The weights $t_i$ depend on how far we expect the adversary to lower each atom. To lower an atom with expected count $\lambda$ by the fraction $x$, it has to pay about $\lambda x^2$ for a tilt or $\lambda^2h(x)$ for hiding. So its cost is
\[
T_\lambda(x)=\min\{\lambda x^2,\,\lambda^2h(x)\}\quad(0\le x<1),\qquad T_\lambda(1)=\lambda .
\]
The adversary uses its budget best if the next unit of expected count costs the same at every atom. We call this marginal cost $\psi$; it is the only parameter of the test. The equation $T_\lambda'(x)=\psi\lambda$ then tells us by which fraction an atom is lowered: $x=\frac\psi2$ if the tilt is cheaper, and if hiding is cheaper, $x\approx(\psi/4\lambda)^{1/3}$ for small $x$ and $1-x\approx\sqrt{\lambda/\psi}$ for $x$ near $1$. Up to constant factors, this is our $x_i=x(\lambda_i,\psi)$, and the weight $t_i$ is adapted to it:
\begin{equation}\label{eq:xpsi}
\renewcommand{\arraystretch}{1.25}
\begin{array}{@{}c@{\ \ }|@{\ \ }c@{\quad\ }c@{\quad\ }c@{}}
&\lambda_i\ge1&\lambda_i<1,\ \psi\le\lambda_i&\lambda_i<1,\ \psi>\lambda_i\\
&\text{(tilt or random signs)}&\text{(random signs)}&\text{(random deletions)}\\\hline
x_i&\min\{1,\max\{\psi,(\psi/\lambda_i)^{1/3}\}\}&\frac12(\psi/\lambda_i)^{1/3}&1-\frac12\min\{1/\psi,\sqrt{\lambda_i/\psi}\}\\
t_i/\kappa&\min\{x_i,\,x_i^2\sqrt{\lambda_i}\}&4^{\lambda_i-1}(\psi/\lambda_i)^{2/3}&\min\{1,\,4^{\lambda_i-1}(\psi/\lambda_i)^{2/3}\}\\
\omega_i&0&\sqrt{\psi\lambda_i}&\min\{1,\sqrt{\psi\lambda_i}\}
\end{array}
\end{equation}
Here $b_i=\Pr_{\lambda_i}(X\ge j_i)+\eta\omega_i$, and $\kappa,\eta$ are universal constants ($\frac1{120000}$ and $\frac1{400}$ in the proof; $1$ and $\frac15$ in the experiments, which do not rely on Lemma~\ref{lem:atom}). The factor $4^{\lambda_i-1}\in[\frac14,1]$ only affects constants. If $\psi\lambda_i$ is large (last column), a tilt that removes the atom is best, and Lemma~\ref{lem:atom} with $\mu=0$ requires that $1-x_i$ is at most of order $1/\psi$. In the middle column, up to constants, $x_i$ is proportional to $q_i^{-1/3}$ and $t_i$ to $q_i^{-2/3}$, the weights of \citet{ValiantV17}. For larger $\psi$ the weights saturate, because no atom can lose more than all of its mass. The number $\eta\omega_i$ matters for light atoms with $x_i$ near $1$: they are mostly deleted, so even a single observation is evidence for $q$.

\paragraph{The test.} For a target $\eps'\in(0,r)$, the test $\mathcal T(n,\eps')$ chooses $\psi$ such that $\sum_{i\ge2}q_ix_i=\eps'$, which is possible because all $x_i$ increase from $0$ to $1$ with $\psi$. It rejects if the sum $S$ of all $\sigma_i(X_i)$ with $i\ge2$ is at least $\ln\E_qe^S+2L$. This takes near-linear time: $\psi$ is found by bisection, $\ln\E_qe^S$ is a sum over the atoms, and only observed atoms contribute to $S$.

\begin{lemma}[One atom]\label{lem:atom}
There are universal constants $\kappa,\eta,c_0\in(0,\frac12]$ and $K_1\ge1$ such that for all $\lambda,\psi>0$ and $\mu\ge0$, with $x=x(\lambda,\psi)$, the score $\sigma$ from \eqref{eq:score} and \eqref{eq:xpsi}, and $y=(1-\mu/\lambda)_+$,
\[
\ln\E_\lambda e^{\sigma(X)}+\ln\E_\mu e^{-\sigma(X)}\ \le\ -c_0\big[\,T_\lambda(x)+K_1\psi\lambda\,(y-x)\,\big].
\]
\end{lemma}

The left side is the contribution of the atom to the exponent of the product of the two error bounds, if its expected count is $\lambda$ under $q$ and $\mu$ under $p$. If the adversary lowers the atom by exactly the fraction $y=x$, this is at most $-c_0T_\lambda(x)$. If it lowers the atom by less, the bound becomes worse, but only at a fixed rate, proportional to $\psi$, per unit of expected count. This is why one parameter suffices: as the rate is the same for all atoms, an adversary that has to remove a given total mass cannot gain by distributing it differently.

The proof is a second-order expansion: the left side is at most $-tD+O(t^2v)$, where $D$ is the increase of the mean of $(X-j)_+-bX$ from $\Pr_\lambda$ to $\Pr_\mu$, and $v$ is the sum of its variances. The weight $t$ is such that at $y=x$ the first term dominates and is of order $T_\lambda(x)$.

\begin{lemma}[From costs to distance]\label{lem:det}
Let $n,B>0$, and let $x\in[0,1]^{k-1}$ have a total cost of $\sum_{i\ge2}T_{nq_i}(x_i)\le B$. Then $\sum_{i\ge2}q_ix_i\le\sqrt{rB/n}+V\big(q,n/\sqrt B\big)$.
\end{lemma}
\begin{proof}
Let $I$ be the set of $i$ for which $T_{nq_i}(x_i)=nq_ix_i^2$. By the Cauchy--Schwarz inequality, $\sum_Iq_ix_i\le(\sum_Iq_i)^{1/2}(\sum_Iq_ix_i^2)^{1/2}\le\sqrt{rB/n}$. The other $i$ have $x_i<1$ and $n^2\sum q_i^2h(x_i)\le B$, so they contribute at most $V(q,n/\sqrt B)$.
\end{proof}

\begin{proposition}[The test]\label{prop:tester}
Let $B=4L/c_0$ and $\sqrt{rB/n}+V(q,n/\sqrt B)<\eps'<r$. Then $\mathcal T(n,\eps')$ has error at most $e^{-2L}$ under $q$ and under every $p$ with $\sum_{i\ge2}(q_i-p_i)_+\ge\eps'$.
\end{proposition}
\begin{proof}
Let $y_i=(1-p_i/q_i)_+$, so that $\sum_{i\ge2}q_iy_i\ge\eps'=\sum_{i\ge2}q_ix_i$. We add up the bounds of Lemma~\ref{lem:atom} for $i\ge2$. The terms with $\psi$ give $-c_0K_1\psi n\sum_{i\ge2}q_i(y_i-x_i)\le0$, so
\[
\ln\E_qe^S+\ln\E_pe^{-S}\ \le\ -c_0\sum_{i\ge2}T_{\lambda_i}(x_i)\ \le\ -c_0B\ =\ -4L ,
\]
where we used Lemma~\ref{lem:det}. As we saw above, this bounds both errors by $e^{-2L}$.
\end{proof}

\paragraph{The upper bound in Theorem~\ref{thm:small}.} Let $n=CN$ for a large constant $C$. The test $\mathcal T(n,\eps')$ ignores atom~$1$, so we combine it with a count of the samples outside atom~$1$. By the Chernoff bound, this count reveals every $p$ with $q_1-p_1>\Delta$, where $\Delta$ is of order $\sqrt{rL/n}+L/n$. If $\TV(p,q)>\eps$ and $q_1-p_1\le\Delta$, then $\sum_{i\ge2}(q_i-p_i)_+>\eps':=\eps-\Delta$. If $\eps'\ge r$, this is impossible. Otherwise $\mathcal T(n,\eps')$ rejects by Proposition~\ref{prop:tester}, whose condition holds for $C$ large by the definition of $N$. (For the details and a fixed number of samples, see Appendix~\ref{app:upper}.)

\section{Lower bound: tilt first, then hide}\label{sec:lower}

\paragraph{Strategy.} The adversary draws $p$ at random. It is convenient to let $p$ be a random \emph{measure} on $[k]$, whose masses $p_1,\dots,p_k$ are independent and whose total mass $|p|$ is only close to one, and to use a Poisson number of samples with parameter $n'$ ($n'=\rho n$ below). Let $P_q$ be the law of independent counts $X_i\sim\Poi(n'q_i)$, and let $P_\Pi$ be the law of the counts if $p$ is drawn from a prior $\Pi$ and then $X_i\sim\Poi(n'p_i)$. The following lemma compares both with an intermediate law $W$, in terms of the relative entropy $\mathrm{KL}$.

\begin{lemma}[Template]\label{lem:templ}
Let $n'\ge70L$, and suppose that with probability at least $1-e^{-10L}$ under $\Pi$ we have $|p|\ge1$ and $\sum_i(q_i-p_i)_+>\eps$. If there is a law $W$ with $\mathrm{KL}(W\|P_q)<L/20$ and $\mathrm{KL}(W\|P_\Pi)<L/20$, then $\nstar(q,\eps,\delta)>n'/2$.
\end{lemma}

Indeed, if $|p|\ge1$, then $p/|p|$ is at least as far from $q$ as $p$, so a test with $n'/2$ samples must accept with probability at least $1-\delta$ under $P_q$ and at most about $\delta$ under $P_\Pi$. Under $W$ it either accepts or rejects with probability at least $\frac12$. But if an event has probability at least $\frac12$ under $W$ and only about $\delta$ under another law, then the relative entropy of $W$ with respect to this law is at least of order $\ln\frac1\delta=L$.

For $W$ we take the law of the counts \emph{after the tilt and before anything is hidden}: independent $X_i\sim\Poi(n'\bar p_i)$ with $\bar p_i=\E p_i$. So the adversary wins if neither the tilt, from $q$ to $\bar p$, nor the hiding, from $\bar p$ to the random $p$, can be noticed. As relative entropies add up over the atoms, we only need the costs for a single one: (a) for the tilt, and (b) for hiding.

\begin{lemma}[Costs]\label{lem:prices}
(a) $\mathrm{KL}(\Poi(\lambda')\|\Poi(\lambda))\le(\lambda'-\lambda)^2/\lambda$.

(b) Let $Q=\Poi(\lambda)$, and let $P$ be the law of $X\sim\Poi(\lambda\xi)$ for random $\xi\ge0$, $\E\xi=1$.
\begin{itemize}[leftmargin=*,itemsep=0pt,topsep=1pt]
\item \emph{Signs.} If $\xi=1\pm2x$ with a fair coin, $x\le\frac14$ and $\lambda x^2\le\frac14$, then $\mathrm{KL}(Q\|P)\le32\lambda^2x^4$.
\item \emph{Deletions.} If $\xi=\frac1a$ with probability $a$, else $0$, and $\lambda\le\frac a8$, then $\mathrm{KL}(Q\|P)\le3\lambda^2/a$.
\end{itemize}
\end{lemma}

\paragraph{The random alternative.} Let $n$ be such that $V(q,n/\sqrt L)+\sqrt{Ls/n}>\eps$. We have to show that $\nstar\ge cn$. Two fixed alternatives give $\nstar\ge c\max\{L/\eps,Ls/\eps^2\}$ (Lemma~\ref{lem:easy}), so we may assume that $n$ is at least a large multiple of this. We describe the case $q_1\ge\frac1{24}$. (Otherwise a set of atoms takes the place of atom~$1$, or no atom has to be lowered by a tilt; see Appendix~\ref{app:lower}.) Let $\lambda_i=nq_i$, and let $x$ attain $V(q,n/\sqrt L)$, so that $\sum_{i\ge2}\lambda_i^2h(x_i)\le L$. Let $\Delta$ be a large multiple of $\sqrt{Ls/n}$. The $p_i$ are independent. (Signs and multipliers are twice as large as in Section~\ref{sec:intro}. Only the case $q_1<\frac1{24}$ needs this.)
\begin{itemize}[leftmargin=*,itemsep=1pt,topsep=2pt]
\item \emph{Tilt.} Atom $1$ gets the mass $p_1=q_1-\Delta$. All other atoms are raised by the factor $1+\nu$ with $\nu=\frac{3\Delta}{2r}$, so that $\E|p|=1+\frac12\Delta$.
\item \emph{Random signs.} If $x_i\le\frac18$, then $p_i=(1+\nu)(1\pm4x_i)\,q_i$ with a fair sign.
\item \emph{Random deletions.} If $x_i>\frac18$, then $p_i=(1+\nu)\frac2{1-x_i}\,q_i$ with probability $\frac{1-x_i}2$, else $p_i=0$.
\item \emph{Exceptions.} If $\lambda_i^2h(x_i)\ge\lambda_ix_i^2$, hiding would cost more than a tilt. Then $p_i=(1+\nu)q_i$.
\end{itemize}
Why is this $p$ far from $q$? If no atom were an exception, hiding would contribute at least $\sum_{i\ge2}q_ix_i=V(q,n/\sqrt L)$ to the expected distance. By the Cauchy--Schwarz inequality, the exceptions reduce this by at most $\sqrt{rL/n}\le\sqrt2\sqrt{Ls/n}$. The tilt contributes $\Delta$ at atom $1$. The factor $1+\nu$ takes back at most $\nu q_i$ at each atom with a negative sign, on average at most $\frac12\nu r=\frac34\Delta$ in total. So the expected distance is at least
\[
\Delta-\tfrac34\Delta+V\big(q,n/\sqrt L\big)-\sqrt2\sqrt{Ls/n}\ >\ \eps+\tfrac14\Delta-3\sqrt{Ls/n} .
\]
As the $p_i$ are independent, $|p|$ and the distance fluctuate by $O(\sqrt{Ls/n})$ only. So a large enough tilt pays for all losses: $|p|\ge1$ and $\sum_i(q_i-p_i)_+>\eps$, except with probability $e^{-10L}$.

\paragraph{The costs.} At the Poisson parameter $n'=\rho n$ with a small constant $\rho$, Lemma~\ref{lem:prices} gives
\[
\mathrm{KL}(W\|P_q)\le C\rho n\,\frac{\Delta^2}s\le C'\rho L,\qquad
\mathrm{KL}(W\|P_\Pi)\le C\rho^2\sum_{i\ge2}\lambda_i^2h(x_i)\le C\rho^2L .
\]
(Here $\bar p_1=q_1-\Delta$ and $\bar p_i=(1+\nu)q_i$ for $i\ge2$. All hidden atoms have $\lambda_ix_i^2<1-x_i$, so (b) applies.) For small $\rho$, Lemma~\ref{lem:templ} yields $\nstar\ge\rho n/2$. Appendix~\ref{app:lower} contains the full proof.

\section{Two different error probabilities}\label{sec:two}

Often one kind of error is much more costly than the other. Let $\nstar(q,\eps,\alpha,\beta)$ be the least $n$ for which there is a test that rejects with probability at most $\alpha$ if $p=q$ (type I error), and accepts with probability at most $\beta$ if $\TV(p,q)>\eps$ (type II error). Does the smaller error probability determine $\nstar$? Let $k\ge3$ and $\eps<\frac12$.

\emph{If the type II error is the smaller one}, then the answer is yes: a larger type I error does not help, even a constant one, and $\nstar(q,\eps,\alpha,\beta)\asymp\nstar(q,\eps,\beta,\beta)$. \emph{If the type I error is the smaller one}, then a larger type II error helps, but only by logarithmic factors and in two situations: if the adversary has to delete atoms almost surely, or if $\eps$ is much larger than $r$. The reason is an asymmetry of the relative entropy. Let an atom with expected count $\lambda\ll a\le\frac12$ be deleted with probability $1-a$ and multiplied by $\frac1a$ otherwise. Let $Q$ and $P$ be the laws of its count before and after. Then $\mathrm{KL}(Q\|P)$ is of order $\lambda^2/a$, while $\mathrm{KL}(P\|Q)$ can be about $\ln\frac ea$ times larger: if the atom survives, it is seen twice far more often than $q$ predicts, and a test with small type I error can use this. The adversary may pay $\mathrm{KL}(Q\|P)$ from a budget of about $\ln\frac1\beta$ or $\mathrm{KL}(P\|Q)$ from one of about $\ln\frac1\alpha$. So let
\[
L=\max\Big\{\ln\frac1\alpha,\ln\frac1\beta\Big\},\quad\ 
\vartheta=\max\Big\{1,\frac{\ln(1/\alpha)}{\ln(1/\beta)}\Big\},\quad\ h_\vartheta(x)=h(x)\min\Big\{\vartheta,\ln\frac e{1-x}\Big\},
\]
and let $V_\vartheta(q,m)$ be defined as in \eqref{eq:V}, with $h_\vartheta$ in place of $h$.

\begin{theorem}[Two error probabilities]\label{thm:two}
Let $k\ge3$, $0<\eps<\frac12$ and $0<\alpha,\beta\le\frac13$. Then $\nstar(q,\eps,\alpha,\beta)\asymp N_\vartheta$ with
\[
N_\vartheta=\frac1\eps\max\Big\{\ln\frac1\beta,\,\frac{\ln(1/\alpha)}{\ln(e+\eps/r)}\Big\}+\inf\Big\{n>0:\ V_\vartheta\Big(q,\frac n{\sqrt L}\Big)+\sqrt{\frac{Ls}n}\le\eps\Big\}.
\]
For $k=2$ this remains true if at least one of $\alpha\le\beta$, $\eps\le\frac14$ and $q_2\le\frac13$ holds.
\end{theorem}

For $\alpha=\beta=\delta$ this is Theorem~\ref{thm:small}. The first term matters if $\eps\gg r$. Then it suffices to count the samples outside atom~$1$: the first entry of the maximum makes $\frac12\eps n$ of them likely under~$p$, and the second makes as many unlikely under~$q$. The proof (Appendices~\ref{app:atom}--\ref{app:lower}) uses larger scores for light atoms, and a law $W$ that includes part of the hiding. For $k=2$ or $\eps\ge\frac12$, the smaller error need not determine $\nstar$ (Proposition~\ref{prop:coin}, Theorem~\ref{thm:largetwo}).

\section{Distances at least one half, and one formula for all distances}\label{sec:large}

Let $\frac12\le\eps<1-q_k$ and $\tau=1-\eps$. (If $\eps\ge1-q_k$, there are no alternatives.) As $\TV(p,q)=1-\sum_i\min\{p_i,q_i\}$, the adversary must remove all but $\tau$ of the mass of $q$.

\paragraph{At least $L$ samples.} Recall the cost $T_\lambda(x)$ of lowering an atom by the fraction $x$. Let
\begin{equation}\label{eq:n2}
\textstyle n_2=\min\big\{n>0:\ \sum_{i=1}^kT_{nq_i}(x_i)\ge L\ \text{ for all }x\in[0,1]^k\text{ with }\sum_{i=1}^kq_i(1-x_i)\le\tau\big\}
\end{equation}
be the number of samples at which it costs $L$ to remove all but $\tau$ of the mass. The test of Section~\ref{sec:upper}, now with scores for all atoms including atom~$1$, and a random alternative as in Section~\ref{sec:lower} show that $\nstar\asymp n_2$ whenever $n_2$ is at least a large multiple of $L$ (Lemma~\ref{lem:many}).

\paragraph{Fewer than $L$ samples} may suffice if $\tau$ is small \citep{ProofRush26worst,TPLab26}. The costs $T_\lambda$ do not show this, because they refer to a Poisson number of samples, which is $0$ with probability $e^{-n}>\delta$ if $n<L$. So consider exactly $n<L$ samples. For every alternative $p$, the set $D=\{i:p_i>q_i\}$ satisfies $q(D)<\tau$ and $p(D)>1-\tau$.

\emph{If $D$ were known}, we could reject if at least $90\%$ of the samples fall into $D$. For small $\tau$, both errors are then at most $\tau^{cn}$, so about $L/\ln\frac1\tau$ samples suffice. This many are also necessary. For example, if $q_k\le\frac\tau2$, let $p$ keep the fraction $\frac\tau2$ of $q$ and move the rest to atom $k$. Then with probability $(\frac\tau2)^n$, all $n$ samples from $p$ are just samples from $q$.

\emph{But $D$ is not known}, and the adversary can imitate an unlucky sample from $q$ that shows only light atoms. For $0\le\gamma<1$ let $b(\gamma)$ be the least $b$ such that the atoms of mass at most $b$ have total mass more than $\gamma$. All $n$ samples fall on these atoms with probability more than $\gamma^n$, which is $\delta$ for $\gamma=e^{-L/n}$. Then the observed atoms have total mass at most $n\,b(\gamma)$. If this is less than $\tau$, the empirical distribution $p$ of the sample is an alternative. And $n$ samples from this $p$ are, with probability at least $n!/n^n\ge e^{-n}>\delta$, just the old sample in a different order. So if $n<L$, then $n$ must also be at least of order
\begin{equation}\label{eq:n1}
n_1=\min\big\{n\ge1:\ n\,b(e^{-L/n})\ge\tau\big\} .
\end{equation}

\begin{theorem}[Distances at least one half; proof in Appendix~\ref{app:large}]\label{thm:large}
For all $k\ge2$, all $q$ on $[k]$, all $\frac12\le\eps<1-q_k$ and all $0<\delta\le\frac13$, we have
\begin{equation}\label{eq:cases}
\nstar(q,\eps,\delta)\,\asymp\,L/\ln\tfrac1\tau+n_1\ \text{ if }\ n_1\le L,\qquad\text{and}\qquad\nstar(q,\eps,\delta)\,\asymp\,n_2\ \text{ if }\ n_1>L .
\end{equation}
\end{theorem}

For uniform $q$ and $\frac1k<\tau\le\frac12$, this gives $\nstar\asymp L/\ln\frac1\tau+\min\{\tau k,\sqrt{\tau kL}\}$ by~\eqref{eq:uniflarge}, far below $L$ if $\tau$ and $\tau k/L$ are small.

For $n_1\le L$ and small $\tau$, the upper bound comes from the scan test of \citet{ProofRush26worst}, which rejects if some set $D$ with $q(D)\le\tau$ contains at least $90\%$ of the samples. For an alternative $p$, the set $D=\{i:p_i>q_i\}$ typically does so. Under $q$ this is unlikely: many samples hit atoms of mass at least $\tau/n_1$, at most $n_1$ of which are in~$D$. Thus many would have to repeat earlier ones in $D$, each with probability at most $\tau$. A set $D$ that is good enough can be found by sorting (Appendix~\ref{app:large}). So for given $n$, near-linear time suffices for all distances. (If $n_1\le L$ and $\tau$ is bounded from below, then $\nstar$ is of order $L$, and the test with all $k$ atoms suffices.)

\paragraph{One formula.} Theorems~\ref{thm:small} and~\ref{thm:large} look different, but the adversary always uses the same two moves. We describe them by a pair $(p,x)$: first tilt $q$ to a distribution $p$ on $[k]$, then hide a fraction $x_i$ of each atom. The overlap with $q$ that remains is $\sum_i\min\{p_i,(1-x_i)q_i\}$. Since the tilt may be large, we measure its cost by the affinity $\BC(p,q)^n$ of the two laws of the sample, where $\BC(p,q)=\sum_i\sqrt{p_iq_i}$. The cost of hiding is measured at the normalized geometric mean $\pi_i=\sqrt{p_iq_i}/\BC(p,q)$ of $p$ and $q$. Let $\cA_n$ be the set of all pairs $(p,x)$ of a distribution $p$ on $[k]$ and a vector $x\in[0,1)^k$ with $x_1=0$ that the adversary can afford, that is,
\begin{equation}\label{eq:afford}
n\ln\frac1{\BC(p,q)}\le L\qquad\text{and}\qquad n^2\sum_{i=1}^k\pi_i^2h(x_i)\le\min\{n,L\}.
\end{equation}

\begin{theorem}[Tilt and hide]\label{thm:one}
For all $k\ge2$, all $q$ on $[k]$, all $0<\eps<1-q_k$ and all $0<\delta\le\frac13$, we have $\nstar(q,\eps,\delta)\asymp N_*$ with
\[
N_*=\inf\Big\{n\ge1:\ \sum_{i=1}^k\min\{p_i,(1-x_i)q_i\}\ge1-\eps\ \text{ for all }(p,x)\in\cA_n\Big\}.
\]
\end{theorem}

For $n<L$ the budget for hiding is only $n$, as for the empirical alternatives above. These fit into this picture: the tilt $p$ is $q$ restricted to its light atoms, and the empirical distribution of $n$ samples from $p$ keeps atom $i$ with probability $1-x_i\approx np_i$ if $np_i$ is small, and then gives it the mass $1/n\approx p_i/(1-x_i)$. So these are random deletions, and $n^2\sum_ip_i^2h(x_i)\approx\sum_inp_i=n$. The theorem is proved in Appendix~\ref{app:one}. A remark there shows that it would be false with the budget $L$ for all $n$, and also without the condition $x_1=0$.

\paragraph{Two error probabilities.} Let $\nstar(q,\eps,\alpha,\beta)$, $L$, $\vartheta$ and $h_\vartheta$ be as in Section~\ref{sec:two}, and let $L_0=\ln\frac1\alpha$ and $L_1=\ln\frac1\beta$. For $\eps\ge\frac12$, heavy atoms can make the two kinds of error very different. Let
\begin{equation}\label{eq:R}
\tau_0=\max\{q(D):D\subseteq[k],\ q(D)<\tau\},\qquad\tau_1=\tau-q_k,\qquad R=\frac{L_0}{\ln(1/\tau_0)}+\frac{L_1}{\ln(1/\tau_1)} .
\end{equation}
If $\TV(p,q)>\eps$, then the set $D=\{i:p_i>q_i\}$ satisfies $q(D)\le\tau_0$ and $p(D^c)<\tau_1$, because $q(D)+p(D^c)<\tau$ and $q(D)\ge q_k$. Neither bound can be improved, and this is why at least about $R$ samples are needed. As $\tau_0$ and $\tau_1$ are smaller than $\tau$ and $\tau_0+\tau_1\ge\tau$, $R$ is of order $L/\ln\frac1\tau$ if $\alpha=\beta$. This also holds for $\alpha\ne\beta$ if $q_1\le\frac\tau2$, but in general $R$ can be much smaller. Let $\vartheta_\tau=\min\{\vartheta,\ln\frac e\tau\}$ and
\begin{equation}\label{eq:n1two}
n_1=\min\Big\{n\ge1:\ n\,b(e^{-L_0/n})\,\max\Big\{1,\frac{\vartheta_\tau n}{L_0}\Big\}\ge\tau\Big\} .
\end{equation}
If $\alpha=\beta$, then $\vartheta_\tau=1$, and $n_1$ is the same as in \eqref{eq:n1} unless both are larger than $L$. The new factor matters if the type I error is much smaller than the type II error. Then a test can use that repeated observations are very unlikely under $q$. For uniform $q$, for example, $n_1=\max\{1,\min\{\tau k,\sqrt{\tau kL_0/\vartheta_\tau}\}\}$.

The costs change, too. Let $\vartheta'=\max\{1,L_1/L_0\}$, and for $\lambda>0$ and $0\le x<1$ let
\begin{equation}\label{eq:Tstar}
T^*_\lambda(x)=\begin{cases}\lambda^2h_\vartheta(x)&\text{if }\lambda h_\vartheta(x)\le x^2,\\[2pt]\lambda x^2\min\big\{\vartheta',\ln\frac e{1-x}\big\}&\text{otherwise,}\end{cases}\qquad\text{and}\quad T^*_\lambda(1)=\lambda\vartheta' .
\end{equation}
If $\alpha\le\beta$, then $\vartheta'=1$ and $T^*_\lambda(x)=\min\{\lambda x^2,\lambda^2h_\vartheta(x)\}$. If $\alpha>\beta$, then $\vartheta=1$, and it is expensive to lower an atom almost to $0$, because the relative entropy $\mathrm{KL}(\Poi(\lambda)\|\Poi(\lambda(1-x)))=\lambda(\ln\frac1{1-x}-x)$ is of order $\lambda x^2\ln\frac e{1-x}$. In place of \eqref{eq:n2} let
\begin{equation}\label{eq:n2two}
n_2=\inf\Big\{n>0:\ \sum_{i=1}^kT^*_{nq_i}(x_i)\ge L\ \,\forall x\in[0,1]^k\text{ with }\sum_{i=1}^kq_i(1-x_i)\le\tau\Big\} .
\end{equation}

\begin{theorem}[Two error probabilities, distances at least one half; proof in Appendix~\ref{app:largetwo}]\label{thm:largetwo}
Let $\frac12\le\eps<1-q_k$ and $0<\alpha,\beta\le\frac13$, and let $\nstar=\nstar(q,\eps,\alpha,\beta)$.
\begin{enumerate}[label=(\alph*),leftmargin=*,itemsep=1pt,topsep=2pt]
\item If $n_1\le L_0$, then $\nstar\asymp n_1+R$.
\item If $n_1>L_0$, then $\nstar\asymp n_2$.
\end{enumerate}
\end{theorem}

For $\alpha=\beta$ this is Theorem~\ref{thm:large}. Together with Theorem~\ref{thm:two} and Proposition~\ref{prop:coin}, it determines $\nstar(q,\eps,\alpha,\beta)$ up to universal constant factors for all references, all distances and all $\alpha,\beta\le\frac13$.

\section{The hiding capacity in closed form}\label{sec:closed}

As $h$ is convex, $V$ is the value of a convex program with one constraint, and $N$ is found by bisection. Up to constant factors in $m$, the program can be solved explicitly. We do this now, and then compare the result with the bounds of \citet{ValiantV17}. For $1\le J\le k$ let
\begin{equation}\label{eq:TMA}
r_J=\sum_{i>J}q_i,\qquad M_J=\sum_{i>J}q_i^{3/2},\qquad A_J=\sum_{2\le i\le J}q_i^{2/3} .
\end{equation}

\begin{theorem}[Closed form]\label{thm:closed}
For $m>0$ let
\begin{equation}\label{eq:Vhat}
\hat V(q,m)=\max_{1\le J\le k}\Big[\,r_J-m^2M_J^2+\sum_{2\le i\le J}\min\Big\{\frac{q_i}2,\ \frac{q_i^{2/3}}{(m^2A_J)^{1/4}}\Big\}\Big].
\end{equation}
Then $\hat V(q,\sqrt3\,m)\le V(q,m)\le\hat V(q,m/7)$ for all $m>0$. So if $\hat N$ is defined by \eqref{eq:N} with $\hat V$ in place of $V$, then $\frac17N\le\hat N\le\sqrt3\,N$, and $\nstar(q,\eps,\delta)\asymp\hat N$ in the situation of Theorem~\ref{thm:small}.
\end{theorem}

The index $J$ splits the atoms into a \emph{tail} $\{J+1,\dots,k\}$ and a \emph{bulk} $\{2,\dots,J\}$. The tail is hidden by random deletions, and all of its mass $r_J$ disappears except for $m^2M_J^2$. In the bulk, random signs hide at most half of each atom. Their amplitudes are proportional to $q_i^{-1/3}$ as in \citet{ValiantV17}, and they are scaled so that they would use up the whole budget if none of them were capped at $\frac12$.

For $\delta=\frac13$ we obtain
\begin{equation}\label{eq:const}
\nstar\big(q,\eps,\tfrac13\big)\ \asymp\ \frac1\eps+\inf\Big\{n>0:\ \hat V(q,n)+\sqrt{\frac sn}\ \le\ \eps\Big\}\qquad\big(0<\eps<\tfrac12\big).
\end{equation}
This is an answer to (Q1): the quantity on the right is explicit, it can be computed in time $O(k)$ per value of $n$ if $q$ is sorted, and constants are lost only in $n$, never inside $\eps$. The first characterization up to constant factors is due to \citet{Qin26}, with a convex program like \eqref{eq:V}; see Section~\ref{sec:related}.

\subsection{Proof of Theorem~\ref{thm:closed}}

\paragraph{Lower bound on $V$.} Let $m'=\sqrt3\,m$, and let $J$ attain the maximum in $\hat V(q,m')$. Put
\[
x_i=\min\Big\{\frac12,\ \frac{q_i^{-1/3}}{(m'^2A_J)^{1/4}}\Big\}\ \ (2\le i\le J),\qquad x_i=1-\min\{1,\ m'^2M_J\sqrt{q_i}\}\ \ (i>J).
\]
Since $\sum_{i>J}q_i(1-x_i)\le m'^2M_J\sum_{i>J}q_i^{3/2}=m'^2M_J^2$, we have $\sum_{i\ge2}q_ix_i\ge\hat V(q,m')$. For the cost we use $h(x)\le2x^4$ if $x\le\frac12$, $h(x)\le\frac1{1-x}$, and $h(0)=0$:
\[
\sum_{i\ge2}q_i^2h(x_i)\ \le\ 2\sum_{2\le i\le J}\frac{q_i^{2/3}}{m'^2A_J}+\sum_{i>J}\frac{q_i^{3/2}}{m'^2M_J}\ \le\ \frac3{m'^2}\ =\ \frac1{m^2}.
\]
So $x$ is admissible in \eqref{eq:V}, and $V(q,m)\ge\hat V(q,\sqrt3\,m)$.

\paragraph{Upper bound on $V$.} Let $x$ attain $V(q,m)$. As $h$ is strictly convex and $h'(0)=0$, the optimality conditions say that $q_ih'(x_i)$ does not depend on $i$. So $x_i$ is a non-increasing function of $q_i$, and $\{i\ge2:x_i\le\frac12\}=\{2,\dots,J\}$ for some $J\ge1$.

\emph{Atoms $i>J$.} Here $x_i>\frac12$ and $h(x_i)\ge\frac1{16(1-x_i)}$. By the Cauchy--Schwarz inequality and the constraint in \eqref{eq:V},
\[
M_J^2\ \le\ \sum_{i>J}\frac{q_i^2}{1-x_i}\ \sum_{i>J}q_i(1-x_i)\ \le\ \frac{16}{m^2}\sum_{i>J}q_i(1-x_i),
\qquad\text{so}\quad\sum_{i>J}q_ix_i\ \le\ r_J-\frac{m^2M_J^2}{16}.
\]

\emph{Atoms $2\le i\le J$.} Here $h(x_i)\ge x_i^4$, so $\sum_{2\le i\le J}q_ix_i$ is at most the maximum of $\sum_{2\le i\le J}q_iy_i$ over all $y\in[0,\frac12]^{J-1}$ with $m^2\sum_{2\le i\le J}q_i^2y_i^4\le1$. It is attained at $y_i=\min\{\frac12,(\varphi/q_i)^{1/3}\}$ for some $\varphi\in(0,\infty]$. The atoms with $y_i<\frac12$ form a set $\{2,\dots,\ell\}$, $1\le\ell\le J$. For them $m^2\varphi^{4/3}A_\ell\le1$, and hence
\begin{equation}\label{eq:uncapped}
q_iy_i=\varphi^{1/3}q_i^{2/3}\le\min\Big\{\frac{q_i}2,\frac{q_i^{2/3}}{(m^2A_\ell)^{1/4}}\Big\}\qquad(2\le i\le\ell).
\end{equation}
Let $Q$ be the total mass of the atoms $\ell<i\le J$, for which $y_i=\frac12$. They satisfy $m^2\sum_{\ell<i\le J}q_i^2\le16$, so $(M_\ell-M_J)^2\le Q\sum_{\ell<i\le J}q_i^2\le16Q/m^2$. We move them to the tail. As $(a+b)^2\le3a^2+\frac32b^2$,
\[
\Big(\frac m7\Big)^2M_\ell^2\ \le\ \frac{3m^2}{49}M_J^2+\frac{3m^2}{98}\cdot\frac{16Q}{m^2}\ \le\ \frac{m^2M_J^2}{16}+\frac Q2 ,
\]
and $r_\ell=r_J+Q$. Altogether,
\[
V(q,m)\ \le\ r_J-\frac{m^2M_J^2}{16}+\frac Q2+\sum_{2\le i\le\ell}q_iy_i\ \le\ r_\ell-\Big(\frac m7\Big)^2M_\ell^2+\sum_{2\le i\le\ell}q_iy_i .
\]
By \eqref{eq:uncapped}, the right side is at most the expression with index $\ell$ in $\hat V(q,\frac m7)$.

\paragraph{Consequence for $N$.} Both $V(q,\cdot)$ and $\hat V(q,\cdot)$ are non-increasing. If $n$ satisfies the condition in \eqref{eq:N} with $\hat V$, then $7n$ satisfies it with $V$. If $n$ satisfies it with $V$, then $\sqrt3\,n$ satisfies it with $\hat V$. So $\frac17N\le\hat N\le\sqrt3\,N$, and \eqref{eq:const} follows from \eqref{eq:third} in the same way. \jmlrQED

\paragraph{Computation.} For fixed $m$, atom $i$ of the bulk is capped if $q_i^{1/3}\le2(m^2A_J)^{-1/4}$. The right side decreases when $J$ grows. So the atoms that are not capped form a set $\{2,\dots,\ell(J)\}$ with $\ell(J)$ non-decreasing in $J$, and one pass over $J$ with prefix sums of $q_i$, $q_i^{3/2}$ and $q_i^{2/3}$ gives all $k$ expressions in time $O(k)$. A bisection over $n$ gives $\hat N$.

\subsection{Three regimes}

It is instructive to see how $\hat V$ interpolates between different kinds of bounds. Let $J$ attain the maximum in $\hat V(q,m)$, where $m=n/\sqrt L$ and $\hat V(q,m)=\eps$.
\begin{enumerate}[label=(\roman*),leftmargin=*,itemsep=1pt,topsep=2pt]
\item \emph{No tail.} If $J=k$ and no atom is capped, then $\eps=\hat V(q,m)=\sqrt{\norm{(q_2,\dots,q_k)}_{2/3}/m}$, that is, $n=\sqrt L\,\norm{(q_2,\dots,q_k)}_{2/3}/\eps^2$. This is the expression of \citet{ValiantV17} without truncation.
\item \emph{A tail lighter than $\eps$.} If $r_J<\eps$ and the tail is hidden almost completely, the bulk only has to provide $\eps-r_J$. This leads to $\sqrt L\,\norm{(q_2,\dots,q_J)}_{2/3}/(\eps-r_J)^2$, as on the right side of Corollary~\ref{cor:vv}. In \eqref{eq:vv}, the tail has mass about $\eps$ or $\eps/16$, and the denominator is $\eps^2$.
\item \emph{A tail heavier than $\eps$.} If $r_J>\eps$, the tail alone could hide $\eps$. What prevents this is the part $m^2M_J^2$ of its mass that cannot be hidden, so $n\approx\sqrt L\,\sqrt{r_J-\eps}/M_J$. Bounds in terms of quasinorms do not see this regime. It is the reason for Proposition~\ref{prop:sep}.
\end{enumerate}

\subsection{Comparison with the quasinorm bounds}

\begin{proof}[Proof of Corollary~\ref{cor:vv}, upper bound]
Let $r_J<\eps$ and $d=\eps-r_J$. H\"older's inequality and $h(x)\ge x^4$ give, for every $x$ that is admissible in \eqref{eq:V},
\[
\sum_{2\le i\le J}q_ix_i\ \le\ \Big(\sum_{2\le i\le J}q_i^2x_i^4\Big)^{1/4}\Big(\sum_{2\le i\le J}q_i^{2/3}\Big)^{3/4}\ \le\ m^{-1/2}\,\norm{(q_2,\dots,q_J)}_{2/3}^{1/2},
\]
and therefore
\begin{equation}\label{eq:holder}
V(q,m)\ \le\ r_J+\sqrt{\norm{(q_2,\dots,q_J)}_{2/3}/m}\qquad(1\le J\le k).
\end{equation}
For $m=n/\sqrt L$ the root is at most $\frac d2$ if $n\ge4\sqrt L\,\norm{(q_2,\dots,q_J)}_{2/3}/d^2$, and $\sqrt{Ls/n}\le\frac d2$ if $n\ge4Ls/d^2$. So the infimum in \eqref{eq:N} is at most the sum of these two values, and Theorem~\ref{thm:small} gives the claim.
\end{proof}

\begin{proof}[Proof of Corollary~\ref{cor:vv}, lower bound]
Let $S$ be the set of atoms that are kept in the definition of $\Phi=\Phivv(q,\eps)=(\sum_Sq_i^{2/3})^{3/2}$, and let $R$ be the set of small atoms that are removed, so that $q(R)\le\eps$. As $N\ge L/\eps$ and $L\ge1$, we may assume that $\Phi\ge1000\,\eps$. Let $\kappa=32$ and
\[
m=\frac\Phi{\sqrt2\,\kappa^2\eps^2},\qquad \varphi^{1/3}=\kappa\,\eps\,\Phi^{-2/3},\qquad\text{so that}\quad 2m^2\varphi^{4/3}\sum_{i\in S}q_i^{2/3}=1\quad\text{and}\quad m^2\varphi=\frac1{2\kappa\eps} .
\]
We show that $V(q,m)>\eps$. Then the infimum in \eqref{eq:N} is at least $\sqrt L\,m$, and Theorem~\ref{thm:small} proves the claim. Note that $8\varphi=8\kappa^3\eps^3\Phi^{-2}\le0.27\,\eps$. Let $S_c=\{i\in S:q_i\le8\varphi\}$ and $S_u=S\setminus S_c$.

\emph{Case 1: $\varphi^{1/3}\sum_{S_u}q_i^{2/3}\ge2\eps$.} Let $x_i=(\varphi/q_i)^{1/3}<\frac12$ for $i\in S_u$ and $x_i=0$ for the other atoms. Then $m^2\sum_iq_i^2h(x_i)\le2m^2\sum_{S_u}q_i^2x_i^4\le1$ and $\sum_iq_ix_i\ge2\eps$.

In the other cases $\sum_{S_u}q_i^{2/3}<\frac2\kappa\Phi^{2/3}$, so $S_c\ne\emptyset$ and
\begin{equation}\label{eq:Sc}
\sum_{i\in S_c}q_i^{2/3}\ \ge\ \Big(1-\frac2\kappa\Big)\Phi^{2/3}.
\end{equation}
Let $t$ be the mass of the smallest atom of $S$. Then $t\le8\varphi$, the atoms of $R$ have mass at most $t$, and $q(R)+t>\eps$ by the choice of $R$.

\emph{Case 2: $q(S_c)>\eps$.} Add atoms of $S_c$ one by one to a set $S'$ until $q(S')\ge\eps$. Then $q(S')\le\eps+8\varphi$, and the set $E=R\cup S'$ satisfies $2\eps-t<q(E)\le2\eps+8\varphi<3\eps$. Let $x_i=\frac34$ on $E$ and $x_i=0$ elsewhere. Then $\sum_iq_ix_i>\frac34(2\eps-t)>\eps$. As $h(\frac34)<1.27$, the cost is at most $1.27\,m^2\cdot8\varphi\cdot q(E)\le\frac{31}{2\kappa}<1$.

\emph{Case 3: $q(S_c)\le\eps$.} Every atom of $S_c$ has mass at least $t$, so $\sum_{S_c}q_i^{2/3}\le t^{-1/3}q(S_c)$, and \eqref{eq:Sc} yields $\Phi^2\le1.3\,q(S_c)^3/t$. If $S_c$ had only one atom, then $\Phi^2\le1.3\,t^2$, which contradicts $\Phi\ge1000\,\eps$ and $t\le0.27\,\eps$. So $q(S_c)\ge2t$. Let $E=R\cup S_c$, $y=\frac{q(S_c)}{4\eps}\le\frac14$, $x_i=1-y$ on $E$, and $x_i=0$ elsewhere. As $q(E)\le2\eps$ and $q(E)>\eps-t+q(S_c)\ge\eps+\frac12q(S_c)$,
\[
\sum_iq_ix_i\ =\ q(E)-y\,q(E)\ \ge\ q(E)-\tfrac12q(S_c)\ >\ \eps .
\]
The cost is at most
\[
\frac{m^2}y\sum_{i\in E}q_i^2\ \le\ \frac{4\eps m^2}{q(S_c)}\big(8\varphi\,q(S_c)+t\,\eps\big)\ =\ \frac{16}\kappa+\frac{2t\,\Phi^2}{\kappa^4\eps^2q(S_c)}\ \le\ \frac12+\frac{2.6\,q(S_c)^2}{\kappa^4\eps^2}\ <\ 1 .
\]
So $x$ is admissible and has value larger than $\eps$ in all cases.
\end{proof}

\paragraph{The condition on $q_1$.} Let $q_1=1-\frac32\eps$. Random signs can hide at most half of the mass of the other atoms, that is, at most $\frac34\eps$. So a proof of the lower bound in \eqref{eq:vv} that uses only random signs has to exclude a range of values of $q_1$. In Cases~2 and~3 above, $x_i\ge\frac34$ on the light atoms, and random deletions provide the missing part.

\paragraph{The upper bound in \eqref{eq:vv}.} Let $\delta=\frac13$, and let $\{2,\dots,J\}$ be the set of atoms that are kept in $\Phivv(q,\eps/16)$. Then $r_J\le\eps/16$, and Corollary~\ref{cor:vv} gives $\nstar\le C\big(\frac1\eps+\frac{\Phivv(q,\eps/16)+s}{\eps^2}\big)$. If $r\le\frac\eps8$, then $s/\eps^2\le1/(8\eps)$. Otherwise $\Phivv(q,\eps/16)\ge q_2+\dots+q_J\ge r-\frac\eps{16}\ge\frac s2$. So the term with $s$ can be dropped.

\begin{proof}[Proof of Proposition~\ref{prop:sep}]
Here $s=\frac12$, $\frac14\le\eps\le\frac13$ and $\eta K\ge2L/\eta^4\ge1$. Let $m=n/\sqrt L$.

\emph{Lower bound on $N$.} With $J=2$ we have $r_2=\frac13$ and $M_2^2=\frac1{27K}$, so $V(q,m)\ge\hat V(q,\sqrt3\,m)\ge\frac13-\frac{m^2}{9K}$. This is larger than $\eps$ if $m^2<3\eta K$. So $N\ge\sqrt{3\eta KL}$.

\emph{Upper bound on $N$.} Let $n=\sqrt{288\,\eta KL}$, so that $m^2=288\,\eta K$, and let $x$ attain $V(q,m)$. By the constraint $m^2q_2^2x_2^4\le1$, atom $2$ contributes at most $\sqrt{q_2/m}=(3m)^{-1/2}$. The $K$ light atoms have the same value $x_i=x$, and $m^2\cdot\frac1{9K}h(x)\le1$. If $x\ge\frac12$, then $h(x)\ge\frac1{16(1-x)}$ and $1-x\ge\frac{m^2}{144K}=2\eta$. This also holds if $x<\frac12$. So the light atoms contribute at most $\frac{1-2\eta}3$, and
\[
V(q,m)+\sqrt{\frac L{2n}}\ \le\ \frac{1-2\eta}3+\frac1{\sqrt{3m}}+\sqrt{\frac{\sqrt L}{2m}}\ \le\ \eps-\frac\eta3+\sqrt{\frac{2\sqrt L}m} .
\]
The last root is at most $\frac\eta3$ if $m\ge18\sqrt L/\eta^2$, that is, if $288\,\eta K\ge324L/\eta^4$, which follows from $L\le\frac12\eta^5K$. So the infimum in \eqref{eq:N} is at most $n$. Moreover $\frac L\eps\le4\sqrt L\sqrt{\eta^5K/2}\le C\sqrt{\eta KL}$. Now Theorem~\ref{thm:small} gives $\nstar\asymp\sqrt{\eta KL}$.

\emph{The quasinorms.} To form $\Phivv(q,\eps)$, one of the atoms of mass $\frac13$ and $\lfloor(1-\eta)K\rfloor$ light atoms are removed. So $\Phivv(q,\eps)=\frac13\big(1+\lceil\eta K\rceil K^{-2/3}\big)^{3/2}$. As $\eta K\ge1$ and $\eta K^{1/3}\ge(2\eta^{-2})^{1/3}\ge1$, this is of order $\eta^{3/2}\sqrt K$. For $\Phivv(q,\eps/16)$, at least $\frac{15}{16}K$ light atoms remain, and the value is of order $\sqrt K$.

\emph{The best truncation.} If $r_J<\eps$, then the atoms $2,\dots,J$ include $zK$ light atoms with $\eta<z\le1$, and $\eps-r_J=\frac{z-\eta}3$. So the second term in Corollary~\ref{cor:vv} is at least $\sqrt L\cdot\frac13(zK^{1/3})^{3/2}\cdot\frac9{z^2}\ge3\sqrt{KL}$. For $J=k$ the whole bracket is at most $C(L+\sqrt{KL})\le C'\sqrt{KL}$.
\end{proof}

\section{Constant error: a direct proof with an explicit test}\label{sec:direct}

In this section $\delta=\frac13$, and we write $\nstar(q,\eps)$ for $\nstar(q,\eps,\frac13)$. Its order was determined by \citet{Qin26}, \citet{ProofRush26inst}, \citet{TPLab26} and \citet{Dewas26}. We give another proof for all $\eps<\frac12$, without using Theorem~\ref{thm:small}. All constants are explicit, except for that of the tester of \citet{ValiantV17}. The test splits the alphabet into at most six sets and checks them with this tester, a collision count and a linear statistic. The details are in Appendices~\ref{app:dlower}--\ref{app:dtrunc}.

\subsection{The functional and the result}\label{sec:gamma}

Let $\qt_1=\min\{q_1,1-q_1\}$ and $\qt_i=q_i$ for $i\ge2$. With $r_J$ and $M_J$ from \eqref{eq:TMA} let
\begin{equation}\label{def:gamma}
\begin{gathered}
B_J(n)=\max\Big\{\sum_{i\le J}\qt_ig_i:\ g\in[0,\tfrac12]^J,\ \ n^2\sum_{i\le J}\qt_i^2g_i^4\le1\Big\},\\
\Gamma(q,n)=\max_{1\le J\le k}\big[\,r_J-n^2M_J^2+B_J(n)\,\big],\\
\Nd=\Nd(q,\eps)=\inf\{n\ge1:\Gamma(q,n)\le\eps\}.
\end{gathered}
\end{equation}
This is a variant of $\hat V(q,n)+\sqrt{s/n}$. The mass of the tail $\{J+1,\dots,k\}$ is hidden, except for $n^2M_J^2$. The bulk $\{1,\dots,J\}$ is perturbed by random signs, and the best amplitudes are $g_i=\min\{\frac12,(\varphi/\qt_i)^{1/3}\}$ for some $\varphi\in(0,\infty]$, which we call the \emph{water level}. Atom $1$ now belongs to the bulk, but it enters only through $\qt_1$, because moving mass between atom $1$ and the other atoms becomes visible at a scale that is governed by $\min\{q_1,1-q_1\}$.

\begin{theorem}[Constant error]\label{thm:direct}
Let $C_v=\max\{25,5\sqrt{C_{\mathrm{VV}}}\}$, where $C_{\mathrm{VV}}$ is the constant of the tester of \citet{ValiantV17} (see Lemma~\ref{lem:vvregion}). For all $k\ge2$, all $q$ on $[k]$ and all $0<\eps<\frac12$,
\begin{gather*}
\nstar(q,\eps)\ \ge\ \frac1{18\,\eps},\qquad\qquad \nstar(q,\eps)\ \ge\ \frac{\Nd}{25600}\ \ \text{ if }\ \eps\Nd\ge1.33\cdot10^9,\\
\nstar(q,\eps)\ \le\ 844800\,C_v^2\,\max\Big\{\Nd,\ \frac{2.5\cdot10^5}\eps\Big\}.
\end{gather*}
In particular $\nstar(q,\eps)\asymp\max\{1/\eps,\Nd(q,\eps)\}$ with universal constants.
\end{theorem}

\paragraph{Closed form.} Let $\tilde A_J=\sum_{i\le J}\qt_i^{2/3}$ and
\begin{equation}\label{def:gammahat}
\hat\Gamma(q,n)=\max_{1\le J\le k}\Big[\,r_J-n^2M_J^2+\sum_{i\le J}\min\Big\{\frac{\qt_i}2,\ \frac{\qt_i^{2/3}}{(n^2\tilde A_J)^{1/4}}\Big\}\Big].
\end{equation}

\begin{lemma}[Closed form of $\Gamma$]\label{lem:explicit}
For all $q$ and $n>0$ we have $\hat\Gamma(q,n)\le\Gamma(q,n)\le\hat\Gamma(q,n/\sqrt{33})$. So if $\hat N_\Gamma=\inf\{n\ge1:\hat\Gamma(q,n)\le\eps\}$, then $\hat N_\Gamma\le\Nd\le6\hat N_\Gamma$, and Theorem~\ref{thm:direct} holds with $\hat N_\Gamma$ in place of $\Nd$, up to this factor.
\end{lemma}

\paragraph{Comparison with the hiding capacity.} Let $(J,g)$ attain $\Gamma(q,n)$, and put $x_i=g_i$ for $2\le i\le J$ and $x_i=1-\min\{1,n^2M_J\sqrt{q_i}\}$ for $i>J$. As in the proof of Theorem~\ref{thm:closed}, $n^2\sum_{i\ge2}q_i^2h(x_i)\le3$. Moreover, $\qt_1g_1\le\sqrt{\qt_1/n}\le\sqrt{s/n}$ by the constraint in $B_J(n)$. So
\[
\Gamma(q,n)\ \le\ V\Big(q,\frac n{\sqrt3}\Big)+\sqrt{\frac sn}\qquad(n>0),
\]
and $\Nd\le\max\{1,\sqrt3\,n\}$ for every $n$ with $V(q,n)+\sqrt{s/n}\le\eps$. By Theorems~\ref{thm:small} and~\ref{thm:direct}, $\max\{1/\eps,\Nd\}$ and the right side of \eqref{eq:const} are in fact of the same order.

\begin{lemma}[Basic properties]\label{lem:basic}
Let $q$ be a distribution on $[k]$, $k\ge2$.
\begin{enumerate}[label=(\alph*),leftmargin=*,itemsep=1pt,topsep=2pt]
\item The function $n\mapsto\Gamma(q,n)$ is continuous and non-increasing on $(0,\infty)$, tends to $0$ as $n\to\infty$, and is at most $1$.
\item If $J$ attains the maximum in $\Gamma(q,n)$, then $n^2M_J\sqrt{q_i}\le1$ and $nq_i\le1$ for every $i>J$.
\item If $n^2\sum_{i\le J}\qt_i^2g_i^4\le1$, then $\qt_ig_i\le\sqrt{\qt_i/n}$ for every $i\le J$.
\item For the uniform distribution and $\eps<\frac12$, $\sqrt k/(4\eps^2)\le\Nd(q,\eps)\le4\sqrt k/\eps^2$.
\end{enumerate}
\end{lemma}

Part (b) has a simple interpretation. The best way to hide the tail moves the mass of groups of about $1/(n^2M_J\sqrt{q_i})$ similar atoms onto single atoms. An atom for which this number is less than $1$ cannot be hidden in this way and belongs to the bulk.

\subsection{Lower bound}\label{sec:directlb}

In Section~\ref{sec:lower}, the masses of the atoms were independent. Now we move mass at random inside small sets of similar atoms, so that every $p$ that is drawn has total mass one. In a \emph{group}, one random atom receives the mass of all of them; this plays the role of the random deletions. In a \emph{pair}, a random sign decides which atom gives mass to the other. We compute with the squared Hellinger distance $\Hel^2(P,Q)=1-\BC(P,Q)$, where $\BC(P,Q)=\sum_\omega\sqrt{P(\omega)Q(\omega)}$, and keep track of constants. Let $P_p=\bigotimes_i\Poi(np_i)$ be the law of the counts under $p$ in the Poissonized model with parameter $n$. The following facts are standard.
\begin{enumerate}[label=(F\arabic*),leftmargin=*,itemsep=1pt,topsep=2pt]
\item $\Hel$ is a metric, and $\TV(P,Q)\le\sqrt{2\Hel^2(P,Q)}$.
\item $\Hel^2(\bigotimes_jP_j,\bigotimes_jQ_j)\le\sum_j\Hel^2(P_j,Q_j)$.
\item $\Hel^2$ is jointly convex.
\item $\Hel^2(\Poi(\lambda),\Poi(\mu))=1-e^{-(\sqrt\lambda-\sqrt\mu)^2/2}\le(\lambda-\mu)^2/(8\min\{\lambda,\mu\})$.
\item $\Hel^2(P,Q)\le\chi^2(P,Q)$, and for a random $p$ and an independent copy $p'$ of it \citep{IngsterS03},
\[
1+\chi^2(\E P_p,P_q)=\E\exp\Big(n\sum_i\frac{(p_i-q_i)(p'_i-q_i)}{q_i}\Big).
\]
\end{enumerate}

\begin{lemma}[Template for constant error]\label{lem:dtempl}
Let $n\ge25$, and let $\Pi$ be a prior on $\{p:\TV(p,q)>\eps\}$ with $\Hel^2(\E_{p\sim\Pi}P_p,P_q)\le\frac1{40}$ in the Poissonized model with parameter $n$. Then $\nstar(q,\eps)\ge\frac n2$.
\end{lemma}

\begin{lemma}[Group]\label{lem:group}
Let $G$ be a set of atoms with total mass $w$. Choose $j\in G$ with probability $q_j/w$, and put mass $w$ on $j$ and $0$ on the other atoms of $G$. Let $P_G$ be the law of the counts on $G$ under this prior, let $P_0$ be the law under $q$, and let $\Lambda=nw$. Then
\[
\BC(P_G,P_0)=e^{-\Lambda}\Big[1+\sum_{j\in G}\sqrt{\frac{q_j}w}\,\big(e^{n\sqrt{wq_j}}-1\big)\Big]\ \ge\ e^{-\Lambda}(1+\Lambda)\ \ge\ 1-\frac{\Lambda^2}2 .
\]
The deficit $\sum_G(q_i-p_i)_+$ is $w-q_j\ge w-\max_Gq$.
\end{lemma}

So $\Hel^2\le\Lambda^2/2$ for \emph{every} group, however unbalanced, and the group hides all of its mass except for one atom. The $\chi^2$-divergence would not give this: by (F5), a group of $c$ equal atoms has $1+\chi^2=(1-\frac1c)e^{-\Lambda}+\frac1ce^{(c-1)\Lambda}\ge1+(c-1)\frac{\Lambda^2}2$, and $c$ is not bounded in the next lemma.

\begin{lemma}[Tail]\label{lem:tail}
Let $R$ be a set of atoms, $M_R=\sum_Rq_i^{3/2}$, and let $\mu>0$ be such that $\mu^2M_R\sqrt{q_i}\le1$ for all $i\in R$. There is a product prior that changes $q$ only on $R$, preserves $q(R)$, and satisfies the following. For every $p$ in its support,
\[
\sum_{i\in R}(q_i-p_i)_+\ \ge\ q(R)-\sqrt2\,\mu^2M_R^2-4\max_Rq,
\]
and every atom of $R$ is set to $0$ or has $p_i\ge q_i$. The law of the counts satisfies $\Hel^2\le\frac3{\sqrt2}(n/\mu)^2$.
\end{lemma}

The groups are formed inside dyadic bands. In a band with atoms of size about $a$, each group has mass about $\sqrt a/(\mu^2M_R)$ and leaves one atom of size at most $a$ that is not hidden.

\begin{lemma}[Pairs]\label{lem:pairs}
Let $(a_l,b_l)$ be disjoint pairs of atoms with masses $a_l\ge b_l>a_l/2$, and let $0<d_l\le b_l/2$. Add $\sigma_ld_l$ to $a_l$ and subtract it from $b_l$, where the $\sigma_l$ are independent uniform signs. Then the deficit on these atoms is always $\sum_ld_l$, and $\chi^2\le\exp\big(2n^2\sum_ld_l^4/b_l^2\big)-1$.
\end{lemma}

\begin{lemma}[Shift]\label{lem:shift}
Let $\Pi$ be a product prior on atoms of $\{2,\dots,k\}$ that is built from Lemmas~\ref{lem:tail} and~\ref{lem:pairs}, and let $0<\Delta\le\frac12\qt_1$. Take mass $\Delta$ from atom $1$ and give it to the other blocks (groups, pairs and single atoms) proportionally to their $q$-masses. In a group the chosen atom receives it, and in a pair the raised atom. Let $\Pi'$ be the new prior. Then $\TV(p',q)=\TV(p,q)+\Delta$ for each $p$ in the support of $\Pi$ and the corresponding $p'$, and the laws $P_\Pi$, $P_{\Pi'}$ of the counts satisfy
\[
\Hel(P_{\Pi'},P_q)\ \le\ \Hel(P_\Pi,P_q)+\sqrt{\frac{5n\Delta^2}{8\qt_1}} .
\]
\end{lemma}

This is why atom $1$ enters through $\qt_1$. To get a prior from the maximizer in $\Gamma$, we first move the atoms with amplitudes of at least $0.19$ to the tail.

\begin{lemma}[Regularization]\label{lem:reg}
Let $(J,g)$ attain $\Gamma(q,n_0)$, where $n_0>0$, and let $\mu_1=n_0/40$. There are disjoint sets $B\ni1$ and $R$ of atoms such that
\begin{enumerate}[label=(\roman*),leftmargin=*,itemsep=1pt,topsep=2pt]
\item $B\subseteq\{1,\dots,J\}$ and $g_i<0.19$ for all $i\in B\setminus\{1\}$;
\item $\mu_1^2M_R\sqrt{q_i}\le1$ for all $i\in R$;
\item $q(R)-\mu_1^2M_R^2+\sum_{i\in B}\qt_ig_i\ge\Gamma(q,n_0)$.
\end{enumerate}
\end{lemma}

\begin{proposition}[Realization]\label{prop:real}
If $n_0\ge40000$ and $\Gamma(q,n_0)>\eps+221/n_0$, then $\nstar(q,\eps)\ge n_0/3200$.
\end{proposition}

The prior hides $R$ by groups and $B\setminus\{1\}$ by pairs. A shift of order $\sqrt{\qt_1/n_0}$ pays for the share of atom $1$ and for the atoms that cannot be paired. Some losses of order $1/n_0$ remain. They are harmless: if $n\Gamma(q,n)$ is large, a constant factor in $n$ changes $\Gamma$ by more than a constant times $1/n$.

\begin{lemma}[Slack]\label{lem:slack}
Let $C_0\ge0$ and $C_1=2.17\,(112\,C_0+2.2)^2$. If $n\ge1$, $\Gamma(q,n)<\frac12$ and $n\,\Gamma(q,n)\ge C_1$, then
\[
\Gamma\Big(q,\frac n8\Big)\ >\ \Gamma(q,n)+\frac{8C_0}n .
\]
\end{lemma}

\emph{Idea of the proof.} Let $(J,g)$ attain $\Gamma(q,n)$. At sample size $\frac n8$, the same configuration gains $\frac{63}{64}n^2M_J^2$. Multiplying the amplitudes below $\frac5{11}$ by $1.1$ gains a tenth of their share, and moving the other bulk atoms $i\ge2$ to the tail gains an eighth of their mass. If all three gains were of order $1/n$, then $\qt_1$ would be of order $1/n$ as well. In this case either all atoms are light and the bulk could hide much more, or $1-q_1$ is of order $1/n$ and so is $\Gamma(q,n)$. Both contradict the assumptions.

\begin{proof}[Proof of the lower bounds in Theorem~\ref{thm:direct}]
The bound $\nstar\ge\frac1{18\eps}$ is a two-point argument (Appendix~\ref{app:dlower}). Let $C_0=221$, so that $C_1=2.17\,(112\cdot221+2.2)^2\le1.33\cdot10^9$, and let $\eps\Nd\ge1.33\cdot10^9$. Then $\Nd>1$ and $\Gamma(q,\Nd)=\eps$ by continuity. Lemma~\ref{lem:slack} with $n=\Nd$ gives $\Gamma(q,n_0)>\eps+C_0/n_0$ for $n_0=\frac18\Nd\ge40000$, and Proposition~\ref{prop:real} yields $\nstar\ge n_0/3200=\Nd/25600$.
\end{proof}

\subsection{Upper bound}\label{sec:directub}

The test bounds the missing mass on the parts of a partition of the alphabet. For a set $X\subseteq[k]$ of atoms let $D_X(p)=\sum_{i\in X}(q_i-p_i)_+$. (With an index, $X_i$ is a count, as before.) For every partition of $[k]$ we have $\TV(p,q)=\sum_XD_X(p)$. We work in the Poissonized model with parameter $n$. A \emph{certificate} for $X$ at sample size $n$ is a number $c_X(n)$ together with a test that accepts $q$ with probability at least $1-\frac1{20}$ and rejects every $p$ with $D_X(p)>c_X(n)$ with probability at least $0.7$. The number $c_X=q(X)$ is always a certificate, with the test that never rejects; then we say that $X$ is \emph{conceded}.

\begin{lemma}[Assembling a test]\label{lem:assemble}
Let $n\ge40$, and let a partition of $[k]$ into at most six sets be given, each with a certificate at sample size $n$. If $\sum_Xc_X(n)<\eps$, then $\nstar(q,\eps)\le2n$.
\end{lemma}

For $X\subseteq[k]$ let $M_X=\sum_Xq_i^{3/2}$, $S_X=\sum_Xq_i^2$ and $A_X=\sum_X\qt_i^{2/3}$.

\begin{lemma}[First certificate]\label{lem:vvregion}
There is a constant $C_{\mathrm{VV}}\ge1$ such that, for every distribution $q'$ and every $0<d\le2$, a test with at most $C_{\mathrm{VV}}(1/d+\norm{q'_{-\max}}_{2/3}/d^2)$ samples accepts $q'$ and rejects every $p'$ with $\sum_i|p'_i-q'_i|\ge d$, each with probability at least $0.99$ \citep{ValiantV17}. Here $q'_{-\max}$ is $q'$ without its largest entry. Let $C_v=\max\{25,5\sqrt{C_{\mathrm{VV}}}\}$ and $C_v'=\max\{40,10\,C_{\mathrm{VV}}\}$. For $n\ge40$, every $X\subseteq[k]$ has the certificate
\[
c_X(n)=C_v\sqrt{\frac{A_X^{3/2}}n}+\frac{C_v'}n .
\]
\end{lemma}

\begin{lemma}[Second certificate]\label{lem:wz}
Let $C_{\mathrm{ov}}=415$ and $C_W=19400$. For every $X\subseteq\{2,\dots,k\}$ and $n>0$, let $\varrho_X=\max\{1,n^2S_X\}$. If $n^3M_X^2\ge C_W\varrho_X$, then $X$ has the certificate
\[
c_X(n)=q(X)-\frac{n^2M_X^2}{C_{\mathrm{ov}}\,\varrho_X}.
\]
\end{lemma}

The first certificate uses the tester of \citet{ValiantV17} on the samples in $X$, together with a test of the number of these samples. The second one combines the collision count $Z=\sum_XX_i(X_i-1)$ with the linear statistic $W=\sum_X\sqrt{q_i}X_i$, whose mean under $q$ is $nM_X$. If $p$ passes both tests, then $n^2\sum_Xp_i^2$ is at most of order $\varrho_X$, and $\sum_Xp_i\sqrt{q_i}\ge0.9M_X$. By the Cauchy--Schwarz inequality, applied to $\{i:p_i\ge q_i\}$ and to $\{i:p_i<q_i\}$, the overlap $\sum_X\min\{p_i,q_i\}$ is then at least of order $n^2M_X^2/\varrho_X$. There is no assumption on the sizes of the atoms of $X$. If $n^2S_X\le1$, the certificate matches the part of the mass that is not hidden in Lemma~\ref{lem:tail}.

The main step is deterministic. At a constant multiple of the sample size, the certificates beat $\Gamma$.

\begin{lemma}[Comparison]\label{lem:compare-main}
Let $C_*=52800\,C_v^2$. For every $q$ and every $\mu\ge1$ there is a partition of $[k]$ into at most six sets with certificates at sample size $C_*\mu$ such that
\[
\sum_Xc_X(C_*\mu)\ \le\ \Gamma(q,\mu)+\frac2\mu .
\]
\end{lemma}

\emph{Idea of the proof.} Let $(J,g)$ attain $\Gamma(q,\mu)$ with water level $\varphi$. The optimality of $J$ and $g$ gives three facts: (O1) it does not help to move the largest tail atom to the bulk; (O2) it does not help to move the smallest bulk atoms to the tail; (O3) $\qt_ig_i\ge\qt_i^2g_i^4/\varphi$ for every $i\le J$. By (O1) we may assume, after conceding one atom of mass at most $1/\mu$, that $\mu^2M'\sqrt{q_i}\le\frac58$ for all atoms of the remaining tail, where $M'$ is the sum of $q_i^{3/2}$ over this tail. We credit each set with its contribution to $\Gamma(q,\mu)$, namely with $\sum_X\qt_ig_i$ in the bulk and with $q(X)-\mu^2M'M_X$ in the tail. Let $\gamma=\frac38$ and $\zeta=1/(2C_{\mathrm{ov}})$.
\begin{itemize}[leftmargin=*,itemsep=1pt,topsep=2pt]
\item The bulk atoms with $g_i<\gamma$ use the first certificate. It costs at most half of their credit, unless they use only a tiny part of the budget in $B_J(\mu)$. In that case the other bulk atoms use the budget, and by (O3) their credit pays for the difference.
\item Atom $1$, if $g_1\ge\gamma$, and the bulk atoms $i\ge2$ with $g_i\ge\gamma$ and $\mu^2M_J\sqrt{q_i}\le\zeta$ use the first certificate as well. Their credit is at least $\gamma$ times their mass, and by (O2) these atoms are not too small, so that the certificate costs much less.
\item The tail atoms with $\mu^2M'\sqrt{q_i}<\zeta$ use the second certificate. If they carry at least half of $M'$, then they certify at least $\frac12\mu^2M'^2$ more overlap than their credit requires.
\item The remaining atoms are bulk atoms with $g_i\ge\gamma$ and tail atoms, and all of them have mass at least $\zeta^2/(\mu^4M_J^2)$. Here the first certificate costs little if the mass of these atoms is at least of order $\mu^2M_J^2$. Otherwise we concede them, and the third set pays.
\end{itemize}

\begin{proof}[Proof of the upper bound in Theorem~\ref{thm:direct}]
Lemma~\ref{lem:slack} with $C_0=3$ holds with $C_1=2.17\,(338.2)^2\le248210$. Let $C_5=C_1+3$, $\bar N=\max\{\Nd,C_5/\eps\}$ and $\mu=8\bar N$. Then $\Gamma(q,\mu)\le\Gamma(q,\bar N)\le\eps<\frac12$.

If $\mu\,\Gamma(q,\mu)\ge C_1$, Lemma~\ref{lem:slack} with $n=\mu$ gives $\eps\ge\Gamma(q,\bar N)>\Gamma(q,\mu)+\frac{24}\mu$. If $\mu\,\Gamma(q,\mu)<C_1$, then $\Gamma(q,\mu)+\frac3\mu<\frac{C_5}\mu\le\frac\eps8$. In both cases $\Gamma(q,\mu)+\frac2\mu<\eps$. So Lemma~\ref{lem:compare-main} provides certificates at sample size $C_*\mu$ whose sum is less than $\eps$, and by Lemma~\ref{lem:assemble}
\[
\nstar(q,\eps)\ \le\ 2C_*\mu\ =\ 16\,C_*\bar N\ \le\ 844800\,C_v^2\,\max\Big\{\Nd,\frac{2.5\cdot10^5}\eps\Big\},
\]
which is the claim.
\end{proof}

\subsection{Simpler tests}\label{sec:simple}

For many references a much simpler test is enough. It ignores a tail of mass less than $\eps$.

\begin{proposition}[Truncated test]\label{prop:trunc}
Let $0<\eps<\frac12$, let $J$ be such that $r_J<\eps$, and let $d=\eps-r_J$. Consider the following test. Reject if the fraction of the samples that fall into $\{1,\dots,J\}$ differs from $1-r_J$ by more than $\frac d4$. Otherwise, run the tester of \citet{ValiantV17} on these samples to decide whether the conditional distribution on $\{1,\dots,J\}$ is that of $q$ or has total variation distance more than $\frac d4$ from it. For a universal constant $C$, this test has error probability at most $\frac13$ with
\[
\Big\lceil C\Big(\frac1d+\frac{\norm{(\qt_1,q_2,\dots,q_J)}_{2/3}}{d^2}\Big)\Big\rceil
\]
samples.
\end{proposition}

At $\delta=\frac13$, this attains the upper bound of Corollary~\ref{cor:vv} up to the term $\frac1d$ in place of $\frac1\eps$. For Zipf's law and fixed $\eps$ it is optimal up to a constant factor; see Appendix~\ref{app:dtrunc}. For a tail that is heavier than $\eps$, the test cannot be optimal in general, by Proposition~\ref{prop:sep}. Then one has to certify that a part of the tail is not hidden, as in Lemma~\ref{lem:wz}. If all atoms of the tail are equal, it suffices to count collisions (Lemma~\ref{lem:coll}). Appendix~\ref{app:dtrunc} contains a complete explicit test for the references of Proposition~\ref{prop:sep} with $\eta\le\frac1{192}$.

\section{Numerical experiments}\label{sec:exp}

\begin{figure}[t]
\centering
\includegraphics[width=\textwidth]{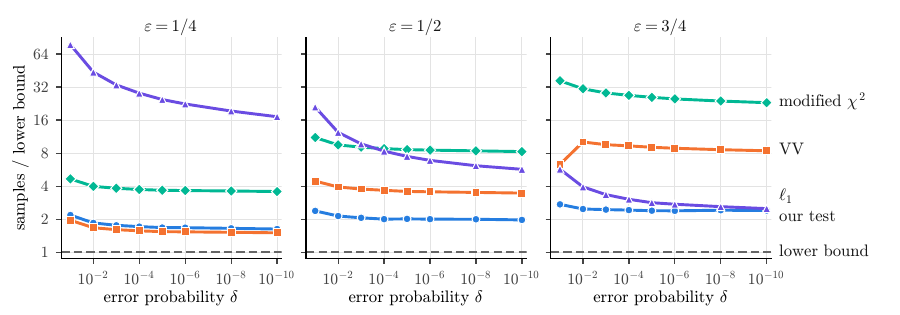}
\caption{Certified sample sizes (both errors at most $\delta$ for all alternatives), divided by a lower bound for every test. The reference is Zipf's law with dyadic masses, \mbox{$k=2^{20}-1$}. ``VV'': statistic of \citet{ValiantV17}. See also Table~\ref{tab:exp}.}
\label{fig:compare}
\end{figure}

We compare the test with three classical statistics and with a lower bound for every test (details in Appendix~\ref{app:num}), for $\eps\in\{\frac14,\frac12,\frac34\}$ and $10^{-10}\le\delta\le10^{-1}$. The reference is Zipf's law with masses rounded to powers of $2$: $q$ has $2^j$ atoms of mass $2^{-j}/20$ for $0\le j<20$.

\emph{Tests.} \emph{Our test} uses the scores \eqref{eq:score} for all atoms, with $\sum_iq_ix_i=\eps$, $\kappa=1$, $\eta=0.2$ and no separate count for atom~$1$. The others use the statistic of \citet{ValiantV17} (VV), the modified $\chi^2$ statistic \citep{AcharyaDK15} and the $\ell_1$ statistic \citep{DiakonikolasGPP18}. We compute the type I error from the law of the statistic, and \emph{certify} the type II error for all alternatives at once, by Markov's inequality and convex duality (Lemma~\ref{lem:cert}). These certificates are not related to those in Section~\ref{sec:direct}.

\emph{Lower bound for every test.} As in Section~\ref{sec:lower}, a random $p$ combines a tilt with hiding, but now changes random sets of fixed size, so that it always has mass $1$ and distance more than $\eps$. We compute the errors of the best test, the likelihood ratio test, without simulation.

\emph{Results} (Figure~\ref{fig:compare}; all sample sizes are certified). Our test needs at most $2.8$ times as many samples as this lower bound, and hence as any test with a Poisson sample size. No other statistic is good at all three distances. VV needs $8$ to $10\%$ fewer samples than our test at $\eps=\frac14$, but $1.8$ to $1.9$ times as many at $\eps=\frac12$, and up to $4.1$ times as many at $\eps=\frac34$. For the $\ell_1$ statistic, this factor is $1.0$ to $2.1$ at $\eps=\frac34$, but at least $10$ at $\eps=\frac14$. For the $\chi^2$ statistic, it is at least $2.1$ at all three distances. For uniform $q$ with $k=10^5$, all tests agree within $3\%$, and for the dyadic $q$ with $k=2^{10}-1$ and $\eps=\frac12$, VV and our test agree within $4\%$ (Table~\ref{tab:exp}). Linear growth of the scores helps only with saturating weights (Table~\ref{tab:abl}).

\emph{Checks.} For over $10^5$ random instances we computed $\nstar$ without our formulas (Table~\ref{tab:num}). For Theorem~\ref{thm:small} ($k=2$ or many light atoms), $\nstar/N$ was between $0.078$ and $6.6$. Appendix~\ref{app:numgamma} evaluates the functional of the direct proof for Zipf's law and for random references, and compares it with \eqref{eq:vv} and with the bound of the truncated test of Section~\ref{sec:simple}.

\section{Limitations and open problems}\label{sec:open}

\emph{Constants.} Our constants are large, also in the direct proof, where all but one are explicit, and the experiments suggest that they are far from the truth. \citet{GuptaP22} found sharp constants for uniform $q$ in some regimes. What about general $q$?

\emph{The $K$-functional.} Question (Q2) of \citet{Canonne24OP} is studied by \citet{Shmalo26}. One of the inequalities there bounds the inverse $K$-functional $\Phi_{\mathrm{BCG}}(q,\eps)$ of \citet{BlaisCG19} by a constant times $\max\{1,\Phivv(q,\eps)/\eps\}$. So their lower bound $c\,\Phi_{\mathrm{BCG}}(q,\eps)/\eps$ follows from the one in \eqref{eq:vv}, which holds for all $q$ and $\eps<\frac12$ by Corollary~\ref{cor:vv}. For Zipf's law and fixed $\eps<\frac12$, this lower bound only has the order $k^{(1-2\eps)/2}$, whereas $\nstar$ has the order $k^{(1-\eps)/2}\ln k$. We do not know whether $\nstar$ itself can be expressed by a $K$-functional. By Theorem~\ref{thm:closed}, the hiding capacity combines the mass of a tail, the sum of $q_i^{3/2}$ over this tail and a term like the $\frac23$-quasinorm.

\emph{Other problems.} Can the approach be used for other distances, or for testing closeness, where the instance would be a pair of unknown distributions?

\section*{AI usage}
AI was used in this work, including the writing.

\newpage
\appendix
\section{The one-atom lemma}\label{app:atom}

We prove Lemma~\ref{lem:atom} in a more general form, which also covers two different error probabilities (Section~\ref{sec:two}). Let $\vartheta\ge1$. For $0\le x<1$ let
\begin{equation}\label{eq:hth}
h_\vartheta(x)=h(x)\min\{\vartheta,\,\ln\tfrac e{1-x}\},\quad T_{\lambda,\vartheta}(x)=\min\{\lambda x^2,\,\lambda^2h_\vartheta(x)\},\quad T_{\lambda,\vartheta}(1)=\lambda .
\end{equation}
As $\ln\frac e{1-x}\ge1$, these are $h$ and $T_\lambda$ if $\vartheta=1$. For $\lambda,\psi>0$ we define $x=x(\lambda,\psi)\in(0,1]$ and a score $\sigma=\sigma_{\lambda,\psi}$ on $\{0,1,2,\dots\}$, with two small universal constants $\kappa,\eta$.
\begin{itemize}[leftmargin=*,itemsep=2pt,topsep=2pt]
\item If $\lambda\ge1$: $x=\min\{1,\max\{\psi,(\psi/\lambda)^{1/3}\}\}$ and $\sigma(X)=\kappa\min\{x,\sqrt\lambda\,x^2\}\,[(X-j)_+-bX]$ with $j=\lfloor\lambda\rfloor+1$ and $b=\Pr_\lambda(X\ge j)$.
\item If $\lambda<1$: let
\[
G=\min\big\{\vartheta,\ \max\{1,\ln\tfrac1\lambda\},\ \max\{1,\ln\tfrac\psi\lambda\}\big\},\qquad\omega=\min\{1,\sqrt{\psi\lambda G}\},
\]
and let $x=\frac12(\psi/\lambda)^{1/3}$ if $\psi\le\lambda$, and $x=1-\frac\omega{2\psi}$ if $\psi>\lambda$. The score is
\[
\sigma(X)=\kappa G\min\big\{1,\,4^{\lambda-1}(\psi/\lambda)^{2/3}\big\}\,[(X-1)_+-bX]\qquad\text{with}\quad b=1-e^{-\lambda}+\frac{\eta\omega}G .
\]
\end{itemize}
For $\vartheta=1$ we have $G=1$, and these are the definitions \eqref{eq:xpsi} and \eqref{eq:score}. For small $\psi$, the weight of the score is proportional to $(\psi/\lambda)^{2/3}$ if $\lambda<1$, up to constants, and to $\sqrt\lambda\,(\psi/\lambda)^{2/3}$ if $\lambda\ge1$. The factor $\sqrt\lambda$ makes up for the smaller curvature of the mean score: a kink at $j$ gives the curvature $\Pr_\lambda(X=j-1)$, which is of order $1/\sqrt\lambda$.

\begin{lemma}[One atom, general form]\label{lem:atomgen}
There are universal constants $\kappa,\eta,c_0\in(0,\frac12]$ and $K_1\ge1$ such that the following holds for all $\vartheta\ge1$ and all $\lambda>0$. The function $\psi\mapsto x(\lambda,\psi)$ is continuous and non-decreasing, with limits $0$ at $0$ and $1$ at $\infty$. For all $\psi>0$ and $\mu\ge0$, with $x=x(\lambda,\psi)$, $\sigma=\sigma_{\lambda,\psi}$ and $y=(1-\mu/\lambda)_+$,
\begin{equation}\label{eq:atomgen}
\ln\E_\lambda e^{\sigma(X)}+\vartheta\ln\E_\mu e^{-\sigma(X)/\vartheta}\ \le\ -c_0\big[\,T_{\lambda,\vartheta}(x)+K_1\psi\lambda\,(y-x)\,\big].
\end{equation}
\end{lemma}

\paragraph{Monotonicity.} Only the case where $\lambda<1$ and $\psi>\lambda$ needs an argument. In this case we have $1-x=\frac12\min\{\frac1\psi,\sqrt{\lambda G/\psi}\}$, and $G/\psi$ is non-increasing in $\psi$, because $u\mapsto\max\{1,\ln u\}/u$ is non-increasing on $[1,\infty)$. As $\max\{1,\ln u\}\le u$ for $u\ge1$, we have $\lambda G\le\psi$, and so
\begin{equation}\label{eq:ompsi}
\omega\le\psi\qquad\text{and}\qquad x\ge\tfrac12\qquad(\psi>\lambda,\ \lambda<1).
\end{equation}
At $\psi=\lambda$ both formulas give $x=\frac12$.

\paragraph{Two facts.} Write $\sigma=tf$ with $f(X)=(X-j)_+-bX$; in both cases $b\in[0,1]$. Let $\Psi(\mu)$ denote the left side of \eqref{eq:atomgen}.

(i) For every $\mu\ge0$ and $|\theta|\le1$,
\begin{equation}\label{eq:mart}
\ln\E_\mu e^{\theta(f-\E_\mu f)}\ \le\ \mu\big(e^{|\theta|}-1-|\theta|\big)\ \le\ \mu\theta^2 .
\end{equation}
To see this, note that the increments $f(X+1)-f(X)=\mathbf 1\{X\ge j\}-b$ lie in $[-1,1]$. Let $Z$ be the sum of $m$ independent Bernoulli variables $Z_l$ with parameter $\mu/m$. The martingale differences of $\E[f(Z)\mid Z_1,\dots,Z_l]$ are $a_l(Z_l-\mu/m)$ with coefficients $a_l\in[-1,1]$ that depend on $Z_1,\dots,Z_{l-1}$ only, and $\E e^{u(Z_l-\mu/m)}\le\exp\big(\frac\mu m(e^u-1-u)\big)\le\exp\big(\frac\mu m(e^{|\theta|}-1-|\theta|)\big)$ for $|u|\le|\theta|$. Multiply these bounds and let $m\to\infty$.

(ii) Let $f_0(X)=(X-j)_+-b_0X$ with $b_0=\Pr_\lambda(X\ge j)$, and $D(\mu)=\E_\mu f_0-\E_\lambda f_0$. Since $\frac d{d\mu}\E_\mu g=\E_\mu[g(X+1)-g(X)]$, we have $D'(\mu)=\Pr_\mu(X\ge j)-b_0$ and $D''(\mu)=\Pr_\mu(X=j-1)$. So $D$ is convex with $D(\lambda)=D'(\lambda)=0$. If $\lambda\ge1$, then with $\kappa_0=\frac1{25}$
\begin{equation}\label{eq:D}
D(\mu)\ \ge\ \kappa_0\sqrt\lambda\;W\Big(\frac{|\mu-\lambda|}{\sqrt\lambda}\Big),\qquad W(v)=\min\{v^2,v\}\qquad(\lambda\ge1,\ \mu\ge0).
\end{equation}
To see this, let $m=j-1=\lfloor\lambda\rfloor$ and $w=\frac\mu m-1$. By $m!\le e\sqrt m\,(m/e)^m$ we have $D''(\mu)\ge\frac1{e\sqrt m}e^{-m(w-\ln(1+w))}$. Let $|\mu-\lambda|\le\frac12\sqrt\lambda$. If $w<0$, then $|w|\le\frac1{2\sqrt m}$ and $m(w-\ln(1+w))\le mw^2\le\frac14$. If $w\ge0$, then $mw\le1+\frac12\sqrt{m+1}$ and $m(w-\ln(1+w))\le\frac{mw^2}{2+w}\le0.8$. So $D''\ge0.16/\sqrt\lambda$ in this range, and hence $D(\mu)\ge0.08(\mu-\lambda)^2/\sqrt\lambda$. Outside of it, convexity gives $D(\mu)\ge0.08\big(|\mu-\lambda|-\frac14\sqrt\lambda\big)\ge0.04\,|\mu-\lambda|$.

If $\lambda<1$, then $j=1$, $b_0=1-e^{-\lambda}$, and with $v=\mu-\lambda$ we have
\begin{equation}\label{eq:Dsmall}
D(\mu)=e^{-\lambda}\big(e^{-v}-1+v\big)\ \ge\ 0.135\,W(|v|),\qquad\text{and}\quad D(\mu)\ge0.18\,v^2\ \text{ if }\mu\le\lambda,
\end{equation}
because $e^{-\lambda}\ge e^{-1}$, $e^{-v}-1+v\ge\frac12v^2$ for $v\le0$, and $e^{-v}-1+v\ge e^{-1}W(v)$ for $v\ge0$.

\paragraph{Constants.} Let $\eta=\frac1{400}$, $\kappa=\eta/300=\frac1{120000}$, $z=\kappa\eta/5$, $K_1=22$ and $c_0=z/K_1$. We have to show that
\begin{equation}\label{eq:goal}
\Psi(\mu)\ \le\ -z\Big[\frac{T_{\lambda,\vartheta}(x)}{K_1}+\psi\lambda\,(y-x)\Big].
\end{equation}

\paragraph{Case 1: $\lambda\ge1$.} Let $v_x=\sqrt\lambda\,x$, $W_x=W(v_x)$ and $v=|\mu-\lambda|/\sqrt\lambda$. Then $t=\kappa\min\{x,\sqrt\lambda x^2\}=\kappa W_x/\sqrt\lambda\le\kappa$. By \eqref{eq:mart}, $\Psi(\mu)\le-tD(\mu)+(\lambda+\mu)t^2$. If $\mu>2\lambda$, then $v\ge\sqrt\lambda\ge1$ and $\mu\le2\sqrt\lambda\,v\le2D(\mu)/\kappa_0$ by \eqref{eq:D}, so that $\mu t^2\le\frac12tD(\mu)$ because $t\le\kappa\le\kappa_0/4$. Hence for all $\mu\ge0$
\[
\Psi(\mu)\ \le\ -\tfrac12tD(\mu)+3\lambda t^2\ \le\ -\tfrac12\kappa\kappa_0W_xW(v)+3\kappa^2W_x^2 .
\]
If $x=1$, then $\psi\ge1$. The left side of \eqref{eq:goal} is then independent of $\psi$, and the right side is non-decreasing in $\psi$ because $y\le1$. So in this case we may assume that $\psi=1$. Now $\psi=\min\{x,\lambda x^3\}$ in all cases, and therefore $\psi\lambda x=\min\{\lambda x^2,\lambda^2x^4\}=W_x^2$.

Next, $T_{\lambda,\vartheta}(x)\le4W_x^2$. This is clear if $v_x\ge\frac12$, because $T_{\lambda,\vartheta}(x)\le v_x^2$. If $v_x<\frac12$, then $x<\frac12$ and $T_{\lambda,\vartheta}(x)\le\lambda^2\cdot2x^4\ln(2e)\le3.4W_x^2$. As $K_1\ge16$, the right side of \eqref{eq:goal} is at least $zW_x^2(\frac34-\frac yx)$.

If $y\le\frac x2$, then \eqref{eq:goal} follows from $3\kappa^2\le\frac z4$. If $y>\frac x2$, then $\mu<\lambda$ and $v=\sqrt\lambda\,y>\frac12v_x$, so that $W(v)=v\min\{v,1\}\ge\frac12v\min\{v_x,1\}=\frac{y}{2x}W_x$. Now \eqref{eq:goal} follows from $3\kappa^2\le\frac34z$ and $z\le\frac14\kappa\kappa_0$.

\paragraph{Case 2: $\lambda<1$; preparations.} Here $f=f_0-\beta X$ with $\beta=\eta\omega/G\le\eta$, so $\E_\lambda f-\E_\mu f=-D(\mu)+\beta v$ with $v=\mu-\lambda$. We have $t\le\kappa G$ and $G\le\vartheta$. Moreover $f(0)=0$, $f(1)=-b$, $|f(X)|\le X-1$ for $X\ge2$, and $f\ge-b\ge-1$. We use $e^u\le1+u+\frac12u^2e^{\max\{u,0\}}$.

Since $t\le\kappa\max\{1,\ln\frac1\lambda\}$, we have $\lambda e^t\le e^\kappa$, and
\begin{align*}
\ln\E_\lambda e^\sigma\ \le\ \E_\lambda[e^\sigma-1]\ &\le\ t\,\E_\lambda f+\frac{t^2b^2\lambda}2+\frac{t^2}2\sum_{l\ge2}\frac{\lambda^l}{l!}(l-1)^2e^{t(l-1)}\\
&\le\ t\,\E_\lambda f+\tfrac12t^2b^2\lambda+0.9\,t^2\lambda^2e^t ,
\end{align*}
because $\sum_{l\ge2}(l-1)^2/l!=e-1$. As $-\sigma/\vartheta\le t/\vartheta\le\kappa$ and $\E_\mu(X-1)^2\mathbf 1\{X\ge2\}\le\E_\mu X(X-1)=\mu^2$, in the same way $\vartheta\ln\E_\mu e^{-\sigma/\vartheta}\le-t\,\E_\mu f+0.51\frac{t^2}\vartheta(b^2\mu+\mu^2)$. By \eqref{eq:mart} it is also at most $-t\,\E_\mu f+\frac{t^2}\vartheta\mu$. Together,
\begin{equation}\label{eq:second}
\Psi(\mu)\ \le\ -tD(\mu)+t\beta v+\tfrac12t^2b^2\lambda+0.9\,t^2\lambda^2e^t+\frac{t^2}\vartheta\min\{0.51(b^2\mu+\mu^2),\,\mu\}.
\end{equation}
In the last term we use $\mu$ if $\mu>\lambda+1$; then $v>1$ and $\mu\le2v\le14.9D(\mu)$ by \eqref{eq:Dsmall}. For $\mu\le\lambda+1$ we use the other bound; then $\mu\le2$, $|v|\le1$ and $\mu^2\le2\lambda^2+2v^2\le2\lambda^2+14.9D(\mu)$.

\paragraph{Case 2a: $\psi\le\lambda$.} Here $G=1$, $\psi=8\lambda x^3$ with $x\le\frac12$, $\omega=\sqrt{\psi\lambda}$, $\beta=\eta\lambda(2x)^{3/2}\le\eta\lambda$ and $b\le1.01\lambda$. As $(\psi/\lambda)^{2/3}=4x^2$, we have $t=4^\lambda\kappa x^2$, so that $\kappa x^2\le t\le4\kappa x^2\le\kappa$. The second-order terms in \eqref{eq:second} are at most $3.6\,t^2\lambda^2+14.9\,t^2D(\mu)$, and since $t\le\frac1{60}$,
\[
\Psi(\mu)\ \le\ -\tfrac34tD(\mu)+t\beta v+3.6\,t^2\lambda^2 .
\]
Since $T_{\lambda,\vartheta}(x)\le3.4\lambda^2x^4$ and $\psi\lambda=8\lambda^2x^3$, the right side of \eqref{eq:goal} is at least $z\lambda^2x^3(7.8x-8y)$. Recall that $z=\frac15\kappa\eta=60\kappa^2$.

If $\mu\ge\lambda$, then $y=0$. By \eqref{eq:Dsmall}, $\beta v-\frac34D(\mu)\le0$ for $v\ge1$, because $\beta\le\eta\le0.1$. For $v<1$ it is at most $\beta v-0.1v^2\le2.5\beta^2$. So $\Psi(\mu)\le4\kappa x^2\cdot2.5\cdot8\eta^2\lambda^2x^3+3.6\cdot16\kappa^2x^4\lambda^2\le(40\kappa\eta^2+57.6\kappa^2)\lambda^2x^4\le7.8z\lambda^2x^4$.

If $\mu<\lambda$, then $v=-\lambda y<0$, and \eqref{eq:Dsmall} gives $\Psi(\mu)\le\lambda^2x^2(-0.135\kappa y^2+57.6\kappa^2x^2)$. For $y\le\frac x2$ the right side of \eqref{eq:goal} is at least $3.8z\lambda^2x^4\ge57.6\kappa^2\lambda^2x^4$. For $y>\frac x2$ we have $57.6\kappa^2x^4\le7.8zx^4$ and $8zx^3y\le16zx^2y^2\le0.135\kappa x^2y^2$. So \eqref{eq:goal} holds in all cases.

\paragraph{Case 2b: $\psi>\lambda$.} Now $x\ge\frac12$ by \eqref{eq:ompsi}, and $\frac14\kappa G\le t\le\kappa G$ because $4^{\lambda-1}\ge\frac14$. We first show that
\begin{equation}\label{eq:Glam}
G^2\lambda e^t\ \le\ 1.2\,\omega,\qquad T_{\lambda,\vartheta}(x)\ \le\ 5.4\,\lambda\omega .
\end{equation}
\emph{First claim.} If $\omega=1$, the left side is at most $\lambda^{1-\kappa}\ln^2\frac1\lambda<1$ for $\lambda<e^{-1}$, and at most $e^\kappa$ otherwise. If $\omega<1$, then $\omega=\lambda\sqrt{G\psi/\lambda}$. For $G=1$ the claim is clear, because $\psi>\lambda$ and $e^t\le1.2$. For $G>1$ we have $\psi/\lambda\ge e^G$, and the claim follows from $G^{3/2}e^{\kappa G}\le1.2\,e^{G/2}$. \emph{Second claim.} It is clear if $\omega=1$, because $T_{\lambda,\vartheta}(x)\le\lambda$. If $\omega<1$, then $\omega^2=\psi\lambda G$, so $\lambda^2/(1-x)=2\psi\lambda^2/\omega=2\lambda\omega/G$, and
\[
\ln\frac e{1-x}=\ln\Big(2e\sqrt{\frac\psi{\lambda G}}\Big)\le1.7+\tfrac12\ln\frac\psi\lambda\le1.7+\ln\frac1\lambda ,
\]
where the last step uses $\psi\lambda\le\omega^2<1$. So $\min\{\vartheta,\ln\frac e{1-x}\}\le2.7\,G$, which proves the claim.

Since $\psi\lambda(1-x)=\frac12\lambda\omega$ and $K_1=22$, the right side of \eqref{eq:goal} is at least
\begin{equation}\label{eq:rhs}
z\big[\psi\lambda(1-y)-\tfrac34\lambda\omega\big].
\end{equation}
Now consider the second-order terms in \eqref{eq:second}. We have $t^2\le\kappa^2G^2$, $t^2/\vartheta\le\kappa^2G$ and $b^2\le2\lambda^2+2\eta^2\omega^2/G^2$. By \eqref{eq:Glam}, the terms $\frac12t^2b^2\lambda+0.9t^2\lambda^2e^t$ are at most $2.4\kappa^2\lambda\omega$. If $\mu>\lambda+1$, the last term is at most $14.9\kappa^2GD(\mu)\le60\kappa\,tD(\mu)$. If $\mu\le\lambda+1$, it is at most
\[
0.51\,\kappa^2G\Big(6\lambda^2+14.9D(\mu)+\frac{2\eta^2\omega^2\mu}{G^2}\Big)\ \le\ 3.7\kappa^2\lambda\omega+60\kappa\,tD(\mu)+1.1\kappa^2\eta^2\omega(\lambda+v_+).
\]
As $60\kappa\le\frac14$, we obtain
\[
\Psi(\mu)\ \le\ -\tfrac34tD(\mu)+t\beta v+6.2\,\kappa^2\lambda\omega+1.1\,\kappa^2\eta^2\omega v_+ .
\]
If $\mu\le\lambda$, then $v=-\lambda y$ and $t\beta=t\eta\omega/G\ge\frac14\kappa\eta\omega$. So $\Psi(\mu)\le\lambda\omega(-\frac14\kappa\eta y+6.2\kappa^2)$. By $\psi\ge\omega$, \eqref{eq:rhs} is at least $z\lambda\omega(\frac14-y)$. As $z\le\frac14\kappa\eta$ and $6.2\kappa^2\le\frac z4$, \eqref{eq:goal} holds.

If $\mu>\lambda$, then $y=0$, and by $\omega\le\psi$ \eqref{eq:rhs} is at least $\frac14z\psi\lambda$. The terms linear in $v$ are at most $1.01\kappa\eta\omega v$, and $\frac34tD(\mu)\ge0.025\kappa G\,W(v)$. For $v\ge1$ the sum of the two is not positive, because $\eta\le\frac1{400}$. For $v<1$ it is at most $(1.01\kappa\eta\omega)^2/(0.1\kappa G)\le10.3\kappa\eta^2\omega^2/G\le10.3\kappa\eta^2\psi\lambda$. So $\Psi(\mu)\le(10.3\kappa\eta^2+6.2\kappa^2)\psi\lambda\le\frac14z\psi\lambda$ by the choice of the constants. \jmlrQED

\section{Upper bounds for distances below one half}\label{app:upper}

We prove the upper bounds in Theorem~\ref{thm:small} and in Theorem~\ref{thm:two} together. Let $0<\eps<\frac12$ and $0<\alpha,\beta\le\frac13$. As $\nstar(q,\eps,\alpha,\beta)\le\nstar(q,\eps,\beta,\beta)$ for $\alpha>\beta$, and the claimed bound for $\alpha>\beta$ is the same as for $\alpha=\beta$, we may assume that $\alpha\le\beta$. So $L=\ln\frac1\alpha$, $L_1=\ln\frac1\beta$ and $\vartheta=L/L_1\ge1$. The case $\alpha=\beta=\delta$ is Theorem~\ref{thm:small}: then $\vartheta=1$, $V_\vartheta=V$ and $N_\vartheta=N$. We use the notation of Appendix~\ref{app:atom}.

\paragraph{Properties of $V_\vartheta$.} As $h_\vartheta(cx)\le c^4h_\vartheta(x)$ for $c\in(0,1)$, scaling a maximizer shows that $V_\vartheta(q,m/c^2)\ge c\,V_\vartheta(q,m)$. So $V_\vartheta(q,\cdot)$ is continuous, and it is clearly non-increasing with $0\le V_\vartheta<r$. The proof of Lemma~\ref{lem:det} with the budget $B=KL$ gives, for every $K>0$,
\begin{equation}\label{eq:detth}
\sum_{i\ge2}T_{nq_i,\vartheta}(x_i)\le KL\quad\Longrightarrow\quad\sum_{i\ge2}q_ix_i\le\sqrt{rKL/n}+V_\vartheta\big(q,n/\sqrt{KL}\big).
\end{equation}

\begin{proposition}[The test for two error probabilities]\label{prop:testerth}
Let $K=4/c_0$ and let $\sqrt{rKL/n}+V_\vartheta(q,n/\sqrt{KL})<\eps'<r$. Take the scores $\sigma_i=\sigma_{\lambda_i,\psi}$ of Appendix~\ref{app:atom} with $\lambda_i=nq_i$, where $\psi$ is chosen such that $\sum_{i\ge2}q_ix(\lambda_i,\psi)=\eps'$. The test that rejects if $S=\sum_{i\ge2}\sigma_i(X_i)\ge\ln\E_qe^S+2L$ satisfies $\Pr_q(\text{reject})\le e^{-2L}$, and $\Pr_p(\text{accept})\le e^{-2L_1}$ for every $p$ with $\sum_{i\ge2}(q_i-p_i)_+\ge\eps'$.
\end{proposition}
\begin{proof}
By Lemma~\ref{lem:atomgen}, such a $\psi$ exists. As in the proof of Proposition~\ref{prop:tester}, Lemma~\ref{lem:atomgen} and \eqref{eq:detth} give $A+\vartheta\ln\E_pe^{-S/\vartheta}\le-4L$ with $A=\ln\E_qe^S$. By Markov's inequality, $\Pr_q(S\ge A+2L)\le e^{-2L}$ and
\[
\Pr_p(S<A+2L)\le\E_pe^{(A+2L-S)/\vartheta}=\exp\Big(\frac{A+2L+\vartheta\ln\E_pe^{-S/\vartheta}}\vartheta\Big)\le e^{-2L/\vartheta}=e^{-2L_1}.
\]
\end{proof}
The assumption $\eps'<r$ is harmless. If $\eps'>r$, there is no $p$ with $\sum_{i\ge2}(q_i-p_i)_+\ge\eps'$. If $\eps'=r$, we can replace $\eps'$ by a slightly smaller number.

\paragraph{Choice of $n$.} Let $n_0=N_\vartheta$. By monotonicity and continuity, $V_\vartheta(q,n_0/\sqrt L)+\sqrt{Ls/n_0}\le\eps$. Let $n=Cn_0$ with a large universal constant $C$, and let $\zeta=n_0s/L$, so that $\sqrt{Ls/n_0}=s/\sqrt\zeta=\sqrt\zeta\,L/n_0$. We distinguish two cases, depending on $\zeta_0=2^{-8}$.

\paragraph{Case 1: $\zeta<\zeta_0$.} Here $r\le2s=2\sqrt\zeta\sqrt{Ls/n_0}\le\frac\eps8$. We take $n'=\lceil n\rceil$ samples and reject if at least $\frac12\eps n'$ of them are outside atom $1$. If $\TV(p,q)>\eps$, then $q_1-p_1>\eps-r>0$, so $1-p_1>\eps$. By the Chernoff bound, $p$ is accepted with probability at most $e^{-\eps n'/8}\le e^{-2L_1}$, because $n\ge CL/(\eps\vartheta)=CL_1/\eps$. Under $q$, the probability of rejection is at most
\[
\Big(\frac{2er}\eps\Big)^{\eps n'/2}\ \le\ \exp\Big(-\frac{\eps n'}{14}\ln\Big(e+\frac\eps r\Big)\Big)\ \le\ e^{-2L},
\]
because $\ln\frac u{2e}\ge\frac17\ln(e+u)$ for $u\ge8$, and $n\ge CL/(\eps\ln(e+\eps/r))$.

\paragraph{Case 2: $\zeta\ge\zeta_0$.} Then $n_0\ge\zeta_0L/s\ge2\zeta_0L$, so $n\ge6L$ for $C$ large. We take $\Poi(n)$ samples, so that the counts are independent and $X_i\sim\Poi(np_i)$.

\emph{Test 1} controls the largest atom. Let $Y=\sum_{i\ge2}X_i\sim\Poi(n(1-p_1))$ and $\Delta=32(\sqrt{rL/n}+L/n)$. Reject if $Y>nr+\frac12n\Delta$. We use the Chernoff bounds $\Pr_\mu(X\ge\mu+u)\le\exp(-\frac{u^2}{2(\mu+u/3)})$ and $\Pr_\mu(X\le\mu-u)\le\exp(-\frac{u^2}{2\mu})$ with $u=\frac12n\Delta=16(\sqrt{nrL}+L)$, where $\mu=nr$ under $q$, and $\mu\ge nr+2u$ under a distribution $p$ with $q_1-p_1>\Delta$. As $u^2\ge4L(nr+2u)$, the test has error at most $e^{-2L}$ in both cases.

\emph{Test 2} is the test of Proposition~\ref{prop:testerth} with $\eps'=\eps-\Delta$. If $\TV(p,q)>\eps$ and $q_1-p_1\le\Delta$, then $\sum_{i\ge2}(q_i-p_i)_+=\TV(p,q)-(q_1-p_1)_+>\eps'$. So every alternative is rejected by one of the two tests, except with probability $e^{-2L_1}$, provided that $\eps'>\sqrt{rKL/n}+V_\vartheta(q,n/\sqrt{KL})$. For $C\ge K$ we have $V_\vartheta(q,n/\sqrt{KL})\le V_\vartheta(q,n_0/\sqrt L)\le\eps-\sqrt{Ls/n_0}$. So it suffices that $\Delta+\sqrt{rKL/n}<\sqrt{Ls/n_0}$. By $r\le2s$ and $L/n_0\le\zeta_0^{-1/2}\sqrt{Ls/n_0}$,
\begin{equation}\label{eq:cond}
\Delta+\sqrt{\frac{rKL}n}\ \le\ \Big(\frac{(32+\sqrt K)\sqrt2}{\sqrt C}+\frac{32}{C\sqrt{\zeta_0}}\Big)\sqrt{\frac{Ls}{n_0}}\ <\ \sqrt{\frac{Ls}{n_0}}
\end{equation}
for $C$ large.

\emph{Fixed sample size.} With $\lceil2n\rceil$ samples we can use the first $\Poi(n)$ of them, unless this number exceeds $2n$, which has probability at most $e^{-n/3}\le e^{-2L}$. So the error under $q$ is at most $3e^{-2L}=3\alpha^2\le\alpha$, and the error under an alternative is at most $e^{-2L}+2e^{-2L_1}\le3\beta^2\le\beta$.

\paragraph{Conclusion.} In Case 1, $n\ge CL_1/\eps\ge1$, and in Case 2, $n\ge6L\ge1$. So at most $\lceil2n\rceil\le3n=3CN_\vartheta$ samples suffice. \jmlrQED

\section{Lower bounds for distances below one half}\label{app:lower}

We prove the lower bounds in Theorems~\ref{thm:small} and~\ref{thm:two} together, and then Corollary~\ref{cor:amp}. Let $0<\alpha,\beta\le\frac13$, $L_0=\ln\frac1\alpha$, $L_1=\ln\frac1\beta$, $L=\max\{L_0,L_1\}$ and $\vartheta=\max\{1,L_0/L_1\}$. A test has error probabilities $\alpha$ and $\beta$ if it rejects with probability at most $\alpha$ under $q$ and accepts with probability at most $\beta$ under every $p$ with $\TV(p,q)>\eps$. In Theorem~\ref{thm:small}, $\alpha=\beta=\delta$, $L_0=L_1=L$ and $\vartheta=1$.

\subsection{Template and easy bounds}

For $u,v\in(0,1)$ let $d(u\|v)=u\ln\frac uv+(1-u)\ln\frac{1-u}{1-v}$. This is non-decreasing in $u$ and non-increasing in $v$ as long as $v\le u$. We use that
\begin{equation}\label{eq:num}
d\big(\tfrac12\big\|\,e^{-l}+2e^{-10l}\big)\ \ge\ \frac l{20}\qquad\text{for all }l\ge\ln3 .
\end{equation}
Indeed, $d(\frac12\|v)=\frac12\ln\frac1{4v(1-v)}$. At $l=\ln3$ the two sides are $0.0588\dots$ and $0.0549\dots$, and the derivative of the left side in $l$ is at least $0.24$ for $l\ge\ln3$.

\begin{lemma}[Template, general form]\label{lem:templgen}
Let $0<\eps<1$ and $n'\ge70L$. Let $\Pi$ be the law of a random measure $p$ on $[k]$, such that with probability at least $1-e^{-10L}$
\begin{equation}\label{eq:good}
|p|=\sum_ip_i\ge1\qquad\text{and}\qquad\sum_i(q_i-p_i)_+>\eps .
\end{equation}
If a law $W$ satisfies $\mathrm{KL}(W\|P_q)<L_0/20$ and $\mathrm{KL}(W\|P_\Pi)<L_1/20$, then $\nstar(q,\eps,\alpha,\beta)>n'/2$.
\end{lemma}
\begin{proof}
Suppose that there is a test with $n\le n'/2$ samples and error probabilities $\alpha,\beta$. Given the counts, we put the $M=\sum_iX_i$ samples in random order and run the test on the first $n$ of them. If $M<n$, we accept. If the $X_i\sim\Poi(n'p_i)$ are independent, then, given $M$, the samples are i.i.d.\ from $p/|p|$. So $P_q(\text{reject})\le\alpha$. If $p$ satisfies \eqref{eq:good}, then $(q_i-p_i/|p|)_+\ge(q_i-p_i)_+$, hence $\TV(p/|p|,q)>\eps$, and $M$ is a Poisson variable with mean at least $n'$. In this case we accept with probability at most $\beta+\Pr(\Poi(n')<n'/2)\le\beta+e^{-0.15n'}$. Altogether $P_\Pi(\text{accept})\le\beta+2e^{-10L}\le\beta+2\beta^{10}$. Under $W$ we reject or accept with probability at least $\frac12$. In the first case, the data-processing inequality and \eqref{eq:num} give $\mathrm{KL}(W\|P_q)\ge d(\frac12\|\alpha)\ge L_0/20$, and in the second case $\mathrm{KL}(W\|P_\Pi)\ge d(\frac12\|\beta+2\beta^{10})\ge L_1/20$. Both contradict the assumption.
\end{proof}

For a single alternative $p$ with $\TV(p,q)>\eps$ and i.i.d.\ samples, the same argument with $W=p^n$, or with $W=q^n$, gives
\begin{equation}\label{eq:simple}
\nstar(q,\eps,\alpha,\beta)\ \ge\ \frac1{20}\max\Big\{\frac{L_0}{\mathrm{KL}(p\|q)},\ \frac{L_1}{\mathrm{KL}(q\|p)}\Big\}.
\end{equation}

\begin{lemma}[Easy bounds]\label{lem:easy}
Let $0<\eps<\frac12$, and suppose that at least one of $\alpha\le\beta$, $\eps\le\frac14$ and $q_k\le\frac13$ holds. Then
\[
\nstar(q,\eps,\alpha,\beta)\ \ge\ c\,\max\Big\{\frac{L_1}\eps,\ \frac{L_0}{\eps\ln(e+\eps/r)},\ \frac{Ls}{\eps^2}\Big\}.
\]
For $\alpha=\beta$, the right side is $c\max\{L/\eps,Ls/\eps^2\}$.
\end{lemma}
\begin{proof}
Let $\eps''>\eps$ be close to $\eps$. We use two alternatives at distance $\eps''$.

\emph{Mixture with the lightest atom.} Let $p=(1-\eta)q+\eta\,\delta_k$, where $\delta_k$ is the point mass at $k$ and $\eta(1-q_k)=\eps''$. This is possible because $q_k\le\frac12$ and $\eps<\frac12$. As $p\ge(1-\eta)q$, $\mathrm{KL}(q\|p)\le\ln\frac1{1-\eta}$. If $\eps\le\frac14$ or $q_k\le\frac13$, then $\eta\le2\eps''$ and $\eta$ is at most $\frac34$, up to an error that vanishes as $\eps''\to\eps$. So $\mathrm{KL}(q\|p)\le5\eps''$.

\emph{Raising a set.} There is a set $B$ of atoms whose mass $w=q(B)$ satisfies $\frac s2\le w\le\frac12$: if $q_1\ge\frac12$, take $B=\{2,\dots,k\}$; if $\frac14\le q_1<\frac12$, take $B=\{1\}$; otherwise add atoms until the mass is at least $\frac14$. Let $p$ be $q$ multiplied by $1+\eps''/w$ on $B$ and by $1-\eps''/(1-w)>0$ on the complement. We write $\eps$ for $\eps''$, and $u=\eps/w\ge2\eps$. Then
\begin{align*}
\mathrm{KL}(p\|q)\ &=\ (w+\eps)\ln(1+u)+(1-w-\eps)\ln\Big(1-\frac\eps{1-w}\Big)\\
&\le\ \eps\Big[\Big(1+\frac1u\Big)\ln(1+u)-1\Big]+\frac{\eps^2}{1-w}\\
&\le\ \eps\ln(1+u)+2\eps^2\ \le\ 2.5\,\eps\ln(1+u),
\end{align*}
where we used $\ln(1+u)\le u$ and $\ln(1+u)\ge\ln(1+2\eps)\ge1.38\eps$. If $\eps\le\frac14$ and $\eps''$ is close enough to $\eps$, then $\eps/(1-w)\le0.6$, and $\ln(1+u)\ge u-\frac{u^2}2$ and $-\ln(1-v)\le v+v^2$ for $0\le v\le0.6$ give
\[
\mathrm{KL}(q\|p)=-w\ln(1+u)-(1-w)\ln\Big(1-\frac\eps{1-w}\Big)\ \le\ \frac{\eps^2}{2w}+\frac{\eps^2}{1-w}\ \le\ \frac{3\eps^2}{2w}\ \le\ \frac{3\eps^2}s .
\]

\emph{The case $\alpha\le\beta$.} Here $L=L_0$. The second alternative and \eqref{eq:simple} give $\nstar\ge cL_0s/\eps^2$ and $\nstar\ge cL_0/(\eps\ln(1+2\eps/s))\ge c'L_0/(\eps\ln(e+\eps/r))$. It remains to prove that $\nstar\ge cL_1/\eps$. If $\eps\le\frac14$ or $q_k\le\frac13$, this follows from the first alternative. Otherwise $r\ge q_k>\frac13$, so that $s>\frac13$ and $\ln(1+2\eps/s)<\ln4$, and the second alternative gives $\nstar\ge cL_0/\eps\ge cL_1/\eps$.

\emph{The case $\alpha>\beta$.} Here $L=L_1>L_0$, so the second term in the maximum is smaller than the first one. Moreover, $\eps\le\frac14$ or $q_k\le\frac13$. The first bound on $\mathrm{KL}(q\|p)$ and \eqref{eq:simple} give $\nstar\ge cL_1/\eps$. If $\eps\le\frac14$, the second one gives $\nstar\ge cL_1s/\eps^2$. If $\eps>\frac14$, then $s<2\eps$, and the first one suffices.
\end{proof}

\subsection{Costs}

The following lemma contains Lemma~\ref{lem:prices}; there, $2x$ is written in place of $x$ in (b).

\begin{lemma}[Costs, general form]\label{lem:pricesgen}
Let $\lambda,\lambda_0>0$ and $\lambda'\ge0$, let $Q=\Poi(\lambda)$ and $Q_0=\Poi(\lambda_0)$, and let $P$ be the law of a Poisson variable with random mean $\lambda\xi$, where $\xi\ge0$ and $\E\xi=1$. Let $\mathrm D(Q\|P)=\ln\sum_XQ(X)^2/P(X)$, so that $\mathrm{KL}(Q\|P)\le\mathrm D(Q\|P)$.
\begin{enumerate}[label=(\alph*),leftmargin=*,itemsep=1pt,topsep=2pt]
\item $\mathrm{KL}(\Poi(\lambda')\|\Poi(\lambda))\le(\lambda'-\lambda)^2/\lambda$.
\item Random sign: if $\xi=1\pm x$ with probability $\frac12$ each, $x\le\frac12$ and $\lambda x^2\le1$, then $\mathrm D(Q\|P)\le2\lambda^2x^4$ and $\mathrm{KL}(P\|Q)\le\lambda^2x^4$.
\item Random deletion: if $\xi=\frac1a$ with probability $a\in(0,1]$ and $\xi=0$ otherwise, and $\lambda\le\frac a8$, then $\mathrm D(Q\|P)\le\frac{3\lambda^2}a$ and $\mathrm{KL}(P\|Q)\le\frac{\lambda^2}{2a}\ln\frac ea$.
\item $\mathrm{KL}(P\|Q_0)=\mathrm{KL}(P\|Q)+\mathrm{KL}(Q\|Q_0)$ and $\mathrm{KL}(Q_0\|P)\le2\,\mathrm{KL}(Q_0\|Q)+\mathrm D(Q\|P)$.
\end{enumerate}
\end{lemma}
\begin{proof}
(a) The left side is $\lambda'\ln\frac{\lambda'}\lambda-\lambda'+\lambda\le\lambda'(\frac{\lambda'}\lambda-1)-\lambda'+\lambda$.

(b) Let $\varrho=P/Q=\frac12[(1+x)^Xe^{-\lambda x}+(1-x)^Xe^{\lambda x}]$. As $\E_Q\varrho=1$ and $\E_Q\varrho^2=\cosh(\lambda x^2)$, Jensen's inequality gives $\mathrm{KL}(P\|Q)=\E_P\ln\varrho\le\ln\E_Q\varrho^2\le\frac12\lambda^2x^4$. For the other bound we use $\frac1\varrho=1+(1-\varrho)+\frac{(1-\varrho)^2}\varrho$. With $\theta=(1-x^2)^{-1/2}$ we have $\varrho\ge(1-x^2)^{X/2}=\theta^{-X}$ by the inequality between the arithmetic and the geometric mean. So
\[
\E_Q\frac1\varrho\ \le\ 1+\E_Q\big[\theta^X(1-\varrho)^2\big]\ =\ 1+e^{\lambda(\theta-1)}\,\E_{\lambda\theta}(1-\varrho)^2 .
\]
Let $g=\lambda x(\theta-1)$ and $w=\lambda\theta x^2$. A direct computation gives $\E_{\lambda\theta}\varrho=\cosh g$ and $\E_{\lambda\theta}\varrho^2=\frac12(e^w\cosh2g+e^{-w})$, so that
\[
\E_{\lambda\theta}(1-\varrho)^2=(\cosh w-1)+e^w\sinh^2g-2(\cosh g-1).
\]
As $x\le\frac12$ and $\lambda x^2\le1$, we have $\theta-1\le0.62x^2$, $\lambda(\theta-1)\le0.62$, $g\le0.31\lambda x^2\le0.31$ and $w\le1.16\lambda x^2$. Hence $\cosh w-1\le0.57w^2\le0.77\lambda^2x^4$ and $e^w\sinh^2g-2(\cosh g-1)\le2.3g^2\le0.23\lambda^2x^4$, and $\E_Q\frac1\varrho\le1+e^{0.62}\lambda^2x^4\le1+2\lambda^2x^4$.

(c) Let $u=\lambda/a\le\frac18$. Then $P(0)=1-a(1-e^{-u})$ and $P(l)=ae^{-u}u^l/l!$ for $l\ge1$, so
\begin{align*}
\sum_X\frac{Q(X)^2}{P(X)}\ &=\ e^{-2\lambda}\Big[\frac1{1-a(1-e^{-u})}+\frac{e^u}a\big(e^{a\lambda}-1\big)\Big]\\
&\le\ e^{-2\lambda}\big[1+\lambda+1.15\lambda^2+\lambda(1+1.7u)\big]\ \le\ 1+\frac{3\lambda^2}a ,
\end{align*}
because $a(1-e^{-u})\le\lambda\le\frac18$ and $a\lambda\le u$. For the second bound, let $v=1-e^{-u}$, so that $P(0)=1-av$. For $l\ge1$ we have $\ln\frac{P(l)}{Q(l)}=(l-1)\ln\frac1a-(1-a)u\le(l-1)\ln\frac1a$, and $\ln\frac{P(0)}{Q(0)}=au+\ln(1-av)\le a(u-v)$. As $\E_u(X-1)_+=u-v\le\frac12u^2$, we get $\mathrm{KL}(P\|Q)\le a(u-v)(1+\ln\frac1a)\le\frac12au^2\ln\frac ea$.

(d) $\ln(Q/Q_0)$ is an affine function of $X$, and $X$ has the same mean under $P$ and $Q$. This gives the identity. The inequality follows from $\mathrm{KL}(Q_0\|P)=\mathrm{KL}(Q_0\|Q)+\E_{Q_0}\ln\frac QP$ and $\E_{Q_0}g\le\mathrm{KL}(Q_0\|Q)+\ln\E_Qe^g$ with $g=\ln\frac QP$.
\end{proof}

\subsection{The construction}

We assume that at least one of $\alpha\le\beta$, $\eps\le\frac14$ and $q_k\le\frac13$ holds, as in Theorem~\ref{thm:two}; for $k\ge3$ the last condition is always true. Let $n$ be such that $V_\vartheta(q,n/\sqrt L)+\sqrt{Ls/n}>\eps$. We show that $\nstar(q,\eps,\alpha,\beta)\ge cn$; together with Lemma~\ref{lem:easy} this proves the lower bounds in both theorems. Let $\Delta_0=\sqrt{Ls/n}$ and $\Delta=150\Delta_0$. There is one more constant $C_3$, which is chosen last. By Lemma~\ref{lem:easy} we may assume that $n\ge C_3Ls/\eps^2$ and $n\ge C_3L/(\eps\ln(e+\eps/r))$. Then $\Delta_0\le\eps/\sqrt{C_3}$, so $r>V_\vartheta(q,n/\sqrt L)\ge\frac\eps2$, hence $s\ge\frac\eps2$, and $\ln(e+\eps/r)\le1.6$ gives
\begin{equation}\label{eq:nsL}
\frac{ns}L\ \ge\ \frac{C_3}{3.2},\qquad\frac Ln=\Delta_0\sqrt{\frac L{ns}}\ \le\ \sqrt{\frac{3.2}{C_3}}\;\Delta_0,\qquad\frac\Delta s=150\sqrt{\frac L{ns}}\ \le\ 150\sqrt{\frac{3.2}{C_3}} .
\end{equation}

\paragraph{Which atoms are hidden.} Let $\lambda_i=nq_i$, and let $x$ attain $V_\vartheta(q,n/\sqrt L)$, so that $\sum_{i\ge2}\lambda_i^2h_\vartheta(x_i)\le L$. Let $F$ be the set of all $i\ge2$ with $\lambda_ix_i^2\le\lambda_i^2h_\vartheta(x_i)$, and split the rest of $\{2,\dots,k\}$ into $H$, where $x_i\le\frac18$, and $R$, where $x_i>\frac18$. By the Cauchy--Schwarz inequality, $\sum_Fq_ix_i\le\sqrt{rL/n}\le\sqrt2\,\Delta_0$, so that
\begin{equation}\label{eq:F}
\sum_{H\cup R}q_ix_i\ \ge\ V_\vartheta(q,n/\sqrt L)-\sqrt2\,\Delta_0\ >\ \eps-2.5\Delta_0 .
\end{equation}
For $i\in H\cup R$ let $a_i=1-x_i$. As $h_\vartheta(x)\ge h(x)=x^4/(1-x)$, the definition of $F$ gives
\begin{equation}\label{eq:hidden}
\lambda_ix_i^2<a_i\ (i\in H\cup R),\quad\ \lambda_i<64a_i\ (i\in R),\quad\ \sum_R\frac{\lambda_i^2}{a_i}\le8^4\sum_R\lambda_i^2h(x_i)\le8^4L .
\end{equation}

\paragraph{The prior.} We choose a set $A\subseteq[k]\setminus R$ and a number $\nu\ge0$, and let the $p_i$ be independent with
\[
p_i=\begin{cases}
(1-\Delta/q(A))\,q_i&\text{if }i\in A,\\
(1+\nu)(1\pm4x_i)\,q_i&\text{if }i\in H\setminus A,\\
(1+\nu)\,\tfrac2{a_i}B_i\,q_i&\text{if }i\in R,\\
(1+\nu)\,q_i&\text{otherwise,}
\end{cases}
\]
where the signs are fair and $B_i$ is a Bernoulli variable with parameter $a_i/2$.
\begin{enumerate}[label=(\Roman*),leftmargin=*,itemsep=1pt,topsep=2pt]
\item If $q_1\ge\frac1{24}$, let $A=\{1\}$.
\item If $q_1<\frac1{24}$ and $q(R)\le\frac34$, put $x_i=0$ on $F\cup\{1\}$ and take the atoms of $[k]\setminus R$ in the order of increasing $x_i$ until their mass is at least $\frac1{12}$. They form the set $A$. Then $\frac1{12}\le q(A)<\frac18$, and $[k]\setminus(R\cup A)$ has mass more than $\frac18>q(A)$.
\item If $q_1<\frac1{24}$ and $q(R)>\frac34$, let $A=\emptyset$ and $\nu=\Delta$.
\end{enumerate}
In (I) and (II) let $\nu=\frac32\Delta/(1-q(A))$. As $q(A)\ge\frac s{12}$ and $1-q(A)\ge s$, both $\Delta/q(A)$ and $\nu$ are at most $12\Delta/s$, and by \eqref{eq:nsL} this is at most $\frac18$ for $C_3$ large.

\paragraph{Expected mass and deficit.} Let $D=\sum_i(q_i-p_i)_+$. Then $\E|p|=1-\Delta+\nu(1-q(A))=1+\frac12\Delta$ in (I) and (II), and $\E|p|=1+\Delta$ in (III). The expected deficit of an atom is at least $\frac12(4x_i-\nu)q_i=(2x_i-\frac\nu2)q_i$ on $H\setminus A$, and it is $(1-\frac{a_i}2)q_i=\frac{1+x_i}2q_i$ on $R$.

In (I) and (II), $\sum_{H\setminus A}2x_iq_i\ge\sum_Hx_iq_i$. This is clear if $A\cap H=\emptyset$. Otherwise all atoms of $[k]\setminus(R\cup A)$ belong to $H$, their $x_i$ are at least as large as those in $A$, and their mass is larger than $q(A)$. (Here we use that the signs are twice as large as in Section~\ref{sec:intro}.) As $\frac\nu2(1-q(A))=\frac34\Delta$, \eqref{eq:F} gives
\[
\E D\ \ge\ \Delta+\sum_{H\setminus A}2x_iq_i-\tfrac34\Delta+\sum_Rx_iq_i\ \ge\ \sum_{H\cup R}q_ix_i+\tfrac14\Delta\ >\ \eps+35\Delta_0 .
\]
In (III), let $U=\sum_Rq_ia_i$. If $U\ge\frac18$, then $\E D\ge\sum_{H\cup R}q_ix_i-\frac\Delta2+\frac U2\ge\eps+\frac1{16}-78\Delta_0$. If $U<\frac18$, then $\E D\ge\sum_Rq_ix_i=q(R)-U>\frac58>\eps+\frac18$. As $\Delta_0\le\eps/\sqrt{C_3}$, also here $\E D>\eps+35\Delta_0$ for $C_3$ large.

\paragraph{Fluctuations.} We show that, except with probability $4e^{-12L}\le e^{-10L}$,
\begin{equation}\label{eq:fluct}
|p|\ \ge\ \E|p|-32\Delta_0-\frac{700L}n,\qquad D\ \ge\ \E D-32\Delta_0-\frac{700L}n .
\end{equation}
By \eqref{eq:nsL}, $700L/n\le\Delta_0$ for $C_3$ large, and then \eqref{eq:good} holds outside this event. To prove \eqref{eq:fluct}, we consider $H$ and $R$ separately.

On $H\setminus A$ the two values of $p_i$ differ by at most $9x_iq_i$, and those of $(q_i-p_i)_+$ do not differ by more. By \eqref{eq:hidden}, $q_ix_i^2\le\frac1n$, so $\sum_H(9x_iq_i)^2\le81r/n$. By Hoeffding's inequality, each of the two sums over $H\setminus A$ falls below its mean by more than $\sqrt{486\,rL/n}\le32\Delta_0$ with probability at most $e^{-12L}$.

On $R$ we have $p_i\ge0$ and $\E p_i^2=(1+\nu)^2\frac2{a_i}q_i^2\le3q_i^2/a_i$, and $\sum_Rq_i^2/a_i\le8^4L/n^2$ by \eqref{eq:hidden}. A sum of independent non-negative variables satisfies $\Pr(\sum_ip_i\le\E\sum_ip_i-u)\le\exp(-u^2/(2\sum_i\E p_i^2))$, and $u=700L/n$ gives a probability of at most $e^{-12L}$. The deficit on $R$ is $\sum_Rq_i(1-B_i)$. The variables $q_iB_i$ are at most $q_i\le64/n$, with variances that add up to at most $\frac12\sum_Rq_i^2a_i\le\frac12\cdot8^4L/n^2$. By Bernstein's inequality, $\sum_Rq_iB_i$ exceeds its mean by more than $700L/n$ with probability at most $e^{-12L}$.

\paragraph{The costs.} Let $n'=\rho n$ with a small constant $\rho\le\frac1{2000}$. Let $Q_i=\Poi(n'q_i)$ and $\bar Q_i=\Poi(n'\,\E p_i)$, and let $P_i$ be the law of the count $X_i$ under the prior. By Lemma~\ref{lem:pricesgen}(a),
\begin{equation}\label{eq:tiltprice}
\begin{aligned}
\sum_i\mathrm{KL}(\bar Q_i\|Q_i)\ &\le\ n'\sum_i\frac{(\E p_i-q_i)^2}{q_i}\ =\ n'\Big(\frac{\Delta^2}{q(A)}+\nu^2(1-q(A))\Big)\\
&\le\ \frac{15n'\Delta^2}s\ =\ 15\cdot150^2\rho L ,
\end{aligned}
\end{equation}
where the first term is absent in (III). Since $\E p_i\ge\frac12q_i$, the sum of all $\mathrm{KL}(Q_i\|\bar Q_i)$ is at most twice this bound. For $i\in H\setminus A$ the count has mean $\lambda=(1+\nu)\rho\lambda_i$ under $\bar Q_i$, and $\lambda(4x_i)^2\le18\rho\le1$ by \eqref{eq:hidden}. For $i\in R$ we have $\lambda\le72\rho a_i\le\frac{a_i}{16}$. So we can apply Lemma~\ref{lem:pricesgen}(b) with $4x_i$ in place of $x$ and (c) with $a=\frac{a_i}2$. As $x_i^4\le h(x_i)$, and $1/a_i\le8^4h(x_i)$ on $R$, we get for a universal constant $C$ and all $i\in(H\setminus A)\cup R$
\begin{equation}\label{eq:hideprice}
\mathrm D(\bar Q_i\|P_i)\ \le\ C\rho^2\lambda_i^2h(x_i),\qquad
\mathrm{KL}(P_i\|\bar Q_i)\ \le\ C\rho^2\lambda_i^2h(x_i)\ln\frac e{1-x_i} .
\end{equation}
For the other $i$ we have $P_i=\bar Q_i$.

\emph{The case $\alpha\le\beta$.} We define the intermediate law $W=\bigotimes_iW_i$ as follows: $W_i=P_i$ if $i\in(H\setminus A)\cup R$ and $\ln\frac e{1-x_i}\le\vartheta$, and $W_i=\bar Q_i$ otherwise. (If $\vartheta=1$, then $W=\bigotimes_i\bar Q_i$, as in Section~\ref{sec:lower}.) By Lemma~\ref{lem:pricesgen}(d), \eqref{eq:tiltprice}, \eqref{eq:hideprice} and the definition of $h_\vartheta$,
\begin{align*}
\mathrm{KL}(W\|P_q)&=\sum_i\mathrm{KL}(\bar Q_i\|Q_i)+\sum_{i:W_i=P_i}\mathrm{KL}(P_i\|\bar Q_i)\\
&\le\ C\rho L+C\rho^2\sum_{i\ge2}\lambda_i^2h_\vartheta(x_i)\ \le\ C'\rho L,\\
\mathrm{KL}(W\|P_\Pi)&=\sum_{i:W_i\ne P_i}\mathrm{KL}(\bar Q_i\|P_i)\ \le\ C\rho^2\sum_{\ln\frac e{1-x_i}>\vartheta}\lambda_i^2h(x_i)\\
&\le\ \frac{C\rho^2}\vartheta\sum_{i\ge2}\lambda_i^2h_\vartheta(x_i)\ \le\ \frac{C\rho^2L}\vartheta .
\end{align*}
As $L=L_0$ and $L/\vartheta=L_1$, these bounds are smaller than $L_0/20$ and $L_1/20$ for a small universal $\rho$.

\emph{The case $\alpha>\beta$.} Here $\vartheta=1$ and $L=L_1$. We take $W=P_q$, so that $\mathrm{KL}(W\|P_q)=0$. By Lemma~\ref{lem:pricesgen}(d), $\mathrm{KL}(P_q\|P_\Pi)\le\sum_i[2\,\mathrm{KL}(Q_i\|\bar Q_i)+\mathrm D(\bar Q_i\|P_i)]\le C'\rho L_1$, which is smaller than $L_1/20$ for a small universal $\rho$.

In both cases $n'=\rho n\ge\rho\frac{C_3}{3.2}\frac Ls\ge70L$ for $C_3$ large, and Lemma~\ref{lem:templgen} gives $\nstar(q,\eps,\alpha,\beta)>\frac12\rho n$. \jmlrQED

\subsection{Coins}

Theorem~\ref{thm:two} leaves out the case where $\alpha>\beta$, $\eps>\frac14$ and $q_k>\frac13$. Then $k=2$. Here the smaller one of the two error probabilities need not determine $\nstar$ up to constants. For example, if $q=(\frac12,\frac12)$ and $\eps$ is close enough to $\frac12$, depending on $\alpha$ and $\beta$, then it suffices to reject if all samples are equal, which takes about $\ln\frac1\alpha$ samples.

\begin{proposition}[Coins]\label{prop:coin}
Let $k=2$, $q_2\ge\frac14$, $\frac14<\eps<\frac12$ and $0<\alpha,\beta\le\frac13$. Then $0<q_1-\eps<\frac12$ and
\[
\nstar(q,\eps,\alpha,\beta)\ \asymp\ \ln\frac1\alpha+\frac{\ln(1/\beta)}{\ln(1/(q_1-\eps))} .
\]
\end{proposition}
\begin{proof}
Let $\tau_1=q_1-\eps$. As $\frac12\le q_1\le\frac34$, we have $0<\tau_1<\frac12$.

\emph{Lower bound.} Let $p_1<\tau_1$ be close to $\tau_1$ and $p_2=1-p_1$. Then $\TV(p,q)>\eps$. We have $\mathrm{KL}(p\|q)\le\ln\frac1{q_2}\le\ln4$. As $p_2>\frac12\ge q_2$, we also have $\mathrm{KL}(q\|p)\le q_1\ln\frac{q_1}{p_1}\le\ln\frac1{\tau_1}$ if $p_1$ is close enough to $\tau_1$. Now use \eqref{eq:simple}.

\emph{Upper bound.} Let $N_i$ be the number of samples that are equal to $i$. If $\tau_1>2^{-16}$, reject if $|N_1/n-q_1|\ge\frac\eps2$. By Hoeffding's inequality, both errors are at most $2e^{-n\eps^2/2}\le2e^{-n/32}$, so $\nstar\le CL$, which is at most a constant times the right side. If $\tau_1\le2^{-16}$, accept if $N_1\ge\frac n2q_1$ and $N_2\ge\frac n2q_2$. By the Chernoff bound, $q$ is rejected with probability at most $2e^{-n/32}$. If $\TV(p,q)>\eps$, then $p_1<q_1-\eps$ or $p_2<q_2-\eps$. So $p_i<\tau_1$ for some $i$, and if $p$ is accepted, then $N_i\ge\frac n8$. This has probability at most $2^n\tau_1^{n/8}\le\tau_1^{n/16}$. Hence $\lceil\max\{64\ln\frac1\alpha,16\ln\frac1\beta/\ln\frac1{\tau_1}\}\rceil$ samples suffice.
\end{proof}

\subsection{The price of confidence}

Let $I_L(\eps')=\inf\{n>0:V(q,n/\sqrt L)+\sqrt{Ls/n}\le\eps'\}$ for real $L\ge1$ and $0<\eps'<\frac12$. This is non-decreasing in $L$. If $n$ is feasible for $L$ and $\omega\ge1$, then $\omega n$ is feasible for $\omega L$, because $\omega n/\sqrt{\omega L}\ge n/\sqrt L$. If $n$ is feasible for $L$, then $n/\sqrt L$ is feasible for $1$, because $\sqrt{Ls/n}\ge\sqrt{s\sqrt L/n}$. Hence
\begin{equation}\label{eq:third}
\sqrt L\,I_1(\eps')\le I_L(\eps')\le L\,I_1(\eps'),\qquad\nstar(q,\eps',\tfrac13)\ \asymp\ \frac1{\eps'}+I_1(\eps')\qquad(0<\eps'<\tfrac12),
\end{equation}
where the second statement is Theorem~\ref{thm:small}.

\begin{proof}[Proof of Corollary~\ref{cor:amp}]
The two-sided bound \eqref{eq:twosided} follows from \eqref{eq:third} and $\sqrt L/\eps\le L/\eps$. Now we prove \eqref{eq:amp}.

\emph{Upper bound.} Let $0<z<\eps$. If $n\ge\sqrt L\,I_1(\eps-z)$ and $n\ge Ls/z^2$, then $V(q,n/\sqrt L)\le\eps-z$ and $\sqrt{Ls/n}\le z$, so $n\ge I_L(\eps)$. Hence $I_L(\eps)\le\max\{\sqrt L\,I_1(\eps-z),Ls/z^2\}$, and by \eqref{eq:third} $N$ is at most a constant times the right side of \eqref{eq:amp}.

\emph{Lower bound.} Let $n=I_L(\eps)$, so that $V(q,n/\sqrt L)+\sqrt{Ls/n}\le\eps$, and let $z=\frac12\sqrt{Ls/n}\le\frac\eps2$ and $m=n/\sqrt L$. Then $\sqrt{s/(4m)}\le z$ because $L\ge1$, and $V(q,4m)\le V(q,m)\le\eps-2z$. So $I_1(\eps-z)\le4m$ and $\sqrt L\,I_1(\eps-z)\le4n$. Moreover $Ls/z^2=4n$ and $\sqrt L/(\eps-z)\le2L/\eps$. By \eqref{eq:third}, the right side of \eqref{eq:amp} is at most a constant times $L/\eps+n=N$.
\end{proof}

\paragraph{Remark: the curve at $\delta=\frac13$ determines $s$.} We claim that $s\asymp\min\{\frac12,\eps_0\}$, where $\eps_0$ is the infimum of all $\eps'<\frac12$ with $\nstar(q,\eps',\frac13)\le C/\eps'$, for a suitable universal $C$, and $\eps_0=\infty$ if there is none. If $2r\le\eps'<\frac12$, then $V\le r\le\eps'/2$ and $s\le r\le\eps'/2$ give $I_1(\eps')\le4s/\eps'^2\le2/\eps'$, so $\eps'$ belongs to this set for a suitable $C$. Hence $\min\{\frac12,\eps_0\}\le2r\le4s$. Conversely, $\nstar(q,\eps',\frac13)\ge cs/\eps'^2$ by Lemma~\ref{lem:easy}, so every $\eps'$ in the set satisfies $s\le(C/c)\eps'$. So for $\eps<\frac12$ the function $\eps'\mapsto\nstar(q,\eps',\frac13)$ determines the right side of \eqref{eq:amp} up to a constant factor.

\section{Distances at least one half: proof of Theorem~\ref{thm:large}}\label{app:large}

In this appendix $\frac12\le\eps<1-q_k$, so that $q_k<\tau\le\frac12$. For $n>0$ let
\begin{equation}\label{eq:G}
G(n)=\min\Big\{\sum_{i=1}^kT_{nq_i}(x_i):\ x\in[0,1]^k,\ \sum_{i=1}^kq_i(1-x_i)\le\tau\Big\}.
\end{equation}
Each $T_\lambda$ is continuous on $[0,1]$, and $\omega T_\lambda\le T_{\omega\lambda}\le\omega^2T_\lambda$ for $\omega\ge1$. So $G$ is positive and continuous, $G(\omega n)\ge\omega G(n)$ for $\omega\ge1$, and $G(n_2)=L$. Since $x=(1,\dots,1)$ is allowed, $G(n)\le n$ and $n_2\ge L$. The minimum in \eqref{eq:n1} exists because $n\mapsto n\,b(e^{-L/n})$ is non-decreasing, right-continuous and unbounded. By the definition of $b$,
\begin{equation}\label{eq:quant}
q(\{i:q_i<b(\gamma)\})\ \le\ \gamma\ <\ q(\{i:q_i\le b(\gamma)\})\qquad(0\le\gamma<1).
\end{equation}

\subsection{Fewer than \texorpdfstring{$L$}{L} samples}

\begin{lemma}[Few samples]\label{lem:few}
Let $\frac12\le\eps<1-q_k$.
\begin{enumerate}[label=(\alph*),leftmargin=*,itemsep=1pt,topsep=2pt]
\item If $n_1\le L$ and $\tau\le3^{-20}$, then $\nstar\le\lceil\max\{10\,n_1,\ 40L/\ln(1/\tau)\}\rceil$.
\item $\nstar\ge\frac14\min\{n_1,L\}$.
\item $\nstar\ge L/(40\ln(1/\tau))$.
\item If $n_1\le L$, then $n_2\le C_4L$ for a universal $C_4$.
\end{enumerate}
\end{lemma}

\paragraph{(a) The scan test.} The test and its analysis are those of \citet{ProofRush26worst}, with the quantile $b(e^{-L/n_1})$ in place of a multiple of $\tau/n$. Let $\gamma=e^{-L/n_1}\le e^{-1}$ and $b=b(\gamma)$, so that $n_1b\ge\tau$. Call an atom \emph{heavy} if $q_i\ge b$, and a sample heavy if its atom is. By \eqref{eq:quant} the heavy atoms have total mass at least $1-\gamma$. Let $n$ be the claimed number of samples. The test rejects if some set $D$ of atoms with $q(D)\le\tau$ contains at least $0.9n$ of the samples.

\emph{Under an alternative $p$} take $D=\{i:p_i>q_i\}$. Then $q(D)+p(D^c)=\sum_i\min\{p_i,q_i\}<\tau$. So $q(D)\le\tau$, and the test accepts only if more than $0.1n$ samples fall outside $D$. This has probability at most $2^n\tau^{n/10}\le\tau^{n/20}\le e^{-2L}$, because $\tau\le2^{-20}$ and $n\ge40L/\ln(1/\tau)$.

\emph{Under $q$} the number of heavy samples is binomial with success probability at least $1-\gamma$. Let $u=\ln\frac1\gamma=\frac L{n_1}\ge1$. The relative entropy of the Bernoulli distributions with parameters $\frac{1-\gamma}2$ and $1-\gamma$ is
\[
\frac{1+\gamma}2\big(u+\ln(1+\gamma)\big)-\ln2\ \ge\ \frac u5 .
\]
Indeed, at $u=1$ the left side is $0.205$, and its derivative in $u$ is $\frac12-\frac\gamma2(u+\ln(1+\gamma))\ge\frac14$ for $u\ge1$. By the Chernoff bound, there are fewer than $\frac{1-\gamma}2n$ heavy samples with probability at most $e^{-un/5}\le e^{-2L}$, because $n\ge10n_1$. Otherwise there are at least $0.31n$ heavy samples. If in addition the test rejects, then at least $0.21n$ of them lie in $D$. Since $D$ contains at most $\tau/b\le n_1\le0.1n$ heavy atoms, at least $0.1n$ of these samples repeat an earlier one of them. So there are sets of times $S'\subseteq S\subseteq[n]$ with $|S'|\ge0.1n$ such that the atoms observed at the times in $S$ have total mass at most $\tau$, and the atom observed at any time in $S'$ was observed before at a time in $S$. For fixed $S'$ and $S$ this has probability at most $\tau^{|S'|}$, by conditioning successively on the past at the times in $S'$. There are $3^n$ pairs $S'\subseteq S$, so this case has probability at most $3^n\tau^{n/10}\le\tau^{n/20}\le e^{-2L}$, because $\tau\le3^{-20}$. The error under $q$ is at most $2e^{-2L}=2\delta^2\le\delta$.

\paragraph{(b) A random empirical alternative.} As $\nstar\ge1$, it suffices to show that $\nstar>n$ for every integer $n$ with $1\le n<\frac14\min\{n_1,L\}$. Let $\gamma=e^{-L/(4n)}$ and $B=\{i:q_i\le b(\gamma)\}$. Then $q(B)>\gamma$ by \eqref{eq:quant}, and $4n\,b(\gamma)<\tau$ by the definition of $n_1$, because $1\le4n<n_1$. Let $Z=(Z_1,\dots,Z_n)\sim q^n$, and let $E$ be the event that $q(\{Z_1,\dots,Z_n\})<\tau$. It contains the event that $Z\in B^n$, so $\Pr(E)\ge\gamma^n=e^{-L/4}$. Let $p$ be the empirical distribution of $Z$, where $Z$ is conditioned on $E$. Its overlap with $q$ is at most $q(\{Z_1,\dots,Z_n\})<\tau$, so $p$ is always an alternative. A sample of size $n$ from $p$ is $(Z_{J_1},\dots,Z_{J_n})$ with independent uniform indices $J_l\in[n]$. With probability $n!/n^n\ge e^{-n}$ the indices are distinct, and then the sample has the law of $Z$ given $E$, because $E$ is invariant under permutations. So the mixture $P_\Pi$ of the laws $p^n$ satisfies $P_\Pi(z)\ge e^{-n}\Pr(Z=z\mid E)$, while $q^n(z)\ge\Pr(Z=z,E)$. The error sum of any test with $n$ samples is at least
\begin{align*}
\sum_z\min\{P_\Pi(z),q^n(z)\}\ &\ge\ \sum_z\Pr(Z=z,E)\min\Big\{\frac{e^{-n}}{\Pr(E)},1\Big\}\\
&=\ \min\{e^{-n},\Pr(E)\}\ \ge\ e^{-L/4}\ >\ 2e^{-L},
\end{align*}
where the last step uses $e^{3L/4}\ge3^{3/4}>2$.

\paragraph{(c) Moving mass to the lightest atom.} For $\eta\le1$ slightly larger than $\eps/(1-q_k)$ let $p=(1-\eta)q+\eta\,\delta_k$, where $\delta_k$ is the point mass at $k$. Then $\TV(p,q)=\eta(1-q_k)>\eps$. If $q_k\ge\frac\tau2$, then $p_i\le q_i$ for $i\ne k$ and $p_k\le1$ give $\mathrm{KL}(p\|q)\le\ln\frac1{q_k}\le\ln\frac2\tau$. If $q_k<\frac\tau2$, then $1-\eta$ is close to $(\tau-q_k)/(1-q_k)>\frac\tau2$, and $p\ge(1-\eta)q$ gives $\mathrm{KL}(q\|p)\le\ln\frac1{1-\eta}\le\ln\frac2\tau$. As $\ln\frac2\tau\le2\ln\frac1\tau$, \eqref{eq:simple} with $L_0=L_1=L$ gives $\nstar\ge L/(40\ln\frac1\tau)$.

\paragraph{(d) Comparison of $n_2$ and $L$.} Since $b(\cdot)$ is non-decreasing, $b(e^{-1})\ge b(e^{-L/n_1})\ge\tau/n_1\ge\tau/L$. So by \eqref{eq:quant} the set $A=\{i:q_i\ge\tau/L\}$ has $q(A)\ge1-e^{-1}>0.63$. Let $n=C_4L$, let $\sum_iq_i(1-x_i)\le\tau$, and put $\lambda_i=nq_i$, so that $\lambda_i\ge C_4\tau$ on $A$. We show that $\sum_iT_{\lambda_i}(x_i)\ge L$ for a large universal $C_4$; then $n_2\le C_4L$.

If $\tau\le\frac18$, then by Markov's inequality $1-x_i<4\tau$ on a part $A'$ of $A$ with $q(A')\ge0.38$. There $x_i>\frac12$ and $T_{\lambda_i}(x_i)\ge\min\{\frac{\lambda_i}4,\frac{\lambda_i^2}{64\tau}\}=\frac{\lambda_i}4$ if $C_4\ge16$, so $\sum_iT_{\lambda_i}(x_i)\ge0.09\,C_4L$. If $\tau>\frac18$ and $C_4\ge8$, then $\lambda_i\ge1$ on $A$. As $T_\lambda(x)\ge\lambda x^4$ for $\lambda\ge1$, H\"older's inequality gives $\sum_iT_{\lambda_i}(x_i)\ge n\big(\sum_Aq_ix_i\big)^4\ge(0.63-0.5)^4C_4L$. \jmlrQED

\subsection{At least \texorpdfstring{$L$}{L} samples}

\begin{lemma}[Many samples]\label{lem:many}
There are universal constants $c,C,C_3>0$ such that (a) $\nstar\le Cn_2$, and (b) if $n_2\ge C_3L$, then $\nstar\ge cn_2$.
\end{lemma}

\begin{proof}[Proof of (a)]
We use the scores of Section~\ref{sec:upper} for all $k$ atoms. Let $K=4/c_0\ge8$ and $n=Kn_2$, so that $G(n)\ge KL$ and $n\ge6L$. Let $\lambda_i=nq_i$, choose $\psi$ such that $\sum_{i\le k}q_ix(\lambda_i,\psi)=\eps$, and let $S=\sum_{i\le k}\sigma_i(X_i)$ with the scores \eqref{eq:score}. For an alternative $p$ let $y_i=(1-p_i/q_i)_+$. Then $\sum_iq_iy_i=\TV(p,q)>\eps=\sum_iq_ix_i$, so the terms with $\psi$ in Lemma~\ref{lem:atom} add up to a negative number, and
\[
\ln\E_qe^S+\ln\E_pe^{-S}\ \le\ -c_0\sum_{i\le k}T_{\lambda_i}(x_i)\ \le\ -c_0G(n)\ \le\ -4L ,
\]
because $\sum_iq_i(1-x_i)=\tau$. As in Proposition~\ref{prop:tester}, the test that rejects if $S\ge\ln\E_qe^S+2L$ has errors at most $e^{-2L}$ in the Poissonized model. With $\lceil2n\rceil$ samples we can use the first $\Poi(n)$ of them, unless this number exceeds $2n$, which has probability at most $e^{-n/3}\le e^{-2L}$. So all errors are at most $2e^{-2L}\le\delta$.
\end{proof}

\begin{proof}[Proof of (b)]
Let $n\in[\frac12n_2,n_2)$ and $\lambda_i=nq_i$, so that $L/n\le2/C_3$. We fix a universal constant $C_5$, then a small $\rho$, and finally a large $C_3$. As $G(n)<L$, there is $x\in[0,1]^k$ with $\sum_iq_i(1-x_i)\le\tau$ and $\sum_iT_{\lambda_i}(x_i)\le L$. Let $a_i=1-x_i$.

\emph{Three kinds of atoms.} Let $D$ be the set of all $i$ with $T_{\lambda_i}(x_i)=\lambda_ix_i^2$, and split the rest into $H$, where $x_i\le\frac18$, and $R$, where $x_i>\frac18$. As in \eqref{eq:hidden}, $\lambda_ix_i^2<a_i$ for $i\in H\cup R$, $\lambda_i<64a_i$ for $i\in R$, and $\sum_R\lambda_i^2/a_i\le8^4L$. Let
\[
U=\sum_Rq_ia_i,\qquad S=\Big\{i\in R:\ q_i>\frac U{100L}\Big\},\qquad R'=R\setminus S .
\]
The atoms in $S$ are too heavy to be hidden, because the overlap would fluctuate too much. But it is cheap to remove them: by the Cauchy--Schwarz inequality,
\begin{equation}\label{eq:S}
\sum_S\lambda_i\ \le\ \Big(\sum_S\frac{\lambda_i^2}{a_i}\Big)^{1/2}\Big(\sum_Sa_i\Big)^{1/2}\ \le\ \big(8^4L\big)^{1/2}\big(100L\big)^{1/2}=640\,L ,
\end{equation}
since $\sum_Sa_i\le\frac{100L}U\sum_Sq_ia_i\le100L$.

\emph{The prior.} The $p_i$ are independent, with $p_i=(1-x_i)q_i$ on $D$ and $p_i=0$ on $S$. If $nq(H)\le6400L$, let $p_i=0$ on $H$. Otherwise let $p_i=(1-\nu_H)(1\pm2x_i)q_i$ on $H$, with fair signs and $\nu_H=40\sqrt{L/(nq(H))}\le\frac12$. On $R'$ let $p_i=(1+\nu)\frac2{a_i}B_iq_i$, where $B_i$ is a Bernoulli variable with parameter $a_i/2$, and
\[
\nu=\frac{2C_5}{q(R')}\sqrt{\frac Ln} .
\]

\emph{Mass.} Let $\Delta$ be the expected mass that is removed from $D\cup S\cup H$. By the Cauchy--Schwarz inequality, $\sum_Dq_ix_i\le(\sum_Dq_ix_i^2)^{1/2}\le\sqrt{L/n}$. By \eqref{eq:S}, $q(S)\le640L/n$. And $H$ loses at most $6400L/n$ or $\nu_Hq(H)\le40\sqrt{L/n}$. As $L/n\le\sqrt{L/n}$, we have $\Delta\le C_5\sqrt{L/n}$ for a universal constant $C_5\ge12$. Moreover $q(D)\le\sum_Dq_ia_i+\sqrt{L/n}$ and $q(H)\le\frac87\sum_Hq_ia_i$, so that $q(D)+q(H)\le\frac87\tau+\sqrt{L/n}\le\frac47+\sqrt{2/C_3}$, and $q(R')\ge\frac14$ for $C_3$ large. In particular $\nu\le\frac18$ for $C_3$ large, and $\E|p|=1-\Delta+\nu\,q(R')\ge1+C_5\sqrt{L/n}$. By \eqref{eq:hidden} and Hoeffding's inequality, the sum of the $p_i$ over $H$ is at least its mean minus $\sqrt{96L/n}$, except with probability $e^{-12L}$: the two values of $p_i$ differ by at most $4x_iq_i$, and $\sum_H(4x_iq_i)^2\le16/n$. As in Appendix~\ref{app:lower}, the sum over $R'$ is at least its mean minus $700L/n$, except with probability $e^{-12L}$. For $C_3$ large, $\sqrt{96L/n}+700L/n\le12\sqrt{L/n}$, and therefore $|p|\ge1$, except with probability $2e^{-12L}$.

\emph{Overlap.} We show that $\sum_i\min\{p_i,q_i\}<\tau$, except with probability $2e^{-12L}$. This is equivalent to $\sum_i(q_i-p_i)_+>\eps$. On $D$ the overlap is $\sum_Dq_ia_i$, and on $S$ it is $0$. On $H$ it is $0$, or it is a sum of independent variables with means at most
\[
\tfrac12\big[(1-\nu_H)(1-2x_i)+1\big]q_i=\big[a_i-\tfrac12\nu_H(1-2x_i)\big]q_i\le\big(a_i-\tfrac38\nu_H\big)q_i .
\]
Their two values differ by at most $4x_iq_i$, and $\sum_H(4x_iq_i)^2\le16q(H)/n$. By Hoeffding's inequality, the overlap on $H$ is at most $\sum_Hq_ia_i$, except with probability $\exp(-\frac n{8q(H)}(\frac38\nu_Hq(H))^2)\le e^{-28L}$. On $R'$ the overlap is at most $Z=\sum_{R'}q_iB_i$. The summands are at most $m=\frac U{100L}$, and $\E Z\le\frac U2$. As $2^u-1\le u$ for $u\in[0,1]$, we have $\Pr(Z\ge U)\le2^{-U/m}\,\E2^{Z/m}\le2^{-U/m}e^{U/(2m)}=e^{-100(\ln2-\frac12)L}\le e^{-12L}$. So outside these events the overlap is less than $\sum_iq_ia_i\le\tau$. Altogether, \eqref{eq:good} holds except with probability $4e^{-12L}\le e^{-10L}$.

\emph{Costs.} Let $n'=\rho n$, and let $Q_i=\Poi(n'q_i)$, $\bar Q_i=\Poi(n'\,\E p_i)$ and $P_i$ be as in Appendix~\ref{app:lower}. For the atoms that are not hidden, $P_i=\bar Q_i$. We use $W=\bigotimes_i\bar Q_i$. By Lemma~\ref{lem:pricesgen}(a),
\[
\mathrm{KL}(W\|P_q)\ \le\ \rho\Big[\sum_D\lambda_ix_i^2+\sum_S\lambda_i+6400L+n\,\nu^2q(R')\Big]\ \le\ C\rho L .
\]
Here $6400L$ bounds the cost of $H$, which is $nq(H)\le6400L$ or $nq(H)\nu_H^2=1600L$, and $n\nu^2q(R')=4C_5^2L/q(R')$. By Lemma~\ref{lem:pricesgen}(b) and (c), applied as in Appendix~\ref{app:lower}, $\mathrm{KL}(W\|P_\Pi)\le C\rho^2\sum_{H\cup R}\lambda_i^2h(x_i)\le C\rho^2L$. For a small universal $\rho$ both are less than $\frac L{20}$. As $n'\ge\frac12\rho C_3L\ge70L$ for $C_3$ large, Lemma~\ref{lem:templgen} with $L_0=L_1=L$ gives $\nstar\ge\frac12\rho n\ge\frac14\rho n_2$.
\end{proof}

\subsection{Conclusion}

\begin{proof}[Proof of Theorem~\ref{thm:large}]
We first show that
\begin{equation}\label{eq:M}
M=n_2\min\Big\{1,\ \frac1{\ln(1/\tau)}+\frac{n_1}L\Big\}
\end{equation}
has the order of the right sides in \eqref{eq:cases}. If $n_1>L$, then $M=n_2$. If $n_1\le L$, let $u=1/\ln(1/\tau)+n_1/L$. Then $u\le1/\ln2+1<3$ and $L\le n_2\le C_4L$ by Lemma~\ref{lem:few}(d), so $\frac13uL\le M\le C_4uL$. It remains to prove \eqref{eq:cases}.

Let $n_1>L$. Then $\nstar\le Cn_2$ by Lemma~\ref{lem:many}(a). If $n_2\ge C_3L$, then $\nstar\ge cn_2$ by Lemma~\ref{lem:many}(b). Otherwise $\nstar\ge\frac L4\ge n_2/(4C_3)$ by Lemma~\ref{lem:few}(b).

Let $n_1\le L$. The lower bound follows from Lemma~\ref{lem:few}(b) and (c). If $\tau\le3^{-20}$, the upper bound is Lemma~\ref{lem:few}(a), since $n_1\ge1$ absorbs the rounding. If $\tau>3^{-20}$, then $\ln(1/\tau)<22$, and Lemma~\ref{lem:many}(a) and Lemma~\ref{lem:few}(d) give $\nstar\le Cn_2\le CC_4L\le22CC_4\,L/\ln(1/\tau)$.
\end{proof}

\paragraph{Fast tests.} Once $n$ is fixed, the test in Lemma~\ref{lem:many}(a) runs in near-linear time, for the reasons given in Section~\ref{sec:upper}. The scan test in Lemma~\ref{lem:few}(a) looks for a set of atoms that contains as many samples as possible, subject to a bound on its mass. This is a knapsack problem. But if we allow a constant factor in $n$, it can be solved by sorting. Let $X_i$ be the number of samples that are equal to $i$. Sort the observed atoms with $q_i<\tau$ in the order of decreasing $X_i/q_i$, and let $\hat D$ be the shortest initial segment of this list with $q(\hat D)\ge\tau$, or the whole list if there is no such segment. Then
\begin{equation}\label{eq:greedy}
q(\hat D)<2\tau\quad\text{and}\quad\sum_{i\in D}X_i\le\sum_{i\in\hat D}X_i\ \ \text{for all }D\subseteq\{i:q_i<\tau\}\text{ with }q(D)\le\tau .
\end{equation}
The first inequality holds because the last atom of $\hat D$ is lighter than $\tau$. The second one is clear if $q(\hat D)<\tau$. Otherwise let $\rho$ be the smallest value of $X_i/q_i$ on $\hat D$. As $q(D)\le\tau\le q(\hat D)$, we have
\[
\sum_{D\setminus\hat D}X_i\ \le\ \rho\,q(D\setminus\hat D)\ \le\ \rho\,q(\hat D\setminus D)\ \le\ \sum_{\hat D\setminus D}X_i .
\]
Let $n_1\le L$ and $\tau\le3^{-20}$. We take $n=\lceil\max\{20\,n_1,50L/\ln(1/\tau)\}\rceil$ samples, and reject if $\hat D$ contains at least $0.9n$ of them. For an alternative $p$, the set $D=\{i:p_i>q_i\}$ has mass $q(D)<\tau$, so all its atoms are lighter than $\tau$. By \eqref{eq:greedy}, $p$ is accepted only if more than $0.1n$ samples fall outside $D$, as before. Under $q$ we repeat the argument for the scan test, now for sets of mass less than $2\tau$. They contain at most $2\tau/b\le2n_1\le0.1n$ heavy atoms, and the last probability becomes at most $3^n(2\tau)^{n/10}\le\tau^{n/25}\le e^{-2L}$. So for all distances, the upper bounds on $\nstar$ are attained, up to constant factors, by tests that run in near-linear time once $n$ is fixed.

\paragraph{Computing $n_2$.} The function $T_\lambda$ is not convex. But $g_\lambda(x)=\lambda^2x^4/(1-x+\lambda x^2)$ is convex on $[0,1]$: with $u=1-x$ and $v=\lambda x^2$ one finds
\[
(u+v)^3g_\lambda''(x)=\lambda^2x^2\big(6u^2+6uv+2v^2+4u+2\big)\ \ge\ 0 .
\]
As $1/g_\lambda$ is the sum of $1/(\lambda x^2)$ and $1/(\lambda^2h(x))$, we have $g_\lambda\le T_\lambda\le2g_\lambda$, and therefore $g_{2\lambda}\ge2g_\lambda\ge T_\lambda$. So if $T_\lambda$ is replaced by $g_\lambda$ in \eqref{eq:n2}, then $n_2$ grows by at most a factor of $2$, and it can be computed by convex programming and bisection.

\section{Two error probabilities for distances at least one half}\label{app:largetwo}

We prove Theorem~\ref{thm:largetwo}. In this appendix $\frac12\le\eps<1-q_k$ and $0<\alpha,\beta\le\frac13$. As $q_k<\tau$, the set $D=\{k\}$ is allowed in \eqref{eq:R}, so that
\begin{equation}\label{eq:tau01}
q_k\le\tau_0<\tau,\qquad0<\tau_1<\tau\qquad\text{and}\qquad\tau_0+\tau_1\ge\tau .
\end{equation}
An \emph{alternative} is a distribution $p$ with $\TV(p,q)>\eps$. For such a $p$ let $D_p=\{i:p_i>q_i\}$. Then $D_p\ne\emptyset$ and $q(D_p)+p(D_p^c)=\sum_i\min\{p_i,q_i\}<\tau$, so that $q(D_p)\le\tau_0$ and $p(D_p^c)<\tau_1$. The minimum in \eqref{eq:n1two} exists for the same reason as that in \eqref{eq:n1}, see Appendix~\ref{app:large}.

For all $\lambda>0$ and $x\in[0,1]$ we have
\begin{equation}\label{eq:Tscale}
T^*_{\omega\lambda}(x)\ge\omega\,T^*_\lambda(x)\quad(\omega\ge1)\qquad\text{and}\qquad T^*_\lambda(x)\le\lambda\vartheta' .
\end{equation}
In both cases of \eqref{eq:Tstar} this is clear if $\lambda$ and $\omega\lambda$ belong to the same case. Otherwise $\lambda$ belongs to the first case and $\omega\lambda$ to the second one, and $T^*_\lambda(x)\le\lambda x^2$. So the set in \eqref{eq:n2two} contains with every $n$ all larger numbers, and $x=(1,\dots,1)$ shows that $n_2\ge L/\vartheta'=L_0$. For $\alpha>\beta$ we also need the old costs: let $n_2^\circ$ be defined by \eqref{eq:n2} with $T_\lambda(x)=\min\{\lambda x^2,\lambda^2h(x)\}$ and $L=L_1$. As $T^*_\lambda\ge T_\lambda$, we have $n_2\le n_2^\circ$.

\subsection{Lower bounds in terms of \texorpdfstring{$R$ and $n_1$}{R and n1}}

We prove three bounds.

\emph{(i) $\nstar\ge L_0/(20\ln\frac1{\tau_0})$.} Let $q(D)=\tau_0$ and $p=q(\cdot\mid D)$. Then $\TV(p,q)=1-\tau_0>\eps$ and $\mathrm{KL}(p\|q)=\ln\frac1{\tau_0}$, and the claim follows from \eqref{eq:simple}.

\emph{(ii) $\nstar\ge L_1/(20\ln\frac1{\tau_1})$.} Let $p=(1-\eta)q+\eta\,\delta_k$ with $\tau_1\le1-\eta<\tau_1/(1-q_k)$. Then $\TV(p,q)=\eta(1-q_k)>1-q_k-\tau_1=\eps$ and $\mathrm{KL}(q\|p)\le\ln\frac1{1-\eta}\le\ln\frac1{\tau_1}$, and we use \eqref{eq:simple} again.

\emph{(iii) $\nstar\ge\frac1{128}\min\{n_1,L_0\}$.} Let $c_2=\frac1{128}$, and let $n\ge1$ be an integer with $n<c_2\min\{n_1,L_0\}$. We show that no test with $n$ samples has error probabilities $\alpha$ and $\beta$; for $n=\nstar$ this gives the claim. Let $m=n/c_2$ and $t=b(e^{-L_0/m})$. As $1\le m<n_1$, we have
\begin{equation}\label{eq:nt}
nt<c_2\tau\qquad\text{and}\qquad\vartheta_\tau\,n^2t<c_2^2\,\tau L_0 .
\end{equation}
Let $B=\{i:q_i\le t\}$ and $\bar p=q(\cdot\mid B)$. By \eqref{eq:quant}, $\mathrm{KL}(\bar p^n\|q^n)=n\ln\frac1{q(B)}<c_2L_0$. If $q(B)<\tau$, then $\bar p$ is an alternative, and we are done by \eqref{eq:simple}, because $20c_2<1$. So let $q(B)\ge\tau$ and $a=\tau/(4q(B))\le\frac14$. We hide $\bar p$ in a random set $A\subseteq B$, which contains each atom of $B$ with probability $a$, independently. Then $q(A)$ has mean $\frac\tau4$ and variance at most $a\sum_Bq_i^2\le\frac{t\tau}4$. Let $G$ be the event that $\frac\tau8\le q(A)\le\frac\tau2$, and let $P_\Pi$ be the law of $n$ samples from $q(\cdot\mid A)$, where $A$ is conditioned on $G$. The overlap of $q(\cdot\mid A)$ and $q$ is $q(A)<\tau$, so this is a mixture of alternatives.

Let $z\in B^n$, let $Z$ be the set of its different entries, and let $d=|Z|$. Then
\[
\varrho(z)=\frac{P_\Pi(z)}{\bar p^n(z)}=\frac{a^d}{\Pr(G)}\;\E\Big[\Big(\frac{q(B)}{q(A)}\Big)^n\mathbf 1_G\,\Big|\,Z\subseteq A\Big].
\]
Given $Z\subseteq A$, we have $q(A)=q(Z)+Y$. Here $q(Z)\le nt<c_2\tau$, and $Y$ is a sum of independent variables with values in $\{0,q_i\}$, whose second moments add up to at most $\frac{t\tau}4$. As $\E Y=\frac\tau4-a\,q(Z)$, we have $(1-c_2)\frac\tau4\le\E Y\le\frac\tau4$. If $G$ does not occur, then $|Y-\E Y|\ge\frac\tau{16}$. So $g=\Pr(G\mid Z\subseteq A)$ satisfies $1-g\le64\,t/\tau\le\frac12$ by Chebyshev's inequality, and also $\Pr(G)\ge\frac12$.

\emph{If $\vartheta\le\ln\frac e\tau$}, let $W=\bar p^n$. By Jensen's inequality,
\[
\E\big[q(A)^{-n}\mathbf 1_G\mid Z\subseteq A\big]\ \ge\ g\,\big(\E[q(A)\mid Z\subseteq A]/g\big)^{-n}\ \ge\ g^{n+1}\big(\tfrac\tau4+q(Z)\big)^{-n} .
\]
As $q(B)=\frac\tau{4a}$, $d\le n$ and $\ln\frac1g\le2(1-g)$, this gives $\ln\frac1{\varrho(z)}\le(n+1)\ln\frac1g+\frac{4n}\tau q(Z)\le\frac{256nt}\tau+\frac{4n}\tau q(Z)$. Under $\bar p^n$, the mean of $q(Z)$ is at most $n\sum_i\bar p_iq_i\le nt$. By \eqref{eq:nt}, $\mathrm{KL}(W\|P_\Pi)\le260\,n^2t/\tau<260\,c_2^2L_0/\vartheta<\frac{L_1}{20}$, because $L_0/\vartheta\le L_1$.

\emph{If $\vartheta>\ln\frac e\tau$}, let $W=P_\Pi$. On $G$ we have $Y\ge\frac\tau8-c_2\tau\ge0.46\,\E Y$. As $-\ln(1-u)\le1.5u$ for $0\le u\le0.54$, it follows that
\[
\E\Big[\Big(\frac{\E Y}{q(A)}\Big)^n\mathbf 1_G\,\Big|\,Z\subseteq A\Big]\ \le\ 1+\E\exp\Big(\frac{1.5\,n}{\E Y}(\E Y-Y)\Big)\ \le\ 2\exp\Big(\frac{4.6\,n^2t}\tau\Big),
\]
where we used $e^{-v}\le1-v+\frac{v^2}2$ for $v\ge0$. Moreover $\E Y=a(q(B)-q(Z))$ and $q(Z)/q(B)\le nt/\tau$, so that $(q(B)/\E Y)^n\le a^{-n}\exp(1.1\,n^2t/\tau)$. Altogether $\varrho(z)\le4\,a^{d-n}\exp(6\,n^2t/\tau)$. Under $P_\Pi$, $n-d$ is at most the number of pairs of equal samples, whose mean is at most $\max_{A\in G}\frac{n^2}2\sum_A(q_i/q(A))^2\le4n^2t/\tau$. As $\ln\frac1a\le\ln\frac4\tau\le1.25\ln\frac e\tau$, we get
\[
\mathrm{KL}(W\|q^n)\ \le\ c_2L_0+\ln4+\big(5\,\vartheta_\tau+6\big)\frac{n^2t}\tau\ \le\ \big(c_2+11\,c_2^2\big)L_0+\ln4\ <\ \frac{L_0}{20} .
\]
In the last step we used that $L_0>n/c_2\ge128$.

In both cases $\mathrm{KL}(W\|q^n)<\frac{L_0}{20}$ and $\mathrm{KL}(W\|P_\Pi)<\frac{L_1}{20}$. As at the end of the proof of Lemma~\ref{lem:templgen}, this excludes a test with $n$ samples.

\subsection{Upper bounds in terms of \texorpdfstring{$R$ and $n_1$}{R and n1}}

We describe four tests.

\emph{(A) If $n_1\le L_0$ and $\tau\le3^{-128}$, then $\nstar\le\lceil C_7(n_1+R)\rceil$ with $C_7=4096$.} Let $n=\lceil C_7(n_1+R)\rceil$, $t=b(e^{-L_0/n_1})$ and $F=\{i:q_i\ge t\}$. By the first part of the proof of Lemma~\ref{lem:few}(a), with $L_0$ in place of $L$, the inequalities $n_1\le L_0$ and $n\ge10n_1$ imply that under $q$ fewer than $0.31n$ samples lie in $F$ with probability at most $e^{-2L_0}=\alpha^2$. Recall also that $\tau_0,\tau_1<3^{-128}$, and that $\tau_0^n\le\alpha^{4096}$ and $\tau_1^n\le\beta^{4096}$ because $n\ge4096R$.

\emph{Case 1: $nt\ge10\tau$.} We reject if some set $D$ of atoms with $q(D)\le\tau_0$ contains at least $0.9n$ of the samples. An alternative $p$ is accepted only if more than $0.1n$ samples fall outside $D_p$. This has probability at most $2^n\tau_1^{n/10}\le\tau_1^{n/20}\le\beta^2$. Under $q$ we argue as in the proof of Lemma~\ref{lem:few}(a). A set $D$ with $q(D)\le\tau_0$ contains at most $\tau_0/t\le0.1n$ atoms of $F$, and we get the bound $\alpha^2+3^n\tau_0^{n/10}\le\alpha^2+\tau_0^{n/20}\le2\alpha^2\le\alpha$ for the probability of rejection.

\emph{Case 2: $nt<10\tau$.} Then $n_1t<\tau$, and the definition of $n_1$ gives $\vartheta_\tau n_1^2t\ge\tau L_0$ and $\vartheta_\tau n_1>L_0$. As $n_1\le L_0$, we have $\vartheta_\tau>1$. So $\alpha<\beta$ and $L_0/\vartheta_\tau\ge L_0/\vartheta=L_1$, and therefore
\begin{equation}\label{eq:rep}
n\ \ge\ C_7L_1\qquad\text{and}\qquad\frac{n^2t}\tau\ \ge\ \frac{C_7^2L_0}{\vartheta_\tau}\ \ge\ C_7^2L_1 .
\end{equation}
We look for repeated observations in $F$. Let $X_i$ be the number of samples that are equal to $i$, and let $\zeta=\frac{n^2t}{1280\,\tau}$. We reject
\begin{itemize}[leftmargin=2.6em,itemsep=0pt,topsep=2pt]
\item[(T1)] if fewer than $0.31n$ samples lie in $F$,
\item[(T2)] or if $S=\sum_{i\in F}\frac t{q_i}(X_i-1)_+\ge\zeta$,
\item[(T3)] or if $\sum_{i\in D}(X_i-1)_+\ge\frac n{64}$ for some set $D$ of atoms with $q(D)\le\tau_0$.
\end{itemize}

\emph{Alternatives.} Let $p$ be an alternative. If $p(F\cap D_p)<\frac14$, then $p(F)<\frac14+\tau$, and (T1) rejects except with probability at most $e^{-n/200}\le\beta^2$ by Hoeffding's inequality. Otherwise one of the sets $F_1=\{i\in F\cap D_p:np_i\le1\}$ and $F_2=\{i\in F\cap D_p:np_i>1\}$ has probability at least $\frac18$ under $p$.

Let $p(F_2)\ge\frac18$. For $n\ge2$ and $np_i\ge1$ we have $\E(X_i-1)_+=np_i-1+(1-p_i)^n\ge\frac14np_i$, because $(1-(1-v)^n)/v$ is decreasing in $v$ and $(1-\frac1n)^n\ge\frac14$. So the number of repeats $\sum_{F_2}(X_i-1)_+$ has mean at least $\frac n{32}$. It changes by at most $1$ if one sample is changed. By McDiarmid's inequality it is smaller than $\frac n{64}$ with probability at most $e^{-n/2048}\le\beta^2$. Otherwise (T3) rejects, because $q(F_2)\le q(D_p)\le\tau_0$.

Let $p(F_1)\ge\frac18$. We compare with $\Poi(\frac n2)$ samples, for which the $X_i$ are independent Poisson variables with means $\mu_i=\frac12np_i\le\frac12$. The sum $\sum_{F_1}\frac t{q_i}(X_i-1)_+$ does not decrease if samples are added, and a $\Poi(\frac n2)$ variable is at most $n$ with probability at least $\frac12$. So the probability that this sum is less than $\zeta$ is at most twice as large as for $\Poi(\frac n2)$ samples. For these, the mean $M$ of the sum satisfies, by $\E(X_i-1)_+\ge0.4\mu_i^2$ and the Cauchy--Schwarz inequality,
\[
M\ \ge\ 0.4\sum_{F_1}\frac t{q_i}\mu_i^2\ =\ 0.1\,n^2t\sum_{F_1}\frac{p_i^2}{q_i}\ \ge\ 0.1\,n^2t\,\frac{p(F_1)^2}{q(F_1)}\ \ge\ \frac{n^2t}{640\,\tau}\ =\ 2\zeta .
\]
The second moments of the summands add up to at most $\sum_{F_1}\frac t{q_i}\E X_i(X_i-1)=\sum_{F_1}\frac t{q_i}\mu_i^2\le2.5M$. So the sum is less than $\frac M2$ with probability at most $e^{-M/20}\le e^{-\zeta/10}$, and (T2) rejects except with probability at most $2e^{-\zeta/10}\le\beta^2$. Altogether, $p$ is accepted with probability at most $\beta^2\le\beta$.

\emph{The reference.} Under $q$, (T1) rejects with probability at most $\alpha^2$. As in the proof of Lemma~\ref{lem:few}(a), (T3) rejects with probability at most $3^n\tau_0^{n/64}\le\tau_0^{n/128}\le\alpha^2$, because $\tau_0\le3^{-128}$ and $\tau_0^n\le\alpha^{4096}$. For (T2) we compare with $\Poi(2n)$ samples, whose number is at least $n$ with probability at least $\frac12$. So $\Pr_q(S\ge\zeta)$ is at most twice the corresponding probability for independent $X_i\sim\Poi(\lambda_i)$ with $\lambda_i=2nq_i$. Let $s_i=\frac t{q_i}\le1$ and $\theta=\frac12\ln\frac1\tau$. We claim that
\begin{equation}\label{eq:mgf}
\E e^{\theta s_i(X_i-1)_+}\ \le\ 1+\tau^{-1/2}s_i\lambda_i^2\qquad(i\in F).
\end{equation}
If $\lambda_i\le\sqrt\tau$, then $\lambda_ie^\theta\le1$, and by convexity
\[
\E\big[e^{\theta s_i(X_i-1)_+}-1\big]\ \le\ s_i\,\E\big[e^{\theta(X_i-1)_+}-1\big]\ \le\ s_i\lambda_i\sum_{l\ge2}\frac{(\lambda_ie^\theta)^{l-1}}{l!}\ \le\ s_i\lambda_i^2e^\theta .
\]
If $\lambda_i>\sqrt\tau$, let $\omega=\theta s_i$. As $s_i=\frac{2nt}{\lambda_i}<\frac{20\tau}{\lambda_i}$, both $\omega$ and $\lambda_i\omega$ are at most $10\sqrt\tau\ln\frac1\tau\le0.1$. So
\[
\E\big[e^{\omega(X_i-1)_+}-1\big]\ \le\ \omega\,\E\big[X_i(X_i-1)e^{\omega X_i}\big]\ =\ \omega\lambda_i^2e^{2\omega}\exp\big(\lambda_i(e^\omega-1)\big)\ \le\ 1.4\,\theta s_i\lambda_i^2 .
\]
As $1.4\,\theta\le\tau^{-1/2}$, this proves \eqref{eq:mgf}. As $\sum_Fs_i\lambda_i^2=4n^2t\,q(F)\le5120\,\tau\zeta$, Markov's inequality gives
\[
\Pr_q(S\ge\zeta)\ \le\ 2\exp\big(-\theta\zeta+5120\sqrt\tau\,\zeta\big)\ \le\ 2\exp\Big(-\frac\zeta4\ln\frac1\tau\Big)\ \le\ 2e^{-3L_0}\ \le\ \alpha^2,
\]
because $\vartheta_\tau\le\ln\frac e\tau\le1.01\ln\frac1\tau$ and $\zeta\ge C_7^2L_0/(1280\,\vartheta_\tau)$ by \eqref{eq:rep}. So $q$ is rejected with probability at most $3\alpha^2\le\alpha$.

\emph{(B) If $\tau_0<\frac\tau2$ and $\tau_0\le2^{-8}$, then $\nstar\le\lceil8R\rceil$.} Let $T=\{i:q_i<\tau\}$. We claim that $q(T)=\tau_0$. Every set $D$ with $q(D)<\tau$ is contained in $T$, so $q(T)\ge\tau_0$, and it remains to show that $q(T)<\tau$. Otherwise, add atoms of $T$ one by one until their mass is at least $\tau$. Before the last step the mass was at most $\tau_0<\frac\tau2$, so the last atom is heavier than $\frac\tau2$. But every single atom of $T$ has mass at most $\tau_0$, a contradiction.

Now take $n=\lceil8R\rceil$ samples, and reject if at least $\frac n4$ of them are in $T$. Under $q$ this has probability at most $2^n\tau_0^{n/4}\le\tau_0^{n/8}\le\alpha$. If $p$ is an alternative, then $D_p\subseteq T$, so that a sample falls outside $T$ with probability less than $\tau_1<\frac12$. By the Chernoff bound, $p$ is accepted with probability at most $e^{-n\,d(3/4\|\tau_1)}\le\tau_1^{n/6}\le\beta$, because $d(\frac34\|v)\ge\frac16\ln\frac1v$ for $0<v\le\frac12$. (At $v=\frac12$ the two sides are $0.130\dots$ and $0.115\dots$, and the derivative of the left side with respect to $\ln\frac1v$ is $\frac34-\frac v{4(1-v)}\ge\frac12$.)

\emph{(C) If $\tau_1\le\frac\tau2$ and $\tau_1\le2^{-8}$, then $\nstar\le\lceil32\,\tau^{-2}R\rceil$.} Now $q_k=\tau-\tau_1\ge\frac\tau2$. So there are at most $\frac2\tau$ atoms, and $\tau_0\ge q_k\ge\frac\tau2$. Take $n=\lceil32\,\tau^{-2}R\rceil$ samples, and accept if every atom $i$ occurs at least $\frac12nq_i$ times. By the Chernoff bound, $q$ is rejected with probability at most $\sum_ie^{-nq_i/8}\le\frac2\tau e^{-n\tau/16}$. This is at most $\alpha$: with $t=\frac2\tau\ge4$ and $\ln\frac1{\tau_0}\le\ln t$ we have
\[
\frac{n\tau}{16}\ \ge\ \frac{2}{\tau}\cdot\frac{L_0}{\ln(1/\tau_0)}\ \ge\ \frac{t\,L_0}{\ln t}\ \ge\ (1+\ln t)L_0\ \ge\ L_0+\ln\frac2\tau ,
\]
where we used $t\ge(1+\ln t)\ln t$ for $t\ge4$, and $L_0\ge1$. If an alternative $p$ is accepted, then at least $\frac n2q(D_p^c)\ge\frac n2(1-\tau)\ge\frac n4$ samples fall outside $D_p$. This has probability at most $2^n\tau_1^{n/4}\le\tau_1^{n/8}\le\beta$.

\emph{(D) If $\alpha\le\beta$, then $\nstar\le Cn_2$. If $\alpha>\beta$, then $\nstar\le Cn_2^\circ$.} If $\alpha>\beta$, then $\nstar(q,\eps,\alpha,\beta)\le\nstar(q,\eps,\beta,\beta)\le Cn_2^\circ$ by Lemma~\ref{lem:many}(a). If $\alpha\le\beta$, we use the proof of Lemma~\ref{lem:many}(a) with the scores $\sigma_{\lambda_i,\psi}$ of Appendix~\ref{app:atom} for the given $\vartheta$, and with Lemma~\ref{lem:atomgen} in place of Lemma~\ref{lem:atom}. For $K=4/c_0$, $n=Kn_2$ and $S=\sum_{i\le k}\sigma_{\lambda_i,\psi}(X_i)$ it shows that $\ln\E_qe^S+\vartheta\ln\E_pe^{-S/\vartheta}\le-4L$ for every alternative $p$, because of \eqref{eq:Tscale}, and because $T^*_\lambda$ is the function $T_{\lambda,\vartheta}$ of Appendix~\ref{app:atom}. As in the proof of Proposition~\ref{prop:testerth}, the test that rejects if $S\ge\ln\E_qe^S+2L$ has type I error at most $e^{-2L}=\alpha^2$ and type II error at most $e^{-2L/\vartheta}=\beta^2$ with $\Poi(n)$ samples. As $n_2\ge L_0=L$, we have $n\ge6L$, so with $\lceil2n\rceil$ samples each error grows by at most $e^{-n/3}\le e^{-2L}$.

\begin{proof}[Proof of Theorem~\ref{thm:largetwo}(a)]
Let $n_1\le L_0$. The lower bound follows from (i), (ii) and (iii). If $\tau\le3^{-128}$, the upper bound is (A), since $n_1\ge1$ absorbs the rounding. Let $\tau>3^{-128}$. If (B) or (C) applies, we are done. Otherwise both $\tau_0$ and $\tau_1$ are at least $\min\{\frac\tau2,2^{-8}\}\ge3^{-129}$, so that $R\ge cL$. By $n_1\le L_0$ and $\vartheta_\tau\le\ln\frac e\tau$, the definition of $n_1$ gives $\tau\le n_1\,b(e^{-L_0/n_1})\ln\frac e\tau\le L\,b(e^{-1})\ln\frac e\tau$. So $b(e^{-1})\ge c_8\tau/L$ for a universal constant $c_8\in(0,1]$. If the set $\{i:q_i\ge\tau/L\}$ in the proof of Lemma~\ref{lem:few}(d) is replaced by $\{i:q_i\ge c_8\tau/L\}$, this proof gives $n_2^\circ\le C_4L/c_8$ if $\alpha>\beta$, and also $n_2\le C_4L/c_8$ if $\alpha\le\beta$, because then $T^*_\lambda\ge T_\lambda$. Now (D) yields $\nstar\le CL\le C'R$.
\end{proof}

\subsection{Many samples}

We modify the proof of Lemma~\ref{lem:many}(b), whose notation we use (so in this subsection, $R$ and $S$ are sets of atoms), and show the following.
\begin{enumerate}[label=(\Alph*),leftmargin=*,itemsep=1pt,topsep=2pt,start=5]
\item If $\alpha\le\beta$ and $n_2\ge CL$, then $\nstar\ge cn_2$.
\item If $\alpha>\beta$ and $n_2^\circ\ge CL/\tau$, then $\nstar\ge cn_2^\circ$.
\end{enumerate}

\paragraph{Proof of (E).} Here $L=L_0=\vartheta L_1$. Let $n_2\ge CL$. In the proof of Lemma~\ref{lem:many}(b) we replace $T_{\lambda_i}$ by $T^*_{\lambda_i}$. So $D$ is now the set of all $i$ with $T^*_{\lambda_i}(x_i)=\lambda_ix_i^2$, and $\sum_{H\cup R}\lambda_i^2h_\vartheta(x_i)\le L$. As $h\le h_\vartheta$, all inequalities for $D$, $H$, $R$ and $S$ in that proof remain true, and with them everything that is said there about the prior, its mass and its overlap. Only the law $W$ changes. As in Appendix~\ref{app:lower}, let $W=\bigotimes_iW_i$ with $W_i=P_i$ if $p_i$ is random and $\ln\frac e{1-x_i}\le\vartheta$, and $W_i=\bar Q_i$ otherwise. Then Lemma~\ref{lem:pricesgen} gives, exactly as there,
\begin{align*}
\mathrm{KL}(W\|P_q)\ &\le\ \sum_i\mathrm{KL}(\bar Q_i\|Q_i)+C\rho^2\sum_{H\cup R}\lambda_i^2h_\vartheta(x_i)\ \le\ C'\rho L_0,\\
\mathrm{KL}(W\|P_\Pi)\ &\le\ \frac{C\rho^2}\vartheta\sum_{H\cup R}\lambda_i^2h_\vartheta(x_i)\ \le\ C\rho^2L_1 .
\end{align*}
For a small universal $\rho$, Lemma~\ref{lem:templgen} yields $\nstar\ge\frac14\rho n_2$.

\paragraph{Proof of (F).} Here $\vartheta=1$ and $L=L_1$. Let $n_2^\circ\ge C_3L/\tau$ with a large universal constant $C_3$. Now $\mathrm{KL}(W\|P_q)$ has to be smaller than $L_0/20$, and $L_0$ may be much smaller than $L$. We take $W=P_q$. So we have to bound $\mathrm{KL}(P_q\|P_\Pi)$, and for this reason we do not lower any expected count by more than a factor of $2$. This makes the overlap a little larger. We compensate for this in advance.

\emph{A smaller overlap.} Let $n_0\in[\frac12n_2^\circ,n_2^\circ)$, and let $x^0\in[0,1]^k$ satisfy $\sum_iq_i(1-x^0_i)\le\tau$ and $\sum_iT_{n_0q_i}(x^0_i)\le L$. Let
\[
C_6=11000,\qquad z=\frac{C_6L}{n_0\tau},\qquad x_i=x_i^0+z(1-x_i^0),\qquad n=\frac{n_0}{33},\qquad\lambda_i=nq_i .
\]
As $z\le2C_6/C_3$, we may assume that $4C_6z\le1$. With $a_i=1-x_i$ we have $\sum_iq_ia_i=(1-z)\sum_iq_i(1-x_i^0)\le(1-z)\tau$. We claim that $\sum_iT_{\lambda_i}(x_i)\le L$. If $z(1-x_i^0)\le x_i^0$, then $x_i\le2x_i^0$ and $1-x_i\ge\frac12(1-x_i^0)$, hence $T_{n_0q_i}(x_i)\le32\,T_{n_0q_i}(x_i^0)$. Otherwise $x_i\le2z(1-x_i^0)$, hence $T_{n_0q_i}(x_i)\le n_0q_ix_i^2\le4z^2n_0q_i(1-x_i^0)$. So $\sum_iT_{n_0q_i}(x_i)\le32L+4z^2n_0\tau=32L+4C_6zL\le33L$, and the claim follows from $T_\lambda\le\frac1{33}T_{33\lambda}$.

\emph{The prior.} The proof of Lemma~\ref{lem:many}(b) uses only that $\sum_iq_ia_i\le\tau$, that $\sum_iT_{\lambda_i}(x_i)\le L$, and that $L/n$ is small. We define $D$, $H$, $R$, $S$, $R'$, $U$, $\nu_H$ and $\nu$ as there, with the present $n$ and $x$. We keep the prior on $R'$, and on $H$ if $nq(H)>6400L$. But now
\[
p_i=\max\{a_i,\tfrac12\}\,q_i\ \text{ on }D,\qquad p_i=\tfrac12q_i\ \text{ on }S,\qquad p_i=\tfrac12q_i\ \text{ on }H\text{ if }nq(H)\le6400L .
\]
We remove less mass than before, so $|p|\ge1$ except with probability $2e^{-12L}$. The bound for the overlap in that proof was $\sum_iq_ia_i$, except with probability $2e^{-12L}$. It does not change on $H$, because $a_i>\frac12$ there. On $D$ and $S$ it grows, by \eqref{eq:S}, by at most
\[
\sum_{i\in D,\,x_i>1/2}\tfrac12q_i+\tfrac12q(S)\ \le\ 2\sum_Dq_ix_i^2+\frac{320L}n\ \le\ \frac{322L}n\ <\ \frac{C_6L}{33n}\ =\ z\tau .
\]
So the overlap is less than $(1-z)\tau+z\tau=\tau$, and \eqref{eq:good} holds except with probability $4e^{-12L}$.

\emph{Costs.} Let $n'=\rho n$, and let $Q_i$, $\bar Q_i$ and $P_i$ be as before. If $p_i=(1-y_i)q_i$ is not random, then $y_i\le\frac12$, and Lemma~\ref{lem:pricesgen}(a) gives $\mathrm{KL}(Q_i\|P_i)\le2\rho\lambda_iy_i^2$. The sum of these terms is at most
\[
2\rho\Big[\sum_D\lambda_ix_i^2+\tfrac14\sum_S\lambda_i+\tfrac14\cdot6400L\Big]\ \le\ C\rho L .
\]
For the other atoms, $\mathrm{KL}(Q_i\|P_i)\le2\,\mathrm{KL}(Q_i\|\bar Q_i)+\mathrm D(\bar Q_i\|P_i)$ by Lemma~\ref{lem:pricesgen}(d). As $\E p_i\ge\frac12q_i$, the sum of the first terms is at most $4\rho\,(1600L+n\nu^2q(R'))\le C\rho L$, and the sum of the second terms is at most $C\rho^2\sum_{H\cup R}\lambda_i^2h(x_i)\le C\rho^2L$, as in the proof of Lemma~\ref{lem:many}(b). So $\mathrm{KL}(P_q\|P_\Pi)<\frac L{20}=\frac{L_1}{20}$ for a small universal $\rho$. As $n'\ge70L$ for $C_3$ large, Lemma~\ref{lem:templgen} with $W=P_q$ gives $\nstar\ge\frac12\rho n\ge\frac1{132}\rho n_2^\circ$. \jmlrQED

\subsection{The type II error is the smaller one}

In this subsection $\alpha>\beta$, so that $\vartheta=1$, $L=L_1$ and $\vartheta'=L_1/L_0$. We have to compare an adversary who lowers the $J$ heaviest atoms and hides all others with the tests that can stop it. For $0\le J\le k$ let
\[
g_J=\sum_{i\le J}q_i,\qquad S_J=\sum_{i>J}q_i^2,\qquad M_J=\sum_{i>J}q_i^{3/2},\qquad\ell_J=\min\Big\{\vartheta',\ln\Big(e+\frac{g_J}\tau\Big)\Big\},
\]
and let $C_9=10^{13}$. For $n>0$ and $0\le J\le k$ we consider the conditions
\begin{equation}\label{eq:three}
nS_J\ge C_9\tau,\qquad n^2M_J^2\ge C_9\tau L,\qquad n\,g_J\ell_J\ge C_9L .
\end{equation}
We show the following.
\begin{enumerate}[label=(\Alph*),leftmargin=*,itemsep=1pt,topsep=2pt,start=7]
\item If $n>4C_9n_2$, then for every $J$ at least one of the conditions \eqref{eq:three} holds. Moreover, $n_2^\circ\le C(n_2+L/\tau)$.
\item If $n\tau\le L$, and for every $J$ at least one of the conditions \eqref{eq:three} holds, then $\nstar\le\lceil2n\rceil$.
\item If $n_1>L_0$ and $n_2^\circ\le C_{11}L/\tau$, then $\nstar\ge cn_2$, where $c>0$ depends only on $C_{11}$.
\end{enumerate}

\paragraph{Proof of (G).} Suppose that $J$ violates all three conditions, and let $n'=n/(4C_9)$. Let $a_i=\min\{1,\tau/(2g_J)\}$ for $i\le J$, let $a_i=\min\{1,n'q_i+\sqrt{q_i}\,\tau/(4M_J)\}$ for $i>J$, and let $x_i=1-a_i$. Then $\sum_iq_ia_i\le\frac\tau2+n'S_J+\frac\tau4\le\tau$. If $i>J$ and $a_i<1$, then $n'q_ix_i^2\le a_i$, and the cost is $T^*_{n'q_i}(x_i)\le(n'q_i)^2/a_i\le4n'^2q_i^{3/2}M_J/\tau$. These costs add up to at most $4n'^2M_J^2/\tau\le L/(4C_9)$. If $i\le J$ and $a_i<1$, then the cost is at most $n'q_i\min\{\vartheta',\ln(2eg_J/\tau)\}\le2n'q_i\ell_J$, because $2eu\le(e+u)^2$. These costs add up to at most $2n'g_J\ell_J\le\frac L2$. So the sum of all costs is less than $L$, and hence $n'\le n_2$.

For the second claim let $C_3L/\tau\le n_0<n_2^\circ$. (If there is no such $n_0$, the claim is trivial.) The first step in the proof of (F) works for every such $n_0$, and it gives $x$ and $z$ with $\sum_iq_i(1-x_i)\le(1-z)\tau$ and $\sum_iT_{\lambda_i}(x_i)\le L$, where $\lambda_i=n_0q_i/33$. Replace $x_i$ by $\min\{x_i,\frac12\}$ on the set $D$ of all $i$ with $T_{\lambda_i}(x_i)=\lambda_ix_i^2$. This raises $\sum_iq_i(1-x_i)$ by at most $z\tau$, as we have seen there. Now $T^*_{\lambda_i}(x_i)\le\lambda_ix_i^2\ln(2e)$ on $D$, and outside of $D$ we have $T^*_{\lambda_i}(x_i)=T_{\lambda_i}(x_i)$. So $\sum_iT^*_{\lambda_i}(x_i)<2L$, and \eqref{eq:Tscale} gives $n_2\ge n_0/66$.

\paragraph{Proof of (H): preparations.} Let $J$ be the smallest index for which the third condition in \eqref{eq:three} holds. It exists because $S_k=M_k=0$, and $J\ge1$ because $g_0=0$. Let $t=q_J$ and $g=g_J$. As $n\tau\le L$, we have
\begin{equation}\label{eq:ng}
ng\ge C_9L_0\qquad\text{and}\qquad ng\ln\Big(e+\frac g\tau\Big)\ge C_9L\ge C_9n\tau .
\end{equation}
In particular, $\frac g\tau\ge10^{11}$, and hence $\ln(e+\frac g\tau)\le2\ln\frac g\tau$. For $J-1$ the first or the second condition holds. Let $\tilde S=\sum_iq_i\min\{q_i,t\}$ and $\tilde M=\sum_iq_i\min\{\sqrt{q_i},\sqrt t\}$. As $t\le g$, we have $\tilde S=tg+S_J\ge S_{J-1}$ and $\tilde M=\sqrt t\,g+M_J\ge M_{J-1}$.

We describe two tests, for $n\tilde S\ge100\tau$ and for $n\tilde S<100\tau$. Both use a Poisson number of samples with mean $m\le n$: from $\lceil2n\rceil$ samples we use the first $N\sim\Poi(m)$ of them, and we reject if $N>2n$. This does not raise the type II error, and raises the type I error by at most $e^{-n/3}\le\alpha^4$. So the numbers $X_i$ of samples that are equal to $i$ are independent Poisson variables with means $mq_i$ or $mp_i$.

\paragraph{Proof of (H): the case $n\tilde S\ge100\tau$.} Let $m=n$ and $\kappa=ng/(100\tau)$, and accept if $f=\sum_i\min\{X_i,\kappa q_i\}\ge2\kappa\tau$.

Let $p$ be an alternative. The atoms in $D_p$ contribute at most $\kappa q(D_p)\le\kappa\tau$ to $f$. So $p$ is accepted only if $\sum_{i\notin D_p}X_i\ge\kappa\tau$. This is a Poisson variable with mean less than $n\tau$, and by the Chernoff bound the probability is at most
\[
\Big(\frac{e\,n\tau}{\kappa\tau}\Big)^{\kappa\tau}=\Big(\frac{100e\,\tau}g\Big)^{ng/100}\ \le\ \exp\Big(-\frac{ng}{200}\ln\frac g\tau\Big)\ \le\ e^{-C_9L/400}\ \le\ \beta .
\]

Now consider $q$. Let $\lambda=nq_i$ and $v=\kappa q_i\ge\lambda$. Then
\begin{equation}\label{eq:lap}
\E e^{-\min\{X_i,v\}}\ \le\ \exp\big(-\tfrac14\lambda\min\{1,v\}\big).
\end{equation}
Indeed, if $\lambda\le2$, then $\min\{X_i,v\}\ge\min\{1,v\}\mathbf 1\{X_i\ge1\}$, and the left side is at most $1-(1-e^{-\min\{1,v\}})(1-e^{-\lambda})$, where $1-e^{-\min\{1,v\}}\ge0.63\min\{1,v\}$ and $1-e^{-\lambda}\ge0.43\lambda$. If $\lambda>2$, it is at most $\E e^{-X_i}+e^{-v}\le e^{-0.63\lambda}+e^{-\lambda}\le e^{-\lambda/4}$. So $\E_qe^{-f}\le\exp\big(-\frac n4\sum_iq_i\min\{1,\kappa q_i\}\big)$. If $\kappa t\ge1$, the atoms $i\le J$ show that $n\sum_iq_i\min\{1,\kappa q_i\}\ge ng=100\kappa\tau$. If $\kappa t<1$, then $\min\{1,\kappa q_i\}\ge\kappa\min\{q_i,t\}$, and the sum is at least $\kappa n\tilde S\ge100\kappa\tau$. So $q$ is rejected with probability at most $e^{2\kappa\tau}\,\E_qe^{-f}\le e^{-23\kappa\tau}\le\alpha^4$, up to the error $\alpha^4$ from above.

\paragraph{Proof of (H): the case $n\tilde S<100\tau$.} Now $nS_{J-1}<C_9\tau$, so the second condition in \eqref{eq:three} holds for $J-1$, and $n^2\tilde M^2\ge C_9\tau L$. We use only a small part of the samples, $m=10^{-4}n$. Then
\begin{equation}\label{eq:mm}
\begin{gathered}
m\tilde S\le\frac\tau{100},\qquad m^2\tilde M^2\ge10^5\,\tau L,\qquad m\tau\le10^{-4}L,\\
mg\ge10^9L_0,\qquad mg\ln\Big(e+\frac g\tau\Big)\ge10^9L .
\end{gathered}
\end{equation}
Let $t'$ be the largest of the masses $q_i\le t$ with $\sum_{i:\,q_i\ge t'}q_i\min\{\sqrt{q_i},\sqrt t\}\ge\frac12\tilde M$, and let
\[
M'=\sum_iq_i\min\{\sqrt{q_i},\sqrt{t'}\},\qquad S'=\sum_iq_i\min\{q_i,t'\}.
\]
Then
\begin{equation}\label{eq:median}
M'\ge\tfrac12\tilde M,\qquad M'\ge\sqrt{t'}\,g,\qquad S'\le\tilde S,\qquad\sqrt{t'}\,M'\le2\tilde S .
\end{equation}
The first inequality is clear if $t'=t$. If $t'<t$, then the atoms with $q_i>t'$ contribute less than $\frac12\tilde M$ to $\tilde M$, so that $\sum_{q_i\le t'}q_i^{3/2}\ge\frac12\tilde M$. The second one holds because $q_i\ge t'$ for $i\le J$, and the third one is clear. Finally, $\frac12\sqrt{t'}\,\tilde M\le\sum_{q_i\ge t'}q_i\sqrt{t'}\min\{\sqrt{q_i},\sqrt t\}\le\sum_iq_i\min\{q_i,t\}=\tilde S$, and $M'\le\tilde M$.

Let
\[
Y=mM',\qquad\Lambda=\frac{Y^2}\tau,\qquad\hat q=\frac{20\,\tau\sqrt{t'}}Y,
\]
and let $v_i=\min\{\sqrt{q_i},\sqrt{t'}\}$ and $s_i=\min\{1,t'/q_i\}$. Then $v_i^2=s_iq_i=\min\{q_i,t'\}$, and by \eqref{eq:mm} and \eqref{eq:median}
\begin{equation}\label{eq:Lam}
\Lambda\ge25000\,L,\qquad Y\sqrt{t'}\le\frac\tau{50},\qquad\hat q\ge1000\,t',\qquad\frac\tau{\hat q}=\frac Y{20\sqrt{t'}}\ge\frac{mg}{20} .
\end{equation}
We reject
\begin{itemize}[leftmargin=2.8em,itemsep=0pt,topsep=2pt]
\item[(R1)] if $\sum_iv_iX_i<\frac12Y$,
\item[(R2)] or if $\sum_is_i(X_i-1)_+\ge0.0008\,\Lambda$,
\item[(R3)] or if $\sum_{i:\,q_i>\hat q}(X_i-q_i/\hat q)_+\ge\tau/\hat q$.
\end{itemize}

\emph{Alternatives.} Let $p$ be an alternative, and suppose that it is accepted. The number of samples outside $D_p$ is a Poisson variable with mean less than $m\tau$. As above, it is at least $\frac{mg}{10}$ with probability at most $(10e\tau/g)^{mg/10}\le\exp(-\frac{mg}{20}\ln\frac g\tau)\le\beta^2$. Otherwise the atoms outside $D_p$ contribute at most $\sqrt{t'}\,\frac{mg}{10}\le\frac Y{10}$ to the sum in (R1). Let $D'$ be the set of all $i\in D_p$ with $q_i>\hat q$, and $D''=D_p\setminus D'$. As (R3) does not reject, $\sum_{D'}X_i<\tau/\hat q+q(D')/\hat q\le2\tau/\hat q=Y/(10\sqrt{t'})$, so that also $D'$ contributes at most $\frac Y{10}$. Therefore
\begin{equation}\label{eq:both}
\sum_{D''}v_iX_i\ \ge\ 0.3\,Y\qquad\text{and}\qquad\sum_{D''}s_i(X_i-1)_+\ <\ 0.0008\,\Lambda .
\end{equation}
We show that this has probability at most $\beta^2$, whatever the means of the $X_i$ are. For a Poisson variable $X$ with any mean $\mu$ and for $0<s\le1$ and $0\le u\le\frac s8$ we have
\begin{equation}\label{eq:anymean}
\E e^{uX-s(X-1)_+}\ \le\ e^{2.4\,u^2/s} .
\end{equation}
Indeed, the exponent is $u$ for $X=1$, and at most $2u-s\le-\frac34s$ for $X\ge2$. So the left side is at most $1+1.07\,u\,\Pr(X=1)-\frac s2\Pr(X\ge2)$. If $\mu\le1$, this is at most $1+1.07\,u\mu-\frac s8\mu^2\le1+2.4\,u^2/s$. If $\mu>1$, it is at most $1+0.4u-\frac s8<1$. Now let $\omega=Y/(160\tau)$. Then $\omega v_i\le\omega\sqrt{t'}=t'/(8\hat q)\le\frac{s_i}8$ for all $i\in D''$, because $q_i\le\hat q$. As $v_i^2/s_i=q_i$, Markov's inequality and \eqref{eq:anymean} bound the probability of \eqref{eq:both} by
\[
\exp\big(-0.3\,\omega Y+0.0008\,\Lambda+2.4\,\omega^2q(D'')\big)\ \le\ e^{-0.0009\,\Lambda}\ \le\ \beta^2,
\]
where we used $q(D'')<\tau$ and $-\frac{0.3}{160}+0.0008+\frac{2.4}{160^2}<-0.0009$. So $p$ is accepted with probability at most $2\beta^2\le\beta$.

\emph{The reference.} Under $q$ let $\lambda_i=mq_i$. We show that each of the three conditions rejects with probability at most $\alpha^4$. The sum in (R1) has mean $Y$, and $\sum_iv_i^2\lambda_i=mS'\le\frac\tau{100}$. By the Chernoff bound for sums of independent Poisson variables with positive weights, (R1) rejects with probability at most $\exp(-(\frac Y2)^2/(2\cdot\frac\tau{100}))=e^{-12.5\,\Lambda}$.

(R2) By \eqref{eq:mm} and $S'\ge t'g$ we have $mt'\le\frac\tau{100g}\le0.01$. We claim that $\E e^{s_i(X_i-1)_+}\le1+8s_i\lambda_i^2$. If $q_i\le t'$, then $s_i=1$, $\lambda_i\le0.01$, and $\E[e^{(X_i-1)_+}-1]\le\sum_{l\ge2}\frac{\lambda_i^l}{l!}e^{l-1}\le\lambda_i^2\sum_{l\ge2}\frac{e^{l-1}}{l!}\le5\lambda_i^2$. If $q_i>t'$, then $s_i\lambda_i=mt'\le0.01$, and $\E[e^{s_i(X_i-1)_+}-1]\le s_i\E[X_i(X_i-1)e^{s_iX_i}]=s_i\lambda_i^2e^{2s_i}\exp(\lambda_i(e^{s_i}-1))\le8s_i\lambda_i^2$. As $\sum_is_i\lambda_i^2=m^2S'\le\frac{m\tau}{100}\le10^{-6}L$, (R2) rejects with probability at most $\exp(L-0.0008\,\Lambda)\le e^{-19L}$.

(R3) Let $q_i>\hat q$, $v=q_i/\hat q>1$ and $\varrho=1/(m\hat q)$, so that $\lambda_i=v/\varrho$. By \eqref{eq:median}, $\varrho=M'/(20\tau\sqrt{t'})\ge g/(20\tau)\ge10^9$. Let $l_0=\lfloor v\rfloor+1\ge2$. Then
\[
\E\big[e^{(X_i-v)_+}-1\big]\ \le\ \sum_{l\ge l_0}\frac{\lambda_i^l}{l!}e^{l-v}\ \le\ 2e^{-v}\Big(\frac{e^2\lambda_i}{l_0}\Big)^{l_0}\ \le\ 2\Big(\frac{e^2}\varrho\Big)^2\ \le\ \frac{110\,v}{\varrho^2} .
\]
As $\hat q\ge t'$, the atoms with $q_i>\hat q$ have total mass at most $S'/t'\le\frac\tau{100\,mt'}$. So the sum of these bounds is at most $\frac{1.1}{\varrho^2mt'}\cdot\frac\tau{\hat q}$, where $\varrho^2mt'=\Lambda/(400\,m\tau)\ge10^5$ by \eqref{eq:mm} and \eqref{eq:Lam}. Hence (R3) rejects with probability at most $\exp(-\frac\tau{\hat q}+\frac\tau{2\hat q})\le e^{-mg/40}$. All these bounds are at most $\alpha^4$, and $4\alpha^4\le\alpha$. \jmlrQED

\paragraph{Proof of (I).} Let $K_0$ be a large constant, which may depend on $C_{11}$. By (iii), $\nstar\ge\frac{L_0}{128}$, so we may assume that $n_2\ge2K_0L_0$. Let $n_0=\frac12n_2$ and $n=\lfloor n_0/K_0\rfloor\ge1$. We show that $\nstar>n$. By \eqref{eq:Tscale} and the definition of $n_2$ there is $x\in[0,1]^k$ with $\sum_iq_i(1-x_i)\le\tau$ and $\sum_iT^*_{n_0q_i}(x_i)<L$. Let $a_i=1-x_i$, and let
\begin{align*}
B&=\{i:\ a_i\le\tfrac12,\ n_0q_ix_i^2\le a_i\},&F&=[k]\setminus B,\\
F_0&=\{i\in F:\ a_i\le\tfrac12,\ \ln\tfrac e{a_i}>\vartheta'\},&F_1&=F\setminus F_0 .
\end{align*}
The atoms of $F$ will be lowered, and those of $B$ will be hidden. Let $c_{10}=10^{-5}$, $\hat a_i=c_{10}a_i$ and $\lambda_i=nq_i\le n_0q_i/K_0$. If $K_0$ is large enough, then
\begin{equation}\label{eq:five}
\begin{gathered}
\sum_iq_i\hat a_i\le c_{10}\tau,\qquad\sum_B\lambda_iq_i\le c_{10}\tau,\qquad\sum_B\frac{\lambda_i^2}{\hat a_i}\le c_{10}L,\\
\sum_{F_1}\lambda_i\ln\frac1{\hat a_i}\le c_{10}L,\qquad n\,q(F_0)\le c_{10}L_0,\qquad q(F_0)\le\tfrac12,\qquad n\tau\le L .
\end{gathered}
\end{equation}
The first inequality is clear. On $B$ we have $x_i\ge\frac12$, hence $n_0q_i\le4a_i$, which gives the second one, and $T^*_{n_0q_i}(x_i)=(n_0q_i)^2x_i^4/a_i\ge(n_0q_i)^2/(16a_i)$, which gives the third one. The atoms with $a_i>\frac12$ have mass at most $2\tau$, and $n\tau\le n_2^\circ\tau/K_0\le C_{11}L/K_0$. The other atoms $i\in F_1$ have the cost $n_0q_ix_i^2\ln\frac e{a_i}\ge\frac14n_0q_i\ln\frac e{a_i}$. This gives the fourth and the last inequality. The atoms $i\in F_0$ have the cost $n_0q_ix_i^2\vartheta'\ge\frac14n_0q_i\vartheta'$, so that $n_0q(F_0)\le4L/\vartheta'=4L_0$, and $n_0\ge K_0L_0$. This gives the other two.

\emph{The random alternative.} Let $A$ be a random subset of $B$ that contains each $i\in B$ with probability $\hat a_i$, independently, and let $\eta=\sum_F\hat a_iq_i\le c_{10}\tau$. Given $A\ne\emptyset$, let
\[
p_i=\hat a_iq_i\ \text{ for }i\in F,\qquad p_i=(1-\eta)\,\frac{q_i/\hat a_i}{V_A}\ \text{ for }i\in A,\qquad\text{where}\quad V_A=\sum_{i\in A}\frac{q_i}{\hat a_i},
\]
and $p_i=0$ on $B\setminus A$. If $A=\emptyset$, start with $p_i=\hat a_iq_i$ on $F$ and $p_i=0$ on $B$, and add the remaining mass $1-\eta$ to atom $k$. Let $G$ be the event that $q(A)\le\frac\tau2$, and let $P_\Pi$ be the law of $n$ samples from $p$, where $A$ is conditioned on $G$. The overlap of $p$ and $q$ is at most $\eta+q(A)<\tau$, or at most $\eta+q_k$ if $A=\emptyset$. As $n_1>L_0\ge1$, \eqref{eq:n1two} gives $L_0\,b(e^{-1})<\tau$, so that $q_k<\tau/L_0\le0.92\,\tau$. So $P_\Pi$ is a mixture of alternatives.

\emph{The intermediate law.} Let $\bar p_i=\hat a_iq_i/Z_0$ for $i\in F_0$ and $\bar p_i=q_i/Z_0$ for all other $i$, where $Z_0\ge1-q(F_0)\ge\frac12$ is chosen such that $\bar p$ is a distribution. For $z\in[k]^n$ let $N_i$ be the number of entries that are equal to $i$, let $N_B=\sum_BN_i$, and let $Z_B$ be the set of all $i\in B$ with $N_i\ge1$. Let $E$ be the event that $q(Z_B)\le\frac\tau{100}$, and let $W$ be the law $\bar p^n$ conditioned on $E$. Under $\bar p^n$ the mean of $q(Z_B)$ is at most $\sum_Bn\bar p_iq_i\le2\sum_B\lambda_iq_i$, so that $E$ has probability at least $1-200\,c_{10}\ge0.99$. As $\bar p_i\le q_i/Z_0$ and $-\ln(1-u)\le1.4u$ for $0\le u\le\frac12$,
\[
\mathrm{KL}(W\|q^n)\ \le\ \ln\frac1{0.99}+n\ln\frac1{Z_0}\ \le\ 0.011+1.4\,c_{10}L_0\ <\ \frac{L_0}{20} .
\]

\emph{The other relative entropy.} Let $z\in E$. Given $Z_B\subseteq A$, the mean of $q(A)$ is at most $q(Z_B)+\sum_B\hat a_iq_i\le(0.01+c_{10})\tau$, so that $\Pr(G\mid Z_B\subseteq A)\ge0.97$. The event $G$ is decreasing in $A$, and $V_A$ is increasing. By Harris' inequality,
\[
\E[V_A\mid G,\ Z_B\subseteq A]\ \le\ \E[V_A\mid Z_B\subseteq A]\ \le\ 1+\sum_{i\in Z_B}\frac{q_i}{\hat a_i} .
\]
As $\Pr(Z_B\subseteq A)=\prod_{i\in Z_B}\hat a_i$, Jensen's inequality gives
\[
P_\Pi(z)\ \ge\ 0.97\,(1-\eta)^{N_B}\prod_{i\in F}(\hat a_iq_i)^{N_i}\prod_{i\in Z_B}\hat a_i\Big(\frac{q_i}{\hat a_i}\Big)^{N_i}\Big(1+\sum_{i\in Z_B}\frac{q_i}{\hat a_i}\Big)^{-N_B} .
\]
We divide $\bar p^n(z)$ by this. As $\hat a_i^{N_i-1}\le1$ on $Z_B$, and $\ln(1+u)\le u$,
\[
\ln\frac{\bar p^n(z)}{P_\Pi(z)}\ \le\ 0.031+n\ln\frac1{Z_0}+\sum_{F_1}N_i\ln\frac1{\hat a_i}+n\ln\frac1{1-\eta}+n\sum_{i\in Z_B}\frac{q_i}{\hat a_i} .
\]
All terms on the right are non-negative, so their means under $W$ are at most $\frac1{0.99}$ times those under $\bar p^n$. As $\bar p_i\le2q_i$, the latter add up to at most $0.031+1.4c_{10}L_0+2c_{10}L+2c_{10}L+2c_{10}L$ by \eqref{eq:five}. Hence $\mathrm{KL}(W\|P_\Pi)\le0.011+\frac1{0.99}(0.031+8c_{10}L)<\frac{L_1}{20}$, because $L=L_1\ge\ln3$. As at the end of the proof of Lemma~\ref{lem:templgen}, there is no test with $n$ samples. \jmlrQED

\subsection{Conclusion}

\begin{proof}[Proof of Theorem~\ref{thm:largetwo}(b)]
Let $n_1>L_0$. By \eqref{eq:Tscale} we have $n_2\ge L_0\ge1$.

\emph{The case $\alpha\le\beta$.} Then $L=L_0$. By (D), $\nstar\le Cn_2$. If $n_2\ge CL$, then $\nstar\ge cn_2$ by (E). Otherwise $\nstar\ge\frac L{128}\ge cn_2$ by (iii).

\emph{The case $\alpha>\beta$.} For the upper bound let $n=5C_9n_2$. If $n\tau\le L$, then (G) and (H) give $\nstar\le\lceil2n\rceil\le Cn_2$. If $n\tau>L$, then $L/\tau<5C_9n_2$, and (D) and (G) give $\nstar\le Cn_2^\circ\le C'n_2$. For the lower bound, let $C$ be the constant in (F). If $n_2^\circ\ge CL/\tau$, then $\nstar\ge cn_2^\circ\ge cn_2$ by (F). Otherwise (I) applies.
\end{proof}

\paragraph{Fast tests.} Once $n$ and $n_1$ are known, the tests in this appendix can be carried out in near-linear time as well. For (B), (C), (T1), (T2) and (H) this is clear, and for (D) the reasons are those in Section~\ref{sec:upper}. The value of $\tau_0$ is given by a subset sum problem, but we can use $\hat\tau_0=\min\{\tau,q(T)\}$ with $T=\{i:q_i<\tau\}$ instead. Indeed,
\[
\tau_0\ \le\ \hat\tau_0\ \le\ 2\tau_0 .
\]
If $q(T)<\tau$, then $\tau_0=q(T)=\hat\tau_0$. Otherwise add atoms of $T$ one by one until their mass is at least $\tau$. Before the last step the mass was at most $\tau_0$, and the last atom has mass at most $\tau_0$, so that $\tau\le2\tau_0$. If $\tau_0$ is replaced by $\hat\tau_0$ in \eqref{eq:R}, then $R$ does not decrease, and it grows at most by a factor of $2$, because $\ln\frac1{\tau_0}\le\ln\frac2{\hat\tau_0}\le2\ln\frac1{\hat\tau_0}$. The conditions in (B) do not change either: if $\tau_0<\frac\tau2$ or $\hat\tau_0<\frac\tau2$, then $\hat\tau_0=q(T)=\tau_0$.

In Case~1 of (A) and in (T3), sort the observed atoms of $T$ in the order of decreasing $X_i/q_i$ and $(X_i-1)_+/q_i$, respectively, and let $\hat D$ be the shortest initial segment with $q(\hat D)\ge\hat\tau_0$, or the whole list if there is no such segment. Every set $D$ with $q(D)\le\tau_0$ is contained in $T$, and as in \eqref{eq:greedy}, $\hat D$ contains at least as many samples, or repeats, as $D$. So if we use $\hat D$ in place of $D$, every alternative is still rejected with at least the same probability. Each atom of $T$ has mass at most $\tau_0$, so that $q(\hat D)\le3\tau_0$, and also $q(\hat D)<2\tau$. Now consider the errors under $q$. In Case~1, $\hat D$ contains at most $2\tau/t\le0.2n$ atoms of $F$. If at least $0.31n$ samples lie in $F$ and at least $0.9n$ in $\hat D$, then at least $0.21n$ samples lie in $F\cap\hat D$, and at least $0.01n$ of them are repeats. This has probability at most $3^n(3\tau_0)^{n/100}\le\tau_0^{n/500}\le\alpha^2$, because $\tau_0\le3^{-128}$ and $\tau_0^n\le\alpha^{4096}$. For (T3) we get in the same way $3^n(3\tau_0)^{n/64}\le\tau_0^{n/500}\le\alpha^2$.

\paragraph{Example.} Let $\alpha>\beta$ and $2\tau\le\theta\le\frac12$, and let $q$ consist of one atom of mass $\theta$ and of $K$ atoms of mass $(1-\theta)/K$. If $K$ is large enough, depending on the other parameters, then $n_1>L_0$, the light atoms can be hidden at almost no cost, and the heavy atom has to be lowered to less than $\tau$. So
\[
\nstar\ \asymp\ n_2\ \asymp\ \frac{L_1}{\theta\,\min\{\vartheta',\ln(\theta/\tau)\}} .
\]
This shows that both $\vartheta'$ and the logarithm in \eqref{eq:Tstar} matter.

\section{The single formula: proof of Theorem~\ref{thm:one}}\label{app:one}

Let $\tau=1-\eps$, $O(p,x)=\sum_i\min\{p_i,(1-x_i)q_i\}$ and $O_n=\inf_{\cA_n}O$. The sets $\cA_n$ shrink as $n$ grows, so $O_n$ is non-decreasing. Let $N_0$ be $N$ from \eqref{eq:N} if $\eps<\frac12$, and the right side in \eqref{eq:cases}, that is, $L/\ln(1/\tau)+n_1$ or $n_2$, if $\eps\ge\frac12$. We show that $cN_0\le N_*\le CN_0$. Then Theorem~\ref{thm:one} follows from Theorems~\ref{thm:small} and~\ref{thm:large}. We use $H^2(p,q)=\sum_i(\sqrt{p_i}-\sqrt{q_i})^2=2-2\BC(p,q)$, which is twice the $\Hel^2(p,q)$ of Section~\ref{sec:direct}. So $H^2\le2\ln\frac1{\BC}$, and $\ln\frac1{\BC}\le H^2$ if $H^2\le1$.

\subsection{Upper bound: \texorpdfstring{$N_*\le CN_0$}{N* at most C N0}}

Let $n=CN_0$ with a large constant $C$, and let $(p,x)\in\cA_n$. As $O_n$ is non-decreasing, it suffices to show that $O(p,x)\ge\tau$.

\paragraph{Case 1: $\eps<\frac12$, or $n_1>L$, or $\tau>3^{-20}$.} Let $a_i=(1-p_i/q_i)_+$ and $y_i=\max\{a_i,x_i\}$, so that $O(p,x)=\sum_iq_i(1-y_i)$. We first prove
\begin{equation}\label{eq:Xcost}
\sum_{i=1}^kT_{nq_i}(y_i)\ \le\ 20L .
\end{equation}
As $a_i\le2(1-\sqrt{p_i/q_i})_+$, we have $\sum_inq_ia_i^2\le4nH^2(p,q)\le8L$.
\begin{itemize}[leftmargin=*,itemsep=1pt,topsep=2pt]
\item If $a_i\ge x_i$, then $T_{nq_i}(y_i)\le nq_ia_i^2$.
\item If $\frac34<a_i<x_i$, then $T_{nq_i}(y_i)\le nq_i\le2nq_ia_i^2$.
\item If $a_i<x_i$ and $a_i\le\frac34$, then $p_i\ge\frac14q_i$, so $\pi_i\ge\sqrt{p_iq_i}\ge\frac12q_i$ and $T_{nq_i}(y_i)\le n^2q_i^2h(x_i)\le4n^2\pi_i^2h(x_i)$.
\end{itemize}
The sum of these bounds is at most $16L+4L$.

If $\eps\ge\frac12$, then $n_2$ is at most a constant times $N_0$: for $n_1>L$ they are equal, and for $n_1\le L$ we have $n_2\le C_4L$ by Lemma~\ref{lem:few}(d) and $N_0\ge L/\ln(1/\tau)\ge L/22$. So $n>20n_2$ and $G(n)>20L$ for $C$ large, with $G$ from \eqref{eq:G}, and \eqref{eq:Xcost} forces $\sum_iq_i(1-y_i)>\tau$.

If $\eps<\frac12$, we use that $x_1=0$. Lemma~\ref{lem:det} with $B=20L$ gives $\sum_{i\ge2}q_iy_i\le\sqrt{20rL/n}+V(q,n/\sqrt{20L})$. Merging the atoms $2,\dots,k$ does not increase $H^2$, so $\sqrt{1-p_1}\le\sqrt r+\sqrt{2L/n}$ and
\[
q_1y_1=(q_1-p_1)_+\le2\sqrt{2rL/n}+2L/n\le\Delta,
\]
with $\Delta$ as in Appendix~\ref{app:upper}. We continue as there, with $n_0=N$, $K=20$ and $\zeta_0=2^{-8}$. If $n_0s/L\ge\zeta_0$, then \eqref{eq:cond} holds for $C$ large, and
\[
\sum_iq_iy_i\ \le\ \Delta+\sqrt{\frac{20rL}n}+V\Big(q,\frac n{\sqrt{20L}}\Big)\ <\ \sqrt{\frac{Ls}{n_0}}+V\Big(q,\frac{n_0}{\sqrt L}\Big)\ \le\ \eps .
\]
If $n_0s/L<\zeta_0$, then $\sum_{i\ge2}q_iy_i\le r\le\frac\eps8$ as in Appendix~\ref{app:upper}. Together with $n\ge CL/\eps$ this gives $q_1y_1\le\Delta\le32\eps(\frac1{\sqrt{8C}}+\frac1C)\le\frac34\eps$ for $C$ large. In both cases $O(p,x)\ge1-\eps=\tau$.

\paragraph{Case 2: $\eps\ge\frac12$, $n_1\le L$ and $\tau\le3^{-20}$.} Then $n>400n_1$ and $n\ge4L/\ln(1/\tau)$ for $C$ large. Suppose that $O(p,x)<\tau$. Note that $\sum_i\pi_i=1$. For every set $A$ of atoms, the Cauchy--Schwarz inequality gives $\pi(A):=\sum_{i\in A}\pi_i\le\sqrt{p(A)q(A)}\,e^{L/n}$. Let
\[
P=\{i:p_i\le(1-x_i)q_i\},\qquad Y=\{i\notin P:x_i<\tfrac12\},\qquad S=\{i:q_i<b\},
\]
with $b=b(e^{-L/n_1})$, so that $n_1b\ge\tau$. Then $p(P)<\tau$ and $q(Y)<2\tau$, and $e^{L/n}\le\tau^{-1/4}$ gives $\pi(P)+\pi(Y)\le3\tau^{1/4}\le0.02$. By \eqref{eq:quant} $q(S)\le e^{-L/n_1}$, so $\pi(S)\le e^{-L/(2n_1)+L/n}\le e^{-1/4}<0.78$. So the set $W$ of the remaining atoms has $\pi(W)\ge0.2$. On $W$ we have $q_i\ge b$, $x_i\ge\frac12$ and $h(x_i)\ge\frac1{16(1-x_i)}$, and $\sum_W(1-x_i)q_i\le O(p,x)<\tau$. By the Cauchy--Schwarz inequality,
\[
0.04\,b\ \le\ \Big(\sum_W\pi_i\sqrt{q_i}\Big)^2\ \le\ \sum_W\frac{\pi_i^2}{1-x_i}\ \sum_W(1-x_i)q_i\ \le\ \frac{16}n\,\tau\ \le\ \frac{16}n\,n_1b,
\]
where we used the budget $n^2\sum_i\pi_i^2h(x_i)\le n$. This contradicts $n>400n_1$. \jmlrQED

\subsection{Lower bound: \texorpdfstring{$N_*\ge cN_0$}{N* at least c N0}}

If $n\ge1$ and there is a pair $(p,x)\in\cA_n$ with $O(p,x)<\tau$, then $N_*\ge n$, because $O_n$ is non-decreasing. We find such pairs for each of the terms in $N_0$. Terms smaller than $1$ need no proof, because $N_*\ge1$. Let $C_3$ be a large universal constant, which is chosen last.

\paragraph{(i) The terms $L/\eps$, $Ls/\eps^2$ and $L/\ln(1/\tau)$.} Let $x=0$. By Jensen's inequality,
\[
\ln\frac1{\BC(p,q)}\ \le\ \tfrac12\min\{\mathrm{KL}(p\|q),\mathrm{KL}(q\|p)\} .
\]
So if $\TV(p,q)>\eps$, then $N_*$ is at least $2L$ divided by this minimum, provided that the quotient is at least $1$. For $\eps<\frac12$, the alternatives in the proof of Lemma~\ref{lem:easy} (with $\alpha=\beta=\delta$) give $N_*\ge cL/\eps$ and $N_*\ge cLs/\eps^2$. For $\eps\ge\frac12$, those in the proof of Lemma~\ref{lem:few}(c) give $N_*\ge L/\ln\frac1\tau$.

\paragraph{(ii) The term $n_1$ for $\eps\ge\frac12$.} We show that $N_*\ge\frac14\min\{n_1,L\}$. Let $n\ge1$ and $4n\le\min\{n_1,L\}$. Let $B=\{i:q_i\le b(e^{-L/(2n)})\}$ and $p=q(\cdot\mid B)$, and let $x_i=(1-n\pi_i)_+$ for $i\in B\setminus\{1\}$ and $x_i=0$ otherwise. Then $\BC(p,q)=\sqrt{q(B)}\ge e^{-L/(4n)}$ and $\pi=p$. If $x_i>0$, then $h(x_i)\le1/(n\pi_i)$, so $n^2\sum_i\pi_i^2h(x_i)\le n=\min\{n,L\}$. Finally
\[
O(p,x)\ \le\ \sum_{i\in B}n\pi_iq_i+\max_{i\in B}q_i\ \le\ 2n\,b(e^{-L/(2n)})\ <\ \tau,
\]
by the definition of $n_1$, because $1\le2n<n_1$.

\paragraph{(iii) The term $n_2$ for $\eps\ge\frac12$ and $n_2\ge C_3L$.} Let $n_0\in[\frac12n_2,n_2)$ and $\lambda_i=n_0q_i$. As $G(n_0)<L$ and the $T_\lambda$ are continuous, there is $x\in[0,1]^k$ with $\sum_iT_{\lambda_i}(x_i)\le L$ and $\sum_iq_i(1-x_i)<\tau$. Let $D$ consist of atom $1$ and of all $i$ with $T_{\lambda_i}(x_i)=\lambda_ix_i^2$. If atom $1$ is not of the latter kind, then $\lambda_1x_1^2\le(\lambda_1^2h(x_1))^{1/2}\le\sqrt L$. So $\sum_D\lambda_ix_i^2\le2L$. With $z=\sum_Dq_ix_i\le\sqrt{2L/n_0}$ we get $q(D)\le\tau+z\le\frac34$ for $C_3$ large. Let $p_i=q_i(1-x_i)$ on $D$ and $p_i=(1+\eta)q_i$ elsewhere, with $\eta=z/q(D^c)\le4z$. Then
\[
H^2(p,q)\ \le\ \sum_Dq_ix_i^2+\eta^2q(D^c)\ \le\ \frac{10L}{n_0}.
\]
Now replace $x_i$ by $0$ on $D$. For $n=n_0/10\ge L$, the first condition in \eqref{eq:afford} holds. The second holds because $\pi_i\le2q_i$ on $D^c$, so that $n^2\sum_{D^c}\pi_i^2h(x_i)\le4(n/n_0)^2L\le L$. And $O(p,x)\le\sum_iq_i(1-x_i)<\tau$ with the original $x$. So $N_*\ge n_0/10\ge n_2/20$.

\paragraph{(iv) The infimum in \eqref{eq:N} for $\eps<\frac12$.} Let $V(q,n_0/\sqrt L)+\sqrt{Ls/n_0}>\eps$ with $n_0\ge C_3L/\eps$ and $n_0\ge C_3Ls/\eps^2$. Let $x$ attain $V=V(q,n_0/\sqrt L)$, and put $x_1=0$ and $z=\sqrt{Ls/n_0}$. We may assume that $V\le\eps$, as otherwise $(q,x)$ works for $n=n_0$. As in Appendix~\ref{app:lower}, $z\le\eps/\sqrt{C_3}$ and $z/s\le\sqrt{2/C_3}$.

\emph{If $q_1\ge\frac12$}, let $p_1=q_1-z$ and $p_i=(1+\frac zr)q_i$ for $i\ge2$. Then $H^2(p,q)\le3z^2/s=3L/n_0$ and $O(p,x)\le1-z-V<\tau$.

\emph{If $q_1<\frac12$}, then $s=\frac12$. Let $A_0=\{i:x_i\le\frac34\}$. From $\sum_iq_i(1-x_i)=1-V>\frac12$ we get $q(A_0)\ge\frac14$. Adding atoms of $A_0$ in decreasing order gives a set $A\subseteq A_0$ with $\frac18\le q(A)\le\frac12$. Let $\eta=128z$, $p_i=(1-\eta)q_i$ on $A$ and $p_i=\big(1+\eta\frac{q(A)}{q(A^c)}\big)q_i$ on $A^c$, and replace $x_i$ by $x'_i=\frac98x_i$ on $A$. For $i\in A$ we have $\max\{\eta,\frac98x_i\}\ge x_i+\frac\eta{16}$; to see this, consider the cases $x_i\le\frac\eta2$ and $x_i>\frac\eta2$. So
\[
1-O(p,x')\ \ge\ \sum_iq_ix_i+\frac\eta{16}q(A)\ \ge\ V+z\ >\ \eps .
\]
Moreover $H^2(p,q)\le2\eta^2\le CL/n_0$, and $h(\frac98x_i)\le3h(x_i)$ on $A$.

In both cases $\pi_i\le2q_i$ for $C_3$ large. So \eqref{eq:afford} holds for $n=cn_0$ with a small universal $c$, and $n\ge L$ for $C_3$ large. So $N_*\ge cn_0$.

\paragraph{Conclusion.} Let $\eps<\frac12$. If the infimum in \eqref{eq:N} is at most $C_3\max\{L/\eps,Ls/\eps^2\}$, then (i) suffices. Otherwise use (i) and (iv). For $\eps\ge\frac12$ and $n_1\le L$ use (i) and (ii). For $n_1>L$ use (ii) if $n_2<C_3L$, and (iii) otherwise. \jmlrQED

\paragraph{Remark: the two restrictions in the definition of $\cA_n$.} \emph{The condition $x_1=0$.} Let $q=(1-r,r)$ with $r\to0$, and let $L\ll\eps^{-2}$. Then $\nstar\asymp L/\eps$ by Theorem~\ref{thm:small}. Without the condition, the pair $p=q$ with $x_1$ slightly larger than $\eps/(1-r)$ would be allowed for all $n$ up to the order $\sqrt L/\eps^2$, which is much larger. \emph{The budget $\min\{n,L\}$.} Let $q$ be uniform, $\tau\to0$ and $\tau k=L/\ln\frac1\tau\ge2$. Then $\nstar\asymp L/\ln\frac1\tau$ by \eqref{eq:uniflarge}. With the budget $L$ instead, the pair $p=q$ with $x_i=1-\frac\tau3$ for all $i\ge2$, whose overlap is less than $\tau$, would be allowed for all $n$ up to the order $\sqrt{\tau kL}=L/\sqrt{\ln(1/\tau)}$, which is again much larger.

\section{Critical distances: proof of Proposition~\ref{prop:crit}}\label{app:critical}

We prove a more explicit version. Let $0<\zeta<\frac12$ and $\theta=\frac{1+\zeta}{1+3\zeta}$, so that $\theta$ takes every value in $(\frac35,1)$. For $a_{\min}=2^{-\ell}$ let $a_{\max}$ be the largest power of two with $a_{\max}^{1+\zeta}\le r(1-2^{-\zeta})a_{\min}^\zeta$. Let $q$ have one atom of mass $1-r$ and, for every power of two $a\in[a_{\min},a_{\max}]$, $\lceil w_a/a\rceil$ equal atoms of total mass $w_a=w_1a^{-\zeta}$, with $w_1$ such that $\sum_aw_a=r$.

\begin{proposition}\label{prop:expo}
If $\ell$ is large enough, depending on $\zeta$ and $r\in(0,\frac12)$, then for all $\delta\le\frac13$ with $L\le r/a_{\min}$,
\[
\nstar(q,r,\delta)\ \asymp_\zeta\ \Big(\frac Lr\Big)^{\theta}\Big(\frac1{a_{\min}}\Big)^{1-\theta}.
\]
\end{proposition}
\begin{proof}
Implied constants depend on $\zeta$ only. We have $r(1-2^{-\zeta})a_{\min}^\zeta\le w_1\le ra_{\min}^\zeta$. So $w_a\ge a$ for $a\le a_{\max}$, and the atoms at scale $a$ have mass in $[\frac a2,a]$. Write $y_i=1-x_i$ and
\[
\bar V(m)=r-V(q,m)=\min\Big\{\sum_{i\ge2}q_iy_i:\ y\in(0,1]^{k-1},\ m^2\sum_{i\ge2}q_i^2\frac{(1-y_i)^4}{y_i}\le1\Big\}.
\]
Let $a_*=(m^2w_1)^{-1/(1-\zeta)}$, so that $m^2w_1a_*^{1-\zeta}=1$. We claim that $\bar V(m)\lesssim w_1a_*^{-\zeta}$ if $a_*\ge a_{\min}$, and $\bar V(m)\gtrsim w_1a_*^{-\zeta}$ if $a_{\min}\le a_*\le\frac12a_{\max}$.

For the upper bound take $y=\min\{1,K\sqrt{a/a_*}\}$ at scale $a\le a_*$, and $y=1$ if $a>a_*$. The left side of the constraint is at most
\[
\frac{m^2}K\sum_{a\le a_*}aw_a\sqrt{\frac{a_*}a}=\frac{m^2w_1\sqrt{a_*}}K\sum_{a\le a_*}a^{1/2-\zeta}\le\frac{m^2w_1a_*^{1-\zeta}}{K(1-2^{\zeta-1/2})}=1\quad\text{for }K=\frac1{1-2^{\zeta-1/2}},
\]
and $\sum q_iy_i\le\sum_{a>a_*} w_1a^{-\zeta}+K\sum_{a\le a_*} w_1a^{1/2-\zeta}a_*^{-1/2}\lesssim w_1a_*^{-\zeta}$.

For the lower bound take the scale $a\in[a_*,2a_*)$, and let $\bar y$ be the average of $y$ over it. By convexity of $(1-y)^4/y$, $m^2\cdot\frac a2w_a\frac{(1-\bar y)^4}{\bar y}\le1$, and $m^2aw_a=m^2w_1a^{1-\zeta}\ge1$. So $(1-\bar y)^4\le2\bar y$ and $\bar y\ge\frac15$. Hence $\bar V(m)\ge\frac15w_a\gtrsim w_1a_*^{-\zeta}$.

So $\bar V(m)\asymp w_1^{1/(1-\zeta)}m^{2\zeta/(1-\zeta)}$ as long as $a_*$ is in this range. With $\eps=s=r$ and $n=m\sqrt L$, the condition in \eqref{eq:N} reads $r\sqrt L\le m\,\bar V(m)^2$. The right side is increasing in $m$. So it suffices to test the condition at a large and at a small constant multiple of
\[
m_0=(r\sqrt L)^{(1-\zeta)/(1+3\zeta)}\, w_1^{-2/(1+3\zeta)},
\]
where
\[
a_*=\Big(\frac{w_1^3}{r^2L}\Big)^{1/(1+3\zeta)}\asymp\Big(\frac{ra_{\min}^{3\zeta}}L\Big)^{1/(1+3\zeta)} .
\]
At both multiples $a_*\ge a_{\min}$ if $L\le c\,r/a_{\min}$ with $c=c(\zeta)$ small. Also $a_*\le\frac12a_{\max}$ if $L\ge1$ and $\ell$ is large, because $a_{\max}\asymp(ra_{\min}^\zeta)^{1/(1+\zeta)}$ and $\frac{3\zeta}{1+3\zeta}>\frac\zeta{1+\zeta}$. So the infimum in \eqref{eq:N} is $\asymp m_0\sqrt L\asymp(L/r)^\theta a_{\min}^{-(1-\theta)}$, and this is at least $L/r=L/\eps$ since $L\le r/a_{\min}$. For $c\,r/a_{\min}\le L\le r/a_{\min}$, where $c\,r/a_{\min}\ge1$ for $\ell$ large, recall from the lines before \eqref{eq:third} that the infimum in \eqref{eq:N} is non-decreasing in $L$ and grows by at most a factor $\omega$ when $L$ grows by a factor $\omega\ge1$. Theorem~\ref{thm:small} concludes the proof.
\end{proof}

\paragraph{Proof of Proposition~\ref{prop:crit}.} Given $\theta$, $r$ and $L_{\max}$, define $\zeta$ by $\theta=\frac{1+\zeta}{1+3\zeta}$, and choose $\ell$ in Proposition~\ref{prop:expo} so large that also $r/a_{\min}\ge L_{\max}$. The claim holds with $n_0=r^{-\theta}a_{\min}^{-(1-\theta)}$. As the smallest atoms of $q$ have mass between $\frac12a_{\min}$ and $a_{\min}$, the price of confidence is $L^\theta$ until $L$ is as large as the ratio of $r$ to the mass of the smallest atoms.

\paragraph{Below the critical distance.} At $\eps=(1-\gamma)r$ with a fixed $\gamma\in(0,1)$, the same references have
\[
N\ \asymp_{\gamma,\zeta}\ \max\Big\{\sqrt{\frac L{ra_{\min}}},\ \frac Lr\Big\},
\]
so the exponent of $L$ is first $\frac12$ and then $1$. Indeed, $V(q,m)\le(1-\gamma)r$ means that $\bar V(m)\ge\gamma r$. Then the upper bound on $\bar V$ gives $a_*\lesssim_{\gamma,\zeta}a_{\min}$, that is, $m\gtrsim_{\gamma,\zeta}(ra_{\min})^{-1/2}$. In the other direction, \eqref{eq:holder} with $J=k$ bounds $V(q,m)$ by $m^{-1/2}\big(\sum_{i\ge2}q_i^{2/3}\big)^{3/4}$, which here is $\lesssim_\zeta r^{3/4}(m^2a_{\min})^{-1/4}$. Our constants in the display for $N$ grow without bound as $\zeta\to0$, and those in Proposition~\ref{prop:expo} as $\zeta\to\frac12$, that is, as $\theta\to\frac35$. The exponent $\frac35$ itself is attained by a nearly uniform tail \citep{TPLab26}; see \eqref{eq:tplab}.

\section{Known cases and Zipf's law}\label{app:special}

We derive the known results from Theorems~\ref{thm:small} and~\ref{thm:large}. Together with the numerical comparison in Appendix~\ref{app:num}, this is also a check of our formulas. Recall that $L\ge\ln3$. For $\eps\ge\frac12$ we use the quantity $M$ from \eqref{eq:M}, which is defined for every $q$ and every $\tau\in(q_k,\frac12]$. By Theorem~\ref{thm:large} and its proof, $\nstar\asymp M$, and \eqref{eq:cases} holds with $M$ in place of $\nstar$.

\subsection{Constant \texorpdfstring{$\delta$}{delta}}

Let $\delta=\frac13$. For $\eps<\frac12$, \eqref{eq:third} gives $\nstar\asymp\frac1\eps+\inf\{n:V(q,n)+\sqrt{s/n}\le\eps\}$, and \eqref{eq:const} puts this into closed form. For $\eps\ge\frac12$, we have $n_1\ge1$ and $L=\ln3$, so that $0.91\,n_2\le M\le n_2$ and $\nstar\asymp n_2$. So Theorems~\ref{thm:small} and~\ref{thm:large} contain a characterization for constant error, which is due to \citet{Qin26}, \citet{ProofRush26inst}, \citet{TPLab26} and \citet{Dewas26} in different forms. The functional of \citet{Qin26} is closest to ours. It is \eqref{eq:V} with $x^4/(1-x^4)$ in place of $h(x)$ (over all atoms if $q_1\le\frac34$), together with a term $\sqrt{r/n}$ inside $\eps$ if $q_1>\frac34$ and $\eps\le r$; for larger $\eps$ it has other branches.

If all coordinates of the maximizer in \eqref{eq:V} are at most $\frac12$, then $n$ has to be of the order $\norm{(q_2,\dots,q_k)}_{2/3}/\eps^2$, as in regime (i) of Section~\ref{sec:closed}. This is the main term of \eqref{eq:vv}, where the lightest atoms, of total mass of order $\eps$, are removed first. The factor $1/(1-x)$ in $h$ takes the place of this removal.

\subsection{Uniform references}

Let $q_i=\frac1k$ for all $i$.

\paragraph{Distances below one half.} Here $s=\frac12$. We claim that $N\asymp(\sqrt{kL}+L)/\eps^2$, which is \eqref{eq:unif}. By symmetry and convexity, the maximum in \eqref{eq:V} is attained when all $x_i$ are equal to some $x$. So
\begin{equation}\label{eq:unifV}
V(q,m)=\frac{k-1}kx\qquad\text{with}\qquad h(x)=\frac{k^2}{m^2(k-1)} .
\end{equation}
\emph{Upper bound.} We have $V\le x\le h(x)^{1/4}\le(2k/m^2)^{1/4}$. With $m=n/\sqrt L$ this is at most $\frac\eps2$ if $n\ge6\sqrt{kL}/\eps^2$, and $\sqrt{L/(2n)}\le\frac\eps2$ if $n\ge2L/\eps^2$. \emph{Lower bound.} Let $n$ satisfy the condition in \eqref{eq:N}. Then $\sqrt{L/(2n)}\le\eps$, so $n\ge L/(2\eps^2)$. Also $x\le\frac k{k-1}\eps$. If $\eps\le\frac18$, then $x\le2\eps\le\frac14$ and $h(x)\le2x^4\le32\eps^4$, so that $m^2\ge k/(32\eps^4)$ and $n\ge\sqrt{kL}/(6\eps^2)$. If $\frac18<\eps<\frac12$ and $k\ge3$, then $x\le\frac34$ and $h(x)\le1.27$, so that $n\ge\sqrt{kL}/1.13\ge c\sqrt{kL}/\eps^2$. If $k=2$, then $\sqrt{kL}\le\sqrt2L$, and the bound $n\ge L/(2\eps^2)$ suffices.

\paragraph{Distances at least one half.} Let $\frac1k<\tau\le\frac12$. We claim that
\begin{equation}\label{eq:uniflarge}
M\ \asymp\ \frac L{\ln(1/\tau)}+\min\big\{\tau k,\sqrt{\tau kL}\big\}.
\end{equation}
Since $b\equiv\frac1k$, we have $n_1=\tau k$. To find $n_2$, recall the convex function $g_\lambda$ with $g_\lambda\le T_\lambda\le2g_\lambda$ from the end of Appendix~\ref{app:large}, which is also non-decreasing. With $\lambda=\frac nk$ and $G$ from \eqref{eq:G}, Jensen's inequality gives
\[
\tfrac12kT_\lambda(1-\tau)\ \le\ kg_\lambda(1-\tau)\ \le\ G(n)\ \le\ kT_\lambda(1-\tau),
\]
and $kT_\lambda(1-\tau)$ is between $\frac1{16}\min\{n,\frac{n^2}{\tau k}\}$ and $\min\{n,\frac{n^2}{\tau k}\}$, because $1-\tau\ge\frac12$. So $n_2\asymp\max\{L,\sqrt{\tau kL}\}$. If $\tau k\le L$, then \eqref{eq:cases} gives $M\asymp\frac L{\ln(1/\tau)}+\tau k$, and the minimum in \eqref{eq:uniflarge} is $\tau k$. If $\tau k>L$, then $M=n_2\asymp\sqrt{\tau kL}$, the minimum in \eqref{eq:uniflarge} is $\sqrt{\tau kL}$, and $\frac L{\ln(1/\tau)}\le1.5\sqrt{\tau kL}$.

This shows that the lower bound in \eqref{eq:twosided} can fail for $\eps\ge\frac12$. Let $\ln3\le u\le L$ and $\ln\frac ku\ge\frac Lu$, and let $\eps=1-\frac uk$. Then \eqref{eq:uniflarge} gives $\nstar(q,\eps,\delta)\asymp u$ and $\nstar(q,\eps,\frac13)\asymp\sqrt u$, and $u$ is much smaller than $\sqrt{Lu}$ if $u\ll L$.

\subsection{The worst case over the reference}

\citet{ProofRush26worst} determined $\sup_q\nstar(q,\eps,\delta)$ over all $q$ on $[k]$. We recover it as follows.

\paragraph{Distances below one half.} By \eqref{eq:holder} with $J=k$ and since $\sum_iq_i^{2/3}\le k^{1/3}$, every $q$ satisfies $V(q,\frac n{\sqrt L})\le(kL/n^2)^{1/4}$. This is at most $\frac\eps2$ if $n\ge4\sqrt{kL}/\eps^2$. As $s\le\frac12$, we get $N\le C(\sqrt{kL}+L)/\eps^2$ for every $q$, and the uniform reference attains this order by \eqref{eq:unif}.

\paragraph{Distances at least one half.} Let $0<\tau\le\frac12$ and $a=L/(\tau k)$. We claim that the maximum of $M$ over all $q$ on $[k]$ with $q_k<\tau$ is
\begin{equation}\label{eq:worst}
\asymp\ \sqrt{\tau kL}\ \text{ if }a\le1,\qquad\text{and}\qquad\asymp\ 1+\frac L{\min\{\ln(2+a),\,\ln(1/\tau)\}}\ \text{ if }a>1 .
\end{equation}

\emph{Upper bound.} We first show that $n_2\le C\max\{L,\sqrt{\tau kL}\}$ for every $q$. Let $B=\{i:q_i\ge\frac1{4k}\}$, so that $q(B)\ge\frac34$. Let $\sum_iq_i(1-x_i)\le\tau$. Then $\sum_B(1-x_i)\le4k\tau$ and $\sum_Bq_ix_i\ge\frac34-\tau\ge\frac14$. So $Z:=n\sum_Bq_ix_i^2\ge\frac n{16}$ by the Cauchy--Schwarz inequality. As $g_\lambda(x)=(\lambda x^2)^2/(1-x+\lambda x^2)$, a second application of this inequality gives
\[
\sum_{i\in B}T_{nq_i}(x_i)\ \ge\ \sum_{i\in B}g_{nq_i}(x_i)\ \ge\ \frac{Z^2}{4k\tau+Z}\ \ge\ \frac12\min\Big\{Z,\frac{Z^2}{4k\tau}\Big\} .
\]
This is at least $L$ if $n\ge C\max\{L,\sqrt{\tau kL}\}$. For $a\le1$ the claimed upper bound follows, because $M\le n_2$.

Now let $a>1$. As $[k]$ has only $k$ atoms, \eqref{eq:quant} implies that $b(\gamma)>\gamma/k$. So $nb(e^{-L/n})\ge\tau$ holds as soon as $ne^{-L/n}\ge\tau k$. For $n=2L/\ln(ea)$ this condition reads $\frac12\ln(ea)+\ln\big(\frac12\ln(ea)\big)\le\ln a$, or $\sqrt e\,(1+\ln a)\le2\sqrt a$. It is true for all $a\ge1$, since $2e^{t/2}-\sqrt e(1+t)$ is convex in $t=\ln a$ with minimum $0$ at $t=1$. As $n\mapsto nb(e^{-L/n})$ is non-decreasing, we get $n_1\le\max\{1,2L/\ln(ea)\}$. If $n_1\le L$, then \eqref{eq:cases} gives $M\le C\big(1+\frac L{\ln(1/\tau)}+\frac L{\ln(ea)}\big)$. If $n_1>L$, then $\ln(ea)<2$, and $M=n_2\le CL$ is bounded in the same way. Finally $\ln(2+a)\le1.1\ln(ea)$ for $a\ge1$.

\emph{Lower bound.} If $a\le1$, then $\tau k\ge L>1$, and the uniform reference attains the order $\sqrt{\tau kL}$ by \eqref{eq:uniflarge}. Let $a>1$. For every $q$ with $q_k<\tau$ we have $M\ge c(1+L/\ln(1/\tau))$ by \eqref{eq:cases} and $n_2\ge L$. This suffices if $\tau\ge\frac14$. For $\tau<\frac14$ let $q$ have one atom of mass $1-r$ with $r=\frac1{2+2a}<\frac14$ and $k-1$ atoms of mass $\frac r{k-1}$. Since $a\tau=\frac Lk$, we have $\frac{(k-1)\tau}r\ge\frac{2(k-1)L}k\ge L>1$, so that $q_k<\tau$. By \eqref{eq:heavy} below, with $d=k-1$, $M\ge c\min\{L/\ln\frac1r,\,L\}\ge c'L/\ln(2+a)$.

\subsection{One heavy atom and light atoms of bounded mass}\label{app:tplab}

Let $q$ have one atom of mass $1-r\ge\frac12$ and $d$ other atoms, each of mass at most $\frac{2r}d$. This is the family of \citet{TPLab26}. Put $A=d^{2/5}L^{3/5}$. They show that, for $\eps\le\frac34$, $\eps<1-q_k$ and $\delta\le\frac1{16}$,
\begin{equation}\label{eq:tplab}
\nstar\ \asymp\ \begin{cases}
\frac r{\eps^2}\big(\sqrt{dL}+L\big) & \text{if }\eps\le\frac r2,\\[2pt]
\frac1r\big(L+A+\sqrt{dL(1-\eps/r)}\,\big) & \text{if }\frac r2<\eps\le r,\\[2pt]
\frac1r\big(L+\min\{A,\,L(\eps/r-1)^{-2}\}\big) & \text{if }r<\eps<2r,\\[2pt]
\frac L\eps & \text{if }\eps\ge2r .
\end{cases}
\end{equation}
We derive this from Theorems~\ref{thm:small} and~\ref{thm:large}, and then turn to $\eps>\frac34$.

For $d\ge L$, \eqref{eq:tplab} shows how the price of confidence rises from $\sqrt L$ to $L$ near the critical distance $\eps=r$. The terms $\sqrt{dL(1-\eps/r)}$, $A$ and $L(\eps/r-1)^{-2}$ are of the same order if $|\eps/r-1|$ is of order $(L/d)^{1/5}$, so this is the relative width of the window. With two error probabilities, $\vartheta\ge1$ and equal light atoms, Theorem~\ref{thm:two} shows in the same way that, at $\eps=r<\frac12$, the term $A$ is divided by $\min\{\vartheta,\ln(e+d/L)\}^{2/5}$.

\paragraph{Distances below one half.} We have $V(q,m)=rx$ with
\[
\frac d{2m^2r^2}\ \le\ h(x)\ \le\ \frac d{m^2r^2} .
\]
The first inequality follows by choosing all $x_i$ equal, since $\sum_{i\ge2}q_i^2\le\frac{2r^2}d$. For the second one, note that $\sqrt h$ is convex, so that $(u,y)\mapsto u^2h(y/u)$ is convex, as the square of the perspective of $\sqrt h$. By Jensen's inequality, a maximizer in \eqref{eq:V} satisfies $\frac1{m^2}\ge\sum_{i\ge2}q_i^2h(x_i)\ge\frac{r^2}dh(V/r)$. Let $t=nr$ and $u=\eps/r$. Here $s=r$, so the condition in \eqref{eq:N} reads
\begin{equation}\label{eq:tcond}
x+\sqrt{L/t}\ \le\ u,\qquad\text{where}\qquad\frac{dL}{2t^2}\ \le\ h(x)\ \le\ \frac{dL}{t^2},
\end{equation}
and $N=\frac1r(\frac Lu+t_0)$, where $t_0$ is the least $t$ with \eqref{eq:tcond}. At $t=t_0$ there is equality.

\emph{Let $u\le\frac34$.} At $t_0$ we have $x\le\frac34$, so that $x^4\le h(x)\le4x^4$, and $x\ge\frac u2$ or $\sqrt{L/t_0}\ge\frac u2$. So $t_0\le4(\sqrt{dL}+L)/u^2$. Conversely, $x\le u$ gives $t_0\ge\sqrt{dL}/(3u^2)$, and $t_0\ge L/u^2$. Hence $N\asymp(\sqrt{dL}+L)/(ru^2)$. This is the first case of \eqref{eq:tplab}, and for $\frac12<u\le\frac34$ it is also the second one, because $A\le\sqrt{dL}+L$.

\emph{Let $\frac34<u<2$.} Put $z=1-x$. From $\min\{\frac12,\frac1{16h(x)}\}\le1-x\le\min\{1,\frac1{h(x)}\}$ we get
\[
\min\Big\{\frac12,\frac{t^2}{16dL}\Big\}\ \le\ z\ \le\ \min\Big\{1,\frac{2t^2}{dL}\Big\},
\]
and \eqref{eq:tcond} reads $z\ge(1-u)+\sqrt{L/t}$. For $u\le1$, this is true if $t$ is at least $16L$, $4A$ and $\sqrt{32dL(1-u)}$, because then $\sqrt{L/t}\le\frac14$, $\frac{t^2}{16dL}\ge2(1-u)$ and $\frac{t^2}{16dL}\ge2\sqrt{L/t}$. Conversely, at $t_0$ we have $1\ge\sqrt{L/t_0}$, $2t_0^2\ge dL(1-u)$ and $2t_0^{5/2}\ge dL^{3/2}$. So $t_0\asymp L+A+\sqrt{dL(1-u)}$. If $u>1$, put $y=u-1<1$. Then the condition is true if $t\ge L/y^2$, and also if $t\ge\max\{16L,4A\}$. Conversely, at $t_0$ either $y\ge\frac12\sqrt{L/t_0}$, that is $t_0\ge\frac L{4y^2}$, or $z\ge\frac12\sqrt{L/t_0}$, which implies $t_0\ge\frac L4$ and $4t_0^{5/2}\ge dL^{3/2}$. So $t_0\asymp L+\min\{A,L/y^2\}$. As $\frac Lu\le\frac43L$, we obtain the second and the third case of \eqref{eq:tplab}.

\emph{Let $u\ge2$.} Then $V\le r\le\frac\eps2$, and $\sqrt{Lr/n}\le\frac\eps2$ for $n\ge\frac{2L}\eps$. So $\frac L\eps\le N\le\frac{3L}\eps$.

\paragraph{Distances between $\frac12$ and $\frac34$.} Let $\frac12\le\eps\le\frac34$ and $q_k<\tau$. Now $\ln\frac1\tau\le\ln4$, so that $0.72\,n_2\le M\le n_2$. We show that $n_2$ has the order of \eqref{eq:tplab}, that is, $L$ if $\eps\ge2r$, and $L+\min\{A,L/y^2\}$ with $y=\frac\eps r-1$ if $\eps<2r$; in this case $\frac14<r\le\frac12$ and $0\le y<1$.

\emph{Upper bound.} Let $x\in[0,1]^k$ with $\sum_iq_ix_i\ge\eps$ and $\sum_iT_{nq_i}(x_i)<L$, and put $X=\frac1r\sum_{i\ge2}q_ix_i\le1$. Then $q_1x_1\ge\eps-rX$. For $w=nq_1x_1^2\ge n(\eps-rX)^2$ we have $\min\{w,w^2\}\le T_{nq_1}(x_1)<L$, and hence $w<L$ and $\eps-rX<\sqrt{L/n}$. If $\eps\ge2r$, then $\eps-rX\ge\frac\eps2\ge\frac14$ and $n<16L$. If $\eps<2r$, then $\eps-rX=r(y+1-X)$, so that $y+(1-X)<4\sqrt{L/n}$. This implies $n<16L/y^2$. It remains to show that $n\le C(L+A)$. Let $n\ge128L$, so that $1-X<4\sqrt{L/n}<\frac12$. Let $B$ be the set of all $i\ge2$ with $q_i\ge\frac r{4d}$. The other light atoms have total mass at most $\frac r4$. So $\sum_Bq_ix_i\ge\frac r4$, and $Z:=n\sum_Bq_ix_i^2\ge\frac{nr}{16}\ge\frac n{64}$. Moreover, $\sum_B(1-x_i)\le\frac{4d}r\,r(1-X)\le16d\sqrt{L/n}$. As in the previous subsection, we get
\[
L\ >\ \sum_{i\in B}T_{nq_i}(x_i)\ \ge\ \frac{Z^2}{\sum_B(1-x_i)+Z}\ \ge\ \frac12\min\Big\{Z,\ \frac{Z^2\sqrt n}{16d\sqrt L}\Big\} .
\]
As $Z\ge2L$, this gives $n^{5/2}\le2^{17}dL^{3/2}$, that is, $n\le112A$.

\emph{Lower bound.} We have $n_2\ge L$, and this suffices if $\eps\ge2r$ or $d\le L$, since $A\le L$ for $d\le L$. Let $\eps<2r$, $d>L$ and $n\le\frac14\min\{A,L/y^2\}$. Put $z=\frac{n^2}{dL}\le\frac1{16}$, $x_i=1-z$ for $i\ge2$, and $x_1=r(y+z)/q_1$, which is at most $1$ because $\eps+rz\le1$. Then $\sum_iq_ix_i=\eps$. The light atoms cost at most $n^2\frac{2r^2}d\cdot\frac1z=2r^2L\le\frac L2$. Atom $1$ costs at most $nr^2(y+z)^2/q_1\le n(y^2+z^2)\le\frac L4+\frac{n^5}{d^2L^2}\le\frac L4+\frac L{1024}$. So the total cost is less than $L$, and $n_2\ge n$.

\paragraph{Distances above $\frac34$.} Now all light atoms have mass between $\frac r{2d}$ and $\frac{2r}d$. Let $q_k<\tau<\frac14$. We claim that
\begin{equation}\label{eq:heavy}
M\ \asymp\ 1+\min\Big\{\frac L{\ln(1/\max\{r,\tau\})},\ \frac L{\ln(1/\tau)}+\frac{d\tau}r\Big\},
\end{equation}
which is the formula of \citet{TPLab26} in this range.
First, $L\le n_2\le32L$: if $\sum_iq_i(1-x_i)\le\tau$, then $1-x_1\le2\tau<\frac12$, and as $T_\lambda(x)\ge\lambda x^4$ for $\lambda\ge1$, $G(n)\ge T_{nq_1}(x_1)\ge\frac n{32}$ for $n\ge2$. Second, if $\gamma\ge r$, then $b(\gamma)=1-r\ge\frac12>\tau$. If $\gamma<r$, then $\frac r{2d}\le b(\gamma)\le\frac{2r}d$. As $e^{-L/n}\ge r$ is equivalent to $n\ge L/\ln\frac1r$, the definition \eqref{eq:n1} gives
\[
n_1\ \asymp\ \max\Big\{1,\ \min\Big\{\frac L{\ln(1/r)},\frac{d\tau}r\Big\}\Big\} .
\]
So $M\asymp\min\{L,\frac L{\ln(1/\tau)}+n_1\}$. Here $1\le L$, and both $\frac L{\ln(1/\tau)}$ and $\frac L{\ln(1/r)}$ are at most $1.5L$. Hence the outer minimum with $L$ can be omitted, and
\[
M\ \asymp\ 1+\min\Big\{\frac L{\ln(1/\tau)}+\frac L{\ln(1/r)},\ \frac L{\ln(1/\tau)}+\frac{d\tau}r\Big\},
\]
which is the claim, since the sum of the first two terms is of the order of the larger one.

\subsection{Zipf's law}

Let $q_i=1/(iH)$ for $i\le k$ with $H=\sum_{i\le k}1/i$, and note that $\ln k\le H\le\min\{1+\ln k,3\ln k\}$. We determine $\nstar$ for all $k$ and $\delta$.

\begin{proposition}[Zipf's law]\label{prop:zipf}
Let $k_\eps=k^{1-\eps}$ and
\begin{equation}\label{eq:zipf}
F=\sqrt{Lk_\eps}\,\max\Big\{\ln k,\frac1{\eps^2\ln k}\Big\}+L\,\max\Big\{\frac1\eps,\ \frac{\ln k}{\ln(e+L\ln^2k/k_\eps)}\Big\}^2 .
\end{equation}
\begin{enumerate}[label=(\alph*),leftmargin=*,itemsep=1pt,topsep=2pt]
\item For all $k\ge2$, $0<\eps<\frac12$ and $\delta\le\frac13$ we have $\nstar(q,\eps,\delta)\asymp F$.
\item For $\frac12\le\eps<1-q_k$ and $\delta\le\frac13$ we have $\nstar(q,\eps,\delta)\asymp_\eps F$, with constants that depend on $\eps$ only.
\end{enumerate}
\end{proposition}

We first estimate the hiding capacity. For real $\rho>0$ we claim that
\begin{equation}\label{eq:zipfV}
H\,V(q,H\sqrt\rho)\le\max\Big\{0,\ln\frac k\rho\Big\}+3.3,\qquad H\,V(q,H\sqrt\rho)\ge\ln\frac k\rho-3.1\ \text{ if }\rho\ge1,
\end{equation}
and that the first inequality remains true if atom $1$ is included in \eqref{eq:V}.

\emph{Upper bound.} For $\rho<1$ use $HV\le H\le1+\ln k$. Let $\rho\ge1$. The atoms $i>\rho$ have mass at most $\frac1H(1+\ln\frac k\rho)$ if $\rho\le k$, and there are none if $\rho>k$. For the other ones, H\"older's inequality gives, as in the proof of \eqref{eq:holder} with $m=H\sqrt\rho$,
\[
\sum_{i\le\min\{\rho,k\}}q_ix_i\ \le\ m^{-1/2}\Big(\sum_{i\le\rho}q_i^{2/3}\Big)^{3/4}\ \le\ \frac{(3\rho^{1/3})^{3/4}}{\sqrt{mH}}\ =\ \frac{3^{3/4}}H\ <\ \frac{2.3}H .
\]
\emph{Lower bound.} Let $a=6\rho$, $x_i=1-\frac12\sqrt{a/i}$ for $i\ge a$, and $x_i=0$ for the other $i$. As $h(x)\le\frac1{1-x}$,
\[
\sum_iq_i^2h(x_i)\ \le\ \frac2{H^2\sqrt a}\sum_{i\ge a}i^{-3/2}\ \le\ \frac2{H^2a}\Big(\frac1a+2\Big)\ \le\ \frac{4.4}{H^2a}\ \le\ \frac1{H^2\rho},
\]
so $x$ is admissible for $m=H\sqrt\rho$. Moreover $H\sum_iq_ix_i\ge\ln\frac k{a+1}-\frac12(\frac1a+2)\ge\ln\frac k\rho-\ln7-1.1$.

\medskip
\begin{proof}[Proof of Proposition~\ref{prop:zipf}(a)]
By Theorem~\ref{thm:small} we have to show $N\asymp F$. Note that $s\ge\frac13$ and $k_\eps\ge\sqrt k$. For $n>0$ let $\rho=n^2/(LH^2)$, so that $n/\sqrt L=H\sqrt\rho$. Let $R=LH^2/k_\eps$ and $w=\min\{\eps\ln k,\,\ln(e+R)\}$.

\emph{Case 1: $\eps\ln k\ge8$.} Now $w\ge1$ and $\max\{\ln k,\frac1{\eps^2\ln k}\}=\ln k$. As $\ln k\le H\le3\ln k$, we have to show that $N\asymp F':=H\sqrt{Lk_\eps}+LH^2/w^2$.

For the upper bound let $n=KF'$, where $K$ is a large universal constant. This implies that $\rho\ge K^2k_\eps\max\{1,R/w^4\}$. As $w\le\ln(e+R)$, there is a universal $c>0$ with $\max\{1,R/w^4\}\ge c\sqrt{e+R}$. So $\ln\frac\rho{k_\eps}\ge\ln(cK^2)+\frac12w\ge3.3+\frac12w$, if $K$ is large, and also $\eps\ln k\ge3.3+\frac12\eps\ln k\ge3.3+\frac12w$. As $\ln k_\eps=(1-\eps)\ln k$, \eqref{eq:zipfV} yields
\begin{equation}\label{eq:zipfup}
\eps H-H\,V(q,H\sqrt\rho)\ \ge\ \min\Big\{\eps\ln k,\ln\frac\rho{k_\eps}\Big\}-3.3\ \ge\ \frac w2\ \ge\ \frac w{\sqrt K}\ \ge\ H\sqrt{\frac Ln} .
\end{equation}
So the condition in \eqref{eq:N} holds for this $n$. Since $w\le\eps H$, we also have $\frac L\eps\le\frac{LH^2}{w^2}$, and therefore $N\le(K+1)F'$.

For the lower bound let $n$ satisfy the condition in \eqref{eq:N}. First, $V(q,H\sqrt\rho)\le\eps$, where $\eps H\le\eps\ln k+\frac12$. As $V$ is non-increasing in $m$, \eqref{eq:zipfV} gives $\ln(\max\{\rho,1\}/k_\eps)\ge-3.6$. Because of $k_\eps\ge\sqrt k\ge e^8$ this implies $\rho\ge e^{-3.6}k_\eps$, that is, $n\ge e^{-1.8}H\sqrt{Lk_\eps}$. Second, the same estimates give
\[
H\sqrt{\frac L{3n}}\ \le\ \eps H-H\,V(q,H\sqrt\rho)\ \le\ \min\Big\{\eps\ln k,\ln\frac\rho{k_\eps}\Big\}+3.6 .
\]
If $n<LH^2/w^2$, then $\rho<LH^2/w^4\le Rk_\eps$, so the minimum is at most $w$, and since $w\ge1$, we get $H\sqrt{L/(3n)}\le4.6\,w$ and $n\ge LH^2/(64w^2)$. So $N\ge cF'$.

\emph{Case 2: $\eps\ln k<8$.} Now $k_\eps\ge e^{-8}k$, and $F\asymp\frac{\sqrt{Lk}}{\eps^2H}+\frac L{\eps^2}$. By \eqref{eq:holder} with $J=k$, $V(q,m)\le(3^{3/2}\sqrt k/(mH))^{1/2}$, which is at most $\frac\eps2$ for $m\ge21\sqrt k/(\eps^2H)$. This proves $N\le CF$. Conversely, let $n$ satisfy the condition in \eqref{eq:N}. Then $n\ge Ls/\eps^2\ge L/(3\eps^2)$. If $\eps H<\frac15$, let $x_i=2.2\,\eps H(i/k)^{1/3}\le\frac12$ for $i\ge2$. As $\sum_{2\le i\le k}i^{-2/3}\ge(k-1)k^{-2/3}\ge\frac12k^{1/3}$, we have $\sum_{i\ge2}q_ix_i\ge1.1\,\eps$, while $\sum_{i\ge2}q_i^2h(x_i)\le2\sum_{i\ge2}q_i^2x_i^4\le141\,\eps^4H^2/k$. Hence $V(q,m)>\eps$ for $m\le\sqrt k/(12\eps^2H)$, and $n\ge\sqrt{Lk}/(12\eps^2H)$. If $\eps H\ge\frac15$, then \eqref{eq:zipfV} and $\eps H\le8.5$ show that $V(q,H\sqrt\rho)>\eps$ for $1\le\rho<e^{-12}k$. So either $k\le e^{12}$, and $n\ge L/(3\eps^2)$ suffices, or $n\ge e^{-6}H\sqrt{Lk}\ge e^{-6}\sqrt{Lk}/(25\,\eps^2H)$.
\end{proof}

\begin{proof}[Proof of Proposition~\ref{prop:zipf}(b)]
Fix $\eps\in[\frac12,1)$. By Theorem~\ref{thm:large}, $\nstar\asymp M$, and by definition, $\min\{1,1/\ln\frac1\tau\}\,n_2\le M\le n_2$. As long as $k$ is bounded in terms of $\eps$, both $n_2$ and $F$ are of order $L$, up to factors that depend on $\eps$, because $L\le n_2\le C\max\{L,\sqrt{\tau kL}\}$, as shown after \eqref{eq:worst}. So we may assume that $k$ is sufficiently large, depending on $\eps$. We define $\rho$, $R$, $w$ and $F'$ as before. Again $w\ge1$ and $F'\asymp F$, and we show that $n_2\asymp_\eps F'$.

\emph{Upper bound.} Let $n=KF'$ with $K$ as in part (a), and let $\sum_iT_{nq_i}(x_i)<L$. As in Lemma~\ref{lem:det}, now with atom $1$, we have $\sum_iq_ix_i<\sqrt{L/n}+V$, where atom $1$ is included in $V=V(q,H\sqrt\rho)$. By \eqref{eq:zipfup}, which holds for all $\eps\in(0,1)$ with $\eps\ln k\ge8$, this is at most $\eps$. So $n_2\le n$.

\emph{Lower bound.} Let $c>0$ be small, depending on $\eps$. Let $n$ be $c$ times the larger one of the two terms of $F'$, so that $\rho=c^2k_\eps\max\{1,R/w^4\}$. We look for $x$ with $\sum_iT_{nq_i}(x_i)<L$ and $\sum_iq_ix_i\ge\eps$. Let $a=12\rho$, which is at least $12c^2k_\eps\ge6$, and let $x_i=1-\frac12\sqrt{a/i}$ for $i\ge a$. As above, these atoms cost at most $n^2\frac{4.4}{H^2a}=\frac{4.4}{12}L<\frac L2$, and they lose the mass $V'$ with
\[
HV'\ \ge\ \ln\frac ka-1.3\ =\ \eps\ln k-\ln\max\Big\{1,\frac R{w^4}\Big\}-\ln(12c^2)-1.3\ \ge\ \eps H-\ln\max\Big\{1,\frac R{w^4}\Big\},
\]
if $c$ is small. If $R\le w^4$, then $V'\ge\eps$, and we are done with $x_i=0$ for $i<a$. Let $R>w^4$, so that $n=cLH^2/w^2$, and let $\Delta=\max\{0,\eps-V'\}$. Then $H\Delta\le\min\{\eps H,\ln(e+R)\}\le2w$. The atoms $i<a$ have a total mass $Q\ge\frac1H\ln(12c^2k_\eps)\ge\frac\tau2$. Put $x_i=\Delta/Q$ for them. This is at most $1$, because the atoms $i\ge a$ keep at most the mass $1.1/H\le\tau$, that is, $V'\ge1-Q-\tau=\eps-Q$. The atoms $i<a$ cost at most $nQ(\Delta/Q)^2=\frac{n\Delta^2}Q\le\frac{cLH^2}{w^2}\cdot\frac{4w^2}{H^2}\cdot\frac2\tau=\frac{8c}\tau L$, which is at most $\frac L2$ for small $c$. So the total cost is less than $L$, while $\sum_iq_ix_i\ge\eps$. Hence $n_2\ge n$.
\end{proof}

For $\delta=\frac13$ the first term of $F$ dominates, because $\ln k\le Ck^{1/4}\le C\sqrt{k_\eps}$ if $\eps\le\frac12$ (and similarly in part (b)). So $\nstar(q,\eps,\frac13)\asymp k^{(1-\eps)/2}\max\{\ln k,\frac1{\eps^2\ln k}\}$. This was shown by \citet{Dewas26harm} for $\eps\le\frac13$, and for every fixed $\eps$ by \citet{Dewas26}. The dependence on $\delta$ is new. For fixed $\eps$, we have $\nstar\asymp_\eps\sqrt{Lk_\eps}\ln k$ as long as $L\le k_\eps/\ln^2k$. Beyond this point $\nstar\asymp_\eps L\,(\ln k/\ln(e+L\ln^2k/k_\eps))^2$ as long as $L\le k$.

\section{Extensions}\label{app:ext}

We extend the main results to two more general settings. We do not repeat the direct proof of Section~\ref{sec:direct} for them.

\subsection{Symbols outside the support}

Suppose that $p$ may also charge symbols that do not belong to $[k]$, as in most of the manuscripts on constant error that we cite. The null hypothesis is still $p=q$, and $\TV(p,q)=\sum_{i\le k}(q_i-p_i)_+$ as before. A single observation of such a symbol rules out $q$, so we may merge all these symbols into one symbol $\infty$ with $q_\infty=0$. Now the overlap $\sum_{i\le k}\min\{p_i,q_i\}$ can be $0$, and the problem is non-trivial for all $0<\eps<1$.

\begin{proposition}\label{prop:out}
Let $p$ range over all distributions on $[k]\cup\{\infty\}$. Then Theorems~\ref{thm:small} and~\ref{thm:two} and Corollaries~\ref{cor:amp} and~\ref{cor:vv} remain true, and Theorems~\ref{thm:large} and~\ref{thm:one} hold without the condition $\eps<1-q_k$, that is, for all $\eps$ up to $1$. In \eqref{eq:afford}, $p$ then also ranges over the distributions on $[k]\cup\{\infty\}$, and $x_\infty=0$.
\end{proposition}
\begin{proof}
The functions $V$ and $N$ do not change. So the two corollaries follow from Theorem~\ref{thm:small} as before.

\emph{Upper bounds on $\nstar$.} The proofs carry over. In Appendix~\ref{app:upper}, $Y$ is now the number of all samples that are different from atom $1$. In the scan test in Lemma~\ref{lem:few}(a), the set $D$ may contain $\infty$. In the proofs of Lemma~\ref{lem:few}(d) and Lemma~\ref{lem:many}(a), only the atoms in $[k]$ matter. None of these arguments uses the condition $\tau>q_k$.

\emph{Lower bounds on $\nstar$.} If $\eps<1-q_k$, which includes all $\eps<\frac12$, they follow from the theorems, because there are more alternatives than before. If $\tau\le q_k$, then $b(\cdot)\ge q_k\ge\tau$ and $n_1=1$. So we only have to show $\nstar\ge c(1+L/\ln(1/\tau))$. For $\theta<\tau$ close to $\tau$ let $p=\theta q+(1-\theta)\delta_\infty$. Its overlap with $q$ is $\theta<\tau$, and $\mathrm{KL}(q\|p)=\ln\frac1\theta$. So the claim follows from \eqref{eq:simple} and $\nstar\ge1$.

\emph{Theorem~\ref{thm:one}.} The proof of $N_*\le CN_0$ in Appendix~\ref{app:one} carries over, with $\pi_\infty=0$. In Case 1 for $\eps<\frac12$ we merge the atoms $2,\dots,k$ and $\infty$. For $\tau>q_k$ the lower bound on $N_*$ holds because there are more pairs $(p,x)$ than before. For $\tau\le q_k$, the pair $(\theta q+(1-\theta)\delta_\infty,0)$, for which $\BC(p,q)=\sqrt\theta$, shows that $N_*\ge c(1+L/\ln(1/\tau))$.
\end{proof}

\subsection{Countable alphabets}

Let $q$ be a distribution on $\{1,2,\dots\}$ with infinitely many atoms $q_1\ge q_2\ge\dots>0$. For constant error, such references were treated by \citet{Qin26}, \citet{ProofRush26inst} and \citet{Dewas26}. We define $\nstar$, $V$, $\hat V$, $N$, $\hat N$, $b$, $n_1$, $n_2$, $M$, $\cA_n$ and $N_*$ as before, with sums over all atoms, and with a supremum over all $J\ge1$ in \eqref{eq:Vhat} and an infimum over these $J$ in Corollary~\ref{cor:vv}. As there are arbitrarily light atoms, there are alternatives for every $\eps<1$.

\begin{proposition}\label{prop:count}
Theorems~\ref{thm:small}, \ref{thm:two}, \ref{thm:large}, \ref{thm:one} and~\ref{thm:closed} and Corollaries~\ref{cor:amp} and~\ref{cor:vv} hold for every such $q$ and all $0<\eps<1$ (with $\eps<\frac12$ and $\eps\ge\frac12$ as before).
\end{proposition}
\begin{proof}
We list what has to be added to the proofs.

\emph{The programs.} The sets of $x$ in \eqref{eq:V}, \eqref{eq:n2} and \eqref{eq:G} are closed subsets of $[0,1]^{\mathbb N}$ with the product topology, if we set $h(1)=\infty$. Indeed, the functions $x\mapsto\sum_iq_ix_i$ and $x\mapsto\sum_iT_{nq_i}(x_i)$ are continuous, because $q_ix_i\le q_i$ and $T_{nq_i}(x_i)\le nq_i$ are dominated by summable sequences, and $x\mapsto\sum_iq_i^2h(x_i)$ is lower semicontinuous, as a sum of continuous functions with values in $[0,\infty]$. So all maxima and minima are attained, and $G$ is continuous. The constraint in \eqref{eq:V} gives $q_ix_i\le\sqrt{q_i/m}$ for every $i$, so that $V(q,m)\to0$ as $m\to\infty$, and $N$ is finite. The optimality condition $q_ih'(x_i)=q_{i'}h'(x_{i'})$ in Section~\ref{sec:closed} follows by varying two coordinates at a time. As $q_i\to0$, the minimum in the definition of $b(\gamma)$ exists for every $\gamma\in(0,1)$, and we only need $\gamma=e^{-L/n}$.

\emph{Upper bounds on $\nstar$.} We apply Proposition~\ref{prop:testerth}, which contains Proposition~\ref{prop:tester}, to the atoms $2,\dots,K'$ only, for a large $K'$. If $\sum_{i\ge2}(q_i-p_i)_+\ge\eps'$, then the sum over $2\le i\le K'$ is at least $\eps'-\sum_{i>K'}q_i$, and the quantities $r$ and $V_\vartheta$ do not increase when atoms are removed. As the condition in the proposition is a strict inequality, it still holds for $K'$ large. Similarly, in the proof of Lemma~\ref{lem:many}(a) we use the atoms $i\le K'$ only, $n=2Kn_2$, so that $G(n)\ge2KL$, and $\psi$ such that $\sum_{i\le K'}q_ix_i=\eps-\sum_{i>K'}q_i$. For every alternative, $\sum_{i\le K'}(q_i-p_i)_+$ is larger than this. Moreover, $\sum_{i\le K'}q_i(1-x_i)=\tau$, and putting $x_i=1$ for $i>K'$ shows that $\sum_{i\le K'}T_{nq_i}(x_i)\ge G(n)-n\sum_{i>K'}q_i$, which is at least $KL=4L/c_0$ for $K'$ large. The proof of Lemma~\ref{lem:few}(a) does not use that there are finitely many atoms.

\emph{Lower bounds on $\nstar$.} In the proofs of Lemma~\ref{lem:easy} and Lemma~\ref{lem:few}(c), replace the lightest atom by an atom of sufficiently small mass. In the other constructions we can achieve that only finitely many atoms are hidden. In Appendix~\ref{app:lower} let $x_i=0$ for all $i>K'$. As $V(q,n/\sqrt L)+\sqrt{Ls/n}>\eps$ is a strict inequality, we still have $\sum_{i\ge2}q_ix_i+\sqrt{Ls/n}>\eps$ for $K'$ large, and only this and the constraint in \eqref{eq:V} were used. (In case (II), the atoms with $x_i=0$ are the first to be put into $A$.) In the proof of Lemma~\ref{lem:many}(b) let $x_i=1$ for all $i>K'$. This raises $\sum_iT_{nq_i}(x_i)$ by at most $n\sum_{i>K'}q_i$, and as $G(n)<L$ is a strict inequality, the sum is still at most $L$ for $K'$ large. Relative entropies also add up over countable products.

\emph{Theorem~\ref{thm:closed} and Corollary~\ref{cor:vv}.} The lower bound on $V$ in Section~\ref{sec:closed} holds for every index $J$. For the upper bound, the optimal $x$ satisfies $x_i\to1$ as $i\to\infty$, because $q_i\to0$. So the bulk $\{i\ge2:x_i\le\frac12\}$ is finite, and the proof does not change. The set of atoms that are kept in $\Phivv(q,\eps)$ is finite as well.

\emph{Theorem~\ref{thm:one} and Corollary~\ref{cor:amp}.} The proofs in Appendices~\ref{app:lower} and~\ref{app:one} compare sums over the atoms and do not use that these are finite.
\end{proof}

\section{Direct proof for constant error: the functional and the lower bound}\label{app:dlower}

The notation is that of Section~\ref{sec:direct}. In particular $\delta=\frac13$.

\subsection{Properties of the functional}

\begin{proof}[Proof of Lemma~\ref{lem:basic}]
(a) Clearly $B_J$ is non-increasing. If $n'>n$ and $g$ is admissible for $n$, then $\sqrt{n/n'}\,g$ is admissible for $n'$, so $B_J(n')\ge\sqrt{n/n'}\,B_J(n)$, and $B_J$ is continuous. As $M_J>0$ for $J<k$, and $B_J(n)\to0$ and $r_k=0$, each of the $k$ expressions in \eqref{def:gamma} is continuous and non-increasing, and their maximum tends to $0$. It is at most $\max_J(r_J+\frac12(1-r_J))\le1$.

(b) Let $a=q_{J+1}$. If atom $J+1$ joins the bulk with $g_{J+1}=0$, the value cannot increase. So $-a+n^2\big(M_J^2-(M_J-a^{3/2})^2\big)\le0$, that is, $2n^2M_J\sqrt a-n^2a^2\le1$. As $M_J\ge a^{3/2}$, we have $n^2a^2\le n^2M_J\sqrt a$. Hence $n^2a^2\le n^2M_J\sqrt a\le1$, and the other atoms of the tail are not heavier than $a$.

(c) The assumption gives $n^2\qt_i^2g_i^4\le1$, that is, $g_i\le(n\qt_i)^{-1/2}$.

(d) Now $\qt_i=\frac1k$ for all $i$. With $J=k$ and $g_i=g:=\min\{2\eps,\frac12\}>\eps$, the constraint reads $n^2g^4\le k$, so $\Gamma(q,n)\ge g>\eps$ for $n\le\sqrt k/g^2$, and $\Nd\ge\sqrt k/(4\eps^2)$. Conversely, let $n=4\sqrt k/\eps^2$. A tail of mass $t$ contributes $t-n^2t^2/k\le\frac k{4n^2}=\frac{\eps^4}{64}$, and by H\"older's inequality $B_J(n)\le\sqrt{\norm\qt_{2/3}/n}=\sqrt{\sqrt k/n}=\frac\eps2$. So $\Gamma(q,n)<\eps$.
\end{proof}

\begin{proof}[Proof of Lemma~\ref{lem:explicit}]
Fix $J$ and let $c=(n^2\tilde A_J)^{-1/4}$. The amplitudes $g_i=\min\{\frac12,c\,\qt_i^{-1/3}\}$ are admissible for $B_J(n)$, because $n^2\sum_{i\le J}\qt_i^2g_i^4\le n^2c^4\tilde A_J=1$, and $\sum_{i\le J}\qt_ig_i$ is the last sum in \eqref{def:gammahat}. Hence $\hat\Gamma(q,n)\le\Gamma(q,n)$.

For the second inequality, let $n'=n/\sqrt{33}$, and let $(J,g)$ attain $\Gamma(q,n)$. The amplitudes are $g_i=\min\{\frac12,(\varphi/\qt_i)^{1/3}\}$ for some $\varphi\in(0,\infty]$. The sequence $\qt$ is non-increasing, because $q_2\le q_1$ and $q_2\le1-q_1$. So the atoms with $g_i<\frac12$ form a set $\{1,\dots,\ell\}$, $0\le\ell\le J$. The constraint gives $n^2\sum_{\ell<i\le J}\qt_i^2\le16$ and, if $\ell\ge1$, $n^2\varphi^{4/3}\tilde A_\ell\le1$.

Let $S\subseteq\{\ell+1,\dots,J\}\setminus\{1\}$, and let $M_S=\sum_Sq_i^{3/2}$. By the Cauchy--Schwarz inequality $M_S^2\le q(S)\sum_Sq_i^2\le16\,q(S)/n^2$. As $(a+b)^2\le33a^2+\frac{33}{32}b^2$,
\[
n'^2(M_J+M_S)^2\ \le\ n^2M_J^2+\frac{n^2M_S^2}{32}\ \le\ n^2M_J^2+\frac{q(S)}2 .
\]
So if we move $S$ to the tail and replace $n$ by $n'$, then the first two terms of the value increase by at least $\frac12q(S)=\sum_S\qt_ig_i$.

If $\ell\ge1$, take $S=\{\ell+1,\dots,J\}$. For $i\le\ell$ the share $\qt_ig_i=\varphi^{1/3}\qt_i^{2/3}$ is at most $\frac12\qt_i$ and at most $\qt_i^{2/3}(n^2\tilde A_\ell)^{-1/4}$. So the expression with index $\ell$ in $\hat\Gamma(q,n')$ is at least $\Gamma(q,n)$. If $\ell=0$, then $g_1=\frac12$ and $n\qt_1\le4$. Take $S=\{2,\dots,J\}$. For the index $1$, the last sum in $\hat\Gamma(q,n')$ is $\min\{\frac12\qt_1,\sqrt{\qt_1/n'}\}=\frac12\qt_1$, because $n'\qt_1\le4$. So the expression with index $1$ in $\hat\Gamma(q,n')$ is at least $\Gamma(q,n)$.

Finally, $\hat\Gamma(q,\cdot)$ is continuous, non-increasing and tends to $0$. So $\Gamma(q,\sqrt{33}\,\hat N_\Gamma)\le\hat\Gamma(q,\hat N_\Gamma)\le\eps$ and $\Nd\le\sqrt{33}\,\hat N_\Gamma\le6\hat N_\Gamma$. Conversely $\hat\Gamma(q,\Nd)\le\Gamma(q,\Nd)\le\eps$ gives $\hat N_\Gamma\le\Nd$.
\end{proof}

\subsection{Building blocks}

\begin{proof}[Proof of Lemma~\ref{lem:dtempl}]
By (F1), the mixture and $P_q$ have total variation distance at most $\sqrt{2/40}<0.224$, so the two error probabilities of every test in the Poissonized model add up to more than $0.776$. Suppose that $\nstar(q,\eps)<\frac n2$. We run a test with at most $\frac n2$ samples in the Poissonized model, and accept if there are not enough samples. This has probability at most $e^{-0.153n}$. So the error probabilities add up to at most $\frac23+2e^{-0.153n}<0.72$, a contradiction.
\end{proof}

\begin{proof}[Proof of Lemma~\ref{lem:group}]
Under the prior, all counts in $G$ vanish except possibly that of the chosen atom $j$, which has law $\Poi(nw)$. The mixture puts mass $e^{-\Lambda}$ on the zero vector, which is also its probability under $q$. On the vector with value $l\ge1$ at coordinate $j$ and zeros elsewhere, the mixture has mass $\frac{q_j}we^{-\Lambda}\frac{(nw)^l}{l!}$, and $P_0$ has mass $e^{-\Lambda}\frac{(nq_j)^l}{l!}$. All other vectors have probability $0$ under the mixture. Summing the square roots of the products gives the formula. Keeping only the terms with $l=1$, we get $\BC\ge e^{-\Lambda}(1+n\sum_Gq_j)=e^{-\Lambda}(1+\Lambda)$. Finally, $f(\Lambda)=e^{-\Lambda}(1+\Lambda)-1+\frac{\Lambda^2}2$ has $f(0)=0$ and $f'(\Lambda)=\Lambda(1-e^{-\Lambda})\ge0$. The deficit is $\sum_{i\in G\setminus\{j\}}q_i$.
\end{proof}

\begin{proof}[Proof of Lemma~\ref{lem:tail}]
For $a>0$ let $w(a)=\sqrt a/(\mu^2M_R)$. By assumption $w(q_i)\ge q_i$ for all $i\in R$. We split $R$ into the bands $R_l=\{i\in R:q_i\in(2^{-l-1},2^{-l}]\}$. For a non-empty band let $a_l=\max_{R_l}q$, $t_l=q(R_l)$ and $w_l=w(a_l)$. If $t_l\ge w_l$, we call the band \emph{dense}. We go through its atoms in any order and close a group as soon as its mass is at least $w_l$. A remainder of mass less than $w_l$ is added to the last group. As $a_l\le w_l$, every group has mass in $[w_l,3w_l)$, and there are at most $t_l/w_l$ groups. If $t_l<w_l$, the band is one group. We use the prior of Lemma~\ref{lem:group} independently in all groups.

\emph{Deficit.} In a dense band, each group leaves at most $a_l$, so the band leaves at most $a_lt_l/w_l=\mu^2M_R\,t_l\sqrt{a_l}$. Every atom of the band has mass more than $\frac12a_l$, so $\sum_{R_l}q_i^{3/2}\ge t_l\sqrt{a_l/2}$. The dense bands together leave at most $\sqrt2\,\mu^2M_R^2$. Each of the other bands leaves at most $a_l\le2^{-l}$. If $l_0$ is the band of the heaviest atom of $R$, the sum over $l\ge l_0$ is at most $2^{1-l_0}<4\max_Rq$.

\emph{Cost.} By (F2) and Lemma~\ref{lem:group}, $\Hel^2\le\frac{n^2}2\sum_Gw_G^2$, where $w_G$ is the mass of $G$. In a dense band $\sum_Gw_G^2\le3w_lt_l$, and in the other bands it is $t_l^2<w_lt_l$. So
\[
\Hel^2\ \le\ \frac{3n^2}2\sum_lw_lt_l\ =\ \frac{3n^2}{2\mu^2M_R}\sum_lt_l\sqrt{a_l}\ \le\ \frac{3\sqrt2}2\Big(\frac n\mu\Big)^2 ,
\]
and $\frac{3\sqrt2}2=\frac3{\sqrt2}$.
\end{proof}

\begin{proof}[Proof of Lemma~\ref{lem:pairs}]
As $d_l\le\frac12b_l$, all masses stay positive, and in each pair exactly one atom is lowered, by $d_l$. By (F5),
\[
1+\chi^2=\prod_l\E\exp\Big(\sigma_l\sigma_l'\,nd_l^2\Big(\frac1{a_l}+\frac1{b_l}\Big)\Big)=\prod_l\cosh(u_l),\qquad 0\le u_l\le\frac{2nd_l^2}{b_l},
\]
and $\cosh u\le e^{u^2/2}$.
\end{proof}

\begin{proof}[Proof of Lemma~\ref{lem:shift}]
Only atom $1$ is lowered, and it was untouched before, so its deficit is $\Delta$. The atoms that receive mass had no deficit. This proves the first claim, and the total mass is preserved. By (F1), $\Hel(P_{\Pi'},P_q)\le\Hel(P_{\Pi'},P_\Pi)+\Hel(P_\Pi,P_q)$. A block of $q$-mass $w$ receives $\eta w$ with $\eta=\Delta/(1-q_1)$. The receiving atom has mass at least $\frac w3$ under $p$: a chosen atom has mass $w$, and in a pair $a\ge b>\frac a2$ the raised atom has mass at least $b\ge\frac13(a+b)$. Also $q_1-\Delta\ge\frac12q_1$. By (F3), (F2) and (F4),
\[
\Hel^2(P_{\Pi'},P_\Pi)\ \le\ \E\sum_i\frac{n(p_i'-p_i)^2}{8\min\{p_i,p_i'\}}\ \le\ \frac{n\Delta^2}{4q_1}+\sum_{\text{blocks}}\frac{3n\eta^2w}8\ \le\ \frac{n\Delta^2}{4q_1}+\frac{3n\Delta^2}{8(1-q_1)} .
\]
This is at most $5n\Delta^2/(8\qt_1)$, because $q_1$ and $1-q_1$ are at least $\qt_1$.
\end{proof}

\subsection{From the functional to a prior}

\begin{proof}[Proof of Lemma~\ref{lem:reg}]
The amplitudes $g_i=\min\{\frac12,(\varphi/\qt_i)^{1/3}\}$ are non-decreasing in $i$. So $C=\{2\le i\le J:g_i\ge0.19\}$ is a set of the form $\{j,\dots,J\}$. Let $M_C=\sum_Cq_i^{3/2}$. The constraint gives $0.19^4\,n_0^2\sum_Cq_i^2\le1$, and by the Cauchy--Schwarz inequality $n_0^2M_C^2\le q(C)\,n_0^2\sum_Cq_i^2\le768\,q(C)$. As $(a+b)^2\le1600a^2+\frac{1600}{1599}b^2$,
\[
\mu_1^2(M_J+M_C)^2\ \le\ n_0^2M_J^2+\frac{n_0^2M_C^2}{1599}\ \le\ n_0^2M_J^2+\frac{q(C)}2 .
\]
Let $B=\{1,\dots,J\}\setminus C$ and $R=C\cup\{J+1,\dots,k\}$. As $\sum_C\qt_ig_i\le\frac12q(C)$, we get
\[
q(R)-\mu_1^2M_R^2+\sum_B\qt_ig_i\ \ge\ r_J+\frac{q(C)}2-n_0^2M_J^2+\sum_B\qt_ig_i\ \ge\ \Gamma(q,n_0) .
\]
So (i) and (iii) hold. If some $i\in R$ violates (ii), we remove it from $R$. With $a=q_i$, this changes the left side of (iii) by
\[
-a+\mu_1^2a^{3/2}(2M_R-a^{3/2})\ \ge\ a\,(\mu_1^2M_R\sqrt a-1)\ >\ 0 .
\]
We repeat this until (ii) holds. The atoms that are removed are left untouched.
\end{proof}

\begin{proof}[Proof of Proposition~\ref{prop:real}]
Let $(J,g)$ attain $\Gamma(q,n_0)$, and take $B$, $R$ and $\mu_1=n_0/40$ from Lemma~\ref{lem:reg}. Let $u_i=\qt_ig_i$ be the shares.

\emph{Tail.} We apply Lemma~\ref{lem:tail} to $R$ with $\mu=2^{-1/4}\mu_1$, so that $\sqrt2\,\mu^2=\mu_1^2$. The deficit on $R$ is at least $q(R)-\mu_1^2M_R^2-4\max_Rq$. By (ii) and $M_R\ge\max_Rq^{3/2}$ we have $\max_Rq\le1/\mu_1=40/n_0$.

\emph{Bulk.} For $i\in B\setminus\{1\}$ we have $g_i<0.19$, so that $u_i=\varphi^{1/3}q_i^{2/3}$. We pair the atoms of $B\setminus\{1\}$ inside dyadic bands. This leaves at most one atom in each band. For a pair $a\ge b>\frac a2$ with shares $u_a$, $u_b$ let $d=2.6\,u_b$. Then $d\le2.6\cdot0.19\,b\le\frac12b$, and $d\ge u_a+u_b$ because $u_a\le2^{2/3}u_b\le1.6\,u_b$. So Lemma~\ref{lem:pairs} realizes at least the shares of all paired atoms.

\emph{Shift.} By Lemma~\ref{lem:basic}(c) the shares of atom $1$ and of the unpaired atoms are at most $\sqrt{\qt_1/n_0}$ and $\sqrt{q_i/n_0}$. The masses of the unpaired atoms are at most $q_2,q_2,\frac{q_2}2,\frac{q_2}4,\dots$, and $q_2\le\qt_1$. So all these shares add up to at most
\[
\Big(1+1+\frac1{1-2^{-1/2}}\Big)\sqrt{\frac{\qt_1}{n_0}}\ \le\ \Delta:=5.5\sqrt{\frac{\qt_1}{n_0}} .
\]
If $\qt_1\ge121/n_0$, then $\Delta\le\frac12\qt_1$, and we use Lemma~\ref{lem:shift}. If $\qt_1<121/n_0$, we do not shift and lose at most $\Delta\le60.5/n_0$. In both cases every $p$ in the support of the prior satisfies
\[
\TV(p,q)\ \ge\ q(R)-\mu_1^2M_R^2-\frac{160}{n_0}+\sum_{i\in B}u_i-\frac{60.5}{n_0}\ \ge\ \Gamma(q,n_0)-\frac{221}{n_0}\ >\ \eps .
\]

\emph{Cost.} Let the Poisson parameter be $n=n_0/1600\ge25$. By Lemma~\ref{lem:tail}, the tail contributes at most $\frac3{\sqrt2}(n/\mu)^2=3(n/\mu_1)^2=3\cdot40^2/1600^2\le0.0019$ to $\Hel^2$. For the pairs, $d^4/b^2=2.6^4\,b^2g_b^4\le46\,b^2g_b^4$, and the constraint in $B_J(n_0)$ gives $2n^2\sum d^4/b^2\le92\,(n/n_0)^2$. So by (F5) they contribute at most $e^{92/1600^2}-1\le0.0001$. By (F2), $\Hel\le\sqrt{0.002}\le0.045$ without the shift, and the shift adds at most
\[
\sqrt{\frac58\cdot\frac{n\Delta^2}{\qt_1}}\ =\ 5.5\sqrt{\frac58\cdot\frac1{1600}}\ \le\ 0.109 .
\]
The sum is less than $\sqrt{1/40}$, and Lemma~\ref{lem:dtempl} gives $\nstar(q,\eps)\ge\frac n2=n_0/3200$.
\end{proof}

\subsection{The slack lemma}

\begin{proof}[Proof of Lemma~\ref{lem:slack}]
Let $(J,g)$ attain $\Gamma(q,n)$, and let $\Gamma=\Gamma(q,n)$ and $m=\frac n8$. Let $b_0$ be the sum of $\qt_ig_i$ over all $i\le J$ with $g_i<\frac5{11}$, and let $P=\{2\le i\le J:g_i\ge\frac5{11}\}$. We compare $\Gamma(q,m)$ with three configurations.
\begin{enumerate}[label=(\roman*),leftmargin=*,itemsep=1pt,topsep=2pt]
\item The same configuration gives $\Gamma(q,m)\ge\Gamma+\frac{63}{64}n^2M_J^2$.
\item Replacing $g_i$ by $1.1\,g_i$ for all $i$ with $g_i<\frac5{11}$ is admissible at $m$, because $1.1^4m^2\le n^2$. So $\Gamma(q,m)\ge\Gamma+0.1\,b_0$.
\item The constraint gives $n^2\sum_Pq_i^2\le(\frac{11}5)^4\le23.5$, and with $M_P=\sum_Pq_i^{3/2}$ the Cauchy--Schwarz inequality gives $n^2M_P^2\le23.5\,q(P)$. As $P$ consists of the last atoms of the bulk, we may move it to the tail. Since $(M_J+M_P)^2\le64M_J^2+\frac{64}{63}M_P^2$ and $\sum_P\qt_ig_i\le\frac12q(P)$, we get $\Gamma(q,m)\ge\Gamma+\frac12q(P)-\frac{23.5}{63}q(P)\ge\Gamma+\frac18q(P)$.
\end{enumerate}
Let $G=8C_0/n$, and suppose that none of the three gains is larger than $G$. As $n\Gamma\ge C_1$ and $\Gamma<\frac12$, we have $n>2C_1$. Since $C_1\ge32C_0$, this gives $G\le\frac18$. If $g_1\ge\frac5{11}$, then Lemma~\ref{lem:basic}(c) gives $\frac5{11}\qt_1\le\sqrt{\qt_1/n}$, so that $\qt_1g_1\le\sqrt{\qt_1/n}\le2.2/n$. Hence
\[
B_J(n)\ \le\ b_0+\frac{q(P)}2+\frac{2.2}n\ \le\ 14G+\frac{2.2}n\ =\ \frac an,\qquad a=112\,C_0+2.2 .
\]
On the other hand $B_J(n)\ge\min\{\frac12\qt_1,\sqrt{\qt_1/n}\}$, because we may use the whole budget for atom $1$. So $\qt_1\le\max\{2a,a^2\}/n=a^2/n$.

\emph{If $q_1\le\frac12$}, then $q_i\le q_1=\qt_1\le a^2/n$ for all $i$. As $\Gamma\ge r_J-n^2M_J^2$ and $n^2M_J^2\le\frac{64}{63}G$, we have $r_J\le\frac12+\frac{64}{63}\cdot\frac18\le\frac23$. So the bulk has mass at least $\frac13$. Let all amplitudes be equal to $\beta=(a^2n)^{-1/4}$. As $n>2C_1\ge4.34\,a^2$ and $a\ge2.2$, we have $\beta\le\frac12$, and the choice is admissible because $n^2\sum_{i\le J}q_i^2\beta^4\le n^2\cdot\frac{a^2}n\,\beta^4=1$. It gives $B_J(n)\ge\frac\beta3$. But $\frac\beta3>\frac an$, because $n>4.34\,a^2>3^{4/3}a^2$. This is a contradiction.

\emph{If $q_1>\frac12$}, then $1-q_1=\qt_1\le a^2/n$. As $r_J\le1-q_1$ and $B_J(n)\le\frac12\sum_{i\le J}\qt_i\le1-q_1$, we get $\Gamma\le2a^2/n$. This contradicts $n\Gamma\ge C_1=2.17\,a^2$.

So one of the gains is larger than $G$, which is the claim.
\end{proof}

\subsection{The bound \texorpdfstring{$1/(18\eps)$}{1/(18 eps)}}

Let $x$ be an atom of minimal mass. As $k\ge2$, we have $1-q_x\ge\frac12>\eps$. For $\eps'\in(\eps,1-q_x]$ let $p=(1-t)q+t\,\delta_x$ with $t=\eps'/(1-q_x)$, where $\delta_x$ is the point mass at $x$. Then $\TV(p,q)=\eps'$, and $\Hel^2(p,q)\le\TV(p,q)$ because $(\sqrt a-\sqrt b)^2\le|a-b|$. By (F1) and (F2), $\TV(p^{\otimes n},q^{\otimes n})\le\sqrt{2n\eps'}$. The two error probabilities of a test with $n$ samples add up to at least $1-\TV(p^{\otimes n},q^{\otimes n})$. If they are at most $\frac13$ each, then $\sqrt{2n\eps'}\ge\frac13$ and $n\ge1/(18\eps')$. With $\eps'\downarrow\eps$ this gives the bound. \jmlrQED

\section{Direct proof for constant error: the test}\label{app:dupper}

We work in the Poissonized model: the number $m$ of samples has law $\Poi(n)$, and the counts $X_i\sim\Poi(np_i)$ are independent. For $X\subseteq[k]$ recall that $M_X=\sum_Xq_i^{3/2}$, $S_X=\sum_Xq_i^2$, $A_X=\sum_X\qt_i^{2/3}$ and $D_X(p)=\sum_X(q_i-p_i)_+$.

\subsection{Certificates}

\begin{proof}[Proof of Lemma~\ref{lem:assemble}]
We run all tests and reject if one of them rejects. Under $q$ this happens with probability at most $\frac6{20}$. If $\TV(p,q)>\eps$, then $\sum_XD_X(p)>\sum_Xc_X(n)$, so $D_X(p)>c_X(n)$ for some $X$, and its test rejects with probability at least $0.7$. With $\lfloor2n\rfloor$ samples we use the first $\Poi(n)$ of them, and accept if this number is larger than $2n$. This has probability at most $e^{-n/3}<0.03$. So both error probabilities are at most $\frac13$.
\end{proof}

\begin{proof}[Proof of Lemma~\ref{lem:vvregion}]
The first statement is the main theorem of \citet{ValiantV17}. (The original version has a Poissonized number of samples, a truncated quasinorm, which is smaller, and success probability $\frac23$. A majority vote over a constant number of runs gives the version stated here.)

Let $c=c_X(n)$. If $q(X)\le c$, then $D_X(p)\le c$ for every $p$, and the test that never rejects suffices. So let $q(X)>c$, and hence $nq(X)>C_v'\ge40$. Let $q'=q_X/q(X)$ and $p'=p_X/p(X)$ be the conditional distributions on $X$, and let $m_X$ be the number of samples in $X$. Given $m$ and $m_X$, the samples in $X$ are independent with law $p'$. The test has two steps.
\begin{enumerate}[label=(\arabic*),leftmargin=*,itemsep=1pt,topsep=2pt]
\item Reject if $m=0$ or $|m_X/m-q(X)|>\frac25c$.
\item Reject if $m_X<\frac12nq(X)$. Otherwise run the test for $q'$ from the first statement, with $d=\frac{2c}{5q(X)}$, on the first $\lceil\frac12nq(X)\rceil$ samples in $X$, and reject if it rejects.
\end{enumerate}
There are enough samples in step (2). Indeed, $\norm{q'_{-\max}}_{2/3}\le A_X^{3/2}/q(X)$: if $1\in X$ and $q_1>\frac12$, then atom $1$ is the maximum of $q'$ and is removed, and otherwise $\qt_i=q_i$ on $X$. As $c^2\ge C_v^2A_X^{3/2}/n$ and $c\ge C_v'/n$, the test in step (2) needs at most
\[
C_{\mathrm{VV}}\Big(\frac{5q(X)}{2c}+\frac{25\,q(X)A_X^{3/2}}{4c^2}\Big)\ \le\ C_{\mathrm{VV}}\,nq(X)\Big(\frac5{2C_v'}+\frac{25}{4C_v^2}\Big)\ \le\ \frac{nq(X)}2
\]
samples, because $C_v'\ge10\,C_{\mathrm{VV}}$ and $C_v^2\ge25\,C_{\mathrm{VV}}$.

\emph{Under $q$.} Let $\omega=\min\{q(X),1-q(X)\}$. Given $m$, the variance of $m_X/m$ is at most $\omega/m$. Moreover $\omega\le A_X^{3/2}$: if $1\notin X$ or $q_1\le\frac12$, then $\omega\le q(X)\le A_X^{3/2}$, because $\norm{\cdot}_{2/3}$ is at least the $\ell_1$-norm; otherwise $\omega\le1-q_1=\qt_1\le A_X^{3/2}$. In particular $nc^2\ge C_v^2\,\omega$. With probability at least $1-e^{-n/8}$ we have $m\ge\frac n2$, and then Chebyshev's inequality shows that step (1) rejects with probability at most $\frac{25\,\omega}{2nc^2}\le\frac{25}{2C_v^2}\le\frac1{50}$. As $m_X\sim\Poi(nq(X))$ and $nq(X)>40$, the probability of $m_X<\frac12nq(X)$ is at most $e^{-0.15\cdot40}<\frac1{400}$. Together with the error probability $\frac1{100}$ of the test in step (2) and $e^{-n/8}\le e^{-5}$, the total is less than $\frac1{20}$.

\emph{Under $p$ with $D_X(p)>c$.} Let $\Delta=|p(X)-q(X)|$. Given $m$, the variance of $m_X/m$ is at most $\min\{p(X),1-p(X)\}/m\le(\omega+\Delta)/m$. If $\Delta>\frac45c$, then step (1) accepts only if $|m_X/m-p(X)|\ge\Delta-\frac25c\ge\frac12\Delta$. The probability of this is at most
\[
\frac{8(\omega+\Delta)}{n\Delta^2}+e^{-n/8}\ \le\ \frac{25\,\omega}{2nc^2}+\frac{10}{nc}+e^{-n/8}\ \le\ \frac1{50}+\frac14+e^{-5}\ <\ 0.3 .
\]
Let $\Delta\le\frac45c$. Then $p(X)>0$, and since $\sum_X|p_i-q_i|=2D_X(p)+p(X)-q(X)$,
\[
\sum_{i\in X}|p'_i-q'_i|\ \ge\ \frac{\sum_X|p_i-q_i|-\Delta}{q(X)}\ \ge\ \frac{2D_X(p)-2\Delta}{q(X)}\ >\ \frac{2c-\frac85c}{q(X)}\ =\ d .
\]
So if the test in step (2) is run, it rejects with probability at least $0.99$; otherwise we have rejected already.
\end{proof}

\begin{proof}[Proof of Lemma~\ref{lem:wz}]
Write $\varrho=\varrho_X$, $W=\sum_X\sqrt{q_i}X_i$ and $Z=\sum_XX_i(X_i-1)$. For every $p$,
\begin{gather*}
\E W=n\sum_Xp_i\sqrt{q_i},\qquad\mathrm{Var}\,W=n\sum_Xp_iq_i,\qquad\E Z=n^2\sum_Xp_i^2,\\
\mathrm{Var}\,Z=2n^2\sum_Xp_i^2+4n^3\sum_Xp_i^3\ \le\ 2\,\E Z+4(\E Z)^{3/2}.
\end{gather*}
Under $q$ we have $\E W=nM_X$, $\mathrm{Var}\,W=nS_X$ and $\E Z=n^2S_X\le\varrho$. The test rejects if
\[
W<nM_X-\sqrt{40\,nS_X}\qquad\text{or}\qquad Z>z_0:=\varrho+\sqrt{40\,(2\varrho+4\varrho^{3/2})} .
\]
By Chebyshev's inequality it rejects $q$ with probability at most $\frac1{40}+\frac1{40}=\frac1{20}$. Note that $z_0\le(1+\sqrt{240})\varrho\le16.5\,\varrho$, because $\varrho\ge1$. Let $C_Z=300$.

If $n^2\sum_Xp_i^2>C_Z\varrho$, then $\E Z>300$ and $z_0\le0.06\,\E Z$. So the probability of $Z\le z_0$ is at most $\big(\frac2{\E Z}+\frac4{\sqrt{\E Z}}\big)/0.94^2<0.3$.

If $n^2\sum_Xp_i^2\le C_Z\varrho$ and $\sum_Xp_i\sqrt{q_i}\le0.9\,M_X$, then $\mathrm{Var}\,W\le n\sqrt{S_X}\sqrt{\sum_Xp_i^2}\le\sqrt{C_ZS_X\varrho}$. So the test rejects with probability at least $0.7$ if $0.1\,nM_X\ge\sqrt{40\,nS_X}+\sqrt{10/3}\,(C_ZS_X\varrho)^{1/4}$. This is true, because $S_X\le\varrho/n^2$, $n^3M_X^2\ge C_W\varrho$ and $100\,\big(\sqrt{40}+\sqrt{10/3}\,C_Z^{1/4}\big)^2\le C_W$.

For all other $p$ let $\omega=\sum_X\min\{p_i,q_i\}=q(X)-D_X(p)$, $X_+=\{i\in X:p_i\ge q_i\}$ and $X_-=X\setminus X_+$, so that $\omega=q(X_+)+p(X_-)$. By the Cauchy--Schwarz inequality,
\begin{gather*}
\sum_{X_+}p_i\sqrt{q_i}\ \le\ \sqrt{q(X_+)}\,\sqrt{\textstyle\sum_{X_+}p_i^2}\ \le\ \sqrt\omega\;\frac{\sqrt{C_Z\varrho}}n,\\
\sum_{X_-}p_i\sqrt{q_i}\ \le\ \sqrt{p(X_-)}\,\sqrt{\textstyle\sum_{X_-}p_iq_i}\ \le\ \sqrt\omega\,\sqrt{S_X}\ \le\ \sqrt\omega\;\frac{\sqrt\varrho}n .
\end{gather*}
Hence $0.9\,M_X<\sqrt\omega\,(1+\sqrt{C_Z})\sqrt\varrho/n$. As $(1+\sqrt{C_Z})^2/0.81\le C_{\mathrm{ov}}$, we get $D_X(p)=q(X)-\omega<q(X)-n^2M_X^2/(C_{\mathrm{ov}}\varrho)=c_X(n)$. So every $p$ with $D_X(p)>c_X(n)$ is rejected with probability at least $0.7$.
\end{proof}

If $n^2S_X\le1$, the second certificate shows an overlap of order $n^2M_X^2$. If $n^2S_X>1$, it shows an overlap of $M_X^2/(C_{\mathrm{ov}}S_X)$, which does not grow with $n$.

\subsection{Proof of Lemma~\ref{lem:compare-main}}

Let $(J,g)$ attain $\Gamma(q,\mu)$, with water level $\varphi$, and let $M=M_J$. We write $u_i=\qt_ig_i$ for the shares and $b_i=\mu^2\qt_i^2g_i^4$ for the budgets of the bulk atoms, and $u_X=\sum_Xu_i$. So $\Gamma(q,\mu)=r_J-\mu^2M^2+\sum_{i\le J}u_i$ and $\sum_{i\le J}b_i\le1$, with equality unless $g_i=\frac12$ for all $i\le J$. Optimality has three consequences.
\begin{enumerate}[label=(O\arabic*),leftmargin=*,itemsep=1pt,topsep=2pt]
\item If $J<k$ and $a_0=q_{J+1}$, then $\mu^2(2M\sqrt{a_0}-a_0^2)\le1$ and $\mu a_0\le1$. This was shown in the proof of Lemma~\ref{lem:basic}(b).
\item If $P=\{j,\dots,J\}$ with $2\le j\le J$, then $q(P)-u_P\le\mu^2M_P(2M+M_P)$. Indeed, moving $P$ to the tail and keeping $g$ on the other atoms does not increase the value.
\item $u_i\ge b_i/(\mu^2\varphi)$ for all $i\le J$, because $g_i^3\le\varphi/\qt_i$.
\end{enumerate}

\paragraph{The partition.} Let $\gamma=\frac38$, $\zeta=\frac1{2C_{\mathrm{ov}}}$ and $n=C_*\mu$ with $C_*=52800\,C_v^2$. Then $n\ge40$.
\begin{itemize}[leftmargin=*,itemsep=1pt,topsep=2pt]
\item $Y_0=\{J+1\}$ if $J<k$ and $\mu a_0>\frac12$, and $Y_0=\emptyset$ otherwise. This set is conceded. Let $R'=\{J+1,\dots,k\}\setminus Y_0$ and $M'=M_{R'}$. Every $i\in R'$ satisfies $\mu^2M'\sqrt{q_i}\le\frac58$. If $Y_0=\emptyset$, this holds because (O1) gives $\mu^2M\sqrt{a_0}\le\frac12(1+\mu^2a_0^2)\le\frac58$. Otherwise (O1) gives $\mu^2M'=\mu^2M-\mu^2a_0^{3/2}\le\frac{1-\mu^2a_0^2}{2\sqrt{a_0}}$, so that $\mu^2M'\sqrt{q_i}\le\frac12(1-\mu^2a_0^2)<\frac38$.
\item $H=\{i\le J:g_i<\gamma\}$ and $Y_1=\{1\}\setminus H$, with the first certificate.
\item Let $P=\{2\le i\le J:g_i\ge\gamma\}$. This is a set $\{j,\dots,J\}$, because $g_i$ is non-decreasing in $i$. The set $P_{\rm lo}=\{i\in P:\mu^2M\sqrt{q_i}\le\zeta\}$ uses the first certificate. Let $P_{\rm hi}=P\setminus P_{\rm lo}$.
\item Let $R_{\rm hi}=\{i\in R':\mu^2M'\sqrt{q_i}\ge\zeta\}$. The set $R_{\rm lo}=R'\setminus R_{\rm hi}$ uses the second certificate, if it is available, and is conceded otherwise.
\item $Y_2=P_{\rm hi}\cup R_{\rm hi}$ uses the first certificate or is conceded, whichever is smaller.
\end{itemize}

\paragraph{Credits.} We assign the credits $\mathrm{cr}_X=u_X$ to $X\in\{H,Y_1,P_{\rm lo}\}$, and
\[
\mathrm{cr}_{Y_2}=u_{P_{\rm hi}}+q(R_{\rm hi})-\mu^2M'M_{R_{\rm hi}},\qquad \mathrm{cr}_{R_{\rm lo}}=q(R_{\rm lo})-\mu^2M'M_{R_{\rm lo}} .
\]
Their sum is $\sum_{i\le J}u_i+q(R')-\mu^2M'^2$. This equals $\Gamma(q,\mu)$ if $Y_0=\emptyset$. Otherwise it is at most $\Gamma(q,\mu)$, because
\[
(r_J-\mu^2M^2)-(q(R')-\mu^2M'^2)\ =\ a_0-\mu^2a_0^{3/2}(2M-a_0^{3/2})\ =\ a_0\big(1-\mu^2(2M\sqrt{a_0}-a_0^2)\big)\ \ge\ 0
\]
by (O1). Moreover $c_{Y_0}\le a_0\le1/\mu$. So it suffices to bound the sum of the \emph{excesses} $\mathrm{ex}_X=c_X(n)-\mathrm{cr}_X$ of the other five sets by $1/\mu$. In the following, $O(1/\mu)$ stands for terms that are at most $10^{-3}/\mu$ in absolute value. There are fewer than ten such terms. The terms $C_v'/n$ of the first certificate are of this kind, because $C_v'/C_*\le10^{-5}$.

\paragraph{(a) Atom $1$.} Let $Y_1=\{1\}$, so that $\gamma\qt_1\le u_1\le\frac12\qt_1$. If $\qt_1\ge4C_v^2/(\gamma^2n)$, then $C_v\sqrt{\qt_1/n}\le\frac\gamma2\qt_1\le\frac12u_1$. Otherwise $C_v\sqrt{\qt_1/n}\le2C_v^2/(\gamma n)=O(1/\mu)$ and $u_1=O(1/\mu)$. In both cases $\mathrm{ex}_{Y_1}\le-\gamma u_1+O(1/\mu)$.

\paragraph{(b) The set $P_{\rm lo}$.} Suppose that it is not empty, and let $a$ be the mass of its smallest atom. Let $P_a=\{i\in P:q_i=a\}$. This is a set $\{j,\dots,J\}$ as in (O2), and $P_a\subseteq P_{\rm lo}$. We have $M_{P_a}=\sqrt a\,q(P_a)$ and $\mu^2M\sqrt a\le\zeta$. As $u_i\le\frac12q_i$, (O2) gives $\frac12q(P_a)\le2\zeta q(P_a)+\mu^2a\,q(P_a)^2$, and hence $\mu^2a\,q(P_a)\ge\frac12-2\zeta\ge\frac14$. So every atom of $P_{\rm lo}$ has mass at least $a\ge\frac1{4\mu^2q(P_{\rm lo})}$. It follows that $A_{P_{\rm lo}}\le q(P_{\rm lo})\,(4\mu^2q(P_{\rm lo}))^{1/3}$ and $A_{P_{\rm lo}}^{3/4}\le\sqrt{2\mu}\,q(P_{\rm lo})$. As $C_*\ge8C_v^2/\gamma^2$,
\[
c_{P_{\rm lo}}\ \le\ C_v\sqrt{\frac2{C_*}}\;q(P_{\rm lo})+O(1/\mu)\ \le\ \frac\gamma2\,q(P_{\rm lo})+O(1/\mu)\ \le\ \frac12u_{P_{\rm lo}}+O(1/\mu).
\]
So $\mathrm{ex}_{P_{\rm lo}}\le-\frac12u_{P_{\rm lo}}+O(1/\mu)\le-\gamma u_{P_{\rm lo}}+O(1/\mu)$.

\paragraph{(c) The set $Y_2$.} As $M'\le M$, every atom of $Y_2$ has mass at least $\zeta^2/(\mu^4M^2)$. So $A_{Y_2}\le q(Y_2)\,(\mu^4M^2/\zeta^2)^{1/3}$, and the first certificate is at most
\[
\frac{C_v}{\sqrt{\zeta C_*}}\;q(Y_2)\Big(\frac{\mu^2M^2}{q(Y_2)}\Big)^{1/4}+O(1/\mu).
\]
The credit is at least $\gamma\,q(P_{\rm hi})+\frac38q(R_{\rm hi})=\gamma\,q(Y_2)$, because $1-\mu^2M'\sqrt{q_i}\ge\frac38$ on $R'$. Let $\Theta=\big(\frac{\gamma^2\zeta C_*}{4C_v^2}\big)^2$. The choice of $C_*$ gives $\Theta\ge5$. If $Y_2$ is \emph{heavy}, that is, $q(Y_2)\ge\mu^2M^2/\Theta$, then the first certificate is at most $\frac\gamma2q(Y_2)+O(1/\mu)$, and $\mathrm{ex}_{Y_2}\le-\frac\gamma2q(Y_2)+O(1/\mu)$. Otherwise we concede $Y_2$, and $\mathrm{ex}_{Y_2}\le q(Y_2)<\mu^2M^2/\Theta$.

\paragraph{(d) The set $R_{\rm lo}$.} Let $y=M_{R_{\rm lo}}$ and $S=S_{R_{\rm lo}}$, and suppose that $R_{\rm lo}\ne\emptyset$. Every $i\in R_{\rm lo}$ satisfies $\mu^2M'\sqrt{q_i}<\zeta$, so $S\le\zeta y/(\mu^2M')$. We have $\mathrm{ex}_{R_{\rm lo}}=\mu^2M'y-n^2y^2/(C_{\mathrm{ov}}\max\{1,n^2S\})$ if the second certificate is available, and $\mathrm{ex}_{R_{\rm lo}}=\mu^2M'y$ otherwise.
\begin{enumerate}[label=(d\arabic*),leftmargin=*,itemsep=1pt,topsep=2pt]
\item Let it be available with $n^2S\le1$. Then $\mathrm{ex}_{R_{\rm lo}}=\mu^2y\,(M'-C_*^2y/C_{\mathrm{ov}})\le C_{\mathrm{ov}}\,\mu^2M'^2/(4C_*^2)$. If $y\ge\frac12M'$, then $\mathrm{ex}_{R_{\rm lo}}\le-\mu^2M'^2$, because $C_*^2\ge6C_{\mathrm{ov}}$.
\item Let it be available with $n^2S>1$. Then $\mathrm{ex}_{R_{\rm lo}}=\mu^2M'y-\frac{y^2}{C_{\mathrm{ov}}S}\le\mu^2M'y\big(1-\frac1{C_{\mathrm{ov}}\zeta}\big)=-\mu^2M'y$.
\item Let it not be available, that is, $n^3y^2<C_W\max\{1,n^2S\}$. If $n^2S>1$, then $ny^2<C_WS\le C_W\zeta y/(\mu^2M')$, and hence $\mu^2M'y<C_W\zeta/n=O(1/\mu)$. If $n^2S\le1$, then $y^2<C_W/(C_*\mu)^3$ and $\mu^2M'y\le\sqrt{C_W/C_*^3}\,\sqrt\mu\,M'\le\sqrt{C_W/C_*^3}\,\max\{\mu^2M'^2,\frac1\mu\}$; here we distinguish $M'\ge\mu^{-3/2}$ and $M'<\mu^{-3/2}$. If in addition $y\ge\frac12M'$, then $\mu^2M'y\le2\mu^2y^2=O(1/\mu)$. So if $y\ge\frac12M'$, then in all cases $\mu^2M'^2\le2\mu^2M'y=O(1/\mu)$.
\end{enumerate}
Let $\kappa=\max\{C_{\mathrm{ov}}/(4C_*^2),\sqrt{C_W/C_*^3}\}$, which is less than $10^{-6}$. We have shown that $\mathrm{ex}_{R_{\rm lo}}\le\kappa\,\mu^2M'^2+O(1/\mu)$ in all cases, and that $\mathrm{ex}_{R_{\rm lo}}\le-\frac12\mu^2M'^2+O(1/\mu)$ if $M_{R_{\rm lo}}\ge\frac12M'$.

\paragraph{(e) The set $H$.} Let $H\ne\emptyset$. For $i\in H$ we have $g_i=(\varphi/\qt_i)^{1/3}$, so $u_i=\varphi^{1/3}\qt_i^{2/3}$ and $b_i=\mu^2\varphi^{4/3}\qt_i^{2/3}$. Let $\beta=\sum_Hb_i=\mu^2\varphi^{4/3}A_H$. Then $u_H=\varphi^{1/3}A_H=A_H^{3/4}\beta^{1/4}\mu^{-1/2}$, and
\[
C_v\sqrt{\frac{A_H^{3/2}}n}\ =\ \frac{C_v}{\sqrt{C_*}\,\beta^{1/4}}\,u_H\ =\ \frac{C_v\,\beta^{3/4}}{\sqrt{C_*}\,\mu^2\varphi} .
\]
Let $\beta_0=(2C_v)^4/C_*^2$. If $\beta\ge\beta_0$, the second expression is at most $\frac12u_H$, and $\mathrm{ex}_H\le O(1/\mu)$. If $\beta<\beta_0$, the last expression is at most $\frac{8C_v^4}{C_*^2\mu^2\varphi}$. As $H\ne\emptyset$, the whole budget is used, so the atoms of $\{1,\dots,J\}\setminus H=Y_1\cup P$ have total budget at least $1-\beta_0\ge\frac12$, and $u_{Y_1}+u_P\ge\frac1{2\mu^2\varphi}$ by (O3). In both cases
\[
\mathrm{ex}_H\ \le\ \eta_H\,(u_{Y_1}+u_{P_{\rm lo}}+u_{P_{\rm hi}})+O(1/\mu),\qquad \eta_H=\frac{16C_v^4}{C_*^2}\le\frac\gamma4 .
\]

\paragraph{Summation.} As $u_{P_{\rm hi}}\le\frac12q(P_{\rm hi})\le\frac12q(Y_2)$, (a), (b) and (e) give
\[
\sum_X\mathrm{ex}_X\ \le\ \frac\gamma8\,q(Y_2)+\mathrm{ex}_{Y_2}+\mathrm{ex}_{R_{\rm lo}}+O(1/\mu) .
\]
Moreover $\mu^2M^2\le2\mu^2M'^2+2\mu^2a_0^3\le2\mu^2M'^2+\frac2\mu$ if $Y_0\ne\emptyset$, and $M=M'$ otherwise. If $Y_2$ is heavy, then $\frac\gamma8q(Y_2)+\mathrm{ex}_{Y_2}\le-\frac{3\gamma}8q(Y_2)+O(1/\mu)$. If it is not heavy, this sum is at most
\[
\Big(1+\frac\gamma8\Big)\frac{\mu^2M^2}\Theta\ \le\ 0.42\,\mu^2M'^2+\frac{0.42}\mu .
\]

\emph{If $M_{R_{\rm lo}}\ge\frac12M'>0$,} then $\mathrm{ex}_{R_{\rm lo}}\le-\frac12\mu^2M'^2+O(1/\mu)$, and the total excess is at most $\frac{0.42}\mu+O(1/\mu)$.

\emph{If $M_{R_{\rm hi}}>\frac12M'$,} then $\mu^2M'M_{R_{\rm hi}}\le\frac58q(R_{\rm hi})$ yields $q(Y_2)\ge q(R_{\rm hi})\ge\frac45\mu^2M'^2$. If $\mu^2M'^2\ge\frac1\mu$, then $\mu^2M^2\le4\mu^2M'^2\le5q(Y_2)\le\Theta\,q(Y_2)$. So $Y_2$ is heavy, and as $\mathrm{ex}_{R_{\rm lo}}\le\frac54\kappa\,q(Y_2)+O(1/\mu)\le\frac\gamma8q(Y_2)+O(1/\mu)$, the total excess is $O(1/\mu)$. If $\mu^2M'^2<\frac1\mu$, the total excess is at most $\frac{0.84}\mu+\frac\kappa\mu+O(1/\mu)$.

\emph{If $M'=0$,} then $R_{\rm lo}=R_{\rm hi}=\emptyset$, and the total excess is at most $\frac{0.42}\mu+O(1/\mu)$.

In all cases the total excess is at most $\frac1\mu$. Together with $c_{Y_0}\le\frac1\mu$ this proves the lemma. \jmlrQED

\section{Direct proof for constant error: constants and formal verification}\label{app:dconst}

All constants in the direct proof are explicit, except for the constant $C_{\mathrm{VV}}$ of the tester of \citet{ValiantV17}, which is used in Lemma~\ref{lem:vvregion}. Table~\ref{tab:const} lists them.

\begin{table}[ht]
\centering
\small
\begin{tabular}{@{}lll@{}}
\toprule
Constant & Value & Where\\
\midrule
$C_v$, $C_v'$ & $\max\{25,5\sqrt{C_{\mathrm{VV}}}\}$, $\max\{40,10\,C_{\mathrm{VV}}\}$ & first certificate, Lemma~\ref{lem:vvregion}\\
$C_Z$, $C_{\mathrm{ov}}$, $C_W$ & $300$, $415$, $19400$ & second certificate, Lemma~\ref{lem:wz}\\
$\gamma$, $\zeta$ & $\frac38$, $\frac1{2C_{\mathrm{ov}}}$ & proof of Lemma~\ref{lem:compare-main}\\
$C_*$; additive loss & $52800\,C_v^2$; $2/\mu$ & Lemma~\ref{lem:compare-main}\\
$C_1$ as a function of $C_0$ & $2.17\,(112\,C_0+2.2)^2$ & Lemma~\ref{lem:slack}\\
$C_0$, $C_1$ in the lower bound & $221$, $1.33\cdot10^9$ & Proposition~\ref{prop:real}, Section~\ref{sec:directlb}\\
$C_0$, $C_1$ in the upper bound & $3$, $2.5\cdot10^5$ & Section~\ref{sec:directub}\\
threshold for $g_i$; $n_0/\mu_1$ & $0.19$; $40$ & Lemma~\ref{lem:reg}\\
\bottomrule
\end{tabular}
\caption{Constants of the direct proof.}
\label{tab:const}
\end{table}

In Theorem~\ref{thm:direct}, the lower bound $\nstar\ge\Nd/25600$ requires $\eps\Nd\ge1.33\cdot10^9$. If this fails, then $\nstar\ge\frac1{18\eps}\ge\Nd/(18\cdot1.33\cdot10^9)$. So for all $q$ and all $\eps<\frac12$,
\[
4\cdot10^{-11}\,\max\Big\{\frac1\eps,\Nd\Big\}\ \le\ \nstar(q,\eps)\ \le\ 2.2\cdot10^{11}\,C_v^2\,\max\Big\{\frac1\eps,\Nd\Big\} .
\]
The large constants come from the terms of order $1/\eps$, that is, from the quadratic dependence of $C_1$ on $C_0$ in the slack lemma. If $\eps\Nd$ is large, the constants are $\frac1{25600}$ and $844800\,C_v^2$. They come from three places: from the certificates, which use Chebyshev's inequality (the factor $52800\,C_v^2$ is proportional to $C_{\mathrm{ov}}C_v^2$); from the shift of the largest atom in Proposition~\ref{prop:real}, which costs a factor $1600$ in the sample size; and from the factor $8$ in the slack lemma.

\paragraph{Formal verification.} Lemma~\ref{lem:explicit} and Lemma~\ref{lem:slack} are formally verified in Lean~4 with Mathlib, together with the optimality of the amplitudes $\min\{\frac12,(\varphi/\qt_i)^{1/3}\}$, which both proofs use. The formal proofs have no gaps and depend only on the three standard axioms of Lean and Mathlib. In the formal statements the atoms are indexed from $0$, and the sample size enters as $n^2$. The formal slack lemma assumes that some configuration attains $\Gamma(q,n)$, which holds by compactness. The other parts of the proof are not formalized: the tests and priors, the comparison lemma and the regularization lemma. We checked the numerical inequalities between constants in the direct proof with interval arithmetic.

\section{Simple tests for constant error}\label{app:dtrunc}

\subsection{The truncated test}

\begin{proof}[Proof of Proposition~\ref{prop:trunc}]
Let $S=\{1,\dots,J\}$ and $q'=q_S/q(S)$. Note that $q(S)=1-r_J>\frac12$ and $d<\frac12$. Let $n$ be the number of samples, and let $n_S$ be the number of samples in $S$. If the first step does not reject, then $n_S\ge n\,(q(S)-\frac d4)\ge\frac38n$. The tester of \citet{ValiantV17}, repeated a constant number of times, has error probability at most $\frac1{10}$ with $C'(1/d+\norm{q'_{-\max}}_{2/3}/d^2)$ samples. As $\norm{q'_{-\max}}_{2/3}\le2\,\norm{(q_2,\dots,q_J)}_{2/3}$, there are enough samples in $S$ if $C$ is large.

\emph{Under $q$.} The variance of $n_S/n$ is at most $r_J/n$. Moreover $r_J\le\norm{(\qt_1,q_2,\dots,q_J)}_{2/3}$: if $q_1\ge r_J$, then $\qt_1\ge r_J$ because also $1-q_1\ge r_J$; and if $q_1<r_J<\frac12$, then $\qt_1=q_1$ and the quasinorm is at least $q(S)>\frac12$. So for $C\ge160$, Chebyshev's inequality shows that the first step rejects with probability at most $\frac1{10}$. Given the set of samples that fall into $S$, these samples are independent with law $q'$, and the second step rejects with probability at most $\frac1{10}$.

\emph{Under $p$ with $\TV(p,q)>\eps$.} Let $\Delta=|p(S)-q(S)|$. The variance of $n_S/n$ is at most $(1-p(S))/n\le(r_J+\Delta)/n$. If $\Delta>\frac d2$, then the first step accepts only if $|n_S/n-p(S)|\ge\Delta-\frac d4\ge\frac\Delta2$. This has probability at most $\frac{4(r_J+\Delta)}{n\Delta^2}\le\frac{16\,r_J}{nd^2}+\frac8{nd}\le\frac1{10}$ if $C$ is large. If $\Delta\le\frac d2$, let $D=\sum_{i\le J}(q_i-p_i)_+$. Then $D\ge\TV(p,q)-r_J>d$, and
\[
\sum_{i\le J}|p_i-q_i|\ =\ 2D-(q(S)-p(S))\ >\ \tfrac32d,\qquad
\sum_{i\le J}\Big|\frac{p_i}{p(S)}-\frac{q_i}{q(S)}\Big|\ \ge\ \frac{\sum_{i\le J}|p_i-q_i|-\Delta}{q(S)}\ >\ d .
\]
So the total variation distance of the conditional distributions is more than $\frac d2$, and the second step rejects with probability at least $\frac9{10}$, unless the first step has rejected already.
\end{proof}

The term with $\qt_1$ is necessary. If all atoms except atom $1$ are tiny and $1-q_1$ is slightly less than $\eps$, then the problem is to estimate $q_1$ up to an error of about $\eps-(1-q_1)$. This is the case $J=1$. We write
\begin{equation}\label{eq:U}
U(q,\eps)=\min_{J:\,r_J<\eps}\Big[\frac1{\eps-r_J}+\frac{\norm{(\qt_1,q_2,\dots,q_J)}_{2/3}}{(\eps-r_J)^2}\Big]
\end{equation}
for the best bound that the truncated test gives.

\paragraph{Zipf's law.} Let $q_i=1/(iH)$ for $i\le k$ with $H=\sum_{i\le k}1/i$, and let $0<\eps<\frac12$ be fixed. Take $J=\lfloor e\,k\,e^{-\eps H}\rfloor$, which for large $k$ is between $1$ and $k$ and satisfies $J\ge e^{-1/2}\cdot e\,k\,e^{-\eps H}$. Then
\[
r_J\,\le\,\frac1H\ln\frac kJ\,\le\,\eps-\frac1{2H},\quad\
\norm{(q_1,\dots,q_J)}_{2/3}\,=\,\frac1H\Big(\sum_{i\le J}i^{-2/3}\Big)^{3/2}\le\,\frac{(3J^{1/3})^{3/2}}H\,\le\,\frac{5.2\sqrt J}H .
\]
As $J\le e\,k^{1-\eps}$, this gives $U(q,\eps)\le2H+4H^2\cdot5.2\,\sqrt{e\,k^{1-\eps}}/H\le C\,k^{(1-\eps)/2}\ln k$. By \citet{Dewas26harm,Dewas26} and Proposition~\ref{prop:zipf} this is the order of $\nstar(q,\eps,\frac13)$.

\subsection{Collisions in a flat tail}\label{app:coll}

If the tail is heavier than $\eps$, a test has to make sure that the mass of the tail is not moved to few atoms. If all atoms of the tail are equal, it suffices to count collisions.

\begin{lemma}[Flat tail]\label{lem:coll}
Let $R$ be a set of atoms of equal mass $a$ with total mass $t$, and let $0<u\le\frac t{64}$. In the Poissonized model with parameter $n=300\,\sqrt{u/a}\,/t$ there is a test that accepts $q$ and rejects every $p$ with $p(R_0)\ge\frac t2$ for some set $R_0\subseteq R$ of at most $u/a$ atoms, each with probability at least $\frac78$.
\end{lemma}
\begin{proof}
Let $Z=\frac12\sum_RX_i(X_i-1)$. For every $p$ we have $\E Z=\frac{n^2}2\sum_Rp_i^2$ and
\[
\mathrm{Var}\,Z=n^3\sum_Rp_i^3+\frac{n^2}2\sum_Rp_i^2\ \le\ (2\,\E Z)^{3/2}+\E Z .
\]
Let $c=300$. Under $q$, $\E Z=\frac12n^2ta=\frac{c^2u}{2t}\le\frac{c^2}{128}$. Under $p$ as in the lemma, the Cauchy--Schwarz inequality gives $\sum_Rp_i^2\ge(\frac t2)^2\frac au$, so that $\E Z\ge\frac{c^2}8$. We reject if $Z\ge\frac{c^2}{16}$. By Markov's inequality, the error under $q$ is at most $\frac18$. By Chebyshev's inequality, the error under $p$ is at most $4\,\mathrm{Var}(Z)/(\E Z)^2\le\frac{32}c+\frac{32}{c^2}\le\frac18$.
\end{proof}

This is the classical collision statistic \citep{GoldreichR00,ChanDVV14,DiakonikolasK16}, restricted to $R$. Let $M_R=\sum_Rq_i^{3/2}=t\sqrt a$. Then the lemma says that a mass $u$ of the order $n^2M_R^2$ of atoms has to remain visible. This is the part of the mass that is not hidden in Lemma~\ref{lem:tail}.

\paragraph{Example.} Let $q$ be as in Proposition~\ref{prop:sep}, with two atoms of mass $\frac13$ and $K$ atoms of mass $\frac1{3K}$, let $\eps=\frac{1-\eta}3$ with $\eta\le\frac1{192}$, and let $K\ge3\eta^{-5}$. We describe a test that has error probability at most $\frac13$ and uses at most $C\sqrt{\eta K}$ samples, which is optimal by Proposition~\ref{prop:sep}. It rejects if the empirical frequency of atom $1$ or of atom $2$ differs from $\frac13$ by more than $\frac\eta{20}$, or if the test of Lemma~\ref{lem:coll} rejects for the set $R$ of the light atoms, with $a=\frac1{3K}$, $t=\frac13$ and $u=\eta$.

As $\sqrt{\eta K}\ge\eta^{-2}$, the two empirical frequencies have errors of at most $\frac\eta{20}$ with probability at least $0.9$ if $C$ is large. So $q$ is accepted with probability at least $\frac23$. Let $\TV(p,q)>\eps$. If $|p_1-\frac13|$ or $|p_2-\frac13|$ is larger than $\frac\eta{10}$, then $p$ is rejected with probability at least $0.9$. Otherwise
\[
\sum_{i\in R}(q_i-p_i)_+\ \ge\ \eps-\frac\eta5\ =\ \frac13-\frac{8\eta}{15} .
\]
So the set $R_0=\{i\in R:p_i\ge q_i\}$ satisfies $q(R_0)\le\frac{8\eta}{15}$, and hence it has at most $\frac{8\eta}5K\le u/a$ atoms. Moreover $p(R)\ge\frac13-\frac\eta5$ and $p(R\setminus R_0)\le\frac13-\big(\frac13-\frac{8\eta}{15}\big)=\frac{8\eta}{15}$, so that $p(R_0)\ge\frac13-\frac{11\eta}{15}\ge\frac t2$. By Lemma~\ref{lem:coll}, $p$ is rejected with probability at least $\frac78$. The number of samples in the lemma is of order $\sqrt{u/a}/t=3\sqrt{3\eta K}$.

\section{Numerical experiments and checks}\label{app:num}

Nothing in this appendix is used in the proofs.

\subsection{Certified sample sizes}\label{app:cert}

We give the details of the comparison in Section~\ref{sec:exp}. All tests reject if $S=\sum_is_i(X_i)\ge t$, with independent $X_i\sim\Poi(np_i)$. Our test uses the scores \eqref{eq:score}. The statistic of \citet{ValiantV17} has $s_i(X)=q_i^{-2/3}[(X-nq_i)^2-X]$, and the modified $\chi^2$ statistic \citep{AcharyaDK15} has $q_i^{-1}$ in place of $q_i^{-2/3}$. For the $\ell_1$ statistic, used by \citet{DiakonikolasGPP18} for uniform $q$, we take $s_i(X)=|X-nq_i|-aX$, where $a$ makes the sum uncorrelated with the number of samples.

\paragraph{Type I error.} We compute the law of $S$ under $q$ by fast Fourier transforms on a lattice with at least $2^{17}$ points. Values between two lattice points are split between them such that the mean is preserved. The threshold $t$ is the smallest one for which the type I error is at most $\delta$.

\paragraph{Type II error.} The following lemma gives an upper bound for all alternatives at once. We call a function $s$ on $\{0,1,2,\dots\}$ convex if $s(l+1)-s(l)$ is non-decreasing. The scores of all tests in the comparison are convex.

\begin{lemma}[Certificate]\label{lem:cert}
Let $s_1,\dots,s_k$ be convex and $\theta>0$. For $\mu\ge0$ let $\varphi_i(\mu)=\ln\E_\mu e^{-\theta s_i(X)}$.
\begin{enumerate}[label=(\alph*),leftmargin=*,itemsep=1pt,topsep=2pt]
\item The functions $\varphi_i$ are concave.
\item If $\TV(p,q)\ge\eps$, then for all $\beta\in\mathbb R$ and $\gamma\ge0$
\[
\ln\Pr_p(S<t)\ \le\ \theta t+\beta-\gamma\eps+\sum_{i=1}^k\max_{0\le z\le1}\big[\varphi_i(nz)-\beta z+\gamma(q_i-z)_+\big].
\]
\end{enumerate}
\end{lemma}
\begin{proof}
(a) Let $f(l)=e^{-\theta s_i(l)}$. A convex function is bounded from below by an affine one, so $\E_\mu f<\infty$. As $\frac d{d\mu}\E_\mu f=\E_\mu[f(X+1)-f(X)]$, the derivative $\varphi_i'(\mu)=\E_\mu f(X+1)/\E_\mu f(X)-1$ is the mean of $g(l)=f(l+1)/f(l)-1$ under the law on $\{0,1,2,\dots\}$ with weights proportional to $f(l)\mu^l/l!$. This law increases stochastically with $\mu$, because its likelihood ratios are monotone, and $g$ is non-increasing, because $s_i$ is convex. So $\varphi_i'$ is non-increasing.

(b) By Markov's inequality, $\ln\Pr_p(S<t)\le\theta t+\sum_i\varphi_i(np_i)$. By $\sum_ip_i=1$ and $\sum_i(q_i-p_i)_+\ge\eps$, the last sum is at most $\beta-\gamma\eps+\sum_i[\varphi_i(np_i)-\beta p_i+\gamma(q_i-p_i)_+]$.
\end{proof}

By (a), the function in brackets is concave on $[0,q_i]$ and on $[q_i,1]$, so each maximum is found by a one-dimensional search. We minimize over $\theta$, and obtain good values of $\beta$ and $\gamma$ from a linear program over a grid of masses $z$, in which equal atoms are grouped and the numbers of atoms are relaxed to real numbers. The bound itself does not depend on the grid. We report an $n$ for which it is at most $\ln\delta$, while at some $n$ smaller by at most $0.5\%$ it is larger.

\paragraph{The $\ell_1$ statistic.} For the two quadratic statistics, $\sum_is_i(X_i)$ is uncorrelated with the number of samples $\sum_iX_i$ under $q$. For $\sum_i|X_i-nq_i|$ this is not true, and random changes of the number of samples would cover up small deviations. So we subtract $a\sum_iX_i$ with $a=\frac1n\sum_i\E_{nq_i}\big[|X-nq_i|\,(X-nq_i)\big]$.

\paragraph{Lower bound for every test.} We draw a random $p$, for which $\sum_ip_i=1$ and $\TV(p,q)>\eps$ always hold. For each scale, that is, for all atoms of the same mass $v$, we choose one of three kinds of changes.
\begin{itemize}[leftmargin=*,itemsep=1pt,topsep=2pt]
\item All atoms get the same new mass, which is not random.
\item The atoms are divided into blocks of $K\in\{2,4,\dots,64\}$ atoms. In each block, a random set of a fixed size gets the mass $av$, and the other atoms get the mass $bv$, with $a\le1\le b$.
\item A random set of a fixed size gets the mass $bv$, and the other atoms are deleted.
\end{itemize}
The random sets are independent and uniformly distributed. The likelihood ratio between the law of the counts under this random $p$ and their law under $q$ is then a product of independent factors. The factor of a block is an elementary symmetric polynomial of the numbers $(b/a)^{X_i}$, up to a simple term, and for a scale of the third kind the likelihood ratio depends only on the number of samples and the number of different atoms among them. So we can enumerate the values of each factor and their probabilities, and compute the law of the logarithm of the product by a fast Fourier transform. To keep rounding errors small compared to $\delta$, we apply it to the law that has a density proportional to the square root of the likelihood ratio with respect to the law under $q$.

This gives the type II error of the likelihood ratio test with type I error $\delta$. If it exceeds $\delta$, then no test with $\Poi(n)$ samples has both errors at most $\delta$, and the same holds for every smaller $n$, because samples can be discarded at random. We choose the sizes and masses such that the affinity between the two laws is large, by sequential quadratic programming under the two constraints; the bound is valid for every choice. As a check, we drew $p$ and the counts at random in five cases and evaluated the likelihood ratio by other formulas. The mass was always $1$, the distance was always more than $\eps$, and the type II error agreed with the computed value within the statistical accuracy.

\paragraph{Accuracy.} All values were computed in double precision, not in interval arithmetic. We computed every entry of Table~\ref{tab:exp} again at the printed value of $n$, on lattices that are four times finer. For the tests, the type I error and the certificate for the type II error were at most $1.04\,\delta$. For the lower bounds, the type II error of the likelihood ratio test was always more than $\delta$.

\begin{table}[p]
\centering
\footnotesize
\begin{tabular}{@{}lrrrrrrrr@{}}
\toprule
$\delta$ & $10^{-1}$ & $10^{-2}$ & $10^{-3}$ & $10^{-4}$ & $10^{-5}$ & $10^{-6}$ & $10^{-8}$ & $10^{-10}$\\
\midrule
\multicolumn{9}{@{}l}{\emph{Dyadic reference, $k=2^{20}-1$, $\eps=\frac14$}}\\
lower bound & 5{,}730 & 10{,}300 & 13{,}700 & 16{,}500 & 18{,}900 & 21{,}000 & 24{,}800 & 28{,}200\\
our test & 12{,}600 & 19{,}300 & 24{,}200 & 28{,}300 & 31{,}900 & 35{,}300 & 41{,}000 & 46{,}000\\
VV & 11{,}300 & 17{,}400 & 22{,}100 & 25{,}900 & 29{,}300 & 32{,}300 & 37{,}800 & 42{,}500\\
modified $\chi^2$ & 26{,}700 & 41{,}400 & 52{,}500 & 61{,}600 & 69{,}700 & 76{,}900 & 89{,}800 & 101{,}000\\
$\ell_1$ & 447{,}000 & 455{,}000 & 460{,}000 & 465{,}000 & 468{,}000 & 473{,}000 & 481{,}000 & 486{,}000\\[2pt]
\multicolumn{9}{@{}l}{\emph{Dyadic reference, $k=2^{20}-1$, $\eps=\frac12$}}\\
lower bound & 759 & 1{,}390 & 1{,}840 & 2{,}240 & 2{,}590 & 2{,}890 & 3{,}430 & 3{,}920\\
our test & 1{,}810 & 2{,}980 & 3{,}810 & 4{,}500 & 5{,}230 & 5{,}800 & 6{,}860 & 7{,}740\\
VV & 3{,}390 & 5{,}470 & 6{,}960 & 8{,}230 & 9{,}310 & 10{,}300 & 12{,}100 & 13{,}600\\
modified $\chi^2$ & 8{,}440 & 13{,}300 & 16{,}800 & 19{,}800 & 22{,}400 & 24{,}700 & 28{,}800 & 32{,}500\\
$\ell_1$ & 16{,}000 & 17{,}200 & 18{,}000 & 18{,}800 & 19{,}500 & 19{,}900 & 21{,}100 & 22{,}400\\[2pt]
\multicolumn{9}{@{}l}{\emph{Dyadic reference, $k=2^{20}-1$, $\eps=\frac34$}}\\
lower bound & 116 & 222 & 307 & 380 & 449 & 512 & 626 & 730\\
our test & 319 & 551 & 752 & 922 & 1{,}080 & 1{,}230 & 1{,}520 & 1{,}760\\
VV & 737 & 2{,}250 & 2{,}940 & 3{,}550 & 4{,}070 & 4{,}550 & 5{,}390 & 6{,}140\\
modified $\chi^2$ & 4{,}260 & 6{,}870 & 8{,}700 & 10{,}300 & 11{,}700 & 12{,}800 & 15{,}000 & 16{,}900\\
$\ell_1$ & 666 & 875 & 1{,}030 & 1{,}160 & 1{,}280 & 1{,}410 & 1{,}630 & 1{,}830\\[2pt]
\multicolumn{9}{@{}l}{\emph{Dyadic reference, $k=2^{10}-1$, $\eps=\frac12$}}\\
lower bound & 73 & 140 & 192 & 240 & 283 & 324 & 390 & 455\\
our test & 167 & 257 & 340 & 396 & 454 & 515 & 615 & 736\\
VV & 162 & 258 & 335 & 401 & 461 & 516 & 619 & 713\\
modified $\chi^2$ & 252 & 398 & 513 & 612 & 702 & 784 & 939 & 1{,}090\\
$\ell_1$ & 307 & 394 & 462 & 518 & 567 & 613 & 708 & 794\\[2pt]
\multicolumn{9}{@{}l}{\emph{Uniform reference, $k=10^5$, $\eps=\frac14$}}\\
lower bound & 4{,}750 & 8{,}640 & 11{,}200 & 13{,}500 & 15{,}600 & 17{,}400 & 20{,}400 & 22{,}400\\
our test & 6{,}560 & 10{,}300 & 13{,}100 & 15{,}500 & 17{,}500 & 19{,}400 & 22{,}800 & 25{,}600\\
VV, modified $\chi^2$ & 6{,}550 & 10{,}300 & 13{,}100 & 15{,}400 & 17{,}500 & 19{,}400 & 22{,}700 & 25{,}500\\
$\ell_1$ & 6{,}570 & 10{,}400 & 13{,}100 & 15{,}500 & 17{,}600 & 19{,}400 & 22{,}900 & 25{,}700\\[2pt]
\multicolumn{9}{@{}l}{\emph{Uniform reference, $k=10^5$, $\eps=\frac12$}}\\
lower bound & 1{,}370 & 2{,}480 & 3{,}290 & 3{,}950 & 4{,}530 & 5{,}040 & 5{,}940 & 6{,}730\\
our test & 1{,}860 & 2{,}900 & 3{,}670 & 4{,}310 & 4{,}870 & 5{,}380 & 6{,}250 & 7{,}030\\
VV, modified $\chi^2$ & 1{,}870 & 2{,}920 & 3{,}710 & 4{,}370 & 4{,}960 & 5{,}470 & 6{,}390 & 7{,}200\\
$\ell_1$ & 1{,}860 & 2{,}900 & 3{,}680 & 4{,}330 & 4{,}890 & 5{,}410 & 6{,}310 & 7{,}080\\[2pt]
\multicolumn{9}{@{}l}{\emph{Uniform reference, $k=10^5$, $\eps=\frac34$}}\\
lower bound & 570 & 1{,}030 & 1{,}360 & 1{,}640 & 1{,}880 & 2{,}100 & 2{,}480 & 2{,}800\\
our test & 769 & 1{,}210 & 1{,}540 & 1{,}810 & 2{,}050 & 2{,}250 & 2{,}630 & 2{,}960\\
VV, modified $\chi^2$ & 767 & 1{,}220 & 1{,}550 & 1{,}830 & 2{,}080 & 2{,}300 & 2{,}670 & 3{,}020\\
$\ell_1$ & 768 & 1{,}220 & 1{,}550 & 1{,}830 & 2{,}060 & 2{,}270 & 2{,}660 & 2{,}990\\
\bottomrule
\end{tabular}
\caption{Expected numbers of samples. For the four tests, the type I error is $\delta$ and the type II error is certified to be at most $\delta$ for all alternatives, up to numerical errors of at most $4\%$ (see ``Accuracy''); the numbers are rounded up to three digits. No test with a Poisson number of samples can do with fewer than the lower bound, which is rounded down. ``VV'' is the statistic of \citet{ValiantV17}; for uniform references it is a multiple of the modified $\chi^2$ statistic. The dyadic reference has $2^j$ atoms of mass $2^{-j}/J$ for $0\le j<J$, with $J=20$ or $J=10$.}
\label{tab:exp}
\end{table}

\begin{table}[t]
\centering
\small
\begin{tabular}{@{}lrrrrrr@{}}
\toprule
 & \multicolumn{2}{c}{$\eps=1/4$} & \multicolumn{2}{c}{$\eps=1/2$} & \multicolumn{2}{c@{}}{$\eps=3/4$}\\
\cmidrule(lr){2-3}\cmidrule(lr){4-5}\cmidrule(l){6-7}
$\delta$ & $10^{-2}$ & $10^{-6}$ & $10^{-2}$ & $10^{-6}$ & $10^{-2}$ & $10^{-6}$\\
\midrule
our test & 19{,}300 & 35{,}300 & 2{,}980 & 5{,}800 & 551 & 1{,}230\\
our test with $\eta=0$ & 17{,}500 & 32{,}300 & 4{,}000 & 7{,}690 & 905 & 1{,}820\\
quadratic scores, our weights & 20{,}800 & 39{,}100 & 5{,}580 & 10{,}900 & 1{,}190 & 2{,}520\\
scores with one kink, VV weights & 20{,}700 & 45{,}400 & 6{,}710 & 13{,}600 & 3{,}550 & 7{,}320\\
quadratic scores, VV weights & 17{,}400 & 32{,}300 & 5{,}470 & 10{,}300 & 2{,}250 & 4{,}550\\
two-part test of \citet{ValiantV17} & 61{,}200 & 114{,}000 & 7{,}990 & 15{,}200 & 2{,}160 & 4{,}240\\
\bottomrule
\end{tabular}
\caption{Which part of the test matters? Certified sample sizes as in Table~\ref{tab:exp}, for the dyadic reference with $k=2^{20}-1$.}
\label{tab:abl}
\end{table}

\paragraph{Ratios.} For the dyadic reference with $k=2^{20}-1$ and $\eps=\frac14,\frac12,\frac34$, the VV statistic needs $0.90$--$0.92$, $1.8$--$1.9$ and $2.3$--$4.1$ times as many samples as our test, the modified $\chi^2$ statistic $2.1$--$2.2$, $4.2$--$4.7$ and $9.6$--$13.4$ times, and the $\ell_1$ statistic $11$--$35$, $2.9$--$8.8$ and $1.0$--$2.1$ times.

\paragraph{Which part of the test matters?} Table~\ref{tab:abl} compares variants of the tests. With $\lambda_i=nq_i$, ``quadratic scores, our weights'' means $s_i(X)=t_i\max\{1,\lambda_i\}^{-1/2}[(X-\lambda_i)^2-X]$ with $t_i$ from \eqref{eq:xpsi}, and ``scores with one kink, VV weights'' means \eqref{eq:score} with $\eta=0$ and $t_i=q_i^{-2/3}\max\{1,\lambda_i\}^{1/2}$. The powers of $\max\{1,\lambda_i\}$ are chosen such that, for the same $t_i$, both forms of the score are of the same order a few standard deviations away from the mean. For $\eps\ge\frac12$, scores with a kink are better than quadratic ones only in combination with saturating weights, and the term with $\eta$ saves about $25\%$ to $40\%$ of the samples. For $\eps=\frac14$ this term costs about $10\%$, and saturating weights matter less, because only the atoms of the three lightest scales have $\lambda_i<\psi$, so that $x_i>\frac12$. \citet{ValiantV17} use their statistic only for part of the atoms: the largest atom is left out, and the lightest atoms of total mass at most $\frac\eps8$ are only counted. The last row shows this test, with the type I error split evenly between its two parts, and with exact thresholds. At $\eps\le\frac12$ it needs more samples than the statistic for all atoms, because an adversary can put the mass that it removes elsewhere on the largest atom.

In the right panel of Figure~\ref{fig:compare}, the VV statistic needs three times as many samples for $\delta=10^{-2}$ as for $\delta=10^{-1}$. Here the type I error comes mainly from single repeated observations of very light atoms, which have large weights. At $n=737$, for example, a single pair can lift the statistic from its mean above the threshold, and under $q$ such a pair occurs with probability $0.08$ for $\delta=10^{-1}$ and $0.009$ for $\delta=10^{-2}$. So the threshold increases quickly as $\delta$ decreases, from $0.8$ to $4.0$ standard deviations above the mean.

\paragraph{The parameter $\eta$.} We used $\eta=0.2$ throughout. We also tried $\eta=0.05,0.1,0.3,0.4,0.6$ in 16 cases (the dyadic references with $\delta=10^{-1},10^{-2},10^{-6},10^{-10}$). The best of these values was $0.4$ for $k=2^{20}-1$ and $\eps\ge\frac12$, and $0.05$ in the other cases. With $\eta=0.2$ the test needed at most $23\%$ more samples than with the best value.

\paragraph{How tight is the certificate?} The linear program also yields an alternative $p$ (with real numbers of atoms, as above) that almost maximizes $\E_pe^{-\theta S}$. For the dyadic reference with $k=2^{20}-1$, the three distances and $\delta=10^{-2},10^{-3}$, we computed the type II errors of the four tests under this $p$ by fast Fourier transforms. They are smaller than the certificate by a factor of $7$ to $10$ for our test, $3$ to $9$ for VV, $6$ to $10$ for the modified $\chi^2$ statistic and $8$ to $15$ for the $\ell_1$ statistic. This is the usual loss in Markov's inequality. So the certified sample sizes are somewhat pessimistic for all four tests. In at least $40{,}000$ simulated runs for each case, both error frequencies agreed with the computed values within the statistical accuracy.

\paragraph{The points in Figure~\ref{fig:price}.} Here we used a test with two parts, as in Appendix~\ref{app:upper}, with $\kappa=1$ and $\eta=0.2$. It rejects if the number of samples outside the largest atom or the sum of the scores of all atoms (with $\sum_iq_ix_i=\eps$) is too large. Each part has type I error at most $\frac\delta2$, and for all alternatives that the first part does not detect, the type II error of the second part is certified as above. As $\delta$ goes down to $e^{-10000}$ here, we used Chernoff bounds instead of Fourier transforms for all points, and we added masses to the grid of the linear program until its value agreed with the certificate up to $0.01$. For $\eps=\frac32r$ the first part suffices. The certified sample sizes are $1.7$ to $11$ times $N$. In the figure, they are divided by $N$ at $\delta=\frac13$, as the lines are, and by one more constant for each line: $1.7$, $2.3$, $6.9$ and $8.5$, from bottom to top.

\paragraph{Running time.} For references with $10^5$, $10^6$ and $10^7$ different masses, our implementation computed $\psi$, all scores and a threshold (by Markov's inequality) in $0.6$, $7$ and $70$ seconds on one processor core. The decision itself takes only a pass over the sample.

\subsection{Checks of the formulas}

As a safeguard against errors in the statements, we compared our formulas with values of $\nstar$ that were computed without them. All instances were drawn at random over many orders of magnitude, some of them close to critical distances, where $\tau$ or $\eps$ is close to the total mass of some of the atoms.

\paragraph{Values of $\nstar$.} For $k=2$, all optimal tests are threshold tests for a binomial count, and $\nstar$ can be computed exactly for $\eps\ge\frac12$, and up to a small factor for $\eps<\frac12$, where there are two sides. For $k=3,4$ and few samples, we solved linear programs over all randomized tests, against a fine grid of alternatives. For uniform references, for one heavy atom with a uniform tail, and for references with two or three scales, we computed errors of explicit tests and mixtures of alternatives, which give upper and lower bounds for $\nstar$. If there is one atom and the remaining mass lies on atoms so small that they are never observed twice, then the number of samples at the large atom is a sufficient statistic, and $\nstar$ can again be computed from binomial distributions. Finally, we used the limit of many atoms, as described next.

\paragraph{Many light atoms.} For $k=2$ the hiding capacity $V$ is never the dominant term in \eqref{eq:N}. To test this term, and also Theorems~\ref{thm:large} and~\ref{thm:one}, we let $L\to\infty$ in proportion to $n$ and to the number of atoms, with one to five classes of light atoms, and with or without one heavy atom. The adversary chooses the empirical law of the masses in each class. Then the sum of the two error exponents of the best test has a variational formula, by the method of types. Errors $e^{-L}$ are possible if $L$ is at most half of this sum, and impossible if $L$ exceeds the sum; Table~\ref{tab:num} includes this uncertainty.

For a Poisson number of samples with mean $n$, let $P(n)$ be the minimum of the sum over all alternatives. We enclosed it between a cutting-plane bound and the value at a feasible point. For exactly $n$ samples, only types with $n$ samples are possible. With a Lagrange multiplier for this constraint, the minimax theorem of \citet{Sion58} gives the value $\max_{t>0}[P(tn)-2n(t-1-\ln t)]$, which we computed on a grid of values of $t$. In eleven cases with a known answer, it was accurate to $4\%$.

For $\eps<\frac12$ we used Poisson samples and $n\ge3L$. The two ends of the enclosure differed by at most $10\%$ in all $1{,}637$ instances, and a finer grid of masses changed them by at most $8\%$. In $1{,}594$ instances $V$ was larger than $\frac\eps2$ at the solution of \eqref{eq:N}, and the second term of $N$ was larger than $\frac L\eps$. For $\eps>\frac12$ we used Poisson samples for $n\ge3L$, where the two ends also differed by at most $10\%$, and exactly $n$ samples for $L/n$ up to $6$, where they differed by at most $20\%$. In $627$ test cases, a finer grid of masses changed them by at most $7\%$. In all $1{,}637$ instances with $\eps<\frac12$ and in $4{,}672$ instances with $\eps>\frac12$, we also computed $N_*$ from its definition, by linear programs over the types $(p_i/q_i,x_i)$ of the atoms. For $n\gg L$ and up to 12 scales, we solved a discretized convex program for the Hellinger distance between the count profiles.

\begin{table}[p]
\centering
\footnotesize
\begin{tabular}{@{}p{0.62\textwidth}rl@{}}
\toprule
Check & instances & ratio\\
\midrule
\multicolumn{3}{@{}l}{\emph{$\nstar$ divided by $N$ (Theorem~\ref{thm:small})}}\\
$k=2$ & 2,953 & 0.078--4.9\\
limit of many light atoms & 1,637 & 0.48--6.6\\[2pt]
\multicolumn{3}{@{}l}{\emph{$\nstar(q,\eps,\alpha,\beta)$ divided by $N_\vartheta$ (Theorem~\ref{thm:two})}}\\
$k=2$, $\alpha\le\beta$ & 7,657 & 0.075--4.7\\
$k=2$, $\alpha>\beta$, $\eps\le1/4$ & 5,630 & 0.10--4.4\\
$k=3$, $\alpha\ge\beta$, $1/4<\eps<1/2$ & 370 & 0.16--1.5\\
limit of many light atoms, $\alpha\le\beta$, $\vartheta$ up to $1000$ & 2,094 & 0.28--5.1\\[2pt]
\multicolumn{3}{@{}l}{\emph{$\nstar(q,\eps,\alpha,\beta)$ divided by the formulas in Proposition~\ref{prop:coin} and Theorem~\ref{thm:largetwo}}}\\
$k=2$, $q_2\ge1/4$, $1/4<\eps<1/2$, $\alpha\ge\beta$ & 4,381 & 0.47--15\\
$k=2$, $\eps\ge1/2$, case (a) & 5,984 & 0.31--3.5\\
$k=2,3,4$, $\eps\ge1/2$, linear programs & 1,592 & 0.25--2.9\\
uniform, $\eps>0.95$, $\alpha\le\beta$, case (a) (see text) & 11,710 & 0.54--2.3\\
uniform, $\eps>0.95$, $\alpha>\beta$ (see text) & 1,274 & 0.50--1.9\\
one atom and tiny atoms, $\alpha>\beta$, $\tau\ge10^{-12}$ & 1,873 & 0.54--6.1\\
limit of many light atoms, $\eps\ge1/2$, $n\ge3L$ & 748 & 0.83--12\\[2pt]
\multicolumn{3}{@{}l}{\emph{$\nstar$ divided by $M$ (Theorem~\ref{thm:large})}}\\
$k=2$ & 4,252 & 0.19--2.2\\
$k=3$ & 6,200 & 0.25--1.5\\
$k=2,3,4$, second implementation & 76,462 & 0.17--2.3\\
uniform; heavy atom and uniform tail; two or three scales & 6,900 & 0.11--2.7\\
uniform, many samples & 15,036 & 0.18--3.8\\
one atom and tiny atoms & 1,205 & 0.48--7.8\\
one atom and tiny atoms, $n_1$ close to $L$ & 312 & 0.61--4.4\\
limit of many light atoms, $n\ge3L$ & 7,845 & 0.47--4.1\\
limit of many light atoms, all $n$ & 2,081 & 0.42--4.3\\
limit of many light atoms, $n\gg L$, up to 12 scales & 9,324 & 1.1--1.8\\[2pt]
\multicolumn{3}{@{}l}{\emph{$\nstar$ divided by $N_*$ (Theorem~\ref{thm:one})}}\\
$k=2$, $L$ up to $10^6$ & 2,379 & 0.04--1.3\\
$k=3,4$ & 1,239 & 0.03--1.1\\
up to $2\cdot10^{16}$ atoms, few samples & 646 & 0.13--1.8\\
limit of many light atoms, $\eps<1/2$ & 1,637 & 0.33--2.3\\
limit of many light atoms, $\eps>1/2$, $n\ge3L$ & 3,661 & 0.40--2.4\\
limit of many light atoms, $\eps>1/2$, all $n$ & 1,011 & 0.43--2.4\\
$p$ may charge symbols outside $[k]$ & 4,196 & 0.09--1.1\\[2pt]
\multicolumn{3}{@{}l}{\emph{First expression divided by the second one}}\\
$N$ and the closed form $\hat N$ of Theorem~\ref{thm:closed}, $L$ up to $10^6$ & 65,186 & 0.77--1.6\\
$N$ and $\hat N$, up to 40 scales & 2,407 & 0.66--2.8\\
$\max\{1/\eps,\Nd\}$ (Section~\ref{sec:direct}) and the right side of \eqref{eq:const} & 1,026 & 0.16--1.0\\
$N$ and the right side of \eqref{eq:amp}, $L$ up to $10^8$ & 3,208 & 0.24--1.0\\
$N$ and the formula of \citet{TPLab26}, $\eps<1/2$ & 10,320 & 0.57--6.9\\
$M$ and the formula of \citet{TPLab26}, $1/2\le\eps\le3/4$ & 5,510 & 0.33--5.7\\
$M$ and the formula of \citet{TPLab26}, $\eps>3/4$ & 1,088 & 0.62--5.2\\
$N$ and the formula of \citet{Dewas26}, $\delta=1/3$ & 2,181 & 0.57--6.7\\
$M$ and the formula of \citet{Dewas26}, $\delta=1/3$ & 1,608 & 0.25--3.4\\
$\max M$ (see text) and the formula of \citet{ProofRush26worst} & 150 & 1.0--2.4\\
$N$ and \eqref{eq:zipf} for Zipf's law, $k\le10^{40}$ & 34,440 & 0.41--8.3\\
$M$ and \eqref{eq:zipf} for Zipf's law, $\eps\in\{0.5,0.6,\dots,0.9,0.95\}$ & 1,170 & 0.26--1.7\\
\bottomrule
\end{tabular}
\caption{Smallest and largest observed ratios, rounded. All constants are set to $1$. The formulas are \eqref{eq:N} for $N$, Theorem~\ref{thm:two} for $N_\vartheta$, \eqref{eq:M} for $M$, and Theorem~\ref{thm:one} for $N_*$.}
\label{tab:num}
\end{table}

\paragraph{Results.} Table~\ref{tab:num} shows the smallest and the largest ratios. We saw no drift in $k$ or in the number of scales. The largest values are explained by Gaussian limits: for one atom of mass slightly above $\tau$ and tiny atoms, $n_2\approx Lq_1/(q_1-\tau)^2$, and the Gaussian test between the two binomial distributions needs about $8L\tau(1-\tau)/(q_1-\tau)^2$ samples as $L\to\infty$. So the ratio approaches $8(1-\tau)$. In the same way, $\nstar/N$ slowly approaches $8(1-r)$ for $k=2$ and $\eps\ll r$. For the comparison with \citet{ProofRush26worst} we took the maximum over references with one atom and a uniform rest. For $1{,}919$ random references with several scales, $M$ was at most $3.6$ times their formula.

\paragraph{The closed form and the quasinorm bounds.} We checked the two inequalities in Theorem~\ref{thm:closed} at $782{,}232$ pairs of a random reference with at most about $2{,}400$ atoms and a value of $m$, and at $9{,}628$ pairs for references with up to $40$ scales. They always held, up to relative errors of $10^{-13}$ in the first case and a tolerance of $10^{-6}$ in the second. With all constants set to $1$, the lower side in Corollary~\ref{cor:vv} never exceeded $N$ (in $66{,}463$ instances), and $N$ was at most $2.0$ times the upper side (in $1{,}277$ instances). For the references of Proposition~\ref{prop:sep} we used $1{,}200$ parameter triples with $0.003\le\eta\le0.25$ and $K$ up to $10^{30}$. All four relations in the proposition held with constants between $2.7$ and $11$.

\paragraph{Undecided instances.} The table contains only instances for which our methods gave an answer. For the limit of many light atoms with $n\gg L$ and up to 12 scales, this excludes 1,020 of 10,344 instances: 845 were not solved, and 175 were below the accuracy of the solver. In the two rows above it, 11 of 7,856 and 127 of 2,208 instances were not solved. For unequal errors in the limit of many light atoms, we left out 609 of 2,703 instances, in which the error exponent was below $10^{-6}$ and hence too close to the accuracy of the solver. In the third row for Theorem~\ref{thm:one}, 214 of 860 instances were out of the range of our program. For 60 of the 6,900 instances in the fourth row for Theorem~\ref{thm:large}, and for two uniform instances with many samples, we only have a lower bound for $\nstar$.

\paragraph{Unequal errors.} For $k=2$ we computed optimal threshold tests for binomial counts, as above. In the limit of many light atoms, errors $e^{-L_0}$ and $e^{-L_1}$ with $L_0=\vartheta L_1$ are possible if and only if $\max_{0<w<1}\min_\nu J_w(\nu)\ge L_1$, where $\nu$ is the empirical law of the masses that the adversary chooses, and $J_w$ is the error exponent of the best additive test for the weights $\frac w\vartheta$ and $1-w$ of the two errors. We enclosed this value by cutting planes; the two ends of the enclosure differed by at most $15\%$. For $k=3$ and $\frac14<\eps<\frac12$, and for $k\le4$ and $\eps\ge\frac12$, we also solved linear programs as above. For $\eps\ge\frac12$ the instances contain both $\alpha\le\beta$ and $\alpha>\beta$, and we divided by the formula of the case (a) or (b) in Theorem~\ref{thm:largetwo} that applies. For one atom and tiny atoms we used binomial distributions, as above. For uniform $q$ and small $\tau$ we computed the best test of $q$ against the uniform distribution on a random set of fewer than $\tau k$ atoms. It only depends on the number of different observations, and gives a lower bound for $\nstar$. For $\alpha>\beta$ we combined it with the two alternatives in (i) and (ii) of Appendix~\ref{app:largetwo}. The table compares these bounds with the formula, for error exponents whose ratio is at most $250$.

\paragraph{Lemmas and constructions.} We evaluated both sides of Lemma~\ref{lem:atomgen} for $7{,}354$ triples $(\lambda,\psi,\vartheta)$ and a fine grid of $\mu$. It holds there already with $\kappa=0.01$ and $\eta=0.1$, so the constants in the proof are far from optimal. Lemma~\ref{lem:pricesgen} was checked in $250{,}000$ random instances for (b) and in $12{,}600$ for (c); the left sides were at most $0.91$ times the right sides. We carried out the random constructions of Appendices~\ref{app:lower} and~\ref{app:large} for $187$ random references with atoms so light that the constants of the proofs are admissible. In $1{,}000$ draws for each of them, the measure $p$ always had mass at least $1$ and distance more than $\eps$, and the relative entropies, computed from the exact laws, respected the bounds in the proofs. The same holds for the constructions in (E) and (F) of Appendix~\ref{app:largetwo}, which we tried for $71$ references. We also checked the pairs $(p,x)$ in Appendix~\ref{app:one} in about $5{,}000$ instances. The scalar inequalities with explicit constants in the proofs were verified by interval arithmetic.

\subsection{The functional of the direct proof}\label{app:numgamma}

\begin{figure}[t]
\centering
\includegraphics[width=0.92\linewidth]{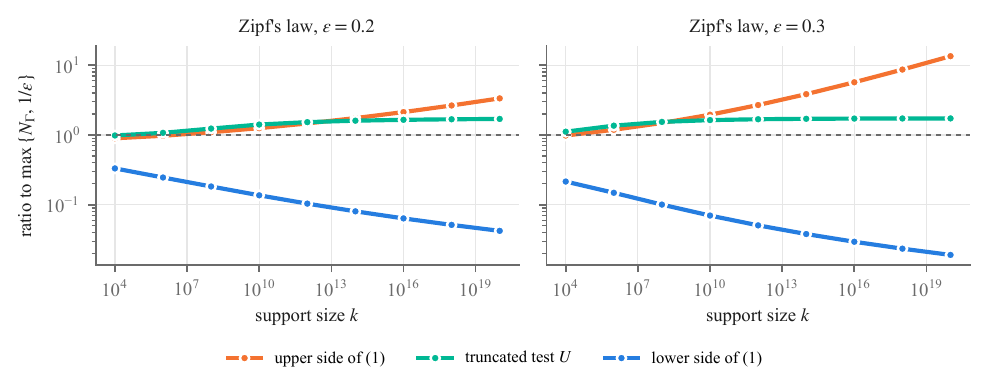}
\caption{Zipf's law and $\delta=\frac13$. We plot the two sides of \eqref{eq:vv} and the bound $U$ of the truncated test from \eqref{eq:U}, without constant factors, divided by $\max\{\Nd,1/\eps\}$.}
\label{fig:harm}
\end{figure}

\begin{figure}[t]
\centering
\includegraphics[width=0.55\linewidth]{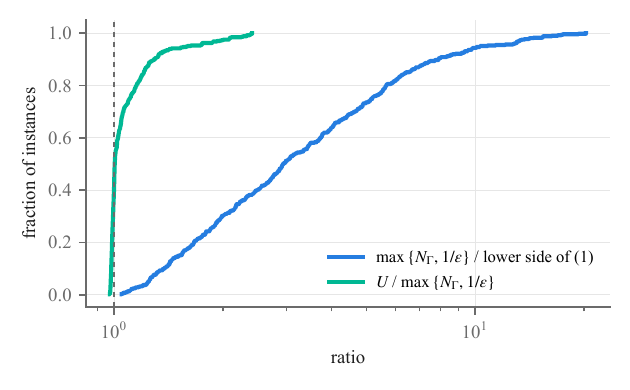}
\caption{Distribution functions of two ratios over $537$ random instances with $\delta=\frac13$, without constant factors.}
\label{fig:rand}
\end{figure}

\paragraph{Computation.} We represent $q$ by its distinct values and their multiplicities. Then $r_J$, $M_J$ and all sums over the bulk are differences of prefix sums, which we compute in double-double arithmetic. This matters: for Zipf's law with $k\ge10^{16}$, some of these differences are $13$ orders of magnitude smaller than the prefix sums. For given $J$ we find the water level by bisection, and we find $\Nd$ by bisection over $n$. On $60$ random references with at most $400$ atoms ($360$ values of $\Gamma$), this agrees with a direct implementation of \eqref{def:gamma} up to a relative error of $3\cdot10^{-13}$. For Zipf's law with $k>2\cdot10^5$ we keep the first $5{,}000$ atoms and replace each interval $[a,b)$ of a geometric partition with ratio $1.002$ by $b-a$ equal atoms of the same total mass. For $k=5\cdot10^4$ and $k=2\cdot10^5$ this changes $\Nd$ by a relative error of $10^{-5}$.

\paragraph{The closed form of $\Gamma$.} Lemma~\ref{lem:explicit} guarantees $1\le\Nd/\hat N_\Gamma\le\sqrt{33}$. In the $537$ random instances described below, the ratio is between $1.00$ and $1.60$ with median $1.02$, and for Zipf's law with $k$ up to $10^{20}$ and $\eps\in\{0.2,0.3\}$ it is about $1.17$. The largest value that we found in a search is $1.69$, for one atom of mass $0.15$, $80$ equal light atoms and $\eps\approx0.497$. The minimum in \eqref{def:gammahat} has to be taken for each atom separately. For example, let $q$ have one atom of mass $\frac12$, $10^4$ atoms of total mass $0.45$ and $K$ atoms of total mass $0.05$, and let $\eps=0.35$. Then $\Nd\approx222$ for all $K\ge10^9$. But for $J=k$ the aggregate term $\min\{\frac12\sum_i\qt_i,\sqrt{\norm\qt_{2/3}/n}\}$ is $\frac12>\eps$ for all $n\le4\,\norm\qt_{2/3}$, and $\norm\qt_{2/3}$ grows like $\sqrt K$.

\paragraph{Zipf's law.} Figure~\ref{fig:harm} compares $\max\{\Nd,1/\eps\}$ with the two sides $\max\{1/\eps,\Phivv(q,\eps)/\eps^2\}$ and $\max\{1/\eps,\Phivv(q,\eps/16)/\eps^2\}$ of \eqref{eq:vv} and with $U$, for $k$ from $10^4$ to $10^{20}$. The lower side falls behind like $1/\ln^2k$. At $k=10^{20}$ it is $0.042\,\Nd$ for $\eps=0.2$ and $0.019\,\Nd$ for $\eps=0.3$. The upper side grows by a power of $k$ and reaches $13.4\,\Nd$ for $\eps=0.3$. The ratio $U/\Nd$ stays between $0.98$ and $1.72$. For $k\ge10^{12}$, $\Nd/(k^{(1-\eps)/2}\ln k)$ is between $1.29$ and $1.52$.

\paragraph{Random instances.} Figure~\ref{fig:rand} shows $537$ pairs $(q,\eps)$ with $\eps\in[0.01,0.5)$ and between about $10$ and about $3{,}000$ atoms. The references come from $300$ draws, $50$ from each of six families: Pareto variables with a random exponent, powers $Y^\beta$ of uniform variables $Y$ with $\beta\in[1,8]$, log-normal variables with $\sigma\in[0.5,4]$, references with $q_1\in[1-2\eps,1-\eps]$ and a random rest, references with two scales, and power laws $i^{-\alpha}$ with $\alpha\in[0.5,2.5]$. In the fourth family $\eps$ is part of the draw. For each of the other references we drew two values of $\eps$, and we left out the $13$ pairs with $\eps\ge1-q_1$. The ratio of $\max\{\Nd,1/\eps\}$ to the lower side of \eqref{eq:vv} is at least $1.05$ in all instances, with median $2.94$. The ratio $U/\max\{\Nd,1/\eps\}$ has median $1.00$, its $90\%$ and $99\%$ quantiles are $1.29$ and $2.31$, and its maximum is $2.41$. The largest values occur if the light atoms together are heavier than $\eps$. In this case the ratio is not bounded: for the references of Proposition~\ref{prop:sep} with $K=10^{12}$, it is $3.5$, $3.8$ and $8.4$ for $\eta=\frac14$, $0.1$ and $0.01$.

\end{document}